%% file: main.tex
\documentclass[10pt,twocolumn,letterpaper]{article}
\usepackage[pagenumbers]{cvpr}
\input{preamble}

\usepackage[hidelinks]{hyperref}
\hypersetup{pdftitle={MapLift: Multi-View Pointmap Prediction from Orthorectified Satellite Imagery}}

\def\seattlecity{Seattle}
\title{MapLift: Multi-View Pointmap Prediction\\from Orthorectified Satellite Imagery}
\input{authors}
\newcommand{\appendixplate}[4][]{%
  \vspace*{\fill}%
  \begin{minipage}{\linewidth}
    \centering
    \includegraphics[page=#3,width=\linewidth,#1]{figures/appendix/#2.pdf}\par
    #4%
  \end{minipage}\par
  \vspace*{\fill}\clearpage}
\newcommand{\comparisonplate}[4]{%
  \vspace*{\fill}%
  \noindent\makebox[\linewidth][c]{\begin{minipage}{10in}
    \centering
    \includegraphics[width=\linewidth]{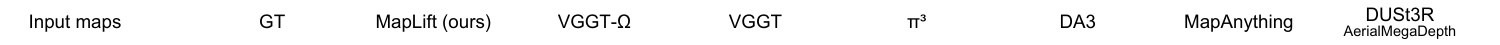}\par
    \nointerlineskip
    \includegraphics[page=#1,viewport=0 #2 540 #3,clip,width=\linewidth]{figures/appendix/comparison.pdf}\par
    #4%
  \end{minipage}}\par
  \vspace*{\fill}\clearpage}
\begin{document}
\raggedbottom
\maketitle

\input{\papersections/00_abstract}
\input{\papersections/01_introduction}

\input{\papersections/02_related_work}
\input{\papersections/03_problem_geometry}
\input{\papersections/04_method}
\input{\papersections/05_training}
\input{\papersections/06_experiments}

\FloatBarrier
\input{\papersections/07_limitations_conclusion}

\FloatBarrier
\label{end:maintext}
\input{\papersections/90_llm_usage}
{
  \small
  \bibliographystyle{ieeenat_fullname}
  \bibliography{references}
}
\clearpage
\appendix
\setcounter{table}{0}
\setcounter{figure}{0}
\renewcommand{\theHtable}{supp.\arabic{table}}
\renewcommand{\theHfigure}{supp.\arabic{figure}}
\twocolumn[\centering{\Large\bfseries Supplementary Material}\par\bigskip]
\renewcommand{\thetable}{S\arabic{table}}
\renewcommand{\thefigure}{S\arabic{figure}}
\input{\papersections/91_data_appendix}
\onecolumn
\begingroup

\captionsetup[figure]{labelfont=md,textfont=md}
\centering
\appendixplate{sat3d_four_views}{1}{\captionof{figure}{\satfirstcaption}\label{fig:sat3d_four_views}}
\appendixplate{sat3d_four_views}{2}{\captionof*{figure}{\satcontinuedcaption}}
\appendixplate{sat3d_synthetic_views}{1}{\captionof{figure}{\satsyntheticcaption}\label{fig:sat3d_synthetic_views}}
\appendixplate{us3d_processed_views}{1}{\captionof{figure}{\usprocessedcaption}\label{fig:us3d_processed_views}}
\endgroup
\twocolumn
\input{\papersections/92_evaluation_details}
\onecolumn
\begingroup

\captionsetup[figure]{labelfont=md,textfont=md}
\centering
\setlength{\paperwidth}{11in}
\setlength{\paperheight}{8.5in}
\setlength{\textwidth}{9.375in}
\setlength{\textheight}{6.9in}
\setlength{\topmargin}{-.10in}
\onecolumn
\makeatletter
\@colht=\textheight \@colroom=\textheight \vsize=\textheight
\makeatother
\ifdefined\pdfpagewidth
  \pdfpagewidth=\paperwidth \pdfpageheight=\paperheight
\else
\fi
\comparisonplate{1}{501}{755}{\captionof{figure}{\seattlecomparisoncaption}\label{fig:comparison_seattle}}
\comparisonplate{1}{250}{501}{\captionof*{figure}{\comparisoncontinued{fig:comparison_seattle}{\seattlecity}{6--10}}}
\comparisonplate{1}{6}{250}{\captionof*{figure}{\comparisoncontinued{fig:comparison_seattle}{\seattlecity}{11--15}}}
\comparisonplate{2}{473}{745}{\captionof{figure}{\uscomparisoncaption}\label{fig:comparison_us3d}}
\comparisonplate{2}{200}{473}{\captionof*{figure}{\comparisoncontinued{fig:comparison_us3d}{US3D}{6--10}}}
\endgroup
\end{document}

%% file: preamble.tex
\newif\ifdraftnotes
\draftnotesfalse
\definecolor{draftorange}{rgb}{0.65,0.28,0.04}

\newcommand{\R}{\mathbb{R}}
\newcommand{\vect}[1]{\boldsymbol{#1}}

\usepackage{booktabs}
\usepackage{array}
\usepackage{placeins}
\usepackage{float}
\usepackage{tikz}
\usetikzlibrary{arrows.meta}

\newcommand{\pending}{\textcolor{red}{\textsf{TBD}}}

\newcommand{\setresult}[3]{\expandafter\def\csname paperresult@#1@#2\endcsname{#3}}
\newcommand{\result}[2]{%
  \ifcsname paperresult@#1@#2\endcsname
    \csname paperresult@#1@#2\endcsname
  \else
    \PackageError{paper-results}{Undefined result #1/#2}{Declare it in results/result_values.tex.}%
  \fi}
\input{results/result_values}

\input{results/result_values_v019}

\input{results/result_values_v020}

\input{results/result_values_v026}

\input{results/result_values_v032}

\input{results/result_values_v036}

\input{results/result_values_v037}

\input{results/result_values_v040}

\input{results/result_values_v044}

%% file: results/result_values.tex
\setresult{val1}{sim3}{5.9543}
\setresult{val1}{se3}{5.9459}
\setresult{val2}{sim3}{4.5976}
\setresult{val2}{se3}{4.6012}
\setresult{val4}{sim3}{4.1392}
\setresult{val4}{se3}{4.1424}
\setresult{test1}{sim3}{6.6027}
\setresult{test1}{se3}{6.5917}
\setresult{test2}{sim3}{5.2211}
\setresult{test2}{se3}{5.2241}
\setresult{test4}{sim3}{4.5661}
\setresult{test4}{se3}{4.5609}
\setresult{us3d1}{sim3}{11.5335}
\setresult{us3d1}{se3}{11.5952}
\setresult{us3d2}{sim3}{7.9707}
\setresult{us3d2}{se3}{7.9879}
\setresult{us3d4}{sim3}{6.8530}
\setresult{us3d4}{se3}{6.8586}
\setresult{val_old}{sim3}{4.2948}
\setresult{val_delta}{gain}{3.62}
\setresult{val_gain}{onefour}{30.48}
\setresult{test_old}{sim3}{4.7440}
\setresult{test_delta}{gain}{3.75}
\setresult{test_gain}{onefour}{30.84}
\setresult{us3d_old}{sim3}{7.3822}
\setresult{us3d_delta}{gain}{7.17}
\setresult{us3d_gain}{onefour}{40.58}
\setresult{single}{sim3}{\pending}
\setresult{single}{se3}{\pending}
\setresult{multi}{sim3}{\pending}
\setresult{multi}{se3}{\pending}
\setresult{multi_repeat}{sim3}{\pending}
\setresult{b3_repeat}{sim3}{\pending}
\setresult{multi_off}{sim3}{\pending}
\setresult{b3_off}{sim3}{\pending}
\setresult{abl_direct}{sim3}{\pending}
\setresult{abl_direct}{se3}{\pending}
\setresult{abl_targets}{sim3}{\pending}
\setresult{abl_targets}{se3}{\pending}
\setresult{abl_weight}{sim3}{\pending}
\setresult{abl_weight}{se3}{\pending}
\setresult{abl_crossview}{sim3}{\pending}
\setresult{abl_crossview}{se3}{\pending}
\setresult{future_multi_loco_a}{sim3}{\pending}
\setresult{future_multi_loco_a}{se3}{\pending}
\setresult{future_full_loco_a}{sim3}{\pending}
\setresult{future_full_loco_a}{se3}{\pending}
\setresult{future_multi_loco_b}{sim3}{\pending}
\setresult{future_multi_loco_b}{se3}{\pending}
\setresult{future_full_loco_b}{sim3}{\pending}
\setresult{future_full_loco_b}{se3}{\pending}
\setresult{future_multi_loco_c}{sim3}{\pending}
\setresult{future_multi_loco_c}{se3}{\pending}
\setresult{future_full_loco_c}{sim3}{\pending}
\setresult{future_full_loco_c}{se3}{\pending}
\setresult{future_multi_loco_d}{sim3}{\pending}
\setresult{future_multi_loco_d}{se3}{\pending}
\setresult{future_full_loco_d}{sim3}{\pending}
\setresult{future_full_loco_d}{se3}{\pending}
\setresult{future_multi_loco_mean}{sim3}{\pending}
\setresult{future_multi_loco_mean}{se3}{\pending}
\setresult{future_full_loco_mean}{sim3}{\pending}
\setresult{future_full_loco_mean}{se3}{\pending}
\setresult{future_multi_us3d}{sim3}{\pending}
\setresult{future_multi_us3d}{se3}{\pending}
\setresult{future_full_us3d}{sim3}{\pending}
\setresult{future_full_us3d}{se3}{\pending}
\setresult{robust_multi_clean}{sim3}{\pending}
\setresult{robust_multi_clean}{se3}{\pending}
\setresult{robust_full_clean}{sim3}{\pending}
\setresult{robust_full_clean}{se3}{\pending}
\setresult{robust_multi_shift_small}{sim3}{\pending}
\setresult{robust_multi_shift_small}{se3}{\pending}
\setresult{robust_full_shift_small}{sim3}{\pending}
\setresult{robust_full_shift_small}{se3}{\pending}
\setresult{robust_multi_shift_large}{sim3}{\pending}
\setresult{robust_multi_shift_large}{se3}{\pending}
\setresult{robust_full_shift_large}{sim3}{\pending}
\setresult{robust_full_shift_large}{se3}{\pending}
\setresult{robust_multi_gsd_in}{sim3}{\pending}
\setresult{robust_multi_gsd_in}{se3}{\pending}
\setresult{robust_full_gsd_in}{sim3}{\pending}
\setresult{robust_full_gsd_in}{se3}{\pending}
\setresult{robust_multi_gsd_fine}{sim3}{\pending}
\setresult{robust_multi_gsd_fine}{se3}{\pending}
\setresult{robust_full_gsd_fine}{sim3}{\pending}
\setresult{robust_full_gsd_fine}{se3}{\pending}
\setresult{robust_multi_gsd_coarse}{sim3}{\pending}
\setresult{robust_multi_gsd_coarse}{se3}{\pending}
\setresult{robust_full_gsd_coarse}{sim3}{\pending}
\setresult{robust_full_gsd_coarse}{se3}{\pending}
\setresult{robust_multi_gsd_noise}{sim3}{\pending}
\setresult{robust_multi_gsd_noise}{se3}{\pending}
\setresult{robust_full_gsd_noise}{sim3}{\pending}
\setresult{robust_full_gsd_noise}{se3}{\pending}

\setresult{current_direct1}{se3}{\pending}
\setresult{current_direct1}{sim3}{\pending}
\setresult{current_direct2}{se3}{\pending}
\setresult{current_direct2}{sim3}{\pending}
\setresult{current_direct4}{se3}{\pending}
\setresult{current_direct4}{sim3}{\pending}
\setresult{current_ours1}{se3}{\pending}
\setresult{current_ours1}{sim3}{\pending}
\setresult{current_ours2}{se3}{\pending}
\setresult{current_ours2}{sim3}{\pending}
\setresult{current_ours4}{se3}{\pending}
\setresult{current_ours4}{sim3}{\pending}

\setresult{v08_baseline_city1}{group_sim3}{6.166}
\setresult{v08_baseline_city1}{ref_sim3}{6.166}
\setresult{v08_baseline_city1}{view_sim3}{6.166}
\setresult{v08_baseline_city1}{all_sim3}{5.156}
\setresult{v08_baseline_city1}{group_se3}{6.174}
\setresult{v08_baseline_city1}{ref_se3}{6.174}
\setresult{v08_baseline_city1}{interior}{6.016}
\setresult{v08_baseline_city1}{boundary}{6.511}
\setresult{v08_baseline_city2}{group_sim3}{5.291}
\setresult{v08_baseline_city2}{ref_sim3}{5.196}
\setresult{v08_baseline_city2}{view_sim3}{5.117}
\setresult{v08_baseline_city2}{all_sim3}{4.364}
\setresult{v08_baseline_city2}{group_se3}{5.310}
\setresult{v08_baseline_city2}{ref_se3}{5.210}
\setresult{v08_baseline_city2}{interior}{4.832}
\setresult{v08_baseline_city2}{boundary}{5.903}
\setresult{v08_baseline_city4}{group_sim3}{4.799}
\setresult{v08_baseline_city4}{ref_sim3}{4.643}
\setresult{v08_baseline_city4}{view_sim3}{4.675}
\setresult{v08_baseline_city4}{all_sim3}{4.025}
\setresult{v08_baseline_city4}{group_se3}{4.809}
\setresult{v08_baseline_city4}{ref_se3}{4.656}
\setresult{v08_baseline_city4}{interior}{4.171}
\setresult{v08_baseline_city4}{boundary}{5.527}
\setresult{v08_baseline_us3d1}{group_sim3}{11.219}
\setresult{v08_baseline_us3d1}{ref_sim3}{11.219}
\setresult{v08_baseline_us3d1}{view_sim3}{11.219}
\setresult{v08_baseline_us3d1}{all_sim3}{7.386}
\setresult{v08_baseline_us3d1}{group_se3}{11.296}
\setresult{v08_baseline_us3d1}{ref_se3}{11.296}
\setresult{v08_baseline_us3d1}{interior}{10.776}
\setresult{v08_baseline_us3d1}{boundary}{11.990}
\setresult{v08_baseline_us3d2}{group_sim3}{8.972}
\setresult{v08_baseline_us3d2}{ref_sim3}{8.794}
\setresult{v08_baseline_us3d2}{view_sim3}{8.778}
\setresult{v08_baseline_us3d2}{all_sim3}{6.164}
\setresult{v08_baseline_us3d2}{group_se3}{8.996}
\setresult{v08_baseline_us3d2}{ref_se3}{8.835}
\setresult{v08_baseline_us3d2}{interior}{8.131}
\setresult{v08_baseline_us3d2}{boundary}{9.964}
\setresult{v08_baseline_us3d4}{group_sim3}{8.222}
\setresult{v08_baseline_us3d4}{ref_sim3}{7.927}
\setresult{v08_baseline_us3d4}{view_sim3}{7.938}
\setresult{v08_baseline_us3d4}{all_sim3}{5.711}
\setresult{v08_baseline_us3d4}{group_se3}{8.230}
\setresult{v08_baseline_us3d4}{ref_se3}{7.963}
\setresult{v08_baseline_us3d4}{interior}{7.203}
\setresult{v08_baseline_us3d4}{boundary}{9.213}
\setresult{v08_ours_city1}{group_sim3}{5.793}
\setresult{v08_ours_city1}{ref_sim3}{5.793}
\setresult{v08_ours_city1}{view_sim3}{5.793}
\setresult{v08_ours_city1}{all_sim3}{4.916}
\setresult{v08_ours_city1}{group_se3}{5.782}
\setresult{v08_ours_city1}{ref_se3}{5.782}
\setresult{v08_ours_city1}{interior}{5.580}
\setresult{v08_ours_city1}{boundary}{6.261}
\setresult{v08_ours_city2}{group_sim3}{5.019}
\setresult{v08_ours_city2}{ref_sim3}{4.884}
\setresult{v08_ours_city2}{view_sim3}{4.795}
\setresult{v08_ours_city2}{all_sim3}{4.128}
\setresult{v08_ours_city2}{group_se3}{5.018}
\setresult{v08_ours_city2}{ref_se3}{4.880}
\setresult{v08_ours_city2}{interior}{4.467}
\setresult{v08_ours_city2}{boundary}{5.703}
\setresult{v08_ours_city4}{group_sim3}{4.545}
\setresult{v08_ours_city4}{ref_sim3}{4.356}
\setresult{v08_ours_city4}{view_sim3}{4.360}
\setresult{v08_ours_city4}{all_sim3}{3.777}
\setresult{v08_ours_city4}{group_se3}{4.537}
\setresult{v08_ours_city4}{ref_se3}{4.349}
\setresult{v08_ours_city4}{interior}{3.834}
\setresult{v08_ours_city4}{boundary}{5.344}
\setresult{v08_ours_city_repeat4}{ref_sim3}{5.888}
\setresult{v08_ours_city_sourceoff4}{ref_sim3}{5.793}
\setresult{v08_ours_us3d1}{group_sim3}{10.738}
\setresult{v08_ours_us3d1}{ref_sim3}{10.738}
\setresult{v08_ours_us3d1}{view_sim3}{10.738}
\setresult{v08_ours_us3d1}{all_sim3}{7.207}
\setresult{v08_ours_us3d1}{group_se3}{10.786}
\setresult{v08_ours_us3d1}{ref_se3}{10.786}
\setresult{v08_ours_us3d1}{interior}{10.315}
\setresult{v08_ours_us3d1}{boundary}{11.451}
\setresult{v08_ours_us3d2}{group_sim3}{8.302}
\setresult{v08_ours_us3d2}{ref_sim3}{8.131}
\setresult{v08_ours_us3d2}{view_sim3}{8.123}
\setresult{v08_ours_us3d2}{all_sim3}{5.852}
\setresult{v08_ours_us3d2}{group_se3}{8.317}
\setresult{v08_ours_us3d2}{ref_se3}{8.160}
\setresult{v08_ours_us3d2}{interior}{7.457}
\setresult{v08_ours_us3d2}{boundary}{9.312}
\setresult{v08_ours_us3d4}{group_sim3}{7.327}
\setresult{v08_ours_us3d4}{ref_sim3}{7.084}
\setresult{v08_ours_us3d4}{view_sim3}{7.100}
\setresult{v08_ours_us3d4}{all_sim3}{5.274}
\setresult{v08_ours_us3d4}{group_se3}{7.332}
\setresult{v08_ours_us3d4}{ref_se3}{7.108}
\setresult{v08_ours_us3d4}{interior}{6.340}
\setresult{v08_ours_us3d4}{boundary}{8.410}
\setresult{v08_ours_us3d_repeat4}{ref_sim3}{10.855}
\setresult{v08_ours_us3d_sourceoff4}{ref_sim3}{10.740}
\setresult{v08_vggt_city1}{group_sim3}{9.183}
\setresult{v08_vggt_city1}{ref_sim3}{9.183}
\setresult{v08_vggt_city1}{view_sim3}{9.183}
\setresult{v08_vggt_city1}{all_sim3}{8.532}
\setresult{v08_vggt_city1}{interior}{9.345}
\setresult{v08_vggt_city1}{boundary}{8.988}
\setresult{v08_vggt_city2}{group_sim3}{27.178}
\setresult{v08_vggt_city2}{ref_sim3}{8.968}
\setresult{v08_vggt_city2}{view_sim3}{9.577}
\setresult{v08_vggt_city2}{all_sim3}{8.860}
\setresult{v08_vggt_city2}{interior}{9.078}
\setresult{v08_vggt_city2}{boundary}{8.865}
\setresult{v08_vggt_city4}{group_sim3}{31.050}
\setresult{v08_vggt_city4}{ref_sim3}{8.594}
\setresult{v08_vggt_city4}{view_sim3}{9.646}
\setresult{v08_vggt_city4}{all_sim3}{8.983}
\setresult{v08_vggt_city4}{interior}{8.612}
\setresult{v08_vggt_city4}{boundary}{8.634}
\setresult{v08_vggt_us3d1}{group_sim3}{14.997}
\setresult{v08_vggt_us3d1}{ref_sim3}{14.997}
\setresult{v08_vggt_us3d1}{view_sim3}{14.997}
\setresult{v08_vggt_us3d1}{all_sim3}{10.480}
\setresult{v08_vggt_us3d1}{interior}{14.712}
\setresult{v08_vggt_us3d1}{boundary}{15.393}
\setresult{v08_vggt_us3d2}{group_sim3}{22.477}
\setresult{v08_vggt_us3d2}{ref_sim3}{21.754}
\setresult{v08_vggt_us3d2}{view_sim3}{21.567}
\setresult{v08_vggt_us3d2}{all_sim3}{14.185}
\setresult{v08_vggt_us3d2}{interior}{22.184}
\setresult{v08_vggt_us3d2}{boundary}{20.971}
\setresult{v08_vggt_us3d4}{group_sim3}{28.238}
\setresult{v08_vggt_us3d4}{ref_sim3}{27.280}
\setresult{v08_vggt_us3d4}{view_sim3}{26.907}
\setresult{v08_vggt_us3d4}{all_sim3}{17.571}
\setresult{v08_vggt_us3d4}{interior}{28.298}
\setresult{v08_vggt_us3d4}{boundary}{25.709}
\setresult{v08_omega_city1}{group_sim3}{8.551}
\setresult{v08_omega_city1}{ref_sim3}{8.551}
\setresult{v08_omega_city1}{view_sim3}{8.551}
\setresult{v08_omega_city1}{all_sim3}{7.851}
\setresult{v08_omega_city1}{interior}{8.611}
\setresult{v08_omega_city1}{boundary}{8.529}
\setresult{v08_omega_city2}{group_sim3}{21.155}
\setresult{v08_omega_city2}{ref_sim3}{9.108}
\setresult{v08_omega_city2}{view_sim3}{9.101}
\setresult{v08_omega_city2}{all_sim3}{8.152}
\setresult{v08_omega_city2}{interior}{9.163}
\setresult{v08_omega_city2}{boundary}{9.083}
\setresult{v08_omega_city4}{group_sim3}{21.594}
\setresult{v08_omega_city4}{ref_sim3}{9.051}
\setresult{v08_omega_city4}{view_sim3}{9.160}
\setresult{v08_omega_city4}{all_sim3}{8.171}
\setresult{v08_omega_city4}{interior}{9.115}
\setresult{v08_omega_city4}{boundary}{9.013}
\setresult{v08_omega_us3d1}{group_sim3}{14.137}
\setresult{v08_omega_us3d1}{ref_sim3}{14.137}
\setresult{v08_omega_us3d1}{view_sim3}{14.137}
\setresult{v08_omega_us3d1}{all_sim3}{9.904}
\setresult{v08_omega_us3d1}{interior}{13.899}
\setresult{v08_omega_us3d1}{boundary}{14.367}
\setresult{v08_omega_us3d2}{group_sim3}{43.135}
\setresult{v08_omega_us3d2}{ref_sim3}{42.793}
\setresult{v08_omega_us3d2}{view_sim3}{42.291}
\setresult{v08_omega_us3d2}{all_sim3}{30.272}
\setresult{v08_omega_us3d2}{interior}{44.506}
\setresult{v08_omega_us3d2}{boundary}{39.999}
\setresult{v08_omega_us3d4}{group_sim3}{56.130}
\setresult{v08_omega_us3d4}{ref_sim3}{56.355}
\setresult{v08_omega_us3d4}{view_sim3}{55.299}
\setresult{v08_omega_us3d4}{all_sim3}{40.146}
\setresult{v08_omega_us3d4}{interior}{58.549}
\setresult{v08_omega_us3d4}{boundary}{52.992}
\setresult{v08_pi3_city1}{group_sim3}{9.218}
\setresult{v08_pi3_city1}{ref_sim3}{9.218}
\setresult{v08_pi3_city1}{view_sim3}{9.218}
\setresult{v08_pi3_city1}{all_sim3}{8.549}
\setresult{v08_pi3_city1}{interior}{9.364}
\setresult{v08_pi3_city1}{boundary}{9.051}
\setresult{v08_pi3_city2}{group_sim3}{36.373}
\setresult{v08_pi3_city2}{ref_sim3}{9.175}
\setresult{v08_pi3_city2}{view_sim3}{9.066}
\setresult{v08_pi3_city2}{all_sim3}{8.413}
\setresult{v08_pi3_city2}{interior}{9.306}
\setresult{v08_pi3_city2}{boundary}{9.032}
\setresult{v08_pi3_city4}{group_sim3}{46.585}
\setresult{v08_pi3_city4}{ref_sim3}{9.066}
\setresult{v08_pi3_city4}{view_sim3}{9.019}
\setresult{v08_pi3_city4}{all_sim3}{8.419}
\setresult{v08_pi3_city4}{interior}{9.172}
\setresult{v08_pi3_city4}{boundary}{8.962}
\setresult{v08_pi3_us3d1}{group_sim3}{15.197}
\setresult{v08_pi3_us3d1}{ref_sim3}{15.197}
\setresult{v08_pi3_us3d1}{view_sim3}{15.197}
\setresult{v08_pi3_us3d1}{all_sim3}{10.535}
\setresult{v08_pi3_us3d1}{interior}{14.914}
\setresult{v08_pi3_us3d1}{boundary}{15.571}
\setresult{v08_pi3_us3d2}{group_sim3}{21.023}
\setresult{v08_pi3_us3d2}{ref_sim3}{19.808}
\setresult{v08_pi3_us3d2}{view_sim3}{19.825}
\setresult{v08_pi3_us3d2}{all_sim3}{13.220}
\setresult{v08_pi3_us3d2}{interior}{19.994}
\setresult{v08_pi3_us3d2}{boundary}{19.368}
\setresult{v08_pi3_us3d4}{group_sim3}{23.182}
\setresult{v08_pi3_us3d4}{ref_sim3}{22.087}
\setresult{v08_pi3_us3d4}{view_sim3}{22.072}
\setresult{v08_pi3_us3d4}{all_sim3}{14.786}
\setresult{v08_pi3_us3d4}{interior}{22.466}
\setresult{v08_pi3_us3d4}{boundary}{21.307}
\setresult{v08_da3_city1}{group_sim3}{11.057}
\setresult{v08_da3_city1}{ref_sim3}{11.057}
\setresult{v08_da3_city1}{view_sim3}{11.057}
\setresult{v08_da3_city1}{all_sim3}{10.492}
\setresult{v08_da3_city1}{interior}{11.334}
\setresult{v08_da3_city1}{boundary}{10.637}
\setresult{v08_da3_city2}{group_sim3}{19.519}
\setresult{v08_da3_city2}{ref_sim3}{10.163}
\setresult{v08_da3_city2}{view_sim3}{10.192}
\setresult{v08_da3_city2}{all_sim3}{9.557}
\setresult{v08_da3_city2}{interior}{10.264}
\setresult{v08_da3_city2}{boundary}{10.074}
\setresult{v08_da3_city4}{group_sim3}{18.037}
\setresult{v08_da3_city4}{ref_sim3}{9.589}
\setresult{v08_da3_city4}{view_sim3}{9.603}
\setresult{v08_da3_city4}{all_sim3}{8.814}
\setresult{v08_da3_city4}{interior}{9.676}
\setresult{v08_da3_city4}{boundary}{9.518}
\setresult{v08_da3_us3d1}{group_sim3}{19.283}
\setresult{v08_da3_us3d1}{ref_sim3}{19.283}
\setresult{v08_da3_us3d1}{view_sim3}{19.283}
\setresult{v08_da3_us3d1}{all_sim3}{14.245}
\setresult{v08_da3_us3d1}{interior}{19.316}
\setresult{v08_da3_us3d1}{boundary}{19.178}
\setresult{v08_da3_us3d2}{group_sim3}{31.284}
\setresult{v08_da3_us3d2}{ref_sim3}{29.675}
\setresult{v08_da3_us3d2}{view_sim3}{29.199}
\setresult{v08_da3_us3d2}{all_sim3}{19.746}
\setresult{v08_da3_us3d2}{interior}{30.681}
\setresult{v08_da3_us3d2}{boundary}{27.821}
\setresult{v08_da3_us3d4}{group_sim3}{45.860}
\setresult{v08_da3_us3d4}{ref_sim3}{45.382}
\setresult{v08_da3_us3d4}{view_sim3}{45.514}
\setresult{v08_da3_us3d4}{all_sim3}{29.836}
\setresult{v08_da3_us3d4}{interior}{48.246}
\setresult{v08_da3_us3d4}{boundary}{40.503}
\setresult{v08_mapanything_city1}{group_sim3}{10.031}
\setresult{v08_mapanything_city1}{ref_sim3}{10.031}
\setresult{v08_mapanything_city1}{view_sim3}{10.031}
\setresult{v08_mapanything_city1}{all_sim3}{9.454}
\setresult{v08_mapanything_city1}{group_se3}{98.085}
\setresult{v08_mapanything_city1}{ref_se3}{98.085}
\setresult{v08_mapanything_city1}{interior}{10.236}
\setresult{v08_mapanything_city1}{boundary}{9.754}
\setresult{v08_mapanything_city2}{group_sim3}{17.874}
\setresult{v08_mapanything_city2}{ref_sim3}{9.614}
\setresult{v08_mapanything_city2}{view_sim3}{9.548}
\setresult{v08_mapanything_city2}{all_sim3}{8.944}
\setresult{v08_mapanything_city2}{group_se3}{92.563}
\setresult{v08_mapanything_city2}{ref_se3}{92.265}
\setresult{v08_mapanything_city2}{interior}{9.774}
\setresult{v08_mapanything_city2}{boundary}{9.420}
\setresult{v08_mapanything_city4}{group_sim3}{25.923}
\setresult{v08_mapanything_city4}{ref_sim3}{9.449}
\setresult{v08_mapanything_city4}{view_sim3}{9.538}
\setresult{v08_mapanything_city4}{all_sim3}{8.964}
\setresult{v08_mapanything_city4}{group_se3}{92.244}
\setresult{v08_mapanything_city4}{ref_se3}{91.883}
\setresult{v08_mapanything_city4}{interior}{9.574}
\setresult{v08_mapanything_city4}{boundary}{9.310}
\setresult{v08_mapanything_us3d1}{group_sim3}{16.411}
\setresult{v08_mapanything_us3d1}{ref_sim3}{16.411}
\setresult{v08_mapanything_us3d1}{view_sim3}{16.411}
\setresult{v08_mapanything_us3d1}{all_sim3}{11.286}
\setresult{v08_mapanything_us3d1}{group_se3}{137.953}
\setresult{v08_mapanything_us3d1}{ref_se3}{137.953}
\setresult{v08_mapanything_us3d1}{interior}{16.333}
\setresult{v08_mapanything_us3d1}{boundary}{16.321}
\setresult{v08_mapanything_us3d2}{group_sim3}{18.009}
\setresult{v08_mapanything_us3d2}{ref_sim3}{17.488}
\setresult{v08_mapanything_us3d2}{view_sim3}{17.792}
\setresult{v08_mapanything_us3d2}{all_sim3}{11.639}
\setresult{v08_mapanything_us3d2}{group_se3}{125.209}
\setresult{v08_mapanything_us3d2}{ref_se3}{125.044}
\setresult{v08_mapanything_us3d2}{interior}{17.611}
\setresult{v08_mapanything_us3d2}{boundary}{17.084}
\setresult{v08_mapanything_us3d4}{group_sim3}{19.044}
\setresult{v08_mapanything_us3d4}{ref_sim3}{18.359}
\setresult{v08_mapanything_us3d4}{view_sim3}{18.849}
\setresult{v08_mapanything_us3d4}{all_sim3}{12.000}
\setresult{v08_mapanything_us3d4}{group_se3}{124.987}
\setresult{v08_mapanything_us3d4}{ref_se3}{124.757}
\setresult{v08_mapanything_us3d4}{interior}{18.656}
\setresult{v08_mapanything_us3d4}{boundary}{17.674}
\setresult{v08_baseline_balanced1}{group_sim3}{8.692}
\setresult{v08_baseline_balanced1}{ref_sim3}{8.692}
\setresult{v08_baseline_balanced1}{view_sim3}{8.692}
\setresult{v08_baseline_balanced1}{all_sim3}{6.271}
\setresult{v08_baseline_balanced1}{group_se3}{8.735}
\setresult{v08_baseline_balanced1}{ref_se3}{8.735}
\setresult{v08_baseline_balanced1}{interior}{8.396}
\setresult{v08_baseline_balanced1}{boundary}{9.251}
\setresult{v08_baseline_balanced2}{group_sim3}{7.132}
\setresult{v08_baseline_balanced2}{ref_sim3}{6.995}
\setresult{v08_baseline_balanced2}{view_sim3}{6.948}
\setresult{v08_baseline_balanced2}{all_sim3}{5.264}
\setresult{v08_baseline_balanced2}{group_se3}{7.153}
\setresult{v08_baseline_balanced2}{ref_se3}{7.023}
\setresult{v08_baseline_balanced2}{interior}{6.482}
\setresult{v08_baseline_balanced2}{boundary}{7.933}
\setresult{v08_baseline_balanced4}{group_sim3}{6.510}
\setresult{v08_baseline_balanced4}{ref_sim3}{6.285}
\setresult{v08_baseline_balanced4}{view_sim3}{6.306}
\setresult{v08_baseline_balanced4}{all_sim3}{4.868}
\setresult{v08_baseline_balanced4}{group_se3}{6.519}
\setresult{v08_baseline_balanced4}{ref_se3}{6.309}
\setresult{v08_baseline_balanced4}{interior}{5.687}
\setresult{v08_baseline_balanced4}{boundary}{7.370}
\setresult{v08_baseline_city}{gain1_4}{24.70}
\setresult{v08_baseline_city}{gain2_4}{10.64}
\setresult{v08_baseline_us3d}{gain1_4}{29.34}
\setresult{v08_baseline_us3d}{gain2_4}{9.87}
\setresult{v08_baseline_balanced}{gain1_4}{27.70}
\setresult{v08_ours_balanced1}{group_sim3}{8.266}
\setresult{v08_ours_balanced1}{ref_sim3}{8.266}
\setresult{v08_ours_balanced1}{view_sim3}{8.266}
\setresult{v08_ours_balanced1}{all_sim3}{6.062}
\setresult{v08_ours_balanced1}{group_se3}{8.284}
\setresult{v08_ours_balanced1}{ref_se3}{8.284}
\setresult{v08_ours_balanced1}{interior}{7.948}
\setresult{v08_ours_balanced1}{boundary}{8.856}
\setresult{v08_ours_balanced2}{group_sim3}{6.661}
\setresult{v08_ours_balanced2}{ref_sim3}{6.508}
\setresult{v08_ours_balanced2}{view_sim3}{6.459}
\setresult{v08_ours_balanced2}{all_sim3}{4.990}
\setresult{v08_ours_balanced2}{group_se3}{6.668}
\setresult{v08_ours_balanced2}{ref_se3}{6.520}
\setresult{v08_ours_balanced2}{interior}{5.962}
\setresult{v08_ours_balanced2}{boundary}{7.507}
\setresult{v08_ours_balanced4}{group_sim3}{5.936}
\setresult{v08_ours_balanced4}{ref_sim3}{5.720}
\setresult{v08_ours_balanced4}{view_sim3}{5.730}
\setresult{v08_ours_balanced4}{all_sim3}{4.525}
\setresult{v08_ours_balanced4}{group_se3}{5.934}
\setresult{v08_ours_balanced4}{ref_se3}{5.729}
\setresult{v08_ours_balanced4}{interior}{5.087}
\setresult{v08_ours_balanced4}{boundary}{6.877}
\setresult{v08_ours_city}{gain1_4}{24.80}
\setresult{v08_ours_city}{gain2_4}{10.81}
\setresult{v08_ours_us3d}{gain1_4}{34.03}
\setresult{v08_ours_us3d}{gain2_4}{12.88}
\setresult{v08_ours_balanced}{gain1_4}{30.80}
\setresult{v08_vggt_balanced1}{group_sim3}{12.090}
\setresult{v08_vggt_balanced1}{ref_sim3}{12.090}
\setresult{v08_vggt_balanced1}{view_sim3}{12.090}
\setresult{v08_vggt_balanced1}{all_sim3}{9.506}
\setresult{v08_vggt_balanced1}{interior}{12.028}
\setresult{v08_vggt_balanced1}{boundary}{12.191}
\setresult{v08_vggt_balanced2}{group_sim3}{24.827}
\setresult{v08_vggt_balanced2}{ref_sim3}{15.361}
\setresult{v08_vggt_balanced2}{view_sim3}{15.572}
\setresult{v08_vggt_balanced2}{all_sim3}{11.522}
\setresult{v08_vggt_balanced2}{interior}{15.631}
\setresult{v08_vggt_balanced2}{boundary}{14.918}
\setresult{v08_vggt_balanced4}{group_sim3}{29.644}
\setresult{v08_vggt_balanced4}{ref_sim3}{17.937}
\setresult{v08_vggt_balanced4}{view_sim3}{18.276}
\setresult{v08_vggt_balanced4}{all_sim3}{13.277}
\setresult{v08_vggt_balanced4}{interior}{18.455}
\setresult{v08_vggt_balanced4}{boundary}{17.171}
\setresult{v08_vggt_city}{gain1_4}{6.42}
\setresult{v08_vggt_city}{gain2_4}{4.17}
\setresult{v08_vggt_us3d}{gain1_4}{-81.90}
\setresult{v08_vggt_us3d}{gain2_4}{-25.40}
\setresult{v08_vggt_balanced}{gain1_4}{-48.36}
\setresult{v08_omega_balanced1}{group_sim3}{11.344}
\setresult{v08_omega_balanced1}{ref_sim3}{11.344}
\setresult{v08_omega_balanced1}{view_sim3}{11.344}
\setresult{v08_omega_balanced1}{all_sim3}{8.877}
\setresult{v08_omega_balanced1}{interior}{11.255}
\setresult{v08_omega_balanced1}{boundary}{11.448}
\setresult{v08_omega_balanced2}{group_sim3}{32.145}
\setresult{v08_omega_balanced2}{ref_sim3}{25.951}
\setresult{v08_omega_balanced2}{view_sim3}{25.696}
\setresult{v08_omega_balanced2}{all_sim3}{19.212}
\setresult{v08_omega_balanced2}{interior}{26.835}
\setresult{v08_omega_balanced2}{boundary}{24.541}
\setresult{v08_omega_balanced4}{group_sim3}{38.862}
\setresult{v08_omega_balanced4}{ref_sim3}{32.703}
\setresult{v08_omega_balanced4}{view_sim3}{32.229}
\setresult{v08_omega_balanced4}{all_sim3}{24.159}
\setresult{v08_omega_balanced4}{interior}{33.832}
\setresult{v08_omega_balanced4}{boundary}{31.002}
\setresult{v08_omega_city}{gain1_4}{-5.86}
\setresult{v08_omega_city}{gain2_4}{0.62}
\setresult{v08_omega_us3d}{gain1_4}{-298.65}
\setresult{v08_omega_us3d}{gain2_4}{-31.69}
\setresult{v08_omega_balanced}{gain1_4}{-188.30}
\setresult{v08_pi3_balanced1}{group_sim3}{12.207}
\setresult{v08_pi3_balanced1}{ref_sim3}{12.207}
\setresult{v08_pi3_balanced1}{view_sim3}{12.207}
\setresult{v08_pi3_balanced1}{all_sim3}{9.542}
\setresult{v08_pi3_balanced1}{interior}{12.139}
\setresult{v08_pi3_balanced1}{boundary}{12.311}
\setresult{v08_pi3_balanced2}{group_sim3}{28.698}
\setresult{v08_pi3_balanced2}{ref_sim3}{14.491}
\setresult{v08_pi3_balanced2}{view_sim3}{14.446}
\setresult{v08_pi3_balanced2}{all_sim3}{10.816}
\setresult{v08_pi3_balanced2}{interior}{14.650}
\setresult{v08_pi3_balanced2}{boundary}{14.200}
\setresult{v08_pi3_balanced4}{group_sim3}{34.884}
\setresult{v08_pi3_balanced4}{ref_sim3}{15.577}
\setresult{v08_pi3_balanced4}{view_sim3}{15.545}
\setresult{v08_pi3_balanced4}{all_sim3}{11.602}
\setresult{v08_pi3_balanced4}{interior}{15.819}
\setresult{v08_pi3_balanced4}{boundary}{15.134}
\setresult{v08_pi3_city}{gain1_4}{1.65}
\setresult{v08_pi3_city}{gain2_4}{1.18}
\setresult{v08_pi3_us3d}{gain1_4}{-45.34}
\setresult{v08_pi3_us3d}{gain2_4}{-11.51}
\setresult{v08_pi3_balanced}{gain1_4}{-27.60}
\setresult{v08_da3_balanced1}{group_sim3}{15.170}
\setresult{v08_da3_balanced1}{ref_sim3}{15.170}
\setresult{v08_da3_balanced1}{view_sim3}{15.170}
\setresult{v08_da3_balanced1}{all_sim3}{12.368}
\setresult{v08_da3_balanced1}{interior}{15.325}
\setresult{v08_da3_balanced1}{boundary}{14.907}
\setresult{v08_da3_balanced2}{group_sim3}{25.401}
\setresult{v08_da3_balanced2}{ref_sim3}{19.919}
\setresult{v08_da3_balanced2}{view_sim3}{19.695}
\setresult{v08_da3_balanced2}{all_sim3}{14.651}
\setresult{v08_da3_balanced2}{interior}{20.473}
\setresult{v08_da3_balanced2}{boundary}{18.948}
\setresult{v08_da3_balanced4}{group_sim3}{31.948}
\setresult{v08_da3_balanced4}{ref_sim3}{27.485}
\setresult{v08_da3_balanced4}{view_sim3}{27.558}
\setresult{v08_da3_balanced4}{all_sim3}{19.325}
\setresult{v08_da3_balanced4}{interior}{28.961}
\setresult{v08_da3_balanced4}{boundary}{25.011}
\setresult{v08_da3_city}{gain1_4}{13.28}
\setresult{v08_da3_city}{gain2_4}{5.65}
\setresult{v08_da3_us3d}{gain1_4}{-135.35}
\setresult{v08_da3_us3d}{gain2_4}{-52.93}
\setresult{v08_da3_balanced}{gain1_4}{-81.18}
\setresult{v08_mapanything_balanced1}{group_sim3}{13.221}
\setresult{v08_mapanything_balanced1}{ref_sim3}{13.221}
\setresult{v08_mapanything_balanced1}{view_sim3}{13.221}
\setresult{v08_mapanything_balanced1}{all_sim3}{10.370}
\setresult{v08_mapanything_balanced1}{group_se3}{118.019}
\setresult{v08_mapanything_balanced1}{ref_se3}{118.019}
\setresult{v08_mapanything_balanced1}{interior}{13.285}
\setresult{v08_mapanything_balanced1}{boundary}{13.038}
\setresult{v08_mapanything_balanced2}{group_sim3}{17.941}
\setresult{v08_mapanything_balanced2}{ref_sim3}{13.551}
\setresult{v08_mapanything_balanced2}{view_sim3}{13.670}
\setresult{v08_mapanything_balanced2}{all_sim3}{10.292}
\setresult{v08_mapanything_balanced2}{group_se3}{108.886}
\setresult{v08_mapanything_balanced2}{ref_se3}{108.654}
\setresult{v08_mapanything_balanced2}{interior}{13.692}
\setresult{v08_mapanything_balanced2}{boundary}{13.252}
\setresult{v08_mapanything_balanced4}{group_sim3}{22.483}
\setresult{v08_mapanything_balanced4}{ref_sim3}{13.904}
\setresult{v08_mapanything_balanced4}{view_sim3}{14.194}
\setresult{v08_mapanything_balanced4}{all_sim3}{10.482}
\setresult{v08_mapanything_balanced4}{group_se3}{108.615}
\setresult{v08_mapanything_balanced4}{ref_se3}{108.320}
\setresult{v08_mapanything_balanced4}{interior}{14.115}
\setresult{v08_mapanything_balanced4}{boundary}{13.492}
\setresult{v08_mapanything_city}{gain1_4}{5.80}
\setresult{v08_mapanything_city}{gain2_4}{1.71}
\setresult{v08_mapanything_us3d}{gain1_4}{-11.87}
\setresult{v08_mapanything_us3d}{gain2_4}{-4.98}
\setresult{v08_mapanything_balanced}{gain1_4}{-5.17}
\setresult{v08_advantage}{city}{6.17}
\setresult{v08_advantage}{us3d}{10.64}
\setresult{v08_advantage}{balanced}{8.99}
\setresult{v08_ours_city_pair}{rho}{0.773}
\setresult{v08_ours_city_pair}{controlled}{0.265}
\setresult{v08_ours_city_ref}{rho}{0.791}
\setresult{v08_ours_city_ref}{controlled}{0.332}
\setresult{v08_baseline_city_pair}{rho}{0.781}
\setresult{v08_baseline_city_pair}{controlled}{0.331}
\setresult{v08_baseline_city_ref}{rho}{0.800}
\setresult{v08_baseline_city_ref}{controlled}{0.388}
\setresult{v08_ours_us3d_pair}{rho}{0.696}
\setresult{v08_ours_us3d_pair}{controlled}{-0.070}
\setresult{v08_ours_us3d_ref}{rho}{0.697}
\setresult{v08_ours_us3d_ref}{controlled}{-0.084}
\setresult{v08_baseline_us3d_pair}{rho}{0.575}
\setresult{v08_baseline_us3d_pair}{controlled}{-0.351}
\setresult{v08_baseline_us3d_ref}{rho}{0.575}
\setresult{v08_baseline_us3d_ref}{controlled}{-0.366}

\setresult{v010_baseline_city1}{vertical}{0.05408}
\setresult{v010_baseline_city2}{vertical}{0.04549}
\setresult{v010_baseline_city4}{vertical}{0.04068}
\setresult{v010_ours_city1}{vertical}{0.05078}
\setresult{v010_ours_city1}{azimuth}{28.833}
\setresult{v010_ours_city1}{tilt}{4.543}
\setresult{v010_ours_city2}{vertical}{0.04264}
\setresult{v010_ours_city2}{azimuth}{25.146}
\setresult{v010_ours_city2}{tilt}{3.881}
\setresult{v010_ours_city4}{vertical}{0.03809}
\setresult{v010_ours_city4}{azimuth}{24.427}
\setresult{v010_ours_city4}{tilt}{3.483}
\setresult{v010_vggt_city1}{vertical}{0.07633}
\setresult{v010_vggt_city2}{vertical}{0.07333}
\setresult{v010_vggt_city4}{vertical}{0.06935}
\setresult{v010_omega_city1}{vertical}{0.07103}
\setresult{v010_omega_city2}{vertical}{0.07672}
\setresult{v010_omega_city4}{vertical}{0.07637}
\setresult{v010_pi3_city1}{vertical}{0.07584}
\setresult{v010_pi3_city2}{vertical}{0.07497}
\setresult{v010_pi3_city4}{vertical}{0.07388}
\setresult{v010_da3_city1}{vertical}{0.09243}
\setresult{v010_da3_city2}{vertical}{0.08426}
\setresult{v010_da3_city4}{vertical}{0.07577}
\setresult{v010_mapanything_city1}{vertical}{0.08234}
\setresult{v010_mapanything_city2}{vertical}{0.07907}
\setresult{v010_mapanything_city4}{vertical}{0.07747}
\setresult{v010_baseline_us3d1}{vertical}{0.06742}
\setresult{v010_baseline_us3d1}{normal}{38.485}
\setresult{v010_baseline_us3d1}{normal_acc}{35.60}
\setresult{v010_baseline_us3d1}{coverage}{86.73}
\setresult{v010_baseline_us3d2}{vertical}{0.05220}
\setresult{v010_baseline_us3d2}{normal}{37.174}
\setresult{v010_baseline_us3d2}{normal_acc}{37.81}
\setresult{v010_baseline_us3d2}{coverage}{86.73}
\setresult{v010_baseline_us3d4}{vertical}{0.04694}
\setresult{v010_baseline_us3d4}{normal}{36.731}
\setresult{v010_baseline_us3d4}{normal_acc}{38.51}
\setresult{v010_baseline_us3d4}{coverage}{86.73}
\setresult{v010_ours_us3d1}{vertical}{0.06370}
\setresult{v010_ours_us3d1}{normal}{29.160}
\setresult{v010_ours_us3d1}{normal_acc}{52.98}
\setresult{v010_ours_us3d1}{coverage}{86.73}
\setresult{v010_ours_us3d2}{vertical}{0.04810}
\setresult{v010_ours_us3d2}{normal}{28.200}
\setresult{v010_ours_us3d2}{normal_acc}{54.92}
\setresult{v010_ours_us3d2}{coverage}{86.73}
\setresult{v010_ours_us3d4}{vertical}{0.04195}
\setresult{v010_ours_us3d4}{normal}{27.892}
\setresult{v010_ours_us3d4}{normal_acc}{55.52}
\setresult{v010_ours_us3d4}{coverage}{86.73}
\setresult{v010_vggt_us3d1}{vertical}{0.07740}
\setresult{v010_vggt_us3d1}{normal}{26.101}
\setresult{v010_vggt_us3d1}{normal_acc}{61.00}
\setresult{v010_vggt_us3d1}{coverage}{86.73}
\setresult{v010_vggt_us3d2}{vertical}{0.11245}
\setresult{v010_vggt_us3d2}{normal}{27.526}
\setresult{v010_vggt_us3d2}{normal_acc}{58.16}
\setresult{v010_vggt_us3d2}{coverage}{86.73}
\setresult{v010_vggt_us3d4}{vertical}{0.14336}
\setresult{v010_vggt_us3d4}{normal}{28.540}
\setresult{v010_vggt_us3d4}{normal_acc}{56.07}
\setresult{v010_vggt_us3d4}{coverage}{86.73}
\setresult{v010_omega_us3d1}{vertical}{0.07497}
\setresult{v010_omega_us3d1}{normal}{34.637}
\setresult{v010_omega_us3d1}{normal_acc}{37.28}
\setresult{v010_omega_us3d1}{coverage}{86.73}
\setresult{v010_omega_us3d2}{vertical}{0.23817}
\setresult{v010_omega_us3d2}{normal}{45.961}
\setresult{v010_omega_us3d2}{normal_acc}{28.52}
\setresult{v010_omega_us3d2}{coverage}{86.73}
\setresult{v010_omega_us3d4}{vertical}{0.30555}
\setresult{v010_omega_us3d4}{normal}{48.504}
\setresult{v010_omega_us3d4}{normal_acc}{26.48}
\setresult{v010_omega_us3d4}{coverage}{86.73}
\setresult{v010_pi3_us3d1}{vertical}{0.07630}
\setresult{v010_pi3_us3d1}{normal}{29.275}
\setresult{v010_pi3_us3d1}{normal_acc}{54.66}
\setresult{v010_pi3_us3d1}{coverage}{86.73}
\setresult{v010_pi3_us3d2}{vertical}{0.09916}
\setresult{v010_pi3_us3d2}{normal}{30.807}
\setresult{v010_pi3_us3d2}{normal_acc}{51.83}
\setresult{v010_pi3_us3d2}{coverage}{86.73}
\setresult{v010_pi3_us3d4}{vertical}{0.10857}
\setresult{v010_pi3_us3d4}{normal}{31.902}
\setresult{v010_pi3_us3d4}{normal_acc}{49.91}
\setresult{v010_pi3_us3d4}{coverage}{86.73}
\setresult{v010_da3_us3d1}{vertical}{0.10539}
\setresult{v010_da3_us3d1}{normal}{34.885}
\setresult{v010_da3_us3d1}{normal_acc}{41.99}
\setresult{v010_da3_us3d1}{coverage}{86.73}
\setresult{v010_da3_us3d2}{vertical}{0.15607}
\setresult{v010_da3_us3d2}{normal}{37.004}
\setresult{v010_da3_us3d2}{normal_acc}{38.30}
\setresult{v010_da3_us3d2}{coverage}{86.73}
\setresult{v010_da3_us3d4}{vertical}{0.23855}
\setresult{v010_da3_us3d4}{normal}{41.573}
\setresult{v010_da3_us3d4}{normal_acc}{31.76}
\setresult{v010_da3_us3d4}{coverage}{86.73}
\setresult{v010_mapanything_us3d1}{vertical}{0.08429}
\setresult{v010_mapanything_us3d1}{normal}{33.747}
\setresult{v010_mapanything_us3d1}{normal_acc}{45.09}
\setresult{v010_mapanything_us3d1}{coverage}{86.73}
\setresult{v010_mapanything_us3d2}{vertical}{0.08748}
\setresult{v010_mapanything_us3d2}{normal}{34.014}
\setresult{v010_mapanything_us3d2}{normal_acc}{44.82}
\setresult{v010_mapanything_us3d2}{coverage}{86.73}
\setresult{v010_mapanything_us3d4}{vertical}{0.09069}
\setresult{v010_mapanything_us3d4}{normal}{34.718}
\setresult{v010_mapanything_us3d4}{normal_acc}{43.52}
\setresult{v010_mapanything_us3d4}{coverage}{86.73}
\setresult{v010_baseline_balanced1}{vertical}{0.06075}
\setresult{v010_baseline_balanced2}{vertical}{0.04884}
\setresult{v010_baseline_balanced4}{vertical}{0.04381}
\setresult{v010_ours_balanced1}{vertical}{0.05724}
\setresult{v010_ours_balanced2}{vertical}{0.04537}
\setresult{v010_ours_balanced4}{vertical}{0.04002}
\setresult{v010_vggt_balanced1}{vertical}{0.07687}
\setresult{v010_vggt_balanced2}{vertical}{0.09289}
\setresult{v010_vggt_balanced4}{vertical}{0.10635}
\setresult{v010_omega_balanced1}{vertical}{0.07300}
\setresult{v010_omega_balanced2}{vertical}{0.15744}
\setresult{v010_omega_balanced4}{vertical}{0.19096}
\setresult{v010_pi3_balanced1}{vertical}{0.07607}
\setresult{v010_pi3_balanced2}{vertical}{0.08706}
\setresult{v010_pi3_balanced4}{vertical}{0.09123}
\setresult{v010_da3_balanced1}{vertical}{0.09891}
\setresult{v010_da3_balanced2}{vertical}{0.12016}
\setresult{v010_da3_balanced4}{vertical}{0.15716}
\setresult{v010_mapanything_balanced1}{vertical}{0.08332}
\setresult{v010_mapanything_balanced2}{vertical}{0.08327}
\setresult{v010_mapanything_balanced4}{vertical}{0.08408}
\setresult{v010_native_city1}{height}{6.987}
\setresult{v010_native_city1}{height_shape}{6.869}
\setresult{v010_native_city1}{height_bias}{0.235}
\setresult{v010_native_city1}{high}{26.712}
\setresult{v010_native_city1}{high_bias}{-19.758}
\setresult{v010_native_city1}{edge}{7.963}
\setresult{v010_native_city1}{scale_pct}{1.77}
\setresult{v010_native_city2}{height}{6.036}
\setresult{v010_native_city2}{height_shape}{5.925}
\setresult{v010_native_city2}{height_bias}{0.038}
\setresult{v010_native_city2}{high}{21.566}
\setresult{v010_native_city2}{high_bias}{-16.230}
\setresult{v010_native_city2}{edge}{7.536}
\setresult{v010_native_city2}{scale_pct}{1.69}
\setresult{v010_native_city4}{height}{5.508}
\setresult{v010_native_city4}{height_shape}{5.440}
\setresult{v010_native_city4}{height_bias}{0.240}
\setresult{v010_native_city4}{high}{18.830}
\setresult{v010_native_city4}{high_bias}{-14.214}
\setresult{v010_native_city4}{edge}{7.221}
\setresult{v010_native_city4}{scale_pct}{1.58}
\setresult{v010_native_us3d1}{height}{10.257}
\setresult{v010_native_us3d1}{height_shape}{10.155}
\setresult{v010_native_us3d1}{height_bias}{-2.576}
\setresult{v010_native_us3d1}{high}{32.386}
\setresult{v010_native_us3d1}{high_bias}{-29.241}
\setresult{v010_native_us3d1}{edge}{14.389}
\setresult{v010_native_us3d1}{scale_pct}{2.24}
\setresult{v010_native_us3d2}{height}{7.873}
\setresult{v010_native_us3d2}{height_shape}{7.796}
\setresult{v010_native_us3d2}{height_bias}{-1.696}
\setresult{v010_native_us3d2}{high}{24.634}
\setresult{v010_native_us3d2}{high_bias}{-21.214}
\setresult{v010_native_us3d2}{edge}{12.306}
\setresult{v010_native_us3d2}{scale_pct}{2.06}
\setresult{v010_native_us3d4}{height}{6.899}
\setresult{v010_native_us3d4}{height_shape}{6.839}
\setresult{v010_native_us3d4}{height_bias}{-1.028}
\setresult{v010_native_us3d4}{high}{21.034}
\setresult{v010_native_us3d4}{high_bias}{-17.128}
\setresult{v010_native_us3d4}{edge}{11.390}
\setresult{v010_native_us3d4}{scale_pct}{2.01}
\setresult{v010_normal}{reduction}{24.06}
\setresult{v010_normal}{gain}{4.35}

\setresult{v012_mixed_city_val1}{se3}{6.5602}
\setresult{v012_mixed_city_val1}{height}{46.690}
\setresult{v012_mixed_city_val1}{bias}{41.099}
\setresult{v012_mixed_city_val1}{normal}{31.335}
\setresult{v012_four_city_city_val1}{se3}{6.4986}
\setresult{v012_four_city_city_val1}{height}{119.498}
\setresult{v012_four_city_city_val1}{bias}{114.358}
\setresult{v012_four_city_city_val1}{normal}{31.699}
\setresult{v012_change_city_val1}{se3_pct}{-0.94}
\setresult{v012_mixed_city_val2}{se3}{5.3118}
\setresult{v012_mixed_city_val2}{height}{42.152}
\setresult{v012_mixed_city_val2}{bias}{37.065}
\setresult{v012_mixed_city_val2}{normal}{30.000}
\setresult{v012_four_city_city_val2}{se3}{5.2730}
\setresult{v012_four_city_city_val2}{height}{72.141}
\setresult{v012_four_city_city_val2}{bias}{67.819}
\setresult{v012_four_city_city_val2}{normal}{29.145}
\setresult{v012_change_city_val2}{se3_pct}{-0.73}
\setresult{v012_mixed_city_val4}{se3}{4.6993}
\setresult{v012_mixed_city_val4}{height}{32.438}
\setresult{v012_mixed_city_val4}{bias}{28.164}
\setresult{v012_mixed_city_val4}{normal}{28.962}
\setresult{v012_four_city_city_val4}{se3}{4.7069}
\setresult{v012_four_city_city_val4}{height}{45.018}
\setresult{v012_four_city_city_val4}{bias}{41.465}
\setresult{v012_four_city_city_val4}{normal}{27.795}
\setresult{v012_change_city_val4}{se3_pct}{0.16}
\setresult{v012_mixed_sim_val1}{se3}{5.8339}
\setresult{v012_mixed_sim_val1}{height}{18.449}
\setresult{v012_mixed_sim_val1}{bias}{13.600}
\setresult{v012_mixed_sim_val1}{normal}{28.023}
\setresult{v012_four_city_sim_val1}{se3}{5.6361}
\setresult{v012_four_city_sim_val1}{height}{39.978}
\setresult{v012_four_city_sim_val1}{bias}{35.591}
\setresult{v012_four_city_sim_val1}{normal}{27.685}
\setresult{v012_change_sim_val1}{se3_pct}{-3.39}
\setresult{v012_mixed_sim_val2}{se3}{4.0900}
\setresult{v012_mixed_sim_val2}{height}{15.961}
\setresult{v012_mixed_sim_val2}{bias}{12.103}
\setresult{v012_mixed_sim_val2}{normal}{26.412}
\setresult{v012_four_city_sim_val2}{se3}{4.0449}
\setresult{v012_four_city_sim_val2}{height}{38.249}
\setresult{v012_four_city_sim_val2}{bias}{34.927}
\setresult{v012_four_city_sim_val2}{normal}{26.612}
\setresult{v012_change_sim_val2}{se3_pct}{-1.10}
\setresult{v012_mixed_sim_val4}{se3}{3.3408}
\setresult{v012_mixed_sim_val4}{height}{8.837}
\setresult{v012_mixed_sim_val4}{bias}{5.637}
\setresult{v012_mixed_sim_val4}{normal}{25.706}
\setresult{v012_four_city_sim_val4}{se3}{3.2024}
\setresult{v012_four_city_sim_val4}{height}{16.053}
\setresult{v012_four_city_sim_val4}{bias}{13.221}
\setresult{v012_four_city_sim_val4}{normal}{25.666}
\setresult{v012_change_sim_val4}{se3_pct}{-4.14}
\setresult{v012_mixed_sim_val6}{se3}{3.1126}
\setresult{v012_mixed_sim_val6}{height}{7.020}
\setresult{v012_mixed_sim_val6}{bias}{4.219}
\setresult{v012_mixed_sim_val6}{normal}{25.589}
\setresult{v012_four_city_sim_val6}{se3}{2.9995}
\setresult{v012_four_city_sim_val6}{height}{12.618}
\setresult{v012_four_city_sim_val6}{bias}{10.116}
\setresult{v012_four_city_sim_val6}{normal}{25.537}
\setresult{v012_change_sim_val6}{se3_pct}{-3.64}
\setresult{v012_mixed_city1}{se3}{7.3524}
\setresult{v012_mixed_city1}{height}{48.707}
\setresult{v012_mixed_city1}{bias}{40.804}
\setresult{v012_mixed_city1}{normal}{32.234}
\setresult{v012_four_city_city1}{se3}{7.2358}
\setresult{v012_four_city_city1}{height}{126.357}
\setresult{v012_four_city_city1}{bias}{119.175}
\setresult{v012_four_city_city1}{normal}{32.539}
\setresult{v012_change_city1}{se3_pct}{-1.59}
\setresult{v012_mixed_city2}{se3}{6.0093}
\setresult{v012_mixed_city2}{height}{45.322}
\setresult{v012_mixed_city2}{bias}{38.676}
\setresult{v012_mixed_city2}{normal}{30.748}
\setresult{v012_four_city_city2}{se3}{5.9478}
\setresult{v012_four_city_city2}{height}{81.270}
\setresult{v012_four_city_city2}{bias}{75.430}
\setresult{v012_four_city_city2}{normal}{29.576}
\setresult{v012_change_city2}{se3_pct}{-1.02}
\setresult{v012_mixed_city4}{se3}{5.1780}
\setresult{v012_mixed_city4}{height}{39.302}
\setresult{v012_mixed_city4}{bias}{33.780}
\setresult{v012_mixed_city4}{normal}{30.050}
\setresult{v012_four_city_city4}{se3}{5.1035}
\setresult{v012_four_city_city4}{height}{60.509}
\setresult{v012_four_city_city4}{bias}{55.954}
\setresult{v012_four_city_city4}{normal}{28.808}
\setresult{v012_change_city4}{se3_pct}{-1.44}
\setresult{v012_mixed_sim1}{se3}{7.3651}
\setresult{v012_mixed_sim1}{height}{17.446}
\setresult{v012_mixed_sim1}{bias}{9.871}
\setresult{v012_mixed_sim1}{normal}{28.998}
\setresult{v012_four_city_sim1}{se3}{7.1623}
\setresult{v012_four_city_sim1}{height}{34.711}
\setresult{v012_four_city_sim1}{bias}{27.677}
\setresult{v012_four_city_sim1}{normal}{28.309}
\setresult{v012_change_sim1}{se3_pct}{-2.75}
\setresult{v012_mixed_sim2}{se3}{4.7690}
\setresult{v012_mixed_sim2}{height}{16.740}
\setresult{v012_mixed_sim2}{bias}{11.292}
\setresult{v012_mixed_sim2}{normal}{27.337}
\setresult{v012_four_city_sim2}{se3}{4.7145}
\setresult{v012_four_city_sim2}{height}{40.854}
\setresult{v012_four_city_sim2}{bias}{35.995}
\setresult{v012_four_city_sim2}{normal}{27.658}
\setresult{v012_change_sim2}{se3_pct}{-1.14}
\setresult{v012_mixed_sim4}{se3}{4.2064}
\setresult{v012_mixed_sim4}{height}{9.017}
\setresult{v012_mixed_sim4}{bias}{4.482}
\setresult{v012_mixed_sim4}{normal}{26.599}
\setresult{v012_four_city_sim4}{se3}{4.0963}
\setresult{v012_four_city_sim4}{height}{19.813}
\setresult{v012_four_city_sim4}{bias}{15.617}
\setresult{v012_four_city_sim4}{normal}{26.482}
\setresult{v012_change_sim4}{se3_pct}{-2.62}
\setresult{v012_mixed_sim6}{se3}{3.8282}
\setresult{v012_mixed_sim6}{height}{8.426}
\setresult{v012_mixed_sim6}{bias}{4.754}
\setresult{v012_mixed_sim6}{normal}{26.634}
\setresult{v012_four_city_sim6}{se3}{3.7092}
\setresult{v012_four_city_sim6}{height}{18.900}
\setresult{v012_four_city_sim6}{bias}{15.499}
\setresult{v012_four_city_sim6}{normal}{26.414}
\setresult{v012_change_sim6}{se3_pct}{-3.11}
\setresult{v012_mixed_us3d1}{se3}{10.9669}
\setresult{v012_mixed_us3d1}{height}{11.183}
\setresult{v012_mixed_us3d1}{bias}{2.386}
\setresult{v012_mixed_us3d1}{normal}{31.714}
\setresult{v012_four_city_us3d1}{se3}{11.4363}
\setresult{v012_four_city_us3d1}{height}{15.129}
\setresult{v012_four_city_us3d1}{bias}{9.806}
\setresult{v012_four_city_us3d1}{normal}{32.863}
\setresult{v012_change_us3d1}{se3_pct}{4.28}
\setresult{v012_mixed_us3d2}{se3}{7.6862}
\setresult{v012_mixed_us3d2}{height}{7.594}
\setresult{v012_mixed_us3d2}{bias}{0.738}
\setresult{v012_mixed_us3d2}{normal}{29.393}
\setresult{v012_four_city_us3d2}{se3}{8.5573}
\setresult{v012_four_city_us3d2}{height}{11.324}
\setresult{v012_four_city_us3d2}{bias}{8.557}
\setresult{v012_four_city_us3d2}{normal}{30.714}
\setresult{v012_change_us3d2}{se3_pct}{11.33}
\setresult{v012_mixed_us3d4}{se3}{6.6002}
\setresult{v012_mixed_us3d4}{height}{6.426}
\setresult{v012_mixed_us3d4}{bias}{0.816}
\setresult{v012_mixed_us3d4}{normal}{28.881}
\setresult{v012_four_city_us3d4}{se3}{7.9222}
\setresult{v012_four_city_us3d4}{height}{10.311}
\setresult{v012_four_city_us3d4}{bias}{8.522}
\setresult{v012_four_city_us3d4}{normal}{30.011}
\setresult{v012_change_us3d4}{se3_pct}{20.03}
\setresult{v012_mixed_balanced1}{se3}{9.1596}
\setresult{v012_mixed_balanced2}{se3}{6.8478}
\setresult{v012_mixed_balanced4}{se3}{5.8891}
\setresult{v012_four_city_balanced1}{se3}{9.3360}
\setresult{v012_four_city_balanced2}{se3}{7.2525}
\setresult{v012_four_city_balanced4}{se3}{6.5128}
\setresult{v012_four_city_us3d}{gain1_4}{30.73}

%% file: results/result_values_v019.tex
\setresult{v019_main_seattle_s4_n1}{sim3}{5.408}
\setresult{v019_main_seattle_s4_n1}{se3}{5.390}
\setresult{v019_main_seattle_s4_n1}{normal}{26.241}
\setresult{v019_main_seattle_s4_n1}{q}{5.421}
\setresult{v019_main_seattle_s4_n1}{tilt}{3.526}
\setresult{v019_main_seattle_s4_n1}{scale_pct}{1.355}
\setresult{v019_main_seattle_s4_n1}{coverage_pct}{90.963}
\setresult{v019_main_seattle_s4_n2}{sim3}{4.221}
\setresult{v019_main_seattle_s4_n2}{se3}{4.224}
\setresult{v019_main_seattle_s4_n2}{normal}{25.746}
\setresult{v019_main_seattle_s4_n2}{q}{5.157}
\setresult{v019_main_seattle_s4_n2}{tilt}{3.412}
\setresult{v019_main_seattle_s4_n2}{scale_pct}{1.136}
\setresult{v019_main_seattle_s4_n2}{coverage_pct}{90.963}
\setresult{v019_main_seattle_s4_n4}{sim3}{3.888}
\setresult{v019_main_seattle_s4_n4}{se3}{3.892}
\setresult{v019_main_seattle_s4_n4}{normal}{25.537}
\setresult{v019_main_seattle_s4_n4}{q}{5.143}
\setresult{v019_main_seattle_s4_n4}{tilt}{3.720}
\setresult{v019_main_seattle_s4_n4}{scale_pct}{1.064}
\setresult{v019_main_seattle_s4_n4}{coverage_pct}{90.963}
\setresult{v019_main3000_seattle_s4_n1}{sim3}{5.654}
\setresult{v019_main3000_seattle_s4_n1}{se3}{5.629}
\setresult{v019_main3000_seattle_s4_n1}{normal}{51.812}
\setresult{v019_main3000_seattle_s4_n1}{q}{5.996}
\setresult{v019_main3000_seattle_s4_n1}{tilt}{5.166}
\setresult{v019_main3000_seattle_s4_n1}{scale_pct}{1.368}
\setresult{v019_main3000_seattle_s4_n1}{coverage_pct}{90.963}
\setresult{v019_main3000_seattle_s4_n2}{sim3}{4.329}
\setresult{v019_main3000_seattle_s4_n2}{se3}{4.326}
\setresult{v019_main3000_seattle_s4_n2}{normal}{51.756}
\setresult{v019_main3000_seattle_s4_n2}{q}{5.988}
\setresult{v019_main3000_seattle_s4_n2}{tilt}{5.237}
\setresult{v019_main3000_seattle_s4_n2}{scale_pct}{1.071}
\setresult{v019_main3000_seattle_s4_n2}{coverage_pct}{90.963}
\setresult{v019_main3000_seattle_s4_n4}{sim3}{4.042}
\setresult{v019_main3000_seattle_s4_n4}{se3}{4.045}
\setresult{v019_main3000_seattle_s4_n4}{normal}{51.834}
\setresult{v019_main3000_seattle_s4_n4}{q}{5.988}
\setresult{v019_main3000_seattle_s4_n4}{tilt}{5.201}
\setresult{v019_main3000_seattle_s4_n4}{scale_pct}{0.996}
\setresult{v019_main3000_seattle_s4_n4}{coverage_pct}{90.963}
\setresult{v019_main6000_seattle_s4_n1}{sim3}{5.423}
\setresult{v019_main6000_seattle_s4_n1}{se3}{5.414}
\setresult{v019_main6000_seattle_s4_n1}{normal}{28.101}
\setresult{v019_main6000_seattle_s4_n1}{q}{5.695}
\setresult{v019_main6000_seattle_s4_n1}{tilt}{3.911}
\setresult{v019_main6000_seattle_s4_n1}{scale_pct}{1.268}
\setresult{v019_main6000_seattle_s4_n1}{coverage_pct}{90.963}
\setresult{v019_main6000_seattle_s4_n2}{sim3}{4.199}
\setresult{v019_main6000_seattle_s4_n2}{se3}{4.206}
\setresult{v019_main6000_seattle_s4_n2}{normal}{26.832}
\setresult{v019_main6000_seattle_s4_n2}{q}{5.304}
\setresult{v019_main6000_seattle_s4_n2}{tilt}{3.596}
\setresult{v019_main6000_seattle_s4_n2}{scale_pct}{1.061}
\setresult{v019_main6000_seattle_s4_n2}{coverage_pct}{90.963}
\setresult{v019_main6000_seattle_s4_n4}{sim3}{3.850}
\setresult{v019_main6000_seattle_s4_n4}{se3}{3.855}
\setresult{v019_main6000_seattle_s4_n4}{normal}{26.165}
\setresult{v019_main6000_seattle_s4_n4}{q}{5.273}
\setresult{v019_main6000_seattle_s4_n4}{tilt}{3.846}
\setresult{v019_main6000_seattle_s4_n4}{scale_pct}{0.921}
\setresult{v019_main6000_seattle_s4_n4}{coverage_pct}{90.963}
\setresult{v019_omega_seattle_s4_n1}{sim3}{9.113}
\setresult{v019_omega_seattle_s4_n2}{sim3}{21.036}
\setresult{v019_omega_seattle_s4_n4}{sim3}{19.802}
\setresult{v019_vggt_seattle_s4_n4}{sim3}{39.537}
\setresult{v019_pi3_seattle_s4_n4}{sim3}{47.000}
\setresult{v019_da3_seattle_s4_n4}{sim3}{15.323}
\setresult{v019_mapanything_seattle_s4_n4}{sim3}{22.020}
\setresult{v019_mapanything_seattle_s4_n4}{se3}{86.011}
\setresult{v019_aerial_dust3r_seattle_s4_n4}{sim3}{10.125}
\setresult{v019_aerial_mast3r_seattle_s4_n4}{sim3}{9.353}
\setresult{v019_main_seattle_s6_n1}{sim3}{5.070}
\setresult{v019_main_seattle_s6_n1}{se3}{5.061}
\setresult{v019_main_seattle_s6_n1}{normal}{26.043}
\setresult{v019_main_seattle_s6_n1}{q}{5.552}
\setresult{v019_main_seattle_s6_n1}{tilt}{3.581}
\setresult{v019_main_seattle_s6_n1}{scale_pct}{1.292}
\setresult{v019_main_seattle_s6_n1}{coverage_pct}{91.044}
\setresult{v019_main_seattle_s6_n2}{sim3}{4.004}
\setresult{v019_main_seattle_s6_n2}{se3}{4.014}
\setresult{v019_main_seattle_s6_n2}{normal}{25.525}
\setresult{v019_main_seattle_s6_n2}{q}{5.317}
\setresult{v019_main_seattle_s6_n2}{tilt}{3.507}
\setresult{v019_main_seattle_s6_n2}{scale_pct}{1.119}
\setresult{v019_main_seattle_s6_n2}{coverage_pct}{91.044}
\setresult{v019_main_seattle_s6_n4}{sim3}{3.707}
\setresult{v019_main_seattle_s6_n4}{se3}{3.718}
\setresult{v019_main_seattle_s6_n4}{normal}{25.305}
\setresult{v019_main_seattle_s6_n4}{q}{5.271}
\setresult{v019_main_seattle_s6_n4}{tilt}{3.792}
\setresult{v019_main_seattle_s6_n4}{scale_pct}{1.043}
\setresult{v019_main_seattle_s6_n4}{coverage_pct}{91.044}
\setresult{v019_main_seattle_s6_n6}{sim3}{3.605}
\setresult{v019_main_seattle_s6_n6}{se3}{3.614}
\setresult{v019_main_seattle_s6_n6}{normal}{25.230}
\setresult{v019_main_seattle_s6_n6}{q}{5.201}
\setresult{v019_main_seattle_s6_n6}{tilt}{3.648}
\setresult{v019_main_seattle_s6_n6}{scale_pct}{1.015}
\setresult{v019_main_seattle_s6_n6}{coverage_pct}{91.044}
\setresult{v019_main3000_seattle_s6_n1}{sim3}{5.298}
\setresult{v019_main3000_seattle_s6_n1}{se3}{5.281}
\setresult{v019_main3000_seattle_s6_n1}{normal}{52.018}
\setresult{v019_main3000_seattle_s6_n1}{q}{6.134}
\setresult{v019_main3000_seattle_s6_n1}{tilt}{5.274}
\setresult{v019_main3000_seattle_s6_n1}{scale_pct}{1.292}
\setresult{v019_main3000_seattle_s6_n1}{coverage_pct}{91.044}
\setresult{v019_main3000_seattle_s6_n2}{sim3}{4.106}
\setresult{v019_main3000_seattle_s6_n2}{se3}{4.111}
\setresult{v019_main3000_seattle_s6_n2}{normal}{51.944}
\setresult{v019_main3000_seattle_s6_n2}{q}{6.150}
\setresult{v019_main3000_seattle_s6_n2}{tilt}{5.383}
\setresult{v019_main3000_seattle_s6_n2}{scale_pct}{1.067}
\setresult{v019_main3000_seattle_s6_n2}{coverage_pct}{91.044}
\setresult{v019_main3000_seattle_s6_n4}{sim3}{3.849}
\setresult{v019_main3000_seattle_s6_n4}{se3}{3.856}
\setresult{v019_main3000_seattle_s6_n4}{normal}{51.972}
\setresult{v019_main3000_seattle_s6_n4}{q}{6.132}
\setresult{v019_main3000_seattle_s6_n4}{tilt}{5.321}
\setresult{v019_main3000_seattle_s6_n4}{scale_pct}{0.977}
\setresult{v019_main3000_seattle_s6_n4}{coverage_pct}{91.044}
\setresult{v019_main3000_seattle_s6_n6}{sim3}{3.735}
\setresult{v019_main3000_seattle_s6_n6}{se3}{3.737}
\setresult{v019_main3000_seattle_s6_n6}{normal}{52.186}
\setresult{v019_main3000_seattle_s6_n6}{q}{6.038}
\setresult{v019_main3000_seattle_s6_n6}{tilt}{5.233}
\setresult{v019_main3000_seattle_s6_n6}{scale_pct}{0.950}
\setresult{v019_main3000_seattle_s6_n6}{coverage_pct}{91.044}
\setresult{v019_main6000_seattle_s6_n1}{sim3}{5.102}
\setresult{v019_main6000_seattle_s6_n1}{se3}{5.099}
\setresult{v019_main6000_seattle_s6_n1}{normal}{27.966}
\setresult{v019_main6000_seattle_s6_n1}{q}{5.836}
\setresult{v019_main6000_seattle_s6_n1}{tilt}{3.984}
\setresult{v019_main6000_seattle_s6_n1}{scale_pct}{1.214}
\setresult{v019_main6000_seattle_s6_n1}{coverage_pct}{91.044}
\setresult{v019_main6000_seattle_s6_n2}{sim3}{3.988}
\setresult{v019_main6000_seattle_s6_n2}{se3}{4.001}
\setresult{v019_main6000_seattle_s6_n2}{normal}{26.659}
\setresult{v019_main6000_seattle_s6_n2}{q}{5.473}
\setresult{v019_main6000_seattle_s6_n2}{tilt}{3.703}
\setresult{v019_main6000_seattle_s6_n2}{scale_pct}{1.069}
\setresult{v019_main6000_seattle_s6_n2}{coverage_pct}{91.044}
\setresult{v019_main6000_seattle_s6_n4}{sim3}{3.676}
\setresult{v019_main6000_seattle_s6_n4}{se3}{3.686}
\setresult{v019_main6000_seattle_s6_n4}{normal}{25.977}
\setresult{v019_main6000_seattle_s6_n4}{q}{5.400}
\setresult{v019_main6000_seattle_s6_n4}{tilt}{3.920}
\setresult{v019_main6000_seattle_s6_n4}{scale_pct}{0.909}
\setresult{v019_main6000_seattle_s6_n4}{coverage_pct}{91.044}
\setresult{v019_main6000_seattle_s6_n6}{sim3}{3.580}
\setresult{v019_main6000_seattle_s6_n6}{se3}{3.589}
\setresult{v019_main6000_seattle_s6_n6}{normal}{25.748}
\setresult{v019_main6000_seattle_s6_n6}{q}{5.328}
\setresult{v019_main6000_seattle_s6_n6}{tilt}{3.802}
\setresult{v019_main6000_seattle_s6_n6}{scale_pct}{0.894}
\setresult{v019_main6000_seattle_s6_n6}{coverage_pct}{91.044}
\setresult{v019_omega_seattle_s6_n1}{sim3}{8.558}
\setresult{v019_omega_seattle_s6_n2}{sim3}{20.299}
\setresult{v019_omega_seattle_s6_n4}{sim3}{19.267}
\setresult{v019_omega_seattle_s6_n6}{sim3}{15.875}
\setresult{v019_vggt_seattle_s6_n4}{sim3}{38.257}
\setresult{v019_pi3_seattle_s6_n4}{sim3}{45.702}
\setresult{v019_da3_seattle_s6_n4}{sim3}{13.354}
\setresult{v019_mapanything_seattle_s6_n4}{sim3}{19.619}
\setresult{v019_mapanything_seattle_s6_n4}{se3}{85.367}
\setresult{v019_aerial_dust3r_seattle_s6_n4}{sim3}{9.358}
\setresult{v019_aerial_mast3r_seattle_s6_n4}{sim3}{8.607}
\setresult{v019_main_us3d_s2_n1}{sim3}{2.648}
\setresult{v019_main_us3d_s2_n1}{se3}{2.677}
\setresult{v019_main_us3d_s2_n1}{normal}{27.458}
\setresult{v019_main_us3d_s2_n1}{q}{4.380}
\setresult{v019_main_us3d_s2_n1}{tilt}{2.842}
\setresult{v019_main_us3d_s2_n1}{scale_pct}{0.408}
\setresult{v019_main_us3d_s2_n1}{coverage_pct}{83.716}
\setresult{v019_main_us3d_s2_n2}{sim3}{2.077}
\setresult{v019_main_us3d_s2_n2}{se3}{2.087}
\setresult{v019_main_us3d_s2_n2}{normal}{27.467}
\setresult{v019_main_us3d_s2_n2}{q}{3.652}
\setresult{v019_main_us3d_s2_n2}{tilt}{2.497}
\setresult{v019_main_us3d_s2_n2}{scale_pct}{0.342}
\setresult{v019_main_us3d_s2_n2}{coverage_pct}{83.716}
\setresult{v019_main3000_us3d_s2_n1}{sim3}{2.764}
\setresult{v019_main3000_us3d_s2_n1}{se3}{2.787}
\setresult{v019_main3000_us3d_s2_n1}{normal}{40.692}
\setresult{v019_main3000_us3d_s2_n1}{q}{4.869}
\setresult{v019_main3000_us3d_s2_n1}{tilt}{2.998}
\setresult{v019_main3000_us3d_s2_n1}{scale_pct}{0.489}
\setresult{v019_main3000_us3d_s2_n1}{coverage_pct}{83.716}
\setresult{v019_main3000_us3d_s2_n2}{sim3}{2.227}
\setresult{v019_main3000_us3d_s2_n2}{se3}{2.236}
\setresult{v019_main3000_us3d_s2_n2}{normal}{42.482}
\setresult{v019_main3000_us3d_s2_n2}{q}{4.282}
\setresult{v019_main3000_us3d_s2_n2}{tilt}{2.908}
\setresult{v019_main3000_us3d_s2_n2}{scale_pct}{0.377}
\setresult{v019_main3000_us3d_s2_n2}{coverage_pct}{83.716}
\setresult{v019_main6000_us3d_s2_n1}{sim3}{2.621}
\setresult{v019_main6000_us3d_s2_n1}{se3}{2.647}
\setresult{v019_main6000_us3d_s2_n1}{normal}{26.385}
\setresult{v019_main6000_us3d_s2_n1}{q}{4.266}
\setresult{v019_main6000_us3d_s2_n1}{tilt}{2.655}
\setresult{v019_main6000_us3d_s2_n1}{scale_pct}{0.432}
\setresult{v019_main6000_us3d_s2_n1}{coverage_pct}{83.716}
\setresult{v019_main6000_us3d_s2_n2}{sim3}{2.071}
\setresult{v019_main6000_us3d_s2_n2}{se3}{2.082}
\setresult{v019_main6000_us3d_s2_n2}{normal}{26.056}
\setresult{v019_main6000_us3d_s2_n2}{q}{3.480}
\setresult{v019_main6000_us3d_s2_n2}{tilt}{2.294}
\setresult{v019_main6000_us3d_s2_n2}{scale_pct}{0.351}
\setresult{v019_main6000_us3d_s2_n2}{coverage_pct}{83.716}
\setresult{v019_omega_us3d_s2_n1}{sim3}{5.541}
\setresult{v019_omega_us3d_s2_n2}{sim3}{17.326}
\setresult{v019_main_us3d_s4_n1}{sim3}{2.708}
\setresult{v019_main_us3d_s4_n1}{se3}{2.739}
\setresult{v019_main_us3d_s4_n1}{normal}{27.166}
\setresult{v019_main_us3d_s4_n1}{q}{4.410}
\setresult{v019_main_us3d_s4_n1}{tilt}{2.873}
\setresult{v019_main_us3d_s4_n1}{scale_pct}{0.436}
\setresult{v019_main_us3d_s4_n1}{coverage_pct}{82.622}
\setresult{v019_main_us3d_s4_n2}{sim3}{2.094}
\setresult{v019_main_us3d_s4_n2}{se3}{2.104}
\setresult{v019_main_us3d_s4_n2}{normal}{27.177}
\setresult{v019_main_us3d_s4_n2}{q}{3.667}
\setresult{v019_main_us3d_s4_n2}{tilt}{2.526}
\setresult{v019_main_us3d_s4_n2}{scale_pct}{0.360}
\setresult{v019_main_us3d_s4_n2}{coverage_pct}{82.622}
\setresult{v019_main_us3d_s4_n4}{sim3}{1.894}
\setresult{v019_main_us3d_s4_n4}{se3}{1.902}
\setresult{v019_main_us3d_s4_n4}{normal}{27.269}
\setresult{v019_main_us3d_s4_n4}{q}{3.307}
\setresult{v019_main_us3d_s4_n4}{tilt}{2.313}
\setresult{v019_main_us3d_s4_n4}{scale_pct}{0.298}
\setresult{v019_main_us3d_s4_n4}{coverage_pct}{82.622}
\setresult{v019_main3000_us3d_s4_n1}{sim3}{2.837}
\setresult{v019_main3000_us3d_s4_n1}{se3}{2.861}
\setresult{v019_main3000_us3d_s4_n1}{normal}{40.731}
\setresult{v019_main3000_us3d_s4_n1}{q}{4.928}
\setresult{v019_main3000_us3d_s4_n1}{tilt}{3.042}
\setresult{v019_main3000_us3d_s4_n1}{scale_pct}{0.520}
\setresult{v019_main3000_us3d_s4_n1}{coverage_pct}{82.622}
\setresult{v019_main3000_us3d_s4_n2}{sim3}{2.249}
\setresult{v019_main3000_us3d_s4_n2}{se3}{2.260}
\setresult{v019_main3000_us3d_s4_n2}{normal}{42.578}
\setresult{v019_main3000_us3d_s4_n2}{q}{4.292}
\setresult{v019_main3000_us3d_s4_n2}{tilt}{2.924}
\setresult{v019_main3000_us3d_s4_n2}{scale_pct}{0.398}
\setresult{v019_main3000_us3d_s4_n2}{coverage_pct}{82.622}
\setresult{v019_main3000_us3d_s4_n4}{sim3}{2.016}
\setresult{v019_main3000_us3d_s4_n4}{se3}{2.023}
\setresult{v019_main3000_us3d_s4_n4}{normal}{44.226}
\setresult{v019_main3000_us3d_s4_n4}{q}{3.855}
\setresult{v019_main3000_us3d_s4_n4}{tilt}{2.636}
\setresult{v019_main3000_us3d_s4_n4}{scale_pct}{0.352}
\setresult{v019_main3000_us3d_s4_n4}{coverage_pct}{82.622}
\setresult{v019_main6000_us3d_s4_n1}{sim3}{2.679}
\setresult{v019_main6000_us3d_s4_n1}{se3}{2.706}
\setresult{v019_main6000_us3d_s4_n1}{normal}{26.107}
\setresult{v019_main6000_us3d_s4_n1}{q}{4.309}
\setresult{v019_main6000_us3d_s4_n1}{tilt}{2.702}
\setresult{v019_main6000_us3d_s4_n1}{scale_pct}{0.459}
\setresult{v019_main6000_us3d_s4_n1}{coverage_pct}{82.622}
\setresult{v019_main6000_us3d_s4_n2}{sim3}{2.085}
\setresult{v019_main6000_us3d_s4_n2}{se3}{2.096}
\setresult{v019_main6000_us3d_s4_n2}{normal}{25.770}
\setresult{v019_main6000_us3d_s4_n2}{q}{3.523}
\setresult{v019_main6000_us3d_s4_n2}{tilt}{2.351}
\setresult{v019_main6000_us3d_s4_n2}{scale_pct}{0.368}
\setresult{v019_main6000_us3d_s4_n2}{coverage_pct}{82.622}
\setresult{v019_main6000_us3d_s4_n4}{sim3}{1.869}
\setresult{v019_main6000_us3d_s4_n4}{se3}{1.877}
\setresult{v019_main6000_us3d_s4_n4}{normal}{25.642}
\setresult{v019_main6000_us3d_s4_n4}{q}{3.172}
\setresult{v019_main6000_us3d_s4_n4}{tilt}{2.163}
\setresult{v019_main6000_us3d_s4_n4}{scale_pct}{0.304}
\setresult{v019_main6000_us3d_s4_n4}{coverage_pct}{82.622}
\setresult{v019_omega_us3d_s4_n1}{sim3}{5.774}
\setresult{v019_omega_us3d_s4_n2}{sim3}{17.931}
\setresult{v019_omega_us3d_s4_n4}{sim3}{22.527}
\setresult{v019_vggt_us3d_s4_n4}{sim3}{20.398}
\setresult{v019_pi3_us3d_s4_n4}{sim3}{18.080}
\setresult{v019_da3_us3d_s4_n4}{sim3}{20.868}
\setresult{v019_mapanything_us3d_s4_n4}{sim3}{12.387}
\setresult{v019_mapanything_us3d_s4_n4}{se3}{89.051}
\setresult{v019_aerial_dust3r_us3d_s4_n4}{sim3}{11.538}
\setresult{v019_aerial_mast3r_us3d_s4_n4}{sim3}{8.632}
\setresult{v019_main_us3d_s6_n1}{sim3}{2.693}
\setresult{v019_main_us3d_s6_n1}{se3}{2.720}
\setresult{v019_main_us3d_s6_n1}{normal}{27.103}
\setresult{v019_main_us3d_s6_n1}{q}{4.439}
\setresult{v019_main_us3d_s6_n1}{tilt}{2.896}
\setresult{v019_main_us3d_s6_n1}{scale_pct}{0.433}
\setresult{v019_main_us3d_s6_n1}{coverage_pct}{82.257}
\setresult{v019_main_us3d_s6_n2}{sim3}{2.062}
\setresult{v019_main_us3d_s6_n2}{se3}{2.073}
\setresult{v019_main_us3d_s6_n2}{normal}{27.106}
\setresult{v019_main_us3d_s6_n2}{q}{3.673}
\setresult{v019_main_us3d_s6_n2}{tilt}{2.530}
\setresult{v019_main_us3d_s6_n2}{scale_pct}{0.358}
\setresult{v019_main_us3d_s6_n2}{coverage_pct}{82.257}
\setresult{v019_main_us3d_s6_n4}{sim3}{1.852}
\setresult{v019_main_us3d_s6_n4}{se3}{1.861}
\setresult{v019_main_us3d_s6_n4}{normal}{27.201}
\setresult{v019_main_us3d_s6_n4}{q}{3.307}
\setresult{v019_main_us3d_s6_n4}{tilt}{2.318}
\setresult{v019_main_us3d_s6_n4}{scale_pct}{0.290}
\setresult{v019_main_us3d_s6_n4}{coverage_pct}{82.257}
\setresult{v019_main_us3d_s6_n6}{sim3}{1.808}
\setresult{v019_main_us3d_s6_n6}{se3}{1.813}
\setresult{v019_main_us3d_s6_n6}{normal}{27.313}
\setresult{v019_main_us3d_s6_n6}{q}{2.992}
\setresult{v019_main_us3d_s6_n6}{tilt}{2.198}
\setresult{v019_main_us3d_s6_n6}{scale_pct}{0.263}
\setresult{v019_main_us3d_s6_n6}{coverage_pct}{82.257}
\setresult{v019_main3000_us3d_s6_n1}{sim3}{2.822}
\setresult{v019_main3000_us3d_s6_n1}{se3}{2.844}
\setresult{v019_main3000_us3d_s6_n1}{normal}{40.746}
\setresult{v019_main3000_us3d_s6_n1}{q}{4.969}
\setresult{v019_main3000_us3d_s6_n1}{tilt}{3.077}
\setresult{v019_main3000_us3d_s6_n1}{scale_pct}{0.519}
\setresult{v019_main3000_us3d_s6_n1}{coverage_pct}{82.257}
\setresult{v019_main3000_us3d_s6_n2}{sim3}{2.225}
\setresult{v019_main3000_us3d_s6_n2}{se3}{2.236}
\setresult{v019_main3000_us3d_s6_n2}{normal}{42.611}
\setresult{v019_main3000_us3d_s6_n2}{q}{4.315}
\setresult{v019_main3000_us3d_s6_n2}{tilt}{2.950}
\setresult{v019_main3000_us3d_s6_n2}{scale_pct}{0.391}
\setresult{v019_main3000_us3d_s6_n2}{coverage_pct}{82.257}
\setresult{v019_main3000_us3d_s6_n4}{sim3}{1.983}
\setresult{v019_main3000_us3d_s6_n4}{se3}{1.990}
\setresult{v019_main3000_us3d_s6_n4}{normal}{44.289}
\setresult{v019_main3000_us3d_s6_n4}{q}{3.868}
\setresult{v019_main3000_us3d_s6_n4}{tilt}{2.657}
\setresult{v019_main3000_us3d_s6_n4}{scale_pct}{0.340}
\setresult{v019_main3000_us3d_s6_n4}{coverage_pct}{82.257}
\setresult{v019_main3000_us3d_s6_n6}{sim3}{1.928}
\setresult{v019_main3000_us3d_s6_n6}{se3}{1.933}
\setresult{v019_main3000_us3d_s6_n6}{normal}{45.099}
\setresult{v019_main3000_us3d_s6_n6}{q}{3.580}
\setresult{v019_main3000_us3d_s6_n6}{tilt}{2.541}
\setresult{v019_main3000_us3d_s6_n6}{scale_pct}{0.297}
\setresult{v019_main3000_us3d_s6_n6}{coverage_pct}{82.257}
\setresult{v019_main6000_us3d_s6_n1}{sim3}{2.667}
\setresult{v019_main6000_us3d_s6_n1}{se3}{2.692}
\setresult{v019_main6000_us3d_s6_n1}{normal}{26.050}
\setresult{v019_main6000_us3d_s6_n1}{q}{4.331}
\setresult{v019_main6000_us3d_s6_n1}{tilt}{2.713}
\setresult{v019_main6000_us3d_s6_n1}{scale_pct}{0.455}
\setresult{v019_main6000_us3d_s6_n1}{coverage_pct}{82.257}
\setresult{v019_main6000_us3d_s6_n2}{sim3}{2.054}
\setresult{v019_main6000_us3d_s6_n2}{se3}{2.065}
\setresult{v019_main6000_us3d_s6_n2}{normal}{25.702}
\setresult{v019_main6000_us3d_s6_n2}{q}{3.533}
\setresult{v019_main6000_us3d_s6_n2}{tilt}{2.354}
\setresult{v019_main6000_us3d_s6_n2}{scale_pct}{0.366}
\setresult{v019_main6000_us3d_s6_n2}{coverage_pct}{82.257}
\setresult{v019_main6000_us3d_s6_n4}{sim3}{1.830}
\setresult{v019_main6000_us3d_s6_n4}{se3}{1.838}
\setresult{v019_main6000_us3d_s6_n4}{normal}{25.572}
\setresult{v019_main6000_us3d_s6_n4}{q}{3.174}
\setresult{v019_main6000_us3d_s6_n4}{tilt}{2.170}
\setresult{v019_main6000_us3d_s6_n4}{scale_pct}{0.296}
\setresult{v019_main6000_us3d_s6_n4}{coverage_pct}{82.257}
\setresult{v019_main6000_us3d_s6_n6}{sim3}{1.779}
\setresult{v019_main6000_us3d_s6_n6}{se3}{1.785}
\setresult{v019_main6000_us3d_s6_n6}{normal}{25.597}
\setresult{v019_main6000_us3d_s6_n6}{q}{2.848}
\setresult{v019_main6000_us3d_s6_n6}{tilt}{2.034}
\setresult{v019_main6000_us3d_s6_n6}{scale_pct}{0.269}
\setresult{v019_main6000_us3d_s6_n6}{coverage_pct}{82.257}
\setresult{v019_omega_us3d_s6_n1}{sim3}{5.779}
\setresult{v019_omega_us3d_s6_n2}{sim3}{17.794}
\setresult{v019_omega_us3d_s6_n4}{sim3}{22.577}
\setresult{v019_omega_us3d_s6_n6}{sim3}{25.732}
\setresult{v019_vggt_us3d_s6_n4}{sim3}{20.518}
\setresult{v019_pi3_us3d_s6_n4}{sim3}{18.223}
\setresult{v019_da3_us3d_s6_n4}{sim3}{21.305}
\setresult{v019_mapanything_us3d_s6_n4}{sim3}{12.417}
\setresult{v019_mapanything_us3d_s6_n4}{se3}{88.994}
\setresult{v019_aerial_dust3r_us3d_s6_n4}{sim3}{11.632}
\setresult{v019_aerial_mast3r_us3d_s6_n4}{sim3}{8.665}
\setresult{v019_main_seattle_s4_n1}{se3_seattle}{5.390}
\setresult{v019_main_seattle_s4_n2}{se3_seattle}{4.224}
\setresult{v019_main_seattle_s4_n4}{se3_seattle}{3.892}
\setresult{v019_main3000_seattle_s4_n1}{se3_seattle}{5.629}
\setresult{v019_main3000_seattle_s4_n2}{se3_seattle}{4.326}
\setresult{v019_main3000_seattle_s4_n4}{se3_seattle}{4.045}
\setresult{v019_main6000_seattle_s4_n1}{se3_seattle}{5.414}
\setresult{v019_main6000_seattle_s4_n2}{se3_seattle}{4.206}
\setresult{v019_main6000_seattle_s4_n4}{se3_seattle}{3.855}
\setresult{v019_mapanything_seattle_s4_n4}{se3_seattle}{86.011}
\setresult{v019_main_seattle_s6_n1}{se3_seattle}{5.061}
\setresult{v019_main_seattle_s6_n2}{se3_seattle}{4.014}
\setresult{v019_main_seattle_s6_n4}{se3_seattle}{3.718}
\setresult{v019_main_seattle_s6_n6}{se3_seattle}{3.614}
\setresult{v019_main3000_seattle_s6_n1}{se3_seattle}{5.281}
\setresult{v019_main3000_seattle_s6_n2}{se3_seattle}{4.111}
\setresult{v019_main3000_seattle_s6_n4}{se3_seattle}{3.856}
\setresult{v019_main3000_seattle_s6_n6}{se3_seattle}{3.737}
\setresult{v019_main6000_seattle_s6_n1}{se3_seattle}{5.099}
\setresult{v019_main6000_seattle_s6_n2}{se3_seattle}{4.001}
\setresult{v019_main6000_seattle_s6_n4}{se3_seattle}{3.686}
\setresult{v019_main6000_seattle_s6_n6}{se3_seattle}{3.589}
\setresult{v019_mapanything_seattle_s6_n4}{se3_seattle}{85.367}
\setresult{v019_main_us3d_s2_n1}{se3_ATL}{3.531}
\setresult{v019_main_us3d_s2_n1}{se3_JAX}{2.186}
\setresult{v019_main_us3d_s2_n1}{se3_OMA}{2.312}
\setresult{v019_main_us3d_s2_n2}{se3_ATL}{2.705}
\setresult{v019_main_us3d_s2_n2}{se3_JAX}{1.715}
\setresult{v019_main_us3d_s2_n2}{se3_OMA}{1.841}
\setresult{v019_main3000_us3d_s2_n1}{se3_ATL}{3.614}
\setresult{v019_main3000_us3d_s2_n1}{se3_JAX}{2.317}
\setresult{v019_main3000_us3d_s2_n1}{se3_OMA}{2.431}
\setresult{v019_main3000_us3d_s2_n2}{se3_ATL}{2.859}
\setresult{v019_main3000_us3d_s2_n2}{se3_JAX}{1.868}
\setresult{v019_main3000_us3d_s2_n2}{se3_OMA}{1.980}
\setresult{v019_main6000_us3d_s2_n1}{se3_ATL}{3.487}
\setresult{v019_main6000_us3d_s2_n1}{se3_JAX}{2.145}
\setresult{v019_main6000_us3d_s2_n1}{se3_OMA}{2.308}
\setresult{v019_main6000_us3d_s2_n2}{se3_ATL}{2.675}
\setresult{v019_main6000_us3d_s2_n2}{se3_JAX}{1.714}
\setresult{v019_main6000_us3d_s2_n2}{se3_OMA}{1.857}
\setresult{v019_main_us3d_s4_n1}{se3_ATL}{3.719}
\setresult{v019_main_us3d_s4_n1}{se3_JAX}{2.186}
\setresult{v019_main_us3d_s4_n1}{se3_OMA}{2.312}
\setresult{v019_main_us3d_s4_n2}{se3_ATL}{2.757}
\setresult{v019_main_us3d_s4_n2}{se3_JAX}{1.715}
\setresult{v019_main_us3d_s4_n2}{se3_OMA}{1.841}
\setresult{v019_main_us3d_s4_n4}{se3_ATL}{2.470}
\setresult{v019_main_us3d_s4_n4}{se3_JAX}{1.591}
\setresult{v019_main_us3d_s4_n4}{se3_OMA}{1.644}
\setresult{v019_main3000_us3d_s4_n1}{se3_ATL}{3.835}
\setresult{v019_main3000_us3d_s4_n1}{se3_JAX}{2.317}
\setresult{v019_main3000_us3d_s4_n1}{se3_OMA}{2.431}
\setresult{v019_main3000_us3d_s4_n2}{se3_ATL}{2.930}
\setresult{v019_main3000_us3d_s4_n2}{se3_JAX}{1.868}
\setresult{v019_main3000_us3d_s4_n2}{se3_OMA}{1.980}
\setresult{v019_main3000_us3d_s4_n4}{se3_ATL}{2.626}
\setresult{v019_main3000_us3d_s4_n4}{se3_JAX}{1.703}
\setresult{v019_main3000_us3d_s4_n4}{se3_OMA}{1.740}
\setresult{v019_main6000_us3d_s4_n1}{se3_ATL}{3.665}
\setresult{v019_main6000_us3d_s4_n1}{se3_JAX}{2.145}
\setresult{v019_main6000_us3d_s4_n1}{se3_OMA}{2.309}
\setresult{v019_main6000_us3d_s4_n2}{se3_ATL}{2.717}
\setresult{v019_main6000_us3d_s4_n2}{se3_JAX}{1.714}
\setresult{v019_main6000_us3d_s4_n2}{se3_OMA}{1.857}
\setresult{v019_main6000_us3d_s4_n4}{se3_ATL}{2.436}
\setresult{v019_main6000_us3d_s4_n4}{se3_JAX}{1.577}
\setresult{v019_main6000_us3d_s4_n4}{se3_OMA}{1.618}
\setresult{v019_mapanything_us3d_s4_n4}{se3_ATL}{95.318}
\setresult{v019_mapanything_us3d_s4_n4}{se3_JAX}{84.986}
\setresult{v019_mapanything_us3d_s4_n4}{se3_OMA}{86.848}
\setresult{v019_main_us3d_s6_n1}{se3_ATL}{3.663}
\setresult{v019_main_us3d_s6_n1}{se3_JAX}{2.186}
\setresult{v019_main_us3d_s6_n1}{se3_OMA}{2.312}
\setresult{v019_main_us3d_s6_n2}{se3_ATL}{2.663}
\setresult{v019_main_us3d_s6_n2}{se3_JAX}{1.715}
\setresult{v019_main_us3d_s6_n2}{se3_OMA}{1.841}
\setresult{v019_main_us3d_s6_n4}{se3_ATL}{2.346}
\setresult{v019_main_us3d_s6_n4}{se3_JAX}{1.591}
\setresult{v019_main_us3d_s6_n4}{se3_OMA}{1.644}
\setresult{v019_main_us3d_s6_n6}{se3_ATL}{2.267}
\setresult{v019_main_us3d_s6_n6}{se3_JAX}{1.555}
\setresult{v019_main_us3d_s6_n6}{se3_OMA}{1.619}
\setresult{v019_main3000_us3d_s6_n1}{se3_ATL}{3.785}
\setresult{v019_main3000_us3d_s6_n1}{se3_JAX}{2.317}
\setresult{v019_main3000_us3d_s6_n1}{se3_OMA}{2.431}
\setresult{v019_main3000_us3d_s6_n2}{se3_ATL}{2.859}
\setresult{v019_main3000_us3d_s6_n2}{se3_JAX}{1.868}
\setresult{v019_main3000_us3d_s6_n2}{se3_OMA}{1.980}
\setresult{v019_main3000_us3d_s6_n4}{se3_ATL}{2.528}
\setresult{v019_main3000_us3d_s6_n4}{se3_JAX}{1.703}
\setresult{v019_main3000_us3d_s6_n4}{se3_OMA}{1.740}
\setresult{v019_main3000_us3d_s6_n6}{se3_ATL}{2.432}
\setresult{v019_main3000_us3d_s6_n6}{se3_JAX}{1.664}
\setresult{v019_main3000_us3d_s6_n6}{se3_OMA}{1.704}
\setresult{v019_main6000_us3d_s6_n1}{se3_ATL}{3.622}
\setresult{v019_main6000_us3d_s6_n1}{se3_JAX}{2.145}
\setresult{v019_main6000_us3d_s6_n1}{se3_OMA}{2.308}
\setresult{v019_main6000_us3d_s6_n2}{se3_ATL}{2.626}
\setresult{v019_main6000_us3d_s6_n2}{se3_JAX}{1.714}
\setresult{v019_main6000_us3d_s6_n2}{se3_OMA}{1.857}
\setresult{v019_main6000_us3d_s6_n4}{se3_ATL}{2.320}
\setresult{v019_main6000_us3d_s6_n4}{se3_JAX}{1.577}
\setresult{v019_main6000_us3d_s6_n4}{se3_OMA}{1.618}
\setresult{v019_main6000_us3d_s6_n6}{se3_ATL}{2.228}
\setresult{v019_main6000_us3d_s6_n6}{se3_JAX}{1.537}
\setresult{v019_main6000_us3d_s6_n6}{se3_OMA}{1.590}
\setresult{v019_mapanything_us3d_s6_n4}{se3_ATL}{95.147}
\setresult{v019_mapanything_us3d_s6_n4}{se3_JAX}{84.986}
\setresult{v019_mapanything_us3d_s6_n4}{se3_OMA}{86.848}
\setresult{v019_seattle_derived}{gain14_pct}{27.78}
\setresult{v019_seattle_derived}{gain14_m}{1.50}
\setresult{v019_seattle_derived}{sim3_gap_aerial_mast3r_pct}{58.43}
\setresult{v019_seattle_derived}{improved_locations_14}{78}
\setresult{v019_seattle_derived}{total_locations}{90}
\setresult{v019_seattle_derived}{gain46_pct}{2.79}
\setresult{v019_seattle_derived}{better_than_aerial_mast3r_locations}{88}
\setresult{v019_seattle_derived}{normal_change14_deg}{-0.70}
\setresult{v019_us3d_derived}{gain14_pct}{30.57}
\setresult{v019_us3d_derived}{gain14_m}{0.84}
\setresult{v019_us3d_derived}{sim3_gap_aerial_mast3r_pct}{78.06}
\setresult{v019_us3d_derived}{improved_locations_14}{248}
\setresult{v019_us3d_derived}{total_locations}{262}
\setresult{v019_us3d_derived}{gain46_pct}{2.53}
\setresult{v019_us3d_derived}{better_than_aerial_mast3r_locations}{262}
\setresult{v019_us3d_derived}{normal_change14_deg}{0.10}

%% file: results/result_values_v020.tex
\setresult{v020_main_val_s4_n1}{sim3}{5.316}
\setresult{v020_main_val_s4_n1}{se3}{5.325}
\setresult{v020_main_val_s4_n1}{normal}{28.532}
\setresult{v020_main_val_s4_n1}{q}{4.431}
\setresult{v020_main_val_s4_n1}{tilt}{2.931}
\setresult{v020_main_val_s4_n1}{scale_pct}{0.852}
\setresult{v020_main_val_s4_n1}{coverage_pct}{87.474}
\setresult{v020_main_val_s4_n2}{sim3}{3.988}
\setresult{v020_main_val_s4_n2}{se3}{4.004}
\setresult{v020_main_val_s4_n2}{normal}{27.891}
\setresult{v020_main_val_s4_n2}{q}{4.040}
\setresult{v020_main_val_s4_n2}{tilt}{2.736}
\setresult{v020_main_val_s4_n2}{scale_pct}{0.719}
\setresult{v020_main_val_s4_n2}{coverage_pct}{87.474}
\setresult{v020_main_val_s4_n4}{sim3}{3.674}
\setresult{v020_main_val_s4_n4}{se3}{3.676}
\setresult{v020_main_val_s4_n4}{normal}{27.736}
\setresult{v020_main_val_s4_n4}{q}{3.704}
\setresult{v020_main_val_s4_n4}{tilt}{2.525}
\setresult{v020_main_val_s4_n4}{scale_pct}{0.773}
\setresult{v020_main_val_s4_n4}{coverage_pct}{87.474}
\setresult{v020_main_synthetic_s4_n1}{sim3}{4.947}
\setresult{v020_main_synthetic_s4_n1}{se3}{4.972}
\setresult{v020_main_synthetic_s4_n1}{normal}{26.548}
\setresult{v020_main_synthetic_s4_n1}{q}{3.753}
\setresult{v020_main_synthetic_s4_n1}{tilt}{2.816}
\setresult{v020_main_synthetic_s4_n1}{scale_pct}{1.142}
\setresult{v020_main_synthetic_s4_n1}{coverage_pct}{88.680}
\setresult{v020_main_synthetic_s4_n2}{sim3}{3.242}
\setresult{v020_main_synthetic_s4_n2}{se3}{3.247}
\setresult{v020_main_synthetic_s4_n2}{normal}{25.726}
\setresult{v020_main_synthetic_s4_n2}{q}{3.142}
\setresult{v020_main_synthetic_s4_n2}{tilt}{2.400}
\setresult{v020_main_synthetic_s4_n2}{scale_pct}{0.951}
\setresult{v020_main_synthetic_s4_n2}{coverage_pct}{88.680}
\setresult{v020_main_synthetic_s4_n4}{sim3}{2.890}
\setresult{v020_main_synthetic_s4_n4}{se3}{2.908}
\setresult{v020_main_synthetic_s4_n4}{normal}{25.682}
\setresult{v020_main_synthetic_s4_n4}{q}{2.878}
\setresult{v020_main_synthetic_s4_n4}{tilt}{2.131}
\setresult{v020_main_synthetic_s4_n4}{scale_pct}{0.936}
\setresult{v020_main_synthetic_s4_n4}{coverage_pct}{88.680}
\setresult{v020_main_seattle_s4_n1}{sim3}{5.204}
\setresult{v020_main_seattle_s4_n1}{se3}{5.190}
\setresult{v020_main_seattle_s4_n1}{normal}{24.419}
\setresult{v020_main_seattle_s4_n1}{q}{4.728}
\setresult{v020_main_seattle_s4_n1}{tilt}{3.339}
\setresult{v020_main_seattle_s4_n1}{scale_pct}{1.188}
\setresult{v020_main_seattle_s4_n1}{coverage_pct}{90.963}
\setresult{v020_main_seattle_s4_n2}{sim3}{4.047}
\setresult{v020_main_seattle_s4_n2}{se3}{4.043}
\setresult{v020_main_seattle_s4_n2}{normal}{23.779}
\setresult{v020_main_seattle_s4_n2}{q}{4.299}
\setresult{v020_main_seattle_s4_n2}{tilt}{2.976}
\setresult{v020_main_seattle_s4_n2}{scale_pct}{0.951}
\setresult{v020_main_seattle_s4_n2}{coverage_pct}{90.963}
\setresult{v020_main_seattle_s4_n4}{sim3}{3.757}
\setresult{v020_main_seattle_s4_n4}{se3}{3.759}
\setresult{v020_main_seattle_s4_n4}{normal}{23.522}
\setresult{v020_main_seattle_s4_n4}{q}{4.103}
\setresult{v020_main_seattle_s4_n4}{tilt}{2.687}
\setresult{v020_main_seattle_s4_n4}{scale_pct}{0.911}
\setresult{v020_main_seattle_s4_n4}{coverage_pct}{90.963}
\setresult{v020_omega_seattle_s4_n1}{sim3}{9.113}
\setresult{v020_omega_seattle_s4_n2}{sim3}{21.036}
\setresult{v020_omega_seattle_s4_n4}{sim3}{19.802}
\setresult{v020_vggt_seattle_s4_n4}{sim3}{39.537}
\setresult{v020_pi3_seattle_s4_n4}{sim3}{47.000}
\setresult{v020_da3_seattle_s4_n4}{sim3}{15.323}
\setresult{v020_mapanything_seattle_s4_n4}{sim3}{22.020}
\setresult{v020_mapanything_seattle_s4_n4}{se3}{86.011}
\setresult{v020_aerial_dust3r_seattle_s4_n4}{sim3}{10.125}
\setresult{v020_aerial_mast3r_seattle_s4_n4}{sim3}{9.353}
\setresult{v020_main_seattle_s6_n1}{sim3}{4.904}
\setresult{v020_main_seattle_s6_n1}{se3}{4.896}
\setresult{v020_main_seattle_s6_n1}{normal}{24.171}
\setresult{v020_main_seattle_s6_n1}{q}{4.811}
\setresult{v020_main_seattle_s6_n1}{tilt}{3.366}
\setresult{v020_main_seattle_s6_n1}{scale_pct}{1.130}
\setresult{v020_main_seattle_s6_n1}{coverage_pct}{91.044}
\setresult{v020_main_seattle_s6_n2}{sim3}{3.813}
\setresult{v020_main_seattle_s6_n2}{se3}{3.816}
\setresult{v020_main_seattle_s6_n2}{normal}{23.518}
\setresult{v020_main_seattle_s6_n2}{q}{4.404}
\setresult{v020_main_seattle_s6_n2}{tilt}{3.037}
\setresult{v020_main_seattle_s6_n2}{scale_pct}{0.907}
\setresult{v020_main_seattle_s6_n2}{coverage_pct}{91.044}
\setresult{v020_main_seattle_s6_n4}{sim3}{3.567}
\setresult{v020_main_seattle_s6_n4}{se3}{3.572}
\setresult{v020_main_seattle_s6_n4}{normal}{23.267}
\setresult{v020_main_seattle_s6_n4}{q}{4.181}
\setresult{v020_main_seattle_s6_n4}{tilt}{2.710}
\setresult{v020_main_seattle_s6_n4}{scale_pct}{0.866}
\setresult{v020_main_seattle_s6_n4}{coverage_pct}{91.044}
\setresult{v020_main_seattle_s6_n6}{sim3}{3.475}
\setresult{v020_main_seattle_s6_n6}{se3}{3.479}
\setresult{v020_main_seattle_s6_n6}{normal}{23.153}
\setresult{v020_main_seattle_s6_n6}{q}{4.052}
\setresult{v020_main_seattle_s6_n6}{tilt}{2.545}
\setresult{v020_main_seattle_s6_n6}{scale_pct}{0.882}
\setresult{v020_main_seattle_s6_n6}{coverage_pct}{91.044}
\setresult{v020_omega_seattle_s6_n1}{sim3}{8.558}
\setresult{v020_omega_seattle_s6_n2}{sim3}{20.299}
\setresult{v020_omega_seattle_s6_n4}{sim3}{19.267}
\setresult{v020_omega_seattle_s6_n6}{sim3}{15.875}
\setresult{v020_vggt_seattle_s6_n4}{sim3}{38.257}
\setresult{v020_pi3_seattle_s6_n4}{sim3}{45.702}
\setresult{v020_da3_seattle_s6_n4}{sim3}{13.354}
\setresult{v020_mapanything_seattle_s6_n4}{sim3}{19.619}
\setresult{v020_mapanything_seattle_s6_n4}{se3}{85.367}
\setresult{v020_aerial_dust3r_seattle_s6_n4}{sim3}{9.358}
\setresult{v020_aerial_mast3r_seattle_s6_n4}{sim3}{8.607}
\setresult{v020_main_us3d_s2_n1}{sim3}{2.555}
\setresult{v020_main_us3d_s2_n1}{se3}{2.571}
\setresult{v020_main_us3d_s2_n1}{normal}{25.211}
\setresult{v020_main_us3d_s2_n1}{q}{3.822}
\setresult{v020_main_us3d_s2_n1}{tilt}{2.255}
\setresult{v020_main_us3d_s2_n1}{scale_pct}{0.407}
\setresult{v020_main_us3d_s2_n1}{coverage_pct}{83.716}
\setresult{v020_main_us3d_s2_n2}{sim3}{1.977}
\setresult{v020_main_us3d_s2_n2}{se3}{1.986}
\setresult{v020_main_us3d_s2_n2}{normal}{24.839}
\setresult{v020_main_us3d_s2_n2}{q}{3.053}
\setresult{v020_main_us3d_s2_n2}{tilt}{1.849}
\setresult{v020_main_us3d_s2_n2}{scale_pct}{0.341}
\setresult{v020_main_us3d_s2_n2}{coverage_pct}{83.716}
\setresult{v020_omega_us3d_s2_n1}{sim3}{5.541}
\setresult{v020_omega_us3d_s2_n2}{sim3}{17.326}
\setresult{v020_main_us3d_s4_n1}{sim3}{2.609}
\setresult{v020_main_us3d_s4_n1}{se3}{2.628}
\setresult{v020_main_us3d_s4_n1}{normal}{24.901}
\setresult{v020_main_us3d_s4_n1}{q}{3.834}
\setresult{v020_main_us3d_s4_n1}{tilt}{2.268}
\setresult{v020_main_us3d_s4_n1}{scale_pct}{0.430}
\setresult{v020_main_us3d_s4_n1}{coverage_pct}{82.622}
\setresult{v020_main_us3d_s4_n2}{sim3}{1.990}
\setresult{v020_main_us3d_s4_n2}{se3}{2.000}
\setresult{v020_main_us3d_s4_n2}{normal}{24.524}
\setresult{v020_main_us3d_s4_n2}{q}{3.044}
\setresult{v020_main_us3d_s4_n2}{tilt}{1.846}
\setresult{v020_main_us3d_s4_n2}{scale_pct}{0.358}
\setresult{v020_main_us3d_s4_n2}{coverage_pct}{82.622}
\setresult{v020_main_us3d_s4_n4}{sim3}{1.770}
\setresult{v020_main_us3d_s4_n4}{se3}{1.776}
\setresult{v020_main_us3d_s4_n4}{normal}{24.354}
\setresult{v020_main_us3d_s4_n4}{q}{2.703}
\setresult{v020_main_us3d_s4_n4}{tilt}{1.693}
\setresult{v020_main_us3d_s4_n4}{scale_pct}{0.297}
\setresult{v020_main_us3d_s4_n4}{coverage_pct}{82.622}
\setresult{v020_omega_us3d_s4_n1}{sim3}{5.774}
\setresult{v020_omega_us3d_s4_n2}{sim3}{17.931}
\setresult{v020_omega_us3d_s4_n4}{sim3}{22.527}
\setresult{v020_vggt_us3d_s4_n4}{sim3}{20.398}
\setresult{v020_pi3_us3d_s4_n4}{sim3}{18.080}
\setresult{v020_da3_us3d_s4_n4}{sim3}{20.868}
\setresult{v020_mapanything_us3d_s4_n4}{sim3}{12.387}
\setresult{v020_mapanything_us3d_s4_n4}{se3}{89.051}
\setresult{v020_aerial_dust3r_us3d_s4_n4}{sim3}{11.538}
\setresult{v020_aerial_mast3r_us3d_s4_n4}{sim3}{8.632}
\setresult{v020_main_us3d_s6_n1}{sim3}{2.594}
\setresult{v020_main_us3d_s6_n1}{se3}{2.611}
\setresult{v020_main_us3d_s6_n1}{normal}{24.837}
\setresult{v020_main_us3d_s6_n1}{q}{3.826}
\setresult{v020_main_us3d_s6_n1}{tilt}{2.256}
\setresult{v020_main_us3d_s6_n1}{scale_pct}{0.431}
\setresult{v020_main_us3d_s6_n1}{coverage_pct}{82.257}
\setresult{v020_main_us3d_s6_n2}{sim3}{1.956}
\setresult{v020_main_us3d_s6_n2}{se3}{1.967}
\setresult{v020_main_us3d_s6_n2}{normal}{24.449}
\setresult{v020_main_us3d_s6_n2}{q}{3.040}
\setresult{v020_main_us3d_s6_n2}{tilt}{1.844}
\setresult{v020_main_us3d_s6_n2}{scale_pct}{0.355}
\setresult{v020_main_us3d_s6_n2}{coverage_pct}{82.257}
\setresult{v020_main_us3d_s6_n4}{sim3}{1.728}
\setresult{v020_main_us3d_s6_n4}{se3}{1.735}
\setresult{v020_main_us3d_s6_n4}{normal}{24.281}
\setresult{v020_main_us3d_s6_n4}{q}{2.694}
\setresult{v020_main_us3d_s6_n4}{tilt}{1.692}
\setresult{v020_main_us3d_s6_n4}{scale_pct}{0.289}
\setresult{v020_main_us3d_s6_n4}{coverage_pct}{82.257}
\setresult{v020_main_us3d_s6_n6}{sim3}{1.681}
\setresult{v020_main_us3d_s6_n6}{se3}{1.685}
\setresult{v020_main_us3d_s6_n6}{normal}{24.287}
\setresult{v020_main_us3d_s6_n6}{q}{2.430}
\setresult{v020_main_us3d_s6_n6}{tilt}{1.554}
\setresult{v020_main_us3d_s6_n6}{scale_pct}{0.275}
\setresult{v020_main_us3d_s6_n6}{coverage_pct}{82.257}
\setresult{v020_omega_us3d_s6_n1}{sim3}{5.779}
\setresult{v020_omega_us3d_s6_n2}{sim3}{17.794}
\setresult{v020_omega_us3d_s6_n4}{sim3}{22.577}
\setresult{v020_omega_us3d_s6_n6}{sim3}{25.732}
\setresult{v020_vggt_us3d_s6_n4}{sim3}{20.518}
\setresult{v020_pi3_us3d_s6_n4}{sim3}{18.223}
\setresult{v020_da3_us3d_s6_n4}{sim3}{21.305}
\setresult{v020_mapanything_us3d_s6_n4}{sim3}{12.417}
\setresult{v020_mapanything_us3d_s6_n4}{se3}{88.994}
\setresult{v020_aerial_dust3r_us3d_s6_n4}{sim3}{11.632}
\setresult{v020_aerial_mast3r_us3d_s6_n4}{sim3}{8.665}
\setresult{v020_main_val_s4_n1}{se3_chicago}{3.066}
\setresult{v020_main_val_s4_n1}{se3_newyork}{7.962}
\setresult{v020_main_val_s4_n1}{se3_sanfrancisco}{4.948}
\setresult{v020_main_val_s4_n2}{se3_chicago}{2.719}
\setresult{v020_main_val_s4_n2}{se3_newyork}{5.870}
\setresult{v020_main_val_s4_n2}{se3_sanfrancisco}{3.423}
\setresult{v020_main_val_s4_n4}{se3_chicago}{2.448}
\setresult{v020_main_val_s4_n4}{se3_newyork}{5.367}
\setresult{v020_main_val_s4_n4}{se3_sanfrancisco}{3.213}
\setresult{v020_main_synthetic_s4_n1}{se3_chicago}{3.393}
\setresult{v020_main_synthetic_s4_n1}{se3_newyork}{7.588}
\setresult{v020_main_synthetic_s4_n1}{se3_sanfrancisco}{3.935}
\setresult{v020_main_synthetic_s4_n2}{se3_chicago}{1.987}
\setresult{v020_main_synthetic_s4_n2}{se3_newyork}{5.085}
\setresult{v020_main_synthetic_s4_n2}{se3_sanfrancisco}{2.670}
\setresult{v020_main_synthetic_s4_n4}{se3_chicago}{1.896}
\setresult{v020_main_synthetic_s4_n4}{se3_newyork}{4.192}
\setresult{v020_main_synthetic_s4_n4}{se3_sanfrancisco}{2.635}
\setresult{v020_main_seattle_s4_n1}{se3_seattle}{5.190}
\setresult{v020_main_seattle_s4_n2}{se3_seattle}{4.043}
\setresult{v020_main_seattle_s4_n4}{se3_seattle}{3.759}
\setresult{v020_mapanything_seattle_s4_n4}{se3_seattle}{86.011}
\setresult{v020_main_seattle_s6_n1}{se3_seattle}{4.896}
\setresult{v020_main_seattle_s6_n2}{se3_seattle}{3.816}
\setresult{v020_main_seattle_s6_n4}{se3_seattle}{3.572}
\setresult{v020_main_seattle_s6_n6}{se3_seattle}{3.479}
\setresult{v020_mapanything_seattle_s6_n4}{se3_seattle}{85.367}
\setresult{v020_main_us3d_s2_n1}{se3_ATL}{3.422}
\setresult{v020_main_us3d_s2_n1}{se3_JAX}{2.058}
\setresult{v020_main_us3d_s2_n1}{se3_OMA}{2.233}
\setresult{v020_main_us3d_s2_n2}{se3_ATL}{2.595}
\setresult{v020_main_us3d_s2_n2}{se3_JAX}{1.628}
\setresult{v020_main_us3d_s2_n2}{se3_OMA}{1.735}
\setresult{v020_main_us3d_s4_n1}{se3_ATL}{3.593}
\setresult{v020_main_us3d_s4_n1}{se3_JAX}{2.058}
\setresult{v020_main_us3d_s4_n1}{se3_OMA}{2.234}
\setresult{v020_main_us3d_s4_n2}{se3_ATL}{2.636}
\setresult{v020_main_us3d_s4_n2}{se3_JAX}{1.628}
\setresult{v020_main_us3d_s4_n2}{se3_OMA}{1.735}
\setresult{v020_main_us3d_s4_n4}{se3_ATL}{2.350}
\setresult{v020_main_us3d_s4_n4}{se3_JAX}{1.456}
\setresult{v020_main_us3d_s4_n4}{se3_OMA}{1.523}
\setresult{v020_mapanything_us3d_s4_n4}{se3_ATL}{95.318}
\setresult{v020_mapanything_us3d_s4_n4}{se3_JAX}{84.986}
\setresult{v020_mapanything_us3d_s4_n4}{se3_OMA}{86.848}
\setresult{v020_main_us3d_s6_n1}{se3_ATL}{3.541}
\setresult{v020_main_us3d_s6_n1}{se3_JAX}{2.058}
\setresult{v020_main_us3d_s6_n1}{se3_OMA}{2.234}
\setresult{v020_main_us3d_s6_n2}{se3_ATL}{2.537}
\setresult{v020_main_us3d_s6_n2}{se3_JAX}{1.628}
\setresult{v020_main_us3d_s6_n2}{se3_OMA}{1.735}
\setresult{v020_main_us3d_s6_n4}{se3_ATL}{2.227}
\setresult{v020_main_us3d_s6_n4}{se3_JAX}{1.456}
\setresult{v020_main_us3d_s6_n4}{se3_OMA}{1.523}
\setresult{v020_main_us3d_s6_n6}{se3_ATL}{2.140}
\setresult{v020_main_us3d_s6_n6}{se3_JAX}{1.423}
\setresult{v020_main_us3d_s6_n6}{se3_OMA}{1.494}
\setresult{v020_mapanything_us3d_s6_n4}{se3_ATL}{95.147}
\setresult{v020_mapanything_us3d_s6_n4}{se3_JAX}{84.986}
\setresult{v020_mapanything_us3d_s6_n4}{se3_OMA}{86.848}
\setresult{v020_seattle_derived}{gain14_pct}{27.56}
\setresult{v020_seattle_derived}{gain14_m}{1.43}
\setresult{v020_seattle_derived}{sim3_gap_aerial_mast3r_pct}{59.83}
\setresult{v020_seattle_derived}{improved_locations_14}{75}
\setresult{v020_seattle_derived}{total_locations}{90}
\setresult{v020_seattle_derived}{gain46_pct}{2.59}
\setresult{v020_seattle_derived}{better_than_aerial_mast3r_locations}{89}
\setresult{v020_seattle_derived}{normal_change14_deg}{-0.90}
\setresult{v020_us3d_derived}{gain14_pct}{32.42}
\setresult{v020_us3d_derived}{gain14_m}{0.85}
\setresult{v020_us3d_derived}{sim3_gap_aerial_mast3r_pct}{79.50}
\setresult{v020_us3d_derived}{improved_locations_14}{255}
\setresult{v020_us3d_derived}{total_locations}{262}
\setresult{v020_us3d_derived}{gain46_pct}{2.88}
\setresult{v020_us3d_derived}{better_than_aerial_mast3r_locations}{262}
\setresult{v020_us3d_derived}{normal_change14_deg}{-0.55}

%% file: results/result_values_v026.tex
\setresult{v026_main_seattle_s4_n1}{sim3}{5.330}
\setresult{v026_main_seattle_s4_n1}{se3}{5.307}
\setresult{v026_main_seattle_s4_n1}{normal}{24.003}
\setresult{v026_main_seattle_s4_n1}{q}{4.873}
\setresult{v026_main_seattle_s4_n1}{scale_pct}{1.22}
\setresult{v026_main_seattle_s4_n1}{coverage_pct}{90.96}
\setresult{v026_main_seattle_s4_n2}{sim3}{4.276}
\setresult{v026_main_seattle_s4_n2}{se3}{4.264}
\setresult{v026_main_seattle_s4_n2}{normal}{23.455}
\setresult{v026_main_seattle_s4_n2}{q}{4.487}
\setresult{v026_main_seattle_s4_n2}{scale_pct}{1.05}
\setresult{v026_main_seattle_s4_n2}{coverage_pct}{90.96}
\setresult{v026_main_seattle_s4_n4}{sim3}{3.944}
\setresult{v026_main_seattle_s4_n4}{se3}{3.939}
\setresult{v026_main_seattle_s4_n4}{normal}{23.359}
\setresult{v026_main_seattle_s4_n4}{q}{4.202}
\setresult{v026_main_seattle_s4_n4}{scale_pct}{1.02}
\setresult{v026_main_seattle_s4_n4}{coverage_pct}{90.96}
\setresult{v026_main_seattle_s6_n1}{sim3}{5.019}
\setresult{v026_main_seattle_s6_n1}{se3}{5.004}
\setresult{v026_main_seattle_s6_n1}{normal}{23.772}
\setresult{v026_main_seattle_s6_n1}{q}{4.984}
\setresult{v026_main_seattle_s6_n1}{scale_pct}{1.16}
\setresult{v026_main_seattle_s6_n1}{coverage_pct}{91.04}
\setresult{v026_main_seattle_s6_n2}{sim3}{4.085}
\setresult{v026_main_seattle_s6_n2}{se3}{4.081}
\setresult{v026_main_seattle_s6_n2}{normal}{23.223}
\setresult{v026_main_seattle_s6_n2}{q}{4.593}
\setresult{v026_main_seattle_s6_n2}{scale_pct}{1.03}
\setresult{v026_main_seattle_s6_n2}{coverage_pct}{91.04}
\setresult{v026_main_seattle_s6_n4}{sim3}{3.784}
\setresult{v026_main_seattle_s6_n4}{se3}{3.784}
\setresult{v026_main_seattle_s6_n4}{normal}{23.119}
\setresult{v026_main_seattle_s6_n4}{q}{4.267}
\setresult{v026_main_seattle_s6_n4}{scale_pct}{0.98}
\setresult{v026_main_seattle_s6_n4}{coverage_pct}{91.04}
\setresult{v026_main_seattle_s6_n6}{sim3}{3.696}
\setresult{v026_main_seattle_s6_n6}{se3}{3.695}
\setresult{v026_main_seattle_s6_n6}{normal}{23.087}
\setresult{v026_main_seattle_s6_n6}{q}{4.153}
\setresult{v026_main_seattle_s6_n6}{scale_pct}{0.99}
\setresult{v026_main_seattle_s6_n6}{coverage_pct}{91.04}
\setresult{v026_main_synthetic_s4_n1}{sim3}{4.703}
\setresult{v026_main_synthetic_s4_n1}{se3}{4.730}
\setresult{v026_main_synthetic_s4_n1}{normal}{26.289}
\setresult{v026_main_synthetic_s4_n1}{q}{2.945}
\setresult{v026_main_synthetic_s4_n1}{scale_pct}{1.06}
\setresult{v026_main_synthetic_s4_n1}{coverage_pct}{88.68}
\setresult{v026_main_synthetic_s4_n2}{sim3}{3.202}
\setresult{v026_main_synthetic_s4_n2}{se3}{3.210}
\setresult{v026_main_synthetic_s4_n2}{normal}{25.896}
\setresult{v026_main_synthetic_s4_n2}{q}{2.855}
\setresult{v026_main_synthetic_s4_n2}{scale_pct}{0.98}
\setresult{v026_main_synthetic_s4_n2}{coverage_pct}{88.68}
\setresult{v026_main_synthetic_s4_n4}{sim3}{2.857}
\setresult{v026_main_synthetic_s4_n4}{se3}{2.863}
\setresult{v026_main_synthetic_s4_n4}{normal}{26.004}
\setresult{v026_main_synthetic_s4_n4}{q}{2.608}
\setresult{v026_main_synthetic_s4_n4}{scale_pct}{0.95}
\setresult{v026_main_synthetic_s4_n4}{coverage_pct}{88.68}
\setresult{v026_main_us3d_s2_n1}{sim3}{2.712}
\setresult{v026_main_us3d_s2_n1}{se3}{2.731}
\setresult{v026_main_us3d_s2_n1}{normal}{25.595}
\setresult{v026_main_us3d_s2_n1}{q}{4.631}
\setresult{v026_main_us3d_s2_n1}{scale_pct}{0.40}
\setresult{v026_main_us3d_s2_n1}{coverage_pct}{83.72}
\setresult{v026_main_us3d_s2_n2}{sim3}{2.089}
\setresult{v026_main_us3d_s2_n2}{se3}{2.099}
\setresult{v026_main_us3d_s2_n2}{normal}{25.514}
\setresult{v026_main_us3d_s2_n2}{q}{3.675}
\setresult{v026_main_us3d_s2_n2}{scale_pct}{0.34}
\setresult{v026_main_us3d_s2_n2}{coverage_pct}{83.72}
\setresult{v026_main_us3d_s4_n1}{sim3}{2.764}
\setresult{v026_main_us3d_s4_n1}{se3}{2.785}
\setresult{v026_main_us3d_s4_n1}{normal}{25.265}
\setresult{v026_main_us3d_s4_n1}{q}{4.622}
\setresult{v026_main_us3d_s4_n1}{scale_pct}{0.42}
\setresult{v026_main_us3d_s4_n1}{coverage_pct}{82.62}
\setresult{v026_main_us3d_s4_n2}{sim3}{2.095}
\setresult{v026_main_us3d_s4_n2}{se3}{2.106}
\setresult{v026_main_us3d_s4_n2}{normal}{25.197}
\setresult{v026_main_us3d_s4_n2}{q}{3.649}
\setresult{v026_main_us3d_s4_n2}{scale_pct}{0.36}
\setresult{v026_main_us3d_s4_n2}{coverage_pct}{82.62}
\setresult{v026_main_us3d_s4_n4}{sim3}{1.826}
\setresult{v026_main_us3d_s4_n4}{se3}{1.833}
\setresult{v026_main_us3d_s4_n4}{normal}{25.173}
\setresult{v026_main_us3d_s4_n4}{q}{2.944}
\setresult{v026_main_us3d_s4_n4}{scale_pct}{0.29}
\setresult{v026_main_us3d_s4_n4}{coverage_pct}{82.62}
\setresult{v026_main_us3d_s6_n1}{sim3}{2.755}
\setresult{v026_main_us3d_s6_n1}{se3}{2.775}
\setresult{v026_main_us3d_s6_n1}{normal}{25.208}
\setresult{v026_main_us3d_s6_n1}{q}{4.641}
\setresult{v026_main_us3d_s6_n1}{scale_pct}{0.42}
\setresult{v026_main_us3d_s6_n1}{coverage_pct}{82.26}
\setresult{v026_main_us3d_s6_n2}{sim3}{2.066}
\setresult{v026_main_us3d_s6_n2}{se3}{2.078}
\setresult{v026_main_us3d_s6_n2}{normal}{25.134}
\setresult{v026_main_us3d_s6_n2}{q}{3.660}
\setresult{v026_main_us3d_s6_n2}{scale_pct}{0.35}
\setresult{v026_main_us3d_s6_n2}{coverage_pct}{82.26}
\setresult{v026_main_us3d_s6_n4}{sim3}{1.791}
\setresult{v026_main_us3d_s6_n4}{se3}{1.799}
\setresult{v026_main_us3d_s6_n4}{normal}{25.115}
\setresult{v026_main_us3d_s6_n4}{q}{2.938}
\setresult{v026_main_us3d_s6_n4}{scale_pct}{0.28}
\setresult{v026_main_us3d_s6_n4}{coverage_pct}{82.26}
\setresult{v026_main_us3d_s6_n6}{sim3}{1.732}
\setresult{v026_main_us3d_s6_n6}{se3}{1.737}
\setresult{v026_main_us3d_s6_n6}{normal}{25.189}
\setresult{v026_main_us3d_s6_n6}{q}{2.568}
\setresult{v026_main_us3d_s6_n6}{scale_pct}{0.25}
\setresult{v026_main_us3d_s6_n6}{coverage_pct}{82.26}
\setresult{v026_main_val_s4_n1}{sim3}{5.430}
\setresult{v026_main_val_s4_n1}{se3}{5.432}
\setresult{v026_main_val_s4_n1}{normal}{28.367}
\setresult{v026_main_val_s4_n1}{q}{4.117}
\setresult{v026_main_val_s4_n1}{scale_pct}{0.86}
\setresult{v026_main_val_s4_n1}{coverage_pct}{87.47}
\setresult{v026_main_val_s4_n2}{sim3}{4.121}
\setresult{v026_main_val_s4_n2}{se3}{4.124}
\setresult{v026_main_val_s4_n2}{normal}{27.926}
\setresult{v026_main_val_s4_n2}{q}{3.846}
\setresult{v026_main_val_s4_n2}{scale_pct}{0.65}
\setresult{v026_main_val_s4_n2}{coverage_pct}{87.47}
\setresult{v026_main_val_s4_n4}{sim3}{3.706}
\setresult{v026_main_val_s4_n4}{se3}{3.709}
\setresult{v026_main_val_s4_n4}{normal}{27.901}
\setresult{v026_main_val_s4_n4}{q}{3.547}
\setresult{v026_main_val_s4_n4}{scale_pct}{0.67}
\setresult{v026_main_val_s4_n4}{coverage_pct}{87.47}
\setresult{v026_noaug_seattle_s4_n1}{sim3}{5.204}
\setresult{v026_noaug_seattle_s4_n1}{se3}{5.190}
\setresult{v026_noaug_seattle_s4_n1}{normal}{24.419}
\setresult{v026_noaug_seattle_s4_n1}{q}{4.728}
\setresult{v026_noaug_seattle_s4_n1}{scale_pct}{1.19}
\setresult{v026_noaug_seattle_s4_n1}{coverage_pct}{90.96}
\setresult{v026_noaug_seattle_s4_n2}{sim3}{4.047}
\setresult{v026_noaug_seattle_s4_n2}{se3}{4.043}
\setresult{v026_noaug_seattle_s4_n2}{normal}{23.779}
\setresult{v026_noaug_seattle_s4_n2}{q}{4.299}
\setresult{v026_noaug_seattle_s4_n2}{scale_pct}{0.95}
\setresult{v026_noaug_seattle_s4_n2}{coverage_pct}{90.96}
\setresult{v026_noaug_seattle_s4_n4}{sim3}{3.757}
\setresult{v026_noaug_seattle_s4_n4}{se3}{3.759}
\setresult{v026_noaug_seattle_s4_n4}{normal}{23.522}
\setresult{v026_noaug_seattle_s4_n4}{q}{4.103}
\setresult{v026_noaug_seattle_s4_n4}{scale_pct}{0.91}
\setresult{v026_noaug_seattle_s4_n4}{coverage_pct}{90.96}
\setresult{v026_noaug_seattle_s6_n1}{sim3}{4.904}
\setresult{v026_noaug_seattle_s6_n1}{se3}{4.896}
\setresult{v026_noaug_seattle_s6_n1}{normal}{24.171}
\setresult{v026_noaug_seattle_s6_n1}{q}{4.811}
\setresult{v026_noaug_seattle_s6_n1}{scale_pct}{1.13}
\setresult{v026_noaug_seattle_s6_n1}{coverage_pct}{91.04}
\setresult{v026_noaug_seattle_s6_n2}{sim3}{3.813}
\setresult{v026_noaug_seattle_s6_n2}{se3}{3.816}
\setresult{v026_noaug_seattle_s6_n2}{normal}{23.518}
\setresult{v026_noaug_seattle_s6_n2}{q}{4.404}
\setresult{v026_noaug_seattle_s6_n2}{scale_pct}{0.91}
\setresult{v026_noaug_seattle_s6_n2}{coverage_pct}{91.04}
\setresult{v026_noaug_seattle_s6_n4}{sim3}{3.567}
\setresult{v026_noaug_seattle_s6_n4}{se3}{3.572}
\setresult{v026_noaug_seattle_s6_n4}{normal}{23.267}
\setresult{v026_noaug_seattle_s6_n4}{q}{4.181}
\setresult{v026_noaug_seattle_s6_n4}{scale_pct}{0.87}
\setresult{v026_noaug_seattle_s6_n4}{coverage_pct}{91.04}
\setresult{v026_noaug_seattle_s6_n6}{sim3}{3.475}
\setresult{v026_noaug_seattle_s6_n6}{se3}{3.479}
\setresult{v026_noaug_seattle_s6_n6}{normal}{23.153}
\setresult{v026_noaug_seattle_s6_n6}{q}{4.052}
\setresult{v026_noaug_seattle_s6_n6}{scale_pct}{0.88}
\setresult{v026_noaug_seattle_s6_n6}{coverage_pct}{91.04}
\setresult{v026_noaug_synthetic_s4_n1}{sim3}{4.947}
\setresult{v026_noaug_synthetic_s4_n1}{se3}{4.972}
\setresult{v026_noaug_synthetic_s4_n1}{normal}{26.548}
\setresult{v026_noaug_synthetic_s4_n1}{q}{3.753}
\setresult{v026_noaug_synthetic_s4_n1}{scale_pct}{1.14}
\setresult{v026_noaug_synthetic_s4_n1}{coverage_pct}{88.68}
\setresult{v026_noaug_synthetic_s4_n2}{sim3}{3.242}
\setresult{v026_noaug_synthetic_s4_n2}{se3}{3.247}
\setresult{v026_noaug_synthetic_s4_n2}{normal}{25.726}
\setresult{v026_noaug_synthetic_s4_n2}{q}{3.142}
\setresult{v026_noaug_synthetic_s4_n2}{scale_pct}{0.95}
\setresult{v026_noaug_synthetic_s4_n2}{coverage_pct}{88.68}
\setresult{v026_noaug_synthetic_s4_n4}{sim3}{2.890}
\setresult{v026_noaug_synthetic_s4_n4}{se3}{2.908}
\setresult{v026_noaug_synthetic_s4_n4}{normal}{25.682}
\setresult{v026_noaug_synthetic_s4_n4}{q}{2.878}
\setresult{v026_noaug_synthetic_s4_n4}{scale_pct}{0.94}
\setresult{v026_noaug_synthetic_s4_n4}{coverage_pct}{88.68}
\setresult{v026_noaug_us3d_s2_n1}{sim3}{2.555}
\setresult{v026_noaug_us3d_s2_n1}{se3}{2.571}
\setresult{v026_noaug_us3d_s2_n1}{normal}{25.211}
\setresult{v026_noaug_us3d_s2_n1}{q}{3.822}
\setresult{v026_noaug_us3d_s2_n1}{scale_pct}{0.41}
\setresult{v026_noaug_us3d_s2_n1}{coverage_pct}{83.72}
\setresult{v026_noaug_us3d_s2_n2}{sim3}{1.977}
\setresult{v026_noaug_us3d_s2_n2}{se3}{1.986}
\setresult{v026_noaug_us3d_s2_n2}{normal}{24.839}
\setresult{v026_noaug_us3d_s2_n2}{q}{3.053}
\setresult{v026_noaug_us3d_s2_n2}{scale_pct}{0.34}
\setresult{v026_noaug_us3d_s2_n2}{coverage_pct}{83.72}
\setresult{v026_noaug_us3d_s4_n1}{sim3}{2.609}
\setresult{v026_noaug_us3d_s4_n1}{se3}{2.628}
\setresult{v026_noaug_us3d_s4_n1}{normal}{24.901}
\setresult{v026_noaug_us3d_s4_n1}{q}{3.834}
\setresult{v026_noaug_us3d_s4_n1}{scale_pct}{0.43}
\setresult{v026_noaug_us3d_s4_n1}{coverage_pct}{82.62}
\setresult{v026_noaug_us3d_s4_n2}{sim3}{1.990}
\setresult{v026_noaug_us3d_s4_n2}{se3}{2.000}
\setresult{v026_noaug_us3d_s4_n2}{normal}{24.524}
\setresult{v026_noaug_us3d_s4_n2}{q}{3.044}
\setresult{v026_noaug_us3d_s4_n2}{scale_pct}{0.36}
\setresult{v026_noaug_us3d_s4_n2}{coverage_pct}{82.62}
\setresult{v026_noaug_us3d_s4_n4}{sim3}{1.770}
\setresult{v026_noaug_us3d_s4_n4}{se3}{1.776}
\setresult{v026_noaug_us3d_s4_n4}{normal}{24.354}
\setresult{v026_noaug_us3d_s4_n4}{q}{2.703}
\setresult{v026_noaug_us3d_s4_n4}{scale_pct}{0.30}
\setresult{v026_noaug_us3d_s4_n4}{coverage_pct}{82.62}
\setresult{v026_noaug_us3d_s6_n1}{sim3}{2.594}
\setresult{v026_noaug_us3d_s6_n1}{se3}{2.611}
\setresult{v026_noaug_us3d_s6_n1}{normal}{24.837}
\setresult{v026_noaug_us3d_s6_n1}{q}{3.826}
\setresult{v026_noaug_us3d_s6_n1}{scale_pct}{0.43}
\setresult{v026_noaug_us3d_s6_n1}{coverage_pct}{82.26}
\setresult{v026_noaug_us3d_s6_n2}{sim3}{1.956}
\setresult{v026_noaug_us3d_s6_n2}{se3}{1.967}
\setresult{v026_noaug_us3d_s6_n2}{normal}{24.449}
\setresult{v026_noaug_us3d_s6_n2}{q}{3.040}
\setresult{v026_noaug_us3d_s6_n2}{scale_pct}{0.36}
\setresult{v026_noaug_us3d_s6_n2}{coverage_pct}{82.26}
\setresult{v026_noaug_us3d_s6_n4}{sim3}{1.728}
\setresult{v026_noaug_us3d_s6_n4}{se3}{1.735}
\setresult{v026_noaug_us3d_s6_n4}{normal}{24.281}
\setresult{v026_noaug_us3d_s6_n4}{q}{2.694}
\setresult{v026_noaug_us3d_s6_n4}{scale_pct}{0.29}
\setresult{v026_noaug_us3d_s6_n4}{coverage_pct}{82.26}
\setresult{v026_noaug_us3d_s6_n6}{sim3}{1.681}
\setresult{v026_noaug_us3d_s6_n6}{se3}{1.685}
\setresult{v026_noaug_us3d_s6_n6}{normal}{24.287}
\setresult{v026_noaug_us3d_s6_n6}{q}{2.430}
\setresult{v026_noaug_us3d_s6_n6}{scale_pct}{0.27}
\setresult{v026_noaug_us3d_s6_n6}{coverage_pct}{82.26}
\setresult{v026_noaug_val_s4_n1}{sim3}{5.316}
\setresult{v026_noaug_val_s4_n1}{se3}{5.325}
\setresult{v026_noaug_val_s4_n1}{normal}{28.532}
\setresult{v026_noaug_val_s4_n1}{q}{4.431}
\setresult{v026_noaug_val_s4_n1}{scale_pct}{0.85}
\setresult{v026_noaug_val_s4_n1}{coverage_pct}{87.47}
\setresult{v026_noaug_val_s4_n2}{sim3}{3.988}
\setresult{v026_noaug_val_s4_n2}{se3}{4.004}
\setresult{v026_noaug_val_s4_n2}{normal}{27.891}
\setresult{v026_noaug_val_s4_n2}{q}{4.040}
\setresult{v026_noaug_val_s4_n2}{scale_pct}{0.72}
\setresult{v026_noaug_val_s4_n2}{coverage_pct}{87.47}
\setresult{v026_noaug_val_s4_n4}{sim3}{3.674}
\setresult{v026_noaug_val_s4_n4}{se3}{3.676}
\setresult{v026_noaug_val_s4_n4}{normal}{27.736}
\setresult{v026_noaug_val_s4_n4}{q}{3.704}
\setresult{v026_noaug_val_s4_n4}{scale_pct}{0.77}
\setresult{v026_noaug_val_s4_n4}{coverage_pct}{87.47}
\setresult{v026_formal_omega_seattle_s4_n1}{sim3}{9.113}
\setresult{v026_formal_omega_seattle_s4_n2}{sim3}{21.036}
\setresult{v026_formal_omega_seattle_s4_n4}{sim3}{19.802}
\setresult{v026_formal_vggt_seattle_s4_n4}{sim3}{39.537}
\setresult{v026_formal_pi3_seattle_s4_n4}{sim3}{47.000}
\setresult{v026_formal_da3_seattle_s4_n4}{sim3}{15.323}
\setresult{v026_formal_mapanything_seattle_s4_n4}{sim3}{22.020}
\setresult{v026_formal_mapanything_seattle_s4_n4}{se3}{86.011}
\setresult{v026_formal_aerial_dust3r_seattle_s4_n4}{sim3}{10.125}
\setresult{v026_formal_aerial_mast3r_seattle_s4_n4}{sim3}{9.353}
\setresult{v026_formal_omega_seattle_s6_n1}{sim3}{8.558}
\setresult{v026_formal_omega_seattle_s6_n2}{sim3}{20.299}
\setresult{v026_formal_omega_seattle_s6_n4}{sim3}{19.267}
\setresult{v026_formal_omega_seattle_s6_n6}{sim3}{15.875}
\setresult{v026_formal_vggt_seattle_s6_n4}{sim3}{38.257}
\setresult{v026_formal_pi3_seattle_s6_n4}{sim3}{45.702}
\setresult{v026_formal_da3_seattle_s6_n4}{sim3}{13.354}
\setresult{v026_formal_mapanything_seattle_s6_n4}{sim3}{19.619}
\setresult{v026_formal_mapanything_seattle_s6_n4}{se3}{85.367}
\setresult{v026_formal_aerial_dust3r_seattle_s6_n4}{sim3}{9.358}
\setresult{v026_formal_aerial_mast3r_seattle_s6_n4}{sim3}{8.607}
\setresult{v026_formal_omega_us3d_s2_n1}{sim3}{5.541}
\setresult{v026_formal_omega_us3d_s2_n2}{sim3}{17.326}
\setresult{v026_formal_omega_us3d_s4_n1}{sim3}{5.774}
\setresult{v026_formal_omega_us3d_s4_n2}{sim3}{17.931}
\setresult{v026_formal_omega_us3d_s4_n4}{sim3}{22.527}
\setresult{v026_formal_vggt_us3d_s4_n4}{sim3}{20.398}
\setresult{v026_formal_pi3_us3d_s4_n4}{sim3}{18.080}
\setresult{v026_formal_da3_us3d_s4_n4}{sim3}{20.868}
\setresult{v026_formal_mapanything_us3d_s4_n4}{sim3}{12.387}
\setresult{v026_formal_mapanything_us3d_s4_n4}{se3}{89.051}
\setresult{v026_formal_aerial_dust3r_us3d_s4_n4}{sim3}{11.538}
\setresult{v026_formal_aerial_mast3r_us3d_s4_n4}{sim3}{8.632}
\setresult{v026_formal_omega_us3d_s6_n1}{sim3}{5.779}
\setresult{v026_formal_omega_us3d_s6_n2}{sim3}{17.794}
\setresult{v026_formal_omega_us3d_s6_n4}{sim3}{22.577}
\setresult{v026_formal_omega_us3d_s6_n6}{sim3}{25.732}
\setresult{v026_formal_vggt_us3d_s6_n4}{sim3}{20.518}
\setresult{v026_formal_pi3_us3d_s6_n4}{sim3}{18.223}
\setresult{v026_formal_da3_us3d_s6_n4}{sim3}{21.305}
\setresult{v026_formal_mapanything_us3d_s6_n4}{sim3}{12.417}
\setresult{v026_formal_mapanything_us3d_s6_n4}{se3}{88.994}
\setresult{v026_formal_aerial_dust3r_us3d_s6_n4}{sim3}{11.632}
\setresult{v026_formal_aerial_mast3r_us3d_s6_n4}{sim3}{8.665}
\setresult{v026_region_seattle_s4_n1}{se3_all}{4.524}
\setresult{v026_region_seattle_s4_n1}{se3_building}{5.307}
\setresult{v026_region_seattle_s4_n1}{se3_nonbuilding}{3.622}
\setresult{v026_region_seattle_s4_n1}{sim3_all}{4.531}
\setresult{v026_region_seattle_s4_n1}{sim3_building}{5.330}
\setresult{v026_region_seattle_s4_n1}{sim3_nonbuilding}{3.592}
\setresult{v026_region_seattle_s4_n2}{se3_all}{3.760}
\setresult{v026_region_seattle_s4_n2}{se3_building}{4.264}
\setresult{v026_region_seattle_s4_n2}{se3_nonbuilding}{3.282}
\setresult{v026_region_seattle_s4_n2}{sim3_all}{3.759}
\setresult{v026_region_seattle_s4_n2}{sim3_building}{4.276}
\setresult{v026_region_seattle_s4_n2}{sim3_nonbuilding}{3.245}
\setresult{v026_region_seattle_s4_n4}{se3_all}{3.557}
\setresult{v026_region_seattle_s4_n4}{se3_building}{3.939}
\setresult{v026_region_seattle_s4_n4}{se3_nonbuilding}{3.217}
\setresult{v026_region_seattle_s4_n4}{sim3_all}{3.544}
\setresult{v026_region_seattle_s4_n4}{sim3_building}{3.944}
\setresult{v026_region_seattle_s4_n4}{sim3_nonbuilding}{3.157}
\setresult{v026_region_seattle_s6_n1}{se3_all}{4.249}
\setresult{v026_region_seattle_s6_n1}{se3_building}{5.004}
\setresult{v026_region_seattle_s6_n1}{se3_nonbuilding}{3.436}
\setresult{v026_region_seattle_s6_n1}{sim3_all}{4.249}
\setresult{v026_region_seattle_s6_n1}{sim3_building}{5.019}
\setresult{v026_region_seattle_s6_n1}{sim3_nonbuilding}{3.402}
\setresult{v026_region_seattle_s6_n2}{se3_all}{3.594}
\setresult{v026_region_seattle_s6_n2}{se3_building}{4.081}
\setresult{v026_region_seattle_s6_n2}{se3_nonbuilding}{3.173}
\setresult{v026_region_seattle_s6_n2}{sim3_all}{3.585}
\setresult{v026_region_seattle_s6_n2}{sim3_building}{4.085}
\setresult{v026_region_seattle_s6_n2}{sim3_nonbuilding}{3.126}
\setresult{v026_region_seattle_s6_n4}{se3_all}{3.413}
\setresult{v026_region_seattle_s6_n4}{se3_building}{3.784}
\setresult{v026_region_seattle_s6_n4}{se3_nonbuilding}{3.115}
\setresult{v026_region_seattle_s6_n4}{sim3_all}{3.395}
\setresult{v026_region_seattle_s6_n4}{sim3_building}{3.784}
\setresult{v026_region_seattle_s6_n4}{sim3_nonbuilding}{3.050}
\setresult{v026_region_seattle_s6_n6}{se3_all}{3.343}
\setresult{v026_region_seattle_s6_n6}{se3_building}{3.695}
\setresult{v026_region_seattle_s6_n6}{se3_nonbuilding}{3.071}
\setresult{v026_region_seattle_s6_n6}{sim3_all}{3.326}
\setresult{v026_region_seattle_s6_n6}{sim3_building}{3.696}
\setresult{v026_region_seattle_s6_n6}{sim3_nonbuilding}{3.006}
\setresult{v026_region_synthetic_s4_n1}{se3_all}{3.881}
\setresult{v026_region_synthetic_s4_n1}{se3_building}{4.730}
\setresult{v026_region_synthetic_s4_n1}{se3_nonbuilding}{2.789}
\setresult{v026_region_synthetic_s4_n1}{sim3_all}{3.852}
\setresult{v026_region_synthetic_s4_n1}{sim3_building}{4.703}
\setresult{v026_region_synthetic_s4_n1}{sim3_nonbuilding}{2.737}
\setresult{v026_region_synthetic_s4_n2}{se3_all}{2.788}
\setresult{v026_region_synthetic_s4_n2}{se3_building}{3.210}
\setresult{v026_region_synthetic_s4_n2}{se3_nonbuilding}{2.261}
\setresult{v026_region_synthetic_s4_n2}{sim3_all}{2.782}
\setresult{v026_region_synthetic_s4_n2}{sim3_building}{3.202}
\setresult{v026_region_synthetic_s4_n2}{sim3_nonbuilding}{2.234}
\setresult{v026_region_synthetic_s4_n4}{se3_all}{2.553}
\setresult{v026_region_synthetic_s4_n4}{se3_building}{2.863}
\setresult{v026_region_synthetic_s4_n4}{se3_nonbuilding}{2.135}
\setresult{v026_region_synthetic_s4_n4}{sim3_all}{2.556}
\setresult{v026_region_synthetic_s4_n4}{sim3_building}{2.857}
\setresult{v026_region_synthetic_s4_n4}{sim3_nonbuilding}{2.134}
\setresult{v026_region_us3d_s2_n1}{se3_all}{2.724}
\setresult{v026_region_us3d_s2_n1}{se3_building}{2.731}
\setresult{v026_region_us3d_s2_n1}{se3_nonbuilding}{2.687}
\setresult{v026_region_us3d_s2_n1}{sim3_all}{2.717}
\setresult{v026_region_us3d_s2_n1}{sim3_building}{2.712}
\setresult{v026_region_us3d_s2_n1}{sim3_nonbuilding}{2.682}
\setresult{v026_region_us3d_s2_n2}{se3_all}{2.406}
\setresult{v026_region_us3d_s2_n2}{se3_building}{2.099}
\setresult{v026_region_us3d_s2_n2}{se3_nonbuilding}{2.464}
\setresult{v026_region_us3d_s2_n2}{sim3_all}{2.401}
\setresult{v026_region_us3d_s2_n2}{sim3_building}{2.089}
\setresult{v026_region_us3d_s2_n2}{sim3_nonbuilding}{2.458}
\setresult{v026_region_us3d_s4_n1}{se3_all}{2.730}
\setresult{v026_region_us3d_s4_n1}{se3_building}{2.785}
\setresult{v026_region_us3d_s4_n1}{se3_nonbuilding}{2.679}
\setresult{v026_region_us3d_s4_n1}{sim3_all}{2.722}
\setresult{v026_region_us3d_s4_n1}{sim3_building}{2.764}
\setresult{v026_region_us3d_s4_n1}{sim3_nonbuilding}{2.673}
\setresult{v026_region_us3d_s4_n2}{se3_all}{2.388}
\setresult{v026_region_us3d_s4_n2}{se3_building}{2.106}
\setresult{v026_region_us3d_s4_n2}{se3_nonbuilding}{2.446}
\setresult{v026_region_us3d_s4_n2}{sim3_all}{2.382}
\setresult{v026_region_us3d_s4_n2}{sim3_building}{2.095}
\setresult{v026_region_us3d_s4_n2}{sim3_nonbuilding}{2.438}
\setresult{v026_region_us3d_s4_n4}{se3_all}{2.225}
\setresult{v026_region_us3d_s4_n4}{se3_building}{1.833}
\setresult{v026_region_us3d_s4_n4}{se3_nonbuilding}{2.304}
\setresult{v026_region_us3d_s4_n4}{sim3_all}{2.222}
\setresult{v026_region_us3d_s4_n4}{sim3_building}{1.826}
\setresult{v026_region_us3d_s4_n4}{sim3_nonbuilding}{2.303}
\setresult{v026_region_us3d_s6_n1}{se3_all}{2.700}
\setresult{v026_region_us3d_s6_n1}{se3_building}{2.775}
\setresult{v026_region_us3d_s6_n1}{se3_nonbuilding}{2.655}
\setresult{v026_region_us3d_s6_n1}{sim3_all}{2.692}
\setresult{v026_region_us3d_s6_n1}{sim3_building}{2.755}
\setresult{v026_region_us3d_s6_n1}{sim3_nonbuilding}{2.648}
\setresult{v026_region_us3d_s6_n2}{se3_all}{2.349}
\setresult{v026_region_us3d_s6_n2}{se3_building}{2.078}
\setresult{v026_region_us3d_s6_n2}{se3_nonbuilding}{2.419}
\setresult{v026_region_us3d_s6_n2}{sim3_all}{2.343}
\setresult{v026_region_us3d_s6_n2}{sim3_building}{2.066}
\setresult{v026_region_us3d_s6_n2}{sim3_nonbuilding}{2.410}
\setresult{v026_region_us3d_s6_n4}{se3_all}{2.181}
\setresult{v026_region_us3d_s6_n4}{se3_building}{1.799}
\setresult{v026_region_us3d_s6_n4}{se3_nonbuilding}{2.272}
\setresult{v026_region_us3d_s6_n4}{sim3_all}{2.177}
\setresult{v026_region_us3d_s6_n4}{sim3_building}{1.791}
\setresult{v026_region_us3d_s6_n4}{sim3_nonbuilding}{2.270}
\setresult{v026_region_us3d_s6_n6}{se3_all}{2.138}
\setresult{v026_region_us3d_s6_n6}{se3_building}{1.737}
\setresult{v026_region_us3d_s6_n6}{se3_nonbuilding}{2.235}
\setresult{v026_region_us3d_s6_n6}{sim3_all}{2.137}
\setresult{v026_region_us3d_s6_n6}{sim3_building}{1.732}
\setresult{v026_region_us3d_s6_n6}{sim3_nonbuilding}{2.236}
\setresult{v026_region_val_s4_n1}{se3_all}{4.542}
\setresult{v026_region_val_s4_n1}{se3_building}{5.432}
\setresult{v026_region_val_s4_n1}{se3_nonbuilding}{3.247}
\setresult{v026_region_val_s4_n1}{sim3_all}{4.562}
\setresult{v026_region_val_s4_n1}{sim3_building}{5.430}
\setresult{v026_region_val_s4_n1}{sim3_nonbuilding}{3.289}
\setresult{v026_region_val_s4_n2}{se3_all}{3.602}
\setresult{v026_region_val_s4_n2}{se3_building}{4.124}
\setresult{v026_region_val_s4_n2}{se3_nonbuilding}{2.939}
\setresult{v026_region_val_s4_n2}{sim3_all}{3.622}
\setresult{v026_region_val_s4_n2}{sim3_building}{4.121}
\setresult{v026_region_val_s4_n2}{sim3_nonbuilding}{2.977}
\setresult{v026_region_val_s4_n4}{se3_all}{3.351}
\setresult{v026_region_val_s4_n4}{se3_building}{3.709}
\setresult{v026_region_val_s4_n4}{se3_nonbuilding}{2.825}
\setresult{v026_region_val_s4_n4}{sim3_all}{3.367}
\setresult{v026_region_val_s4_n4}{sim3_building}{3.706}
\setresult{v026_region_val_s4_n4}{sim3_nonbuilding}{2.874}
\setresult{v026_curve_vggt_seattle_s4_n1}{sim3_building_m}{10.030}
\setresult{v026_curve_vggt_seattle_s4_n1}{reference_fit_sim3_building_m}{10.030}
\setresult{v026_curve_vggt_seattle_s4_n1}{sim3_all_m}{8.793}
\setresult{v026_curve_vggt_seattle_s4_n1}{sim3_nonbuilding_m}{7.520}
\setresult{v026_curve_vggt_seattle_s4_n2}{sim3_building_m}{35.021}
\setresult{v026_curve_vggt_seattle_s4_n2}{reference_fit_sim3_building_m}{9.613}
\setresult{v026_curve_vggt_seattle_s4_n2}{sim3_all_m}{33.915}
\setresult{v026_curve_vggt_seattle_s4_n2}{sim3_nonbuilding_m}{32.453}
\setresult{v026_curve_vggt_seattle_s4_n4}{sim3_building_m}{39.537}
\setresult{v026_curve_vggt_seattle_s4_n4}{reference_fit_sim3_building_m}{9.356}
\setresult{v026_curve_vggt_seattle_s4_n4}{sim3_all_m}{38.084}
\setresult{v026_curve_vggt_seattle_s4_n4}{sim3_nonbuilding_m}{36.596}
\setresult{v026_curve_vggt_seattle_s6_n1}{sim3_building_m}{9.347}
\setresult{v026_curve_vggt_seattle_s6_n1}{reference_fit_sim3_building_m}{9.347}
\setresult{v026_curve_vggt_seattle_s6_n1}{sim3_all_m}{8.145}
\setresult{v026_curve_vggt_seattle_s6_n1}{sim3_nonbuilding_m}{7.033}
\setresult{v026_curve_vggt_seattle_s6_n2}{sim3_building_m}{33.251}
\setresult{v026_curve_vggt_seattle_s6_n2}{reference_fit_sim3_building_m}{8.933}
\setresult{v026_curve_vggt_seattle_s6_n2}{sim3_all_m}{32.136}
\setresult{v026_curve_vggt_seattle_s6_n2}{sim3_nonbuilding_m}{30.689}
\setresult{v026_curve_vggt_seattle_s6_n4}{sim3_building_m}{38.257}
\setresult{v026_curve_vggt_seattle_s6_n4}{reference_fit_sim3_building_m}{8.749}
\setresult{v026_curve_vggt_seattle_s6_n4}{sim3_all_m}{36.761}
\setresult{v026_curve_vggt_seattle_s6_n4}{sim3_nonbuilding_m}{35.278}
\setresult{v026_curve_vggt_seattle_s6_n6}{sim3_building_m}{39.859}
\setresult{v026_curve_vggt_seattle_s6_n6}{reference_fit_sim3_building_m}{8.530}
\setresult{v026_curve_vggt_seattle_s6_n6}{sim3_all_m}{38.988}
\setresult{v026_curve_vggt_seattle_s6_n6}{sim3_nonbuilding_m}{38.174}
\setresult{v026_curve_vggt_us3d_s2_n1}{sim3_building_m}{5.407}
\setresult{v026_curve_vggt_us3d_s2_n1}{reference_fit_sim3_building_m}{5.407}
\setresult{v026_curve_vggt_us3d_s2_n1}{sim3_all_m}{4.871}
\setresult{v026_curve_vggt_us3d_s2_n1}{sim3_nonbuilding_m}{4.656}
\setresult{v026_curve_vggt_us3d_s2_n2}{sim3_building_m}{14.423}
\setresult{v026_curve_vggt_us3d_s2_n2}{reference_fit_sim3_building_m}{7.113}
\setresult{v026_curve_vggt_us3d_s2_n2}{sim3_all_m}{12.717}
\setresult{v026_curve_vggt_us3d_s2_n2}{sim3_nonbuilding_m}{12.147}
\setresult{v026_curve_vggt_us3d_s4_n1}{sim3_building_m}{5.588}
\setresult{v026_curve_vggt_us3d_s4_n1}{reference_fit_sim3_building_m}{5.588}
\setresult{v026_curve_vggt_us3d_s4_n1}{sim3_all_m}{4.943}
\setresult{v026_curve_vggt_us3d_s4_n1}{sim3_nonbuilding_m}{4.685}
\setresult{v026_curve_vggt_us3d_s4_n2}{sim3_building_m}{14.732}
\setresult{v026_curve_vggt_us3d_s4_n2}{reference_fit_sim3_building_m}{7.339}
\setresult{v026_curve_vggt_us3d_s4_n2}{sim3_all_m}{12.850}
\setresult{v026_curve_vggt_us3d_s4_n2}{sim3_nonbuilding_m}{12.181}
\setresult{v026_curve_vggt_us3d_s4_n4}{sim3_building_m}{20.398}
\setresult{v026_curve_vggt_us3d_s4_n4}{reference_fit_sim3_building_m}{8.899}
\setresult{v026_curve_vggt_us3d_s4_n4}{sim3_all_m}{17.880}
\setresult{v026_curve_vggt_us3d_s4_n4}{sim3_nonbuilding_m}{16.980}
\setresult{v026_curve_vggt_us3d_s6_n1}{sim3_building_m}{5.549}
\setresult{v026_curve_vggt_us3d_s6_n1}{reference_fit_sim3_building_m}{5.549}
\setresult{v026_curve_vggt_us3d_s6_n1}{sim3_all_m}{4.866}
\setresult{v026_curve_vggt_us3d_s6_n1}{sim3_nonbuilding_m}{4.613}
\setresult{v026_curve_vggt_us3d_s6_n2}{sim3_building_m}{14.750}
\setresult{v026_curve_vggt_us3d_s6_n2}{reference_fit_sim3_building_m}{7.323}
\setresult{v026_curve_vggt_us3d_s6_n2}{sim3_all_m}{12.804}
\setresult{v026_curve_vggt_us3d_s6_n2}{sim3_nonbuilding_m}{12.125}
\setresult{v026_curve_vggt_us3d_s6_n4}{sim3_building_m}{20.518}
\setresult{v026_curve_vggt_us3d_s6_n4}{reference_fit_sim3_building_m}{9.004}
\setresult{v026_curve_vggt_us3d_s6_n4}{sim3_all_m}{17.881}
\setresult{v026_curve_vggt_us3d_s6_n4}{sim3_nonbuilding_m}{16.950}
\setresult{v026_curve_vggt_us3d_s6_n6}{sim3_building_m}{20.254}
\setresult{v026_curve_vggt_us3d_s6_n6}{reference_fit_sim3_building_m}{9.860}
\setresult{v026_curve_vggt_us3d_s6_n6}{sim3_all_m}{17.498}
\setresult{v026_curve_vggt_us3d_s6_n6}{sim3_nonbuilding_m}{16.578}
\setresult{v026_curve_pi3_seattle_s4_n1}{sim3_building_m}{10.200}
\setresult{v026_curve_pi3_seattle_s4_n1}{reference_fit_sim3_building_m}{10.200}
\setresult{v026_curve_pi3_seattle_s4_n1}{sim3_all_m}{8.966}
\setresult{v026_curve_pi3_seattle_s4_n1}{sim3_nonbuilding_m}{7.740}
\setresult{v026_curve_pi3_seattle_s4_n2}{sim3_building_m}{37.999}
\setresult{v026_curve_pi3_seattle_s4_n2}{reference_fit_sim3_building_m}{9.962}
\setresult{v026_curve_pi3_seattle_s4_n2}{sim3_all_m}{36.877}
\setresult{v026_curve_pi3_seattle_s4_n2}{sim3_nonbuilding_m}{35.230}
\setresult{v026_curve_pi3_seattle_s4_n4}{sim3_building_m}{47.000}
\setresult{v026_curve_pi3_seattle_s4_n4}{reference_fit_sim3_building_m}{9.746}
\setresult{v026_curve_pi3_seattle_s4_n4}{sim3_all_m}{45.839}
\setresult{v026_curve_pi3_seattle_s4_n4}{sim3_nonbuilding_m}{44.588}
\setresult{v026_curve_pi3_seattle_s6_n1}{sim3_building_m}{9.485}
\setresult{v026_curve_pi3_seattle_s6_n1}{reference_fit_sim3_building_m}{9.485}
\setresult{v026_curve_pi3_seattle_s6_n1}{sim3_all_m}{8.281}
\setresult{v026_curve_pi3_seattle_s6_n1}{sim3_nonbuilding_m}{7.171}
\setresult{v026_curve_pi3_seattle_s6_n2}{sim3_building_m}{36.343}
\setresult{v026_curve_pi3_seattle_s6_n2}{reference_fit_sim3_building_m}{9.246}
\setresult{v026_curve_pi3_seattle_s6_n2}{sim3_all_m}{35.290}
\setresult{v026_curve_pi3_seattle_s6_n2}{sim3_nonbuilding_m}{33.819}
\setresult{v026_curve_pi3_seattle_s6_n4}{sim3_building_m}{45.702}
\setresult{v026_curve_pi3_seattle_s6_n4}{reference_fit_sim3_building_m}{9.044}
\setresult{v026_curve_pi3_seattle_s6_n4}{sim3_all_m}{44.610}
\setresult{v026_curve_pi3_seattle_s6_n4}{sim3_nonbuilding_m}{43.543}
\setresult{v026_curve_pi3_seattle_s6_n6}{sim3_building_m}{49.260}
\setresult{v026_curve_pi3_seattle_s6_n6}{reference_fit_sim3_building_m}{9.133}
\setresult{v026_curve_pi3_seattle_s6_n6}{sim3_all_m}{48.318}
\setresult{v026_curve_pi3_seattle_s6_n6}{sim3_nonbuilding_m}{47.453}
\setresult{v026_curve_pi3_us3d_s2_n1}{sim3_building_m}{5.508}
\setresult{v026_curve_pi3_us3d_s2_n1}{reference_fit_sim3_building_m}{5.508}
\setresult{v026_curve_pi3_us3d_s2_n1}{sim3_all_m}{4.873}
\setresult{v026_curve_pi3_us3d_s2_n1}{sim3_nonbuilding_m}{4.630}
\setresult{v026_curve_pi3_us3d_s2_n2}{sim3_building_m}{13.100}
\setresult{v026_curve_pi3_us3d_s2_n2}{reference_fit_sim3_building_m}{6.531}
\setresult{v026_curve_pi3_us3d_s2_n2}{sim3_all_m}{11.962}
\setresult{v026_curve_pi3_us3d_s2_n2}{sim3_nonbuilding_m}{11.535}
\setresult{v026_curve_pi3_us3d_s4_n1}{sim3_building_m}{5.740}
\setresult{v026_curve_pi3_us3d_s4_n1}{reference_fit_sim3_building_m}{5.740}
\setresult{v026_curve_pi3_us3d_s4_n1}{sim3_all_m}{4.972}
\setresult{v026_curve_pi3_us3d_s4_n1}{sim3_nonbuilding_m}{4.677}
\setresult{v026_curve_pi3_us3d_s4_n2}{sim3_building_m}{13.435}
\setresult{v026_curve_pi3_us3d_s4_n2}{reference_fit_sim3_building_m}{6.833}
\setresult{v026_curve_pi3_us3d_s4_n2}{sim3_all_m}{12.105}
\setresult{v026_curve_pi3_us3d_s4_n2}{sim3_nonbuilding_m}{11.563}
\setresult{v026_curve_pi3_us3d_s4_n4}{sim3_building_m}{18.080}
\setresult{v026_curve_pi3_us3d_s4_n4}{reference_fit_sim3_building_m}{7.314}
\setresult{v026_curve_pi3_us3d_s4_n4}{sim3_all_m}{16.176}
\setresult{v026_curve_pi3_us3d_s4_n4}{sim3_nonbuilding_m}{15.512}
\setresult{v026_curve_pi3_us3d_s6_n1}{sim3_building_m}{5.718}
\setresult{v026_curve_pi3_us3d_s6_n1}{reference_fit_sim3_building_m}{5.718}
\setresult{v026_curve_pi3_us3d_s6_n1}{sim3_all_m}{4.907}
\setresult{v026_curve_pi3_us3d_s6_n1}{sim3_nonbuilding_m}{4.617}
\setresult{v026_curve_pi3_us3d_s6_n2}{sim3_building_m}{13.490}
\setresult{v026_curve_pi3_us3d_s6_n2}{reference_fit_sim3_building_m}{6.886}
\setresult{v026_curve_pi3_us3d_s6_n2}{sim3_all_m}{12.055}
\setresult{v026_curve_pi3_us3d_s6_n2}{sim3_nonbuilding_m}{11.497}
\setresult{v026_curve_pi3_us3d_s6_n4}{sim3_building_m}{18.223}
\setresult{v026_curve_pi3_us3d_s6_n4}{reference_fit_sim3_building_m}{7.430}
\setresult{v026_curve_pi3_us3d_s6_n4}{sim3_all_m}{16.187}
\setresult{v026_curve_pi3_us3d_s6_n4}{sim3_nonbuilding_m}{15.498}
\setresult{v026_curve_pi3_us3d_s6_n6}{sim3_building_m}{16.831}
\setresult{v026_curve_pi3_us3d_s6_n6}{reference_fit_sim3_building_m}{7.877}
\setresult{v026_curve_pi3_us3d_s6_n6}{sim3_all_m}{14.525}
\setresult{v026_curve_pi3_us3d_s6_n6}{sim3_nonbuilding_m}{13.688}
\setresult{v026_curve_da3_seattle_s4_n1}{sim3_building_m}{11.383}
\setresult{v026_curve_da3_seattle_s4_n1}{reference_fit_sim3_building_m}{11.383}
\setresult{v026_curve_da3_seattle_s4_n1}{sim3_all_m}{10.346}
\setresult{v026_curve_da3_seattle_s4_n1}{sim3_nonbuilding_m}{9.267}
\setresult{v026_curve_da3_seattle_s4_n2}{sim3_building_m}{19.410}
\setresult{v026_curve_da3_seattle_s4_n2}{reference_fit_sim3_building_m}{9.799}
\setresult{v026_curve_da3_seattle_s4_n2}{sim3_all_m}{18.314}
\setresult{v026_curve_da3_seattle_s4_n2}{sim3_nonbuilding_m}{17.074}
\setresult{v026_curve_da3_seattle_s4_n4}{sim3_building_m}{16.816}
\setresult{v026_curve_da3_seattle_s4_n4}{reference_fit_sim3_building_m}{9.596}
\setresult{v026_curve_da3_seattle_s4_n4}{sim3_all_m}{15.559}
\setresult{v026_curve_da3_seattle_s4_n4}{sim3_nonbuilding_m}{14.103}
\setresult{v026_curve_da3_seattle_s6_n1}{sim3_building_m}{10.653}
\setresult{v026_curve_da3_seattle_s6_n1}{reference_fit_sim3_building_m}{10.653}
\setresult{v026_curve_da3_seattle_s6_n1}{sim3_all_m}{9.643}
\setresult{v026_curve_da3_seattle_s6_n1}{sim3_nonbuilding_m}{8.649}
\setresult{v026_curve_da3_seattle_s6_n2}{sim3_building_m}{17.239}
\setresult{v026_curve_da3_seattle_s6_n2}{reference_fit_sim3_building_m}{9.132}
\setresult{v026_curve_da3_seattle_s6_n2}{sim3_all_m}{16.157}
\setresult{v026_curve_da3_seattle_s6_n2}{sim3_nonbuilding_m}{14.992}
\setresult{v026_curve_da3_seattle_s6_n4}{sim3_building_m}{14.692}
\setresult{v026_curve_da3_seattle_s6_n4}{reference_fit_sim3_building_m}{9.058}
\setresult{v026_curve_da3_seattle_s6_n4}{sim3_all_m}{13.446}
\setresult{v026_curve_da3_seattle_s6_n4}{sim3_nonbuilding_m}{12.049}
\setresult{v026_curve_da3_seattle_s6_n6}{sim3_building_m}{13.445}
\setresult{v026_curve_da3_seattle_s6_n6}{reference_fit_sim3_building_m}{9.747}
\setresult{v026_curve_da3_seattle_s6_n6}{sim3_all_m}{12.065}
\setresult{v026_curve_da3_seattle_s6_n6}{sim3_nonbuilding_m}{10.494}
\setresult{v026_curve_da3_us3d_s2_n1}{sim3_building_m}{7.504}
\setresult{v026_curve_da3_us3d_s2_n1}{reference_fit_sim3_building_m}{7.504}
\setresult{v026_curve_da3_us3d_s2_n1}{sim3_all_m}{6.620}
\setresult{v026_curve_da3_us3d_s2_n1}{sim3_nonbuilding_m}{6.334}
\setresult{v026_curve_da3_us3d_s2_n2}{sim3_building_m}{14.332}
\setresult{v026_curve_da3_us3d_s2_n2}{reference_fit_sim3_building_m}{11.737}
\setresult{v026_curve_da3_us3d_s2_n2}{sim3_all_m}{10.970}
\setresult{v026_curve_da3_us3d_s2_n2}{sim3_nonbuilding_m}{10.209}
\setresult{v026_curve_da3_us3d_s4_n1}{sim3_building_m}{7.746}
\setresult{v026_curve_da3_us3d_s4_n1}{reference_fit_sim3_building_m}{7.746}
\setresult{v026_curve_da3_us3d_s4_n1}{sim3_all_m}{6.740}
\setresult{v026_curve_da3_us3d_s4_n1}{sim3_nonbuilding_m}{6.394}
\setresult{v026_curve_da3_us3d_s4_n2}{sim3_building_m}{14.825}
\setresult{v026_curve_da3_us3d_s4_n2}{reference_fit_sim3_building_m}{12.214}
\setresult{v026_curve_da3_us3d_s4_n2}{sim3_all_m}{11.193}
\setresult{v026_curve_da3_us3d_s4_n2}{sim3_nonbuilding_m}{10.318}
\setresult{v026_curve_da3_us3d_s4_n4}{sim3_building_m}{20.089}
\setresult{v026_curve_da3_us3d_s4_n4}{reference_fit_sim3_building_m}{18.163}
\setresult{v026_curve_da3_us3d_s4_n4}{sim3_all_m}{14.369}
\setresult{v026_curve_da3_us3d_s4_n4}{sim3_nonbuilding_m}{12.765}
\setresult{v026_curve_da3_us3d_s6_n1}{sim3_building_m}{7.727}
\setresult{v026_curve_da3_us3d_s6_n1}{reference_fit_sim3_building_m}{7.727}
\setresult{v026_curve_da3_us3d_s6_n1}{sim3_all_m}{6.672}
\setresult{v026_curve_da3_us3d_s6_n1}{sim3_nonbuilding_m}{6.324}
\setresult{v026_curve_da3_us3d_s6_n2}{sim3_building_m}{14.946}
\setresult{v026_curve_da3_us3d_s6_n2}{reference_fit_sim3_building_m}{12.320}
\setresult{v026_curve_da3_us3d_s6_n2}{sim3_all_m}{11.163}
\setresult{v026_curve_da3_us3d_s6_n2}{sim3_nonbuilding_m}{10.258}
\setresult{v026_curve_da3_us3d_s6_n4}{sim3_building_m}{20.336}
\setresult{v026_curve_da3_us3d_s6_n4}{reference_fit_sim3_building_m}{18.420}
\setresult{v026_curve_da3_us3d_s6_n4}{sim3_all_m}{14.440}
\setresult{v026_curve_da3_us3d_s6_n4}{sim3_nonbuilding_m}{12.779}
\setresult{v026_curve_da3_us3d_s6_n6}{sim3_building_m}{24.406}
\setresult{v026_curve_da3_us3d_s6_n6}{reference_fit_sim3_building_m}{22.205}
\setresult{v026_curve_da3_us3d_s6_n6}{sim3_all_m}{16.723}
\setresult{v026_curve_da3_us3d_s6_n6}{sim3_nonbuilding_m}{14.697}
\setresult{v026_curve_mapanything_seattle_s4_n1}{sim3_building_m}{10.873}
\setresult{v026_curve_mapanything_seattle_s4_n1}{reference_fit_sim3_building_m}{10.873}
\setresult{v026_curve_mapanything_seattle_s4_n1}{se3_building_m}{91.165}
\setresult{v026_curve_mapanything_seattle_s4_n1}{reference_fit_se3_building_m}{91.165}
\setresult{v026_curve_mapanything_seattle_s4_n1}{sim3_all_m}{9.764}
\setresult{v026_curve_mapanything_seattle_s4_n1}{sim3_nonbuilding_m}{8.693}
\setresult{v026_curve_mapanything_seattle_s4_n1}{se3_all_m}{89.658}
\setresult{v026_curve_mapanything_seattle_s4_n1}{se3_nonbuilding_m}{87.799}
\setresult{v026_curve_mapanything_seattle_s4_n2}{sim3_building_m}{16.684}
\setresult{v026_curve_mapanything_seattle_s4_n2}{reference_fit_sim3_building_m}{10.265}
\setresult{v026_curve_mapanything_seattle_s4_n2}{se3_building_m}{86.492}
\setresult{v026_curve_mapanything_seattle_s4_n2}{reference_fit_se3_building_m}{86.263}
\setresult{v026_curve_mapanything_seattle_s4_n2}{sim3_all_m}{15.834}
\setresult{v026_curve_mapanything_seattle_s4_n2}{sim3_nonbuilding_m}{14.858}
\setresult{v026_curve_mapanything_seattle_s4_n2}{se3_all_m}{84.879}
\setresult{v026_curve_mapanything_seattle_s4_n2}{se3_nonbuilding_m}{82.849}
\setresult{v026_curve_mapanything_seattle_s4_n4}{sim3_building_m}{22.020}
\setresult{v026_curve_mapanything_seattle_s4_n4}{reference_fit_sim3_building_m}{10.159}
\setresult{v026_curve_mapanything_seattle_s4_n4}{se3_building_m}{86.011}
\setresult{v026_curve_mapanything_seattle_s4_n4}{reference_fit_se3_building_m}{85.832}
\setresult{v026_curve_mapanything_seattle_s4_n4}{sim3_all_m}{21.702}
\setresult{v026_curve_mapanything_seattle_s4_n4}{sim3_nonbuilding_m}{21.305}
\setresult{v026_curve_mapanything_seattle_s4_n4}{se3_all_m}{84.512}
\setresult{v026_curve_mapanything_seattle_s4_n4}{se3_nonbuilding_m}{82.581}
\setresult{v026_curve_mapanything_seattle_s6_n1}{sim3_building_m}{10.054}
\setresult{v026_curve_mapanything_seattle_s6_n1}{reference_fit_sim3_building_m}{10.054}
\setresult{v026_curve_mapanything_seattle_s6_n1}{se3_building_m}{90.692}
\setresult{v026_curve_mapanything_seattle_s6_n1}{reference_fit_se3_building_m}{90.692}
\setresult{v026_curve_mapanything_seattle_s6_n1}{sim3_all_m}{8.982}
\setresult{v026_curve_mapanything_seattle_s6_n1}{sim3_nonbuilding_m}{8.029}
\setresult{v026_curve_mapanything_seattle_s6_n1}{se3_all_m}{89.283}
\setresult{v026_curve_mapanything_seattle_s6_n1}{se3_nonbuilding_m}{87.625}
\setresult{v026_curve_mapanything_seattle_s6_n2}{sim3_building_m}{14.445}
\setresult{v026_curve_mapanything_seattle_s6_n2}{reference_fit_sim3_building_m}{9.447}
\setresult{v026_curve_mapanything_seattle_s6_n2}{se3_building_m}{85.883}
\setresult{v026_curve_mapanything_seattle_s6_n2}{reference_fit_se3_building_m}{85.714}
\setresult{v026_curve_mapanything_seattle_s6_n2}{sim3_all_m}{13.596}
\setresult{v026_curve_mapanything_seattle_s6_n2}{sim3_nonbuilding_m}{12.642}
\setresult{v026_curve_mapanything_seattle_s6_n2}{se3_all_m}{84.365}
\setresult{v026_curve_mapanything_seattle_s6_n2}{se3_nonbuilding_m}{82.547}
\setresult{v026_curve_mapanything_seattle_s6_n4}{sim3_building_m}{19.619}
\setresult{v026_curve_mapanything_seattle_s6_n4}{reference_fit_sim3_building_m}{9.378}
\setresult{v026_curve_mapanything_seattle_s6_n4}{se3_building_m}{85.367}
\setresult{v026_curve_mapanything_seattle_s6_n4}{reference_fit_se3_building_m}{85.241}
\setresult{v026_curve_mapanything_seattle_s6_n4}{sim3_all_m}{19.333}
\setresult{v026_curve_mapanything_seattle_s6_n4}{sim3_nonbuilding_m}{19.055}
\setresult{v026_curve_mapanything_seattle_s6_n4}{se3_all_m}{83.956}
\setresult{v026_curve_mapanything_seattle_s6_n4}{se3_nonbuilding_m}{82.221}
\setresult{v026_curve_mapanything_seattle_s6_n6}{sim3_building_m}{25.266}
\setresult{v026_curve_mapanything_seattle_s6_n6}{reference_fit_sim3_building_m}{9.322}
\setresult{v026_curve_mapanything_seattle_s6_n6}{se3_building_m}{85.316}
\setresult{v026_curve_mapanything_seattle_s6_n6}{reference_fit_se3_building_m}{85.047}
\setresult{v026_curve_mapanything_seattle_s6_n6}{sim3_all_m}{24.789}
\setresult{v026_curve_mapanything_seattle_s6_n6}{sim3_nonbuilding_m}{24.436}
\setresult{v026_curve_mapanything_seattle_s6_n6}{se3_all_m}{83.882}
\setresult{v026_curve_mapanything_seattle_s6_n6}{se3_nonbuilding_m}{82.162}
\setresult{v026_curve_mapanything_us3d_s2_n1}{sim3_building_m}{6.151}
\setresult{v026_curve_mapanything_us3d_s2_n1}{reference_fit_sim3_building_m}{6.151}
\setresult{v026_curve_mapanything_us3d_s2_n1}{se3_building_m}{98.117}
\setresult{v026_curve_mapanything_us3d_s2_n1}{reference_fit_se3_building_m}{98.117}
\setresult{v026_curve_mapanything_us3d_s2_n1}{sim3_all_m}{5.408}
\setresult{v026_curve_mapanything_us3d_s2_n1}{sim3_nonbuilding_m}{5.135}
\setresult{v026_curve_mapanything_us3d_s2_n1}{se3_all_m}{95.056}
\setresult{v026_curve_mapanything_us3d_s2_n1}{se3_nonbuilding_m}{94.927}
\setresult{v026_curve_mapanything_us3d_s2_n2}{sim3_building_m}{7.621}
\setresult{v026_curve_mapanything_us3d_s2_n2}{reference_fit_sim3_building_m}{6.293}
\setresult{v026_curve_mapanything_us3d_s2_n2}{se3_building_m}{88.692}
\setresult{v026_curve_mapanything_us3d_s2_n2}{reference_fit_se3_building_m}{88.645}
\setresult{v026_curve_mapanything_us3d_s2_n2}{sim3_all_m}{6.632}
\setresult{v026_curve_mapanything_us3d_s2_n2}{sim3_nonbuilding_m}{6.221}
\setresult{v026_curve_mapanything_us3d_s2_n2}{se3_all_m}{85.678}
\setresult{v026_curve_mapanything_us3d_s2_n2}{se3_nonbuilding_m}{85.475}
\setresult{v026_curve_mapanything_us3d_s4_n1}{sim3_building_m}{6.398}
\setresult{v026_curve_mapanything_us3d_s4_n1}{reference_fit_sim3_building_m}{6.398}
\setresult{v026_curve_mapanything_us3d_s4_n1}{se3_building_m}{98.403}
\setresult{v026_curve_mapanything_us3d_s4_n1}{reference_fit_se3_building_m}{98.403}
\setresult{v026_curve_mapanything_us3d_s4_n1}{sim3_all_m}{5.524}
\setresult{v026_curve_mapanything_us3d_s4_n1}{sim3_nonbuilding_m}{5.192}
\setresult{v026_curve_mapanything_us3d_s4_n1}{se3_all_m}{95.233}
\setresult{v026_curve_mapanything_us3d_s4_n1}{se3_nonbuilding_m}{95.118}
\setresult{v026_curve_mapanything_us3d_s4_n2}{sim3_building_m}{7.928}
\setresult{v026_curve_mapanything_us3d_s4_n2}{reference_fit_sim3_building_m}{6.572}
\setresult{v026_curve_mapanything_us3d_s4_n2}{se3_building_m}{88.917}
\setresult{v026_curve_mapanything_us3d_s4_n2}{reference_fit_se3_building_m}{88.867}
\setresult{v026_curve_mapanything_us3d_s4_n2}{sim3_all_m}{6.744}
\setresult{v026_curve_mapanything_us3d_s4_n2}{sim3_nonbuilding_m}{6.235}
\setresult{v026_curve_mapanything_us3d_s4_n2}{se3_all_m}{85.786}
\setresult{v026_curve_mapanything_us3d_s4_n2}{se3_nonbuilding_m}{85.579}
\setresult{v026_curve_mapanything_us3d_s4_n4}{sim3_building_m}{12.387}
\setresult{v026_curve_mapanything_us3d_s4_n4}{reference_fit_sim3_building_m}{6.748}
\setresult{v026_curve_mapanything_us3d_s4_n4}{se3_building_m}{89.051}
\setresult{v026_curve_mapanything_us3d_s4_n4}{reference_fit_se3_building_m}{88.826}
\setresult{v026_curve_mapanything_us3d_s4_n4}{sim3_all_m}{10.908}
\setresult{v026_curve_mapanything_us3d_s4_n4}{sim3_nonbuilding_m}{10.281}
\setresult{v026_curve_mapanything_us3d_s4_n4}{se3_all_m}{85.877}
\setresult{v026_curve_mapanything_us3d_s4_n4}{se3_nonbuilding_m}{85.623}
\setresult{v026_curve_mapanything_us3d_s6_n1}{sim3_building_m}{6.355}
\setresult{v026_curve_mapanything_us3d_s6_n1}{reference_fit_sim3_building_m}{6.355}
\setresult{v026_curve_mapanything_us3d_s6_n1}{se3_building_m}{98.351}
\setresult{v026_curve_mapanything_us3d_s6_n1}{reference_fit_se3_building_m}{98.351}
\setresult{v026_curve_mapanything_us3d_s6_n1}{sim3_all_m}{5.451}
\setresult{v026_curve_mapanything_us3d_s6_n1}{sim3_nonbuilding_m}{5.119}
\setresult{v026_curve_mapanything_us3d_s6_n1}{se3_all_m}{95.270}
\setresult{v026_curve_mapanything_us3d_s6_n1}{se3_nonbuilding_m}{95.186}
\setresult{v026_curve_mapanything_us3d_s6_n2}{sim3_building_m}{7.927}
\setresult{v026_curve_mapanything_us3d_s6_n2}{reference_fit_sim3_building_m}{6.570}
\setresult{v026_curve_mapanything_us3d_s6_n2}{se3_building_m}{88.843}
\setresult{v026_curve_mapanything_us3d_s6_n2}{reference_fit_se3_building_m}{88.795}
\setresult{v026_curve_mapanything_us3d_s6_n2}{sim3_all_m}{6.678}
\setresult{v026_curve_mapanything_us3d_s6_n2}{sim3_nonbuilding_m}{6.158}
\setresult{v026_curve_mapanything_us3d_s6_n2}{se3_all_m}{85.789}
\setresult{v026_curve_mapanything_us3d_s6_n2}{se3_nonbuilding_m}{85.605}
\setresult{v026_curve_mapanything_us3d_s6_n4}{sim3_building_m}{12.417}
\setresult{v026_curve_mapanything_us3d_s6_n4}{reference_fit_sim3_building_m}{6.772}
\setresult{v026_curve_mapanything_us3d_s6_n4}{se3_building_m}{88.993}
\setresult{v026_curve_mapanything_us3d_s6_n4}{reference_fit_se3_building_m}{88.766}
\setresult{v026_curve_mapanything_us3d_s6_n4}{sim3_all_m}{10.859}
\setresult{v026_curve_mapanything_us3d_s6_n4}{sim3_nonbuilding_m}{10.210}
\setresult{v026_curve_mapanything_us3d_s6_n4}{se3_all_m}{85.890}
\setresult{v026_curve_mapanything_us3d_s6_n4}{se3_nonbuilding_m}{85.654}
\setresult{v026_curve_mapanything_us3d_s6_n6}{sim3_building_m}{14.621}
\setresult{v026_curve_mapanything_us3d_s6_n6}{reference_fit_sim3_building_m}{6.874}
\setresult{v026_curve_mapanything_us3d_s6_n6}{se3_building_m}{89.052}
\setresult{v026_curve_mapanything_us3d_s6_n6}{reference_fit_se3_building_m}{88.783}
\setresult{v026_curve_mapanything_us3d_s6_n6}{sim3_all_m}{13.069}
\setresult{v026_curve_mapanything_us3d_s6_n6}{sim3_nonbuilding_m}{12.566}
\setresult{v026_curve_mapanything_us3d_s6_n6}{se3_all_m}{85.973}
\setresult{v026_curve_mapanything_us3d_s6_n6}{se3_nonbuilding_m}{85.769}
\setresult{v026_curve_aerial_dust3r_seattle_s4_n1}{sim3_building_m}{11.023}
\setresult{v026_curve_aerial_dust3r_seattle_s4_n1}{reference_fit_sim3_building_m}{11.023}
\setresult{v026_curve_aerial_dust3r_seattle_s4_n1}{sim3_all_m}{9.730}
\setresult{v026_curve_aerial_dust3r_seattle_s4_n1}{sim3_nonbuilding_m}{8.470}
\setresult{v026_curve_aerial_dust3r_seattle_s4_n2}{sim3_building_m}{12.298}
\setresult{v026_curve_aerial_dust3r_seattle_s4_n2}{reference_fit_sim3_building_m}{9.917}
\setresult{v026_curve_aerial_dust3r_seattle_s4_n2}{sim3_all_m}{11.092}
\setresult{v026_curve_aerial_dust3r_seattle_s4_n2}{sim3_nonbuilding_m}{9.625}
\setresult{v026_curve_aerial_dust3r_seattle_s4_n4}{sim3_building_m}{10.125}
\setresult{v026_curve_aerial_dust3r_seattle_s4_n4}{reference_fit_sim3_building_m}{9.741}
\setresult{v026_curve_aerial_dust3r_seattle_s4_n4}{sim3_all_m}{8.717}
\setresult{v026_curve_aerial_dust3r_seattle_s4_n4}{sim3_nonbuilding_m}{7.022}
\setresult{v026_curve_aerial_dust3r_seattle_s6_n1}{sim3_building_m}{10.144}
\setresult{v026_curve_aerial_dust3r_seattle_s6_n1}{reference_fit_sim3_building_m}{10.144}
\setresult{v026_curve_aerial_dust3r_seattle_s6_n1}{sim3_all_m}{8.886}
\setresult{v026_curve_aerial_dust3r_seattle_s6_n1}{sim3_nonbuilding_m}{7.734}
\setresult{v026_curve_aerial_dust3r_seattle_s6_n2}{sim3_building_m}{11.459}
\setresult{v026_curve_aerial_dust3r_seattle_s6_n2}{reference_fit_sim3_building_m}{9.211}
\setresult{v026_curve_aerial_dust3r_seattle_s6_n2}{sim3_all_m}{10.276}
\setresult{v026_curve_aerial_dust3r_seattle_s6_n2}{sim3_nonbuilding_m}{8.890}
\setresult{v026_curve_aerial_dust3r_seattle_s6_n4}{sim3_building_m}{9.358}
\setresult{v026_curve_aerial_dust3r_seattle_s6_n4}{reference_fit_sim3_building_m}{8.984}
\setresult{v026_curve_aerial_dust3r_seattle_s6_n4}{sim3_all_m}{7.995}
\setresult{v026_curve_aerial_dust3r_seattle_s6_n4}{sim3_nonbuilding_m}{6.460}
\setresult{v026_curve_aerial_dust3r_seattle_s6_n6}{sim3_building_m}{9.800}
\setresult{v026_curve_aerial_dust3r_seattle_s6_n6}{reference_fit_sim3_building_m}{9.022}
\setresult{v026_curve_aerial_dust3r_seattle_s6_n6}{sim3_all_m}{8.433}
\setresult{v026_curve_aerial_dust3r_seattle_s6_n6}{sim3_nonbuilding_m}{6.935}
\setresult{v026_curve_aerial_dust3r_us3d_s2_n1}{sim3_building_m}{5.727}
\setresult{v026_curve_aerial_dust3r_us3d_s2_n1}{reference_fit_sim3_building_m}{5.727}
\setresult{v026_curve_aerial_dust3r_us3d_s2_n1}{sim3_all_m}{5.106}
\setresult{v026_curve_aerial_dust3r_us3d_s2_n1}{sim3_nonbuilding_m}{4.896}
\setresult{v026_curve_aerial_dust3r_us3d_s2_n2}{sim3_building_m}{10.207}
\setresult{v026_curve_aerial_dust3r_us3d_s2_n2}{reference_fit_sim3_building_m}{9.623}
\setresult{v026_curve_aerial_dust3r_us3d_s2_n2}{sim3_all_m}{7.543}
\setresult{v026_curve_aerial_dust3r_us3d_s2_n2}{sim3_nonbuilding_m}{6.871}
\setresult{v026_curve_aerial_dust3r_us3d_s4_n1}{sim3_building_m}{6.000}
\setresult{v026_curve_aerial_dust3r_us3d_s4_n1}{reference_fit_sim3_building_m}{6.000}
\setresult{v026_curve_aerial_dust3r_us3d_s4_n1}{sim3_all_m}{5.248}
\setresult{v026_curve_aerial_dust3r_us3d_s4_n1}{sim3_nonbuilding_m}{4.988}
\setresult{v026_curve_aerial_dust3r_us3d_s4_n2}{sim3_building_m}{10.679}
\setresult{v026_curve_aerial_dust3r_us3d_s4_n2}{reference_fit_sim3_building_m}{10.065}
\setresult{v026_curve_aerial_dust3r_us3d_s4_n2}{sim3_all_m}{7.784}
\setresult{v026_curve_aerial_dust3r_us3d_s4_n2}{sim3_nonbuilding_m}{6.993}
\setresult{v026_curve_aerial_dust3r_us3d_s4_n4}{sim3_building_m}{11.538}
\setresult{v026_curve_aerial_dust3r_us3d_s4_n4}{reference_fit_sim3_building_m}{9.272}
\setresult{v026_curve_aerial_dust3r_us3d_s4_n4}{sim3_all_m}{8.855}
\setresult{v026_curve_aerial_dust3r_us3d_s4_n4}{sim3_nonbuilding_m}{8.052}
\setresult{v026_curve_aerial_dust3r_us3d_s6_n1}{sim3_building_m}{5.930}
\setresult{v026_curve_aerial_dust3r_us3d_s6_n1}{reference_fit_sim3_building_m}{5.930}
\setresult{v026_curve_aerial_dust3r_us3d_s6_n1}{sim3_all_m}{5.160}
\setresult{v026_curve_aerial_dust3r_us3d_s6_n1}{sim3_nonbuilding_m}{4.911}
\setresult{v026_curve_aerial_dust3r_us3d_s6_n2}{sim3_building_m}{10.704}
\setresult{v026_curve_aerial_dust3r_us3d_s6_n2}{reference_fit_sim3_building_m}{10.101}
\setresult{v026_curve_aerial_dust3r_us3d_s6_n2}{sim3_all_m}{7.713}
\setresult{v026_curve_aerial_dust3r_us3d_s6_n2}{sim3_nonbuilding_m}{6.906}
\setresult{v026_curve_aerial_dust3r_us3d_s6_n4}{sim3_building_m}{11.632}
\setresult{v026_curve_aerial_dust3r_us3d_s6_n4}{reference_fit_sim3_building_m}{9.356}
\setresult{v026_curve_aerial_dust3r_us3d_s6_n4}{sim3_all_m}{8.818}
\setresult{v026_curve_aerial_dust3r_us3d_s6_n4}{sim3_nonbuilding_m}{8.000}
\setresult{v026_curve_aerial_dust3r_us3d_s6_n6}{sim3_building_m}{10.250}
\setresult{v026_curve_aerial_dust3r_us3d_s6_n6}{reference_fit_sim3_building_m}{8.934}
\setresult{v026_curve_aerial_dust3r_us3d_s6_n6}{sim3_all_m}{7.403}
\setresult{v026_curve_aerial_dust3r_us3d_s6_n6}{sim3_nonbuilding_m}{6.588}
\setresult{v026_curve_aerial_mast3r_seattle_s4_n1}{sim3_building_m}{10.533}
\setresult{v026_curve_aerial_mast3r_seattle_s4_n1}{reference_fit_sim3_building_m}{10.533}
\setresult{v026_curve_aerial_mast3r_seattle_s4_n1}{sim3_all_m}{9.319}
\setresult{v026_curve_aerial_mast3r_seattle_s4_n1}{sim3_nonbuilding_m}{8.107}
\setresult{v026_curve_aerial_mast3r_seattle_s4_n2}{sim3_building_m}{9.870}
\setresult{v026_curve_aerial_mast3r_seattle_s4_n2}{reference_fit_sim3_building_m}{9.018}
\setresult{v026_curve_aerial_mast3r_seattle_s4_n2}{sim3_all_m}{8.832}
\setresult{v026_curve_aerial_mast3r_seattle_s4_n2}{sim3_nonbuilding_m}{7.693}
\setresult{v026_curve_aerial_mast3r_seattle_s4_n4}{sim3_building_m}{9.353}
\setresult{v026_curve_aerial_mast3r_seattle_s4_n4}{reference_fit_sim3_building_m}{9.008}
\setresult{v026_curve_aerial_mast3r_seattle_s4_n4}{sim3_all_m}{8.213}
\setresult{v026_curve_aerial_mast3r_seattle_s4_n4}{sim3_nonbuilding_m}{6.834}
\setresult{v026_curve_aerial_mast3r_seattle_s6_n1}{sim3_building_m}{9.698}
\setresult{v026_curve_aerial_mast3r_seattle_s6_n1}{reference_fit_sim3_building_m}{9.699}
\setresult{v026_curve_aerial_mast3r_seattle_s6_n1}{sim3_all_m}{8.531}
\setresult{v026_curve_aerial_mast3r_seattle_s6_n1}{sim3_nonbuilding_m}{7.476}
\setresult{v026_curve_aerial_mast3r_seattle_s6_n2}{sim3_building_m}{8.453}
\setresult{v026_curve_aerial_mast3r_seattle_s6_n2}{reference_fit_sim3_building_m}{8.295}
\setresult{v026_curve_aerial_mast3r_seattle_s6_n2}{sim3_all_m}{7.456}
\setresult{v026_curve_aerial_mast3r_seattle_s6_n2}{sim3_nonbuilding_m}{6.438}
\setresult{v026_curve_aerial_mast3r_seattle_s6_n4}{sim3_building_m}{8.607}
\setresult{v026_curve_aerial_mast3r_seattle_s6_n4}{reference_fit_sim3_building_m}{8.301}
\setresult{v026_curve_aerial_mast3r_seattle_s6_n4}{sim3_all_m}{7.517}
\setresult{v026_curve_aerial_mast3r_seattle_s6_n4}{sim3_nonbuilding_m}{6.297}
\setresult{v026_curve_aerial_mast3r_seattle_s6_n6}{sim3_building_m}{9.175}
\setresult{v026_curve_aerial_mast3r_seattle_s6_n6}{reference_fit_sim3_building_m}{8.360}
\setresult{v026_curve_aerial_mast3r_seattle_s6_n6}{sim3_all_m}{8.041}
\setresult{v026_curve_aerial_mast3r_seattle_s6_n6}{sim3_nonbuilding_m}{6.696}
\setresult{v026_curve_aerial_mast3r_us3d_s2_n1}{sim3_building_m}{5.797}
\setresult{v026_curve_aerial_mast3r_us3d_s2_n1}{reference_fit_sim3_building_m}{5.797}
\setresult{v026_curve_aerial_mast3r_us3d_s2_n1}{sim3_all_m}{5.020}
\setresult{v026_curve_aerial_mast3r_us3d_s2_n1}{sim3_nonbuilding_m}{4.765}
\setresult{v026_curve_aerial_mast3r_us3d_s2_n2}{sim3_building_m}{8.351}
\setresult{v026_curve_aerial_mast3r_us3d_s2_n2}{reference_fit_sim3_building_m}{8.028}
\setresult{v026_curve_aerial_mast3r_us3d_s2_n2}{sim3_all_m}{6.155}
\setresult{v026_curve_aerial_mast3r_us3d_s2_n2}{sim3_nonbuilding_m}{5.530}
\setresult{v026_curve_aerial_mast3r_us3d_s4_n1}{sim3_building_m}{6.076}
\setresult{v026_curve_aerial_mast3r_us3d_s4_n1}{reference_fit_sim3_building_m}{6.077}
\setresult{v026_curve_aerial_mast3r_us3d_s4_n1}{sim3_all_m}{5.160}
\setresult{v026_curve_aerial_mast3r_us3d_s4_n1}{sim3_nonbuilding_m}{4.846}
\setresult{v026_curve_aerial_mast3r_us3d_s4_n2}{sim3_building_m}{8.792}
\setresult{v026_curve_aerial_mast3r_us3d_s4_n2}{reference_fit_sim3_building_m}{8.449}
\setresult{v026_curve_aerial_mast3r_us3d_s4_n2}{sim3_all_m}{6.331}
\setresult{v026_curve_aerial_mast3r_us3d_s4_n2}{sim3_nonbuilding_m}{5.586}
\setresult{v026_curve_aerial_mast3r_us3d_s4_n4}{sim3_building_m}{8.632}
\setresult{v026_curve_aerial_mast3r_us3d_s4_n4}{reference_fit_sim3_building_m}{8.120}
\setresult{v026_curve_aerial_mast3r_us3d_s4_n4}{sim3_all_m}{6.253}
\setresult{v026_curve_aerial_mast3r_us3d_s4_n4}{sim3_nonbuilding_m}{5.512}
\setresult{v026_curve_aerial_mast3r_us3d_s6_n1}{sim3_building_m}{6.025}
\setresult{v026_curve_aerial_mast3r_us3d_s6_n1}{reference_fit_sim3_building_m}{6.026}
\setresult{v026_curve_aerial_mast3r_us3d_s6_n1}{sim3_all_m}{5.079}
\setresult{v026_curve_aerial_mast3r_us3d_s6_n1}{sim3_nonbuilding_m}{4.773}
\setresult{v026_curve_aerial_mast3r_us3d_s6_n2}{sim3_building_m}{8.743}
\setresult{v026_curve_aerial_mast3r_us3d_s6_n2}{reference_fit_sim3_building_m}{8.402}
\setresult{v026_curve_aerial_mast3r_us3d_s6_n2}{sim3_all_m}{6.253}
\setresult{v026_curve_aerial_mast3r_us3d_s6_n2}{sim3_nonbuilding_m}{5.506}
\setresult{v026_curve_aerial_mast3r_us3d_s6_n4}{sim3_building_m}{8.665}
\setresult{v026_curve_aerial_mast3r_us3d_s6_n4}{reference_fit_sim3_building_m}{8.148}
\setresult{v026_curve_aerial_mast3r_us3d_s6_n4}{sim3_all_m}{6.193}
\setresult{v026_curve_aerial_mast3r_us3d_s6_n4}{sim3_nonbuilding_m}{5.439}
\setresult{v026_curve_aerial_mast3r_us3d_s6_n6}{sim3_building_m}{8.590}
\setresult{v026_curve_aerial_mast3r_us3d_s6_n6}{reference_fit_sim3_building_m}{8.051}
\setresult{v026_curve_aerial_mast3r_us3d_s6_n6}{sim3_all_m}{6.133}
\setresult{v026_curve_aerial_mast3r_us3d_s6_n6}{sim3_nonbuilding_m}{5.391}
\setresult{v026_pair_noaug_seattle}{group_real}{3.755}
\setresult{v026_pair_noaug_seattle}{group_repeat}{5.241}
\setresult{v026_pair_noaug_seattle}{group_gain}{+1.486}
\setresult{v026_pair_noaug_seattle}{group_ci_low}{1.019}
\setresult{v026_pair_noaug_seattle}{group_ci_high}{1.980}
\setresult{v026_pair_noaug_seattle}{ref_real}{3.559}
\setresult{v026_pair_noaug_seattle}{ref_repeat}{5.237}
\setresult{v026_pair_noaug_seattle}{ref_gain}{+1.678}
\setresult{v026_pair_noaug_seattle}{ref_ci_low}{1.234}
\setresult{v026_pair_noaug_seattle}{ref_ci_high}{2.158}
\setresult{v026_pair_noaug_us3d}{group_real}{2.041}
\setresult{v026_pair_noaug_us3d}{group_repeat}{3.081}
\setresult{v026_pair_noaug_us3d}{group_gain}{+1.040}
\setresult{v026_pair_noaug_us3d}{group_ci_low}{0.918}
\setresult{v026_pair_noaug_us3d}{group_ci_high}{1.183}
\setresult{v026_pair_noaug_us3d}{ref_real}{2.014}
\setresult{v026_pair_noaug_us3d}{ref_repeat}{3.079}
\setresult{v026_pair_noaug_us3d}{ref_gain}{+1.065}
\setresult{v026_pair_noaug_us3d}{ref_ci_low}{0.941}
\setresult{v026_pair_noaug_us3d}{ref_ci_high}{1.207}
\setresult{v026_pair_main_seattle}{group_real}{3.944}
\setresult{v026_pair_main_seattle}{group_repeat}{5.396}
\setresult{v026_pair_main_seattle}{group_gain}{+1.453}
\setresult{v026_pair_main_seattle}{group_ci_low}{1.070}
\setresult{v026_pair_main_seattle}{group_ci_high}{1.868}
\setresult{v026_pair_main_seattle}{ref_real}{3.753}
\setresult{v026_pair_main_seattle}{ref_repeat}{5.394}
\setresult{v026_pair_main_seattle}{ref_gain}{+1.641}
\setresult{v026_pair_main_seattle}{ref_ci_low}{1.268}
\setresult{v026_pair_main_seattle}{ref_ci_high}{2.057}
\setresult{v026_pair_main_us3d}{group_real}{2.079}
\setresult{v026_pair_main_us3d}{group_repeat}{3.235}
\setresult{v026_pair_main_us3d}{group_gain}{+1.156}
\setresult{v026_pair_main_us3d}{group_ci_low}{1.024}
\setresult{v026_pair_main_us3d}{group_ci_high}{1.296}
\setresult{v026_pair_main_us3d}{ref_real}{2.064}
\setresult{v026_pair_main_us3d}{ref_repeat}{3.234}
\setresult{v026_pair_main_us3d}{ref_gain}{+1.170}
\setresult{v026_pair_main_us3d}{ref_ci_low}{1.038}
\setresult{v026_pair_main_us3d}{ref_ci_high}{1.316}
\setresult{v026_transfer_omega_seattle}{sim3_building_m}{19.825}
\setresult{v026_transfer_omega_seattle}{reference_fit_sim3_building_m}{9.233}
\setresult{v026_transfer_omega_seattle}{sim3_all_m}{19.156}
\setresult{v026_transfer_omega_seattle}{sim3_nonbuilding_m}{18.122}
\setresult{v026_pair_omega_seattle}{group_real}{19.825}
\setresult{v026_pair_omega_seattle}{group_repeat}{9.154}
\setresult{v026_pair_omega_seattle}{group_gain}{-10.671}
\setresult{v026_pair_omega_seattle}{group_ci_low}{-14.834}
\setresult{v026_pair_omega_seattle}{group_ci_high}{-7.015}
\setresult{v026_pair_omega_seattle}{ref_real}{9.233}
\setresult{v026_pair_omega_seattle}{ref_repeat}{9.176}
\setresult{v026_pair_omega_seattle}{ref_gain}{-0.057}
\setresult{v026_pair_omega_seattle}{ref_ci_low}{-1.150}
\setresult{v026_pair_omega_seattle}{ref_ci_high}{1.156}
\setresult{v026_transfer_omega_us3d}{sim3_building_m}{22.519}
\setresult{v026_transfer_omega_us3d}{reference_fit_sim3_building_m}{20.606}
\setresult{v026_transfer_omega_us3d}{sim3_all_m}{17.848}
\setresult{v026_transfer_omega_us3d}{sim3_nonbuilding_m}{16.722}
\setresult{v026_pair_omega_us3d}{group_real}{27.534}
\setresult{v026_pair_omega_us3d}{group_repeat}{6.581}
\setresult{v026_pair_omega_us3d}{group_gain}{-20.953}
\setresult{v026_pair_omega_us3d}{group_ci_low}{-22.904}
\setresult{v026_pair_omega_us3d}{group_ci_high}{-18.997}
\setresult{v026_pair_omega_us3d}{ref_real}{27.116}
\setresult{v026_pair_omega_us3d}{ref_repeat}{6.670}
\setresult{v026_pair_omega_us3d}{ref_gain}{-20.445}
\setresult{v026_pair_omega_us3d}{ref_ci_low}{-22.444}
\setresult{v026_pair_omega_us3d}{ref_ci_high}{-18.444}
\setresult{v026_transfer_vggt_seattle}{sim3_building_m}{39.537}
\setresult{v026_transfer_vggt_seattle}{reference_fit_sim3_building_m}{9.356}
\setresult{v026_transfer_vggt_seattle}{sim3_all_m}{38.084}
\setresult{v026_transfer_vggt_seattle}{sim3_nonbuilding_m}{36.596}
\setresult{v026_pair_vggt_seattle}{group_real}{39.537}
\setresult{v026_pair_vggt_seattle}{group_repeat}{10.125}
\setresult{v026_pair_vggt_seattle}{group_gain}{-29.413}
\setresult{v026_pair_vggt_seattle}{group_ci_low}{-35.188}
\setresult{v026_pair_vggt_seattle}{group_ci_high}{-23.807}
\setresult{v026_pair_vggt_seattle}{ref_real}{9.356}
\setresult{v026_pair_vggt_seattle}{ref_repeat}{10.129}
\setresult{v026_pair_vggt_seattle}{ref_gain}{+0.773}
\setresult{v026_pair_vggt_seattle}{ref_ci_low}{0.332}
\setresult{v026_pair_vggt_seattle}{ref_ci_high}{1.327}
\setresult{v026_transfer_vggt_us3d}{sim3_building_m}{20.398}
\setresult{v026_transfer_vggt_us3d}{reference_fit_sim3_building_m}{8.899}
\setresult{v026_transfer_vggt_us3d}{sim3_all_m}{17.880}
\setresult{v026_transfer_vggt_us3d}{sim3_nonbuilding_m}{16.980}
\setresult{v026_pair_vggt_us3d}{group_real}{16.175}
\setresult{v026_pair_vggt_us3d}{group_repeat}{6.518}
\setresult{v026_pair_vggt_us3d}{group_gain}{-9.657}
\setresult{v026_pair_vggt_us3d}{group_ci_low}{-11.513}
\setresult{v026_pair_vggt_us3d}{group_ci_high}{-8.007}
\setresult{v026_pair_vggt_us3d}{ref_real}{11.075}
\setresult{v026_pair_vggt_us3d}{ref_repeat}{6.519}
\setresult{v026_pair_vggt_us3d}{ref_gain}{-4.556}
\setresult{v026_pair_vggt_us3d}{ref_ci_low}{-5.306}
\setresult{v026_pair_vggt_us3d}{ref_ci_high}{-3.834}
\setresult{v026_transfer_pi3_seattle}{sim3_building_m}{47.000}
\setresult{v026_transfer_pi3_seattle}{reference_fit_sim3_building_m}{9.746}
\setresult{v026_transfer_pi3_seattle}{sim3_all_m}{45.839}
\setresult{v026_transfer_pi3_seattle}{sim3_nonbuilding_m}{44.588}
\setresult{v026_pair_pi3_seattle}{group_real}{47.000}
\setresult{v026_pair_pi3_seattle}{group_repeat}{10.199}
\setresult{v026_pair_pi3_seattle}{group_gain}{-36.801}
\setresult{v026_pair_pi3_seattle}{group_ci_low}{-43.265}
\setresult{v026_pair_pi3_seattle}{group_ci_high}{-30.297}
\setresult{v026_pair_pi3_seattle}{ref_real}{9.746}
\setresult{v026_pair_pi3_seattle}{ref_repeat}{10.199}
\setresult{v026_pair_pi3_seattle}{ref_gain}{+0.452}
\setresult{v026_pair_pi3_seattle}{ref_ci_low}{0.227}
\setresult{v026_pair_pi3_seattle}{ref_ci_high}{0.743}
\setresult{v026_transfer_pi3_us3d}{sim3_building_m}{18.080}
\setresult{v026_transfer_pi3_us3d}{reference_fit_sim3_building_m}{7.314}
\setresult{v026_transfer_pi3_us3d}{sim3_all_m}{16.176}
\setresult{v026_transfer_pi3_us3d}{sim3_nonbuilding_m}{15.512}
\setresult{v026_pair_pi3_us3d}{group_real}{14.710}
\setresult{v026_pair_pi3_us3d}{group_repeat}{6.693}
\setresult{v026_pair_pi3_us3d}{group_gain}{-8.018}
\setresult{v026_pair_pi3_us3d}{group_ci_low}{-9.992}
\setresult{v026_pair_pi3_us3d}{group_ci_high}{-6.272}
\setresult{v026_pair_pi3_us3d}{ref_real}{9.717}
\setresult{v026_pair_pi3_us3d}{ref_repeat}{6.693}
\setresult{v026_pair_pi3_us3d}{ref_gain}{-3.024}
\setresult{v026_pair_pi3_us3d}{ref_ci_low}{-3.764}
\setresult{v026_pair_pi3_us3d}{ref_ci_high}{-2.301}
\setresult{v026_transfer_da3_seattle}{sim3_building_m}{16.816}
\setresult{v026_transfer_da3_seattle}{reference_fit_sim3_building_m}{9.596}
\setresult{v026_transfer_da3_seattle}{sim3_all_m}{15.559}
\setresult{v026_transfer_da3_seattle}{sim3_nonbuilding_m}{14.103}
\setresult{v026_pair_da3_seattle}{group_real}{16.816}
\setresult{v026_pair_da3_seattle}{group_repeat}{11.223}
\setresult{v026_pair_da3_seattle}{group_gain}{-5.592}
\setresult{v026_pair_da3_seattle}{group_ci_low}{-9.463}
\setresult{v026_pair_da3_seattle}{group_ci_high}{-2.260}
\setresult{v026_pair_da3_seattle}{ref_real}{9.596}
\setresult{v026_pair_da3_seattle}{ref_repeat}{11.115}
\setresult{v026_pair_da3_seattle}{ref_gain}{+1.519}
\setresult{v026_pair_da3_seattle}{ref_ci_low}{0.384}
\setresult{v026_pair_da3_seattle}{ref_ci_high}{2.796}
\setresult{v026_transfer_da3_us3d}{sim3_building_m}{20.089}
\setresult{v026_transfer_da3_us3d}{reference_fit_sim3_building_m}{18.163}
\setresult{v026_transfer_da3_us3d}{sim3_all_m}{14.369}
\setresult{v026_transfer_da3_us3d}{sim3_nonbuilding_m}{12.765}
\setresult{v026_pair_da3_us3d}{group_real}{23.008}
\setresult{v026_pair_da3_us3d}{group_repeat}{6.935}
\setresult{v026_pair_da3_us3d}{group_gain}{-16.072}
\setresult{v026_pair_da3_us3d}{group_ci_low}{-17.654}
\setresult{v026_pair_da3_us3d}{group_ci_high}{-14.460}
\setresult{v026_pair_da3_us3d}{ref_real}{22.059}
\setresult{v026_pair_da3_us3d}{ref_repeat}{6.903}
\setresult{v026_pair_da3_us3d}{ref_gain}{-15.156}
\setresult{v026_pair_da3_us3d}{ref_ci_low}{-16.733}
\setresult{v026_pair_da3_us3d}{ref_ci_high}{-13.612}
\setresult{v026_transfer_mapanything_seattle}{sim3_building_m}{22.020}
\setresult{v026_transfer_mapanything_seattle}{reference_fit_sim3_building_m}{10.159}
\setresult{v026_transfer_mapanything_seattle}{se3_building_m}{86.011}
\setresult{v026_transfer_mapanything_seattle}{reference_fit_se3_building_m}{85.832}
\setresult{v026_transfer_mapanything_seattle}{sim3_all_m}{21.702}
\setresult{v026_transfer_mapanything_seattle}{sim3_nonbuilding_m}{21.305}
\setresult{v026_transfer_mapanything_seattle}{se3_all_m}{84.512}
\setresult{v026_transfer_mapanything_seattle}{se3_nonbuilding_m}{82.581}
\setresult{v026_pair_mapanything_seattle}{group_real}{22.020}
\setresult{v026_pair_mapanything_seattle}{group_repeat}{10.653}
\setresult{v026_pair_mapanything_seattle}{group_gain}{-11.367}
\setresult{v026_pair_mapanything_seattle}{group_ci_low}{-15.561}
\setresult{v026_pair_mapanything_seattle}{group_ci_high}{-7.433}
\setresult{v026_pair_mapanything_seattle}{ref_real}{10.159}
\setresult{v026_pair_mapanything_seattle}{ref_repeat}{10.727}
\setresult{v026_pair_mapanything_seattle}{ref_gain}{+0.567}
\setresult{v026_pair_mapanything_seattle}{ref_ci_low}{0.411}
\setresult{v026_pair_mapanything_seattle}{ref_ci_high}{0.745}
\setresult{v026_transfer_mapanything_us3d}{sim3_building_m}{12.387}
\setresult{v026_transfer_mapanything_us3d}{reference_fit_sim3_building_m}{6.748}
\setresult{v026_transfer_mapanything_us3d}{se3_building_m}{89.051}
\setresult{v026_transfer_mapanything_us3d}{reference_fit_se3_building_m}{88.826}
\setresult{v026_transfer_mapanything_us3d}{sim3_all_m}{10.908}
\setresult{v026_transfer_mapanything_us3d}{sim3_nonbuilding_m}{10.281}
\setresult{v026_transfer_mapanything_us3d}{se3_all_m}{85.877}
\setresult{v026_transfer_mapanything_us3d}{se3_nonbuilding_m}{85.623}
\setresult{v026_pair_mapanything_us3d}{group_real}{10.344}
\setresult{v026_pair_mapanything_us3d}{group_repeat}{7.267}
\setresult{v026_pair_mapanything_us3d}{group_gain}{-3.077}
\setresult{v026_pair_mapanything_us3d}{group_ci_low}{-4.502}
\setresult{v026_pair_mapanything_us3d}{group_ci_high}{-1.940}
\setresult{v026_pair_mapanything_us3d}{ref_real}{7.871}
\setresult{v026_pair_mapanything_us3d}{ref_repeat}{7.200}
\setresult{v026_pair_mapanything_us3d}{ref_gain}{-0.671}
\setresult{v026_pair_mapanything_us3d}{ref_ci_low}{-0.886}
\setresult{v026_pair_mapanything_us3d}{ref_ci_high}{-0.480}
\setresult{v026_transfer_aerial_dust3r_seattle}{sim3_building_m}{10.125}
\setresult{v026_transfer_aerial_dust3r_seattle}{reference_fit_sim3_building_m}{9.741}
\setresult{v026_transfer_aerial_dust3r_seattle}{sim3_all_m}{8.717}
\setresult{v026_transfer_aerial_dust3r_seattle}{sim3_nonbuilding_m}{7.022}
\setresult{v026_pair_aerial_dust3r_seattle}{group_real}{10.125}
\setresult{v026_pair_aerial_dust3r_seattle}{group_repeat}{11.023}
\setresult{v026_pair_aerial_dust3r_seattle}{group_gain}{+0.898}
\setresult{v026_pair_aerial_dust3r_seattle}{group_ci_low}{0.488}
\setresult{v026_pair_aerial_dust3r_seattle}{group_ci_high}{1.395}
\setresult{v026_pair_aerial_dust3r_seattle}{ref_real}{9.741}
\setresult{v026_pair_aerial_dust3r_seattle}{ref_repeat}{11.023}
\setresult{v026_pair_aerial_dust3r_seattle}{ref_gain}{+1.282}
\setresult{v026_pair_aerial_dust3r_seattle}{ref_ci_low}{0.828}
\setresult{v026_pair_aerial_dust3r_seattle}{ref_ci_high}{1.834}
\setresult{v026_transfer_aerial_dust3r_us3d}{sim3_building_m}{11.538}
\setresult{v026_transfer_aerial_dust3r_us3d}{reference_fit_sim3_building_m}{9.272}
\setresult{v026_transfer_aerial_dust3r_us3d}{sim3_all_m}{8.855}
\setresult{v026_transfer_aerial_dust3r_us3d}{sim3_nonbuilding_m}{8.052}
\setresult{v026_pair_aerial_dust3r_us3d}{group_real}{13.322}
\setresult{v026_pair_aerial_dust3r_us3d}{group_repeat}{6.943}
\setresult{v026_pair_aerial_dust3r_us3d}{group_gain}{-6.379}
\setresult{v026_pair_aerial_dust3r_us3d}{group_ci_low}{-7.456}
\setresult{v026_pair_aerial_dust3r_us3d}{group_ci_high}{-5.366}
\setresult{v026_pair_aerial_dust3r_us3d}{ref_real}{11.983}
\setresult{v026_pair_aerial_dust3r_us3d}{ref_repeat}{6.943}
\setresult{v026_pair_aerial_dust3r_us3d}{ref_gain}{-5.040}
\setresult{v026_pair_aerial_dust3r_us3d}{ref_ci_low}{-5.833}
\setresult{v026_pair_aerial_dust3r_us3d}{ref_ci_high}{-4.243}
\setresult{v026_transfer_aerial_mast3r_seattle}{sim3_building_m}{9.353}
\setresult{v026_transfer_aerial_mast3r_seattle}{reference_fit_sim3_building_m}{9.008}
\setresult{v026_transfer_aerial_mast3r_seattle}{sim3_all_m}{8.213}
\setresult{v026_transfer_aerial_mast3r_seattle}{sim3_nonbuilding_m}{6.834}
\setresult{v026_pair_aerial_mast3r_seattle}{group_real}{9.353}
\setresult{v026_pair_aerial_mast3r_seattle}{group_repeat}{10.533}
\setresult{v026_pair_aerial_mast3r_seattle}{group_gain}{+1.181}
\setresult{v026_pair_aerial_mast3r_seattle}{group_ci_low}{0.776}
\setresult{v026_pair_aerial_mast3r_seattle}{group_ci_high}{1.635}
\setresult{v026_pair_aerial_mast3r_seattle}{ref_real}{9.008}
\setresult{v026_pair_aerial_mast3r_seattle}{ref_repeat}{10.535}
\setresult{v026_pair_aerial_mast3r_seattle}{ref_gain}{+1.527}
\setresult{v026_pair_aerial_mast3r_seattle}{ref_ci_low}{1.078}
\setresult{v026_pair_aerial_mast3r_seattle}{ref_ci_high}{2.029}
\setresult{v026_transfer_aerial_mast3r_us3d}{sim3_building_m}{8.632}
\setresult{v026_transfer_aerial_mast3r_us3d}{reference_fit_sim3_building_m}{8.120}
\setresult{v026_transfer_aerial_mast3r_us3d}{sim3_all_m}{6.253}
\setresult{v026_transfer_aerial_mast3r_us3d}{sim3_nonbuilding_m}{5.512}
\setresult{v026_pair_aerial_mast3r_us3d}{group_real}{11.538}
\setresult{v026_pair_aerial_mast3r_us3d}{group_repeat}{7.283}
\setresult{v026_pair_aerial_mast3r_us3d}{group_gain}{-4.256}
\setresult{v026_pair_aerial_mast3r_us3d}{group_ci_low}{-4.902}
\setresult{v026_pair_aerial_mast3r_us3d}{group_ci_high}{-3.650}
\setresult{v026_pair_aerial_mast3r_us3d}{ref_real}{10.840}
\setresult{v026_pair_aerial_mast3r_us3d}{ref_repeat}{7.283}
\setresult{v026_pair_aerial_mast3r_us3d}{ref_gain}{-3.557}
\setresult{v026_pair_aerial_mast3r_us3d}{ref_ci_low}{-4.176}
\setresult{v026_pair_aerial_mast3r_us3d}{ref_ci_high}{-2.966}
\setresult{v026_rot_noaug_Seattle_N4}{se3_original}{3.757}
\setresult{v026_rot_noaug_Seattle_N4}{se3_rot_mean}{4.256}
\setresult{v026_rot_noaug_Seattle_N4}{q_rot_mean}{5.465}
\setresult{v026_rot_noaug_Seattle_N4}{q_equivariance}{4.236}
\setresult{v026_rot_noaug_Seattle_N4}{se3_penalty}{0.665}
\setresult{v026_rot_noaug_US3D_N4}{se3_original}{2.049}
\setresult{v026_rot_noaug_US3D_N4}{se3_rot_mean}{2.647}
\setresult{v026_rot_noaug_US3D_N4}{q_rot_mean}{8.066}
\setresult{v026_rot_noaug_US3D_N4}{q_equivariance}{9.893}
\setresult{v026_rot_noaug_US3D_N4}{se3_penalty}{0.797}
\setresult{v026_rot_noaug_US3D_all_actual_N}{se3_original}{2.165}
\setresult{v026_rot_noaug_US3D_all_actual_N}{se3_rot_mean}{2.741}
\setresult{v026_rot_noaug_US3D_all_actual_N}{q_rot_mean}{7.835}
\setresult{v026_rot_noaug_US3D_all_actual_N}{q_equivariance}{9.618}
\setresult{v026_rot_noaug_US3D_all_actual_N}{se3_penalty}{0.768}
\setresult{v026_rot_main_Seattle_N4}{se3_original}{3.938}
\setresult{v026_rot_main_Seattle_N4}{se3_rot_mean}{3.973}
\setresult{v026_rot_main_Seattle_N4}{q_rot_mean}{4.199}
\setresult{v026_rot_main_Seattle_N4}{q_equivariance}{1.796}
\setresult{v026_rot_main_Seattle_N4}{se3_penalty}{0.047}
\setresult{v026_rot_main_US3D_N4}{se3_original}{2.088}
\setresult{v026_rot_main_US3D_N4}{se3_rot_mean}{2.059}
\setresult{v026_rot_main_US3D_N4}{q_rot_mean}{2.483}
\setresult{v026_rot_main_US3D_N4}{q_equivariance}{1.988}
\setresult{v026_rot_main_US3D_N4}{se3_penalty}{-0.038}
\setresult{v026_rot_main_US3D_all_actual_N}{se3_original}{2.222}
\setresult{v026_rot_main_US3D_all_actual_N}{se3_rot_mean}{2.193}
\setresult{v026_rot_main_US3D_all_actual_N}{q_rot_mean}{2.472}
\setresult{v026_rot_main_US3D_all_actual_N}{q_equivariance}{2.051}
\setresult{v026_rot_main_US3D_all_actual_N}{se3_penalty}{-0.038}
\setresult{v026_seattle_derived}{gain14_pct}{25.77}
\setresult{v026_seattle_derived}{gain46_pct}{2.38}
\setresult{v026_seattle_derived}{sim3_gap_aerial_mast3r_pct}{57.83}
\setresult{v026_seattle_derived}{improved_locations_14}{79}
\setresult{v026_seattle_derived}{total_locations}{90}
\setresult{v026_seattle_derived}{rotation_gain_pct}{6.63}
\setresult{v026_us3d_derived}{gain14_pct}{34.19}
\setresult{v026_us3d_derived}{gain46_pct}{3.44}
\setresult{v026_us3d_derived}{sim3_gap_aerial_mast3r_pct}{78.85}
\setresult{v026_us3d_derived}{improved_locations_14}{257}
\setresult{v026_us3d_derived}{total_locations}{262}
\setresult{v026_us3d_derived}{rotation_gain_pct}{22.20}

%% file: results/result_values_v032.tex
\setresult{v032_axis_main_seattle_all}{point3d_m}{3.944}
\setresult{v032_axis_main_seattle_all}{vertical_m}{3.318}
\setresult{v032_axis_main_seattle_all}{horizontal_m}{1.614}
\setresult{v032_axis_main_seattle_all}{locations}{90}
\setresult{v032_axis_main_seattle_all}{groups}{180}
\setresult{v032_axis_main_seattle_all}{pixels}{21192720}
\setresult{v032_axis_main_seattle_low}{point3d_m}{3.173}
\setresult{v032_axis_main_seattle_low}{vertical_m}{2.579}
\setresult{v032_axis_main_seattle_low}{horizontal_m}{1.419}
\setresult{v032_axis_main_seattle_low}{locations}{90}
\setresult{v032_axis_main_seattle_low}{groups}{180}
\setresult{v032_axis_main_seattle_low}{pixels}{14340095}
\setresult{v032_support_seattle_low}{groups}{180}
\setresult{v032_support_seattle_low}{scenes}{90}
\setresult{v032_support_seattle_low}{pixels}{14340095}
\setresult{v032_axis_main_seattle_medium}{point3d_m}{6.236}
\setresult{v032_axis_main_seattle_medium}{vertical_m}{5.337}
\setresult{v032_axis_main_seattle_medium}{horizontal_m}{2.533}
\setresult{v032_axis_main_seattle_medium}{locations}{79}
\setresult{v032_axis_main_seattle_medium}{groups}{156}
\setresult{v032_axis_main_seattle_medium}{pixels}{4898636}
\setresult{v032_support_seattle_medium}{groups}{156}
\setresult{v032_support_seattle_medium}{scenes}{79}
\setresult{v032_support_seattle_medium}{pixels}{4898636}
\setresult{v032_axis_main_seattle_high}{point3d_m}{13.631}
\setresult{v032_axis_main_seattle_high}{vertical_m}{12.649}
\setresult{v032_axis_main_seattle_high}{horizontal_m}{3.818}
\setresult{v032_axis_main_seattle_high}{locations}{40}
\setresult{v032_axis_main_seattle_high}{groups}{80}
\setresult{v032_axis_main_seattle_high}{pixels}{1953989}
\setresult{v032_support_seattle_high}{groups}{80}
\setresult{v032_support_seattle_high}{scenes}{40}
\setresult{v032_support_seattle_high}{pixels}{1953989}
\setresult{v032_axis_omega_seattle_all}{point3d_m}{19.825}
\setresult{v032_axis_omega_seattle_all}{vertical_m}{10.246}
\setresult{v032_axis_omega_seattle_all}{horizontal_m}{14.008}
\setresult{v032_axis_omega_seattle_all}{locations}{90}
\setresult{v032_axis_omega_seattle_all}{groups}{180}
\setresult{v032_axis_omega_seattle_all}{pixels}{21192720}
\setresult{v032_axis_omega_seattle_low}{point3d_m}{17.892}
\setresult{v032_axis_omega_seattle_low}{vertical_m}{8.858}
\setresult{v032_axis_omega_seattle_low}{horizontal_m}{12.978}
\setresult{v032_axis_omega_seattle_low}{locations}{90}
\setresult{v032_axis_omega_seattle_low}{groups}{180}
\setresult{v032_axis_omega_seattle_low}{pixels}{14340095}
\setresult{v032_axis_omega_seattle_medium}{point3d_m}{23.981}
\setresult{v032_axis_omega_seattle_medium}{vertical_m}{13.049}
\setresult{v032_axis_omega_seattle_medium}{horizontal_m}{16.152}
\setresult{v032_axis_omega_seattle_medium}{locations}{79}
\setresult{v032_axis_omega_seattle_medium}{groups}{156}
\setresult{v032_axis_omega_seattle_medium}{pixels}{4898636}
\setresult{v032_axis_omega_seattle_high}{point3d_m}{37.728}
\setresult{v032_axis_omega_seattle_high}{vertical_m}{28.226}
\setresult{v032_axis_omega_seattle_high}{horizontal_m}{19.777}
\setresult{v032_axis_omega_seattle_high}{locations}{40}
\setresult{v032_axis_omega_seattle_high}{groups}{80}
\setresult{v032_axis_omega_seattle_high}{pixels}{1953989}
\setresult{v032_axis_vggt_seattle_all}{point3d_m}{39.537}
\setresult{v032_axis_vggt_seattle_all}{vertical_m}{9.710}
\setresult{v032_axis_vggt_seattle_all}{horizontal_m}{35.726}
\setresult{v032_axis_vggt_seattle_all}{locations}{90}
\setresult{v032_axis_vggt_seattle_all}{groups}{180}
\setresult{v032_axis_vggt_seattle_all}{pixels}{21192720}
\setresult{v032_axis_vggt_seattle_low}{point3d_m}{37.194}
\setresult{v032_axis_vggt_seattle_low}{vertical_m}{7.211}
\setresult{v032_axis_vggt_seattle_low}{horizontal_m}{34.764}
\setresult{v032_axis_vggt_seattle_low}{locations}{90}
\setresult{v032_axis_vggt_seattle_low}{groups}{180}
\setresult{v032_axis_vggt_seattle_low}{pixels}{14340095}
\setresult{v032_axis_vggt_seattle_medium}{point3d_m}{45.661}
\setresult{v032_axis_vggt_seattle_medium}{vertical_m}{12.812}
\setresult{v032_axis_vggt_seattle_medium}{horizontal_m}{41.726}
\setresult{v032_axis_vggt_seattle_medium}{locations}{79}
\setresult{v032_axis_vggt_seattle_medium}{groups}{156}
\setresult{v032_axis_vggt_seattle_medium}{pixels}{4898636}
\setresult{v032_axis_vggt_seattle_high}{point3d_m}{68.866}
\setresult{v032_axis_vggt_seattle_high}{vertical_m}{43.803}
\setresult{v032_axis_vggt_seattle_high}{horizontal_m}{46.795}
\setresult{v032_axis_vggt_seattle_high}{locations}{40}
\setresult{v032_axis_vggt_seattle_high}{groups}{80}
\setresult{v032_axis_vggt_seattle_high}{pixels}{1953989}
\setresult{v032_axis_pi3_seattle_all}{point3d_m}{47.000}
\setresult{v032_axis_pi3_seattle_all}{vertical_m}{10.512}
\setresult{v032_axis_pi3_seattle_all}{horizontal_m}{43.384}
\setresult{v032_axis_pi3_seattle_all}{locations}{90}
\setresult{v032_axis_pi3_seattle_all}{groups}{180}
\setresult{v032_axis_pi3_seattle_all}{pixels}{21192720}
\setresult{v032_axis_pi3_seattle_low}{point3d_m}{44.996}
\setresult{v032_axis_pi3_seattle_low}{vertical_m}{6.894}
\setresult{v032_axis_pi3_seattle_low}{horizontal_m}{43.437}
\setresult{v032_axis_pi3_seattle_low}{locations}{90}
\setresult{v032_axis_pi3_seattle_low}{groups}{180}
\setresult{v032_axis_pi3_seattle_low}{pixels}{14340095}
\setresult{v032_axis_pi3_seattle_medium}{point3d_m}{52.453}
\setresult{v032_axis_pi3_seattle_medium}{vertical_m}{15.133}
\setresult{v032_axis_pi3_seattle_medium}{horizontal_m}{47.609}
\setresult{v032_axis_pi3_seattle_medium}{locations}{79}
\setresult{v032_axis_pi3_seattle_medium}{groups}{156}
\setresult{v032_axis_pi3_seattle_medium}{pixels}{4898636}
\setresult{v032_axis_pi3_seattle_high}{point3d_m}{85.018}
\setresult{v032_axis_pi3_seattle_high}{vertical_m}{54.921}
\setresult{v032_axis_pi3_seattle_high}{horizontal_m}{57.296}
\setresult{v032_axis_pi3_seattle_high}{locations}{40}
\setresult{v032_axis_pi3_seattle_high}{groups}{80}
\setresult{v032_axis_pi3_seattle_high}{pixels}{1953989}
\setresult{v032_axis_da3_seattle_all}{point3d_m}{16.816}
\setresult{v032_axis_da3_seattle_all}{vertical_m}{8.867}
\setresult{v032_axis_da3_seattle_all}{horizontal_m}{12.080}
\setresult{v032_axis_da3_seattle_all}{locations}{90}
\setresult{v032_axis_da3_seattle_all}{groups}{180}
\setresult{v032_axis_da3_seattle_all}{pixels}{21192720}
\setresult{v032_axis_da3_seattle_low}{point3d_m}{14.489}
\setresult{v032_axis_da3_seattle_low}{vertical_m}{7.016}
\setresult{v032_axis_da3_seattle_low}{horizontal_m}{10.911}
\setresult{v032_axis_da3_seattle_low}{locations}{90}
\setresult{v032_axis_da3_seattle_low}{groups}{180}
\setresult{v032_axis_da3_seattle_low}{pixels}{14340095}
\setresult{v032_axis_da3_seattle_medium}{point3d_m}{24.810}
\setresult{v032_axis_da3_seattle_medium}{vertical_m}{13.658}
\setresult{v032_axis_da3_seattle_medium}{horizontal_m}{16.871}
\setresult{v032_axis_da3_seattle_medium}{locations}{79}
\setresult{v032_axis_da3_seattle_medium}{groups}{156}
\setresult{v032_axis_da3_seattle_medium}{pixels}{4898636}
\setresult{v032_axis_da3_seattle_high}{point3d_m}{44.770}
\setresult{v032_axis_da3_seattle_high}{vertical_m}{31.756}
\setresult{v032_axis_da3_seattle_high}{horizontal_m}{25.133}
\setresult{v032_axis_da3_seattle_high}{locations}{40}
\setresult{v032_axis_da3_seattle_high}{groups}{80}
\setresult{v032_axis_da3_seattle_high}{pixels}{1953989}
\setresult{v032_axis_mapanything_seattle_all}{point3d_m}{22.020}
\setresult{v032_axis_mapanything_seattle_all}{vertical_m}{9.806}
\setresult{v032_axis_mapanything_seattle_all}{horizontal_m}{16.923}
\setresult{v032_axis_mapanything_seattle_all}{locations}{90}
\setresult{v032_axis_mapanything_seattle_all}{groups}{180}
\setresult{v032_axis_mapanything_seattle_all}{pixels}{21192720}
\setresult{v032_axis_mapanything_seattle_low}{point3d_m}{19.506}
\setresult{v032_axis_mapanything_seattle_low}{vertical_m}{7.385}
\setresult{v032_axis_mapanything_seattle_low}{horizontal_m}{16.009}
\setresult{v032_axis_mapanything_seattle_low}{locations}{90}
\setresult{v032_axis_mapanything_seattle_low}{groups}{180}
\setresult{v032_axis_mapanything_seattle_low}{pixels}{14340095}
\setresult{v032_axis_mapanything_seattle_medium}{point3d_m}{25.539}
\setresult{v032_axis_mapanything_seattle_medium}{vertical_m}{11.809}
\setresult{v032_axis_mapanything_seattle_medium}{horizontal_m}{19.161}
\setresult{v032_axis_mapanything_seattle_medium}{locations}{79}
\setresult{v032_axis_mapanything_seattle_medium}{groups}{156}
\setresult{v032_axis_mapanything_seattle_medium}{pixels}{4898636}
\setresult{v032_axis_mapanything_seattle_high}{point3d_m}{64.752}
\setresult{v032_axis_mapanything_seattle_high}{vertical_m}{49.365}
\setresult{v032_axis_mapanything_seattle_high}{horizontal_m}{34.408}
\setresult{v032_axis_mapanything_seattle_high}{locations}{40}
\setresult{v032_axis_mapanything_seattle_high}{groups}{80}
\setresult{v032_axis_mapanything_seattle_high}{pixels}{1953989}
\setresult{v032_axis_aerial_dust3r_seattle_all}{point3d_m}{10.125}
\setresult{v032_axis_aerial_dust3r_seattle_all}{vertical_m}{8.298}
\setresult{v032_axis_aerial_dust3r_seattle_all}{horizontal_m}{4.454}
\setresult{v032_axis_aerial_dust3r_seattle_all}{locations}{90}
\setresult{v032_axis_aerial_dust3r_seattle_all}{groups}{180}
\setresult{v032_axis_aerial_dust3r_seattle_all}{pixels}{21192720}
\setresult{v032_axis_aerial_dust3r_seattle_low}{point3d_m}{6.957}
\setresult{v032_axis_aerial_dust3r_seattle_low}{vertical_m}{5.660}
\setresult{v032_axis_aerial_dust3r_seattle_low}{horizontal_m}{3.160}
\setresult{v032_axis_aerial_dust3r_seattle_low}{locations}{90}
\setresult{v032_axis_aerial_dust3r_seattle_low}{groups}{180}
\setresult{v032_axis_aerial_dust3r_seattle_low}{pixels}{14340095}
\setresult{v032_axis_aerial_dust3r_seattle_medium}{point3d_m}{14.785}
\setresult{v032_axis_aerial_dust3r_seattle_medium}{vertical_m}{12.472}
\setresult{v032_axis_aerial_dust3r_seattle_medium}{horizontal_m}{6.123}
\setresult{v032_axis_aerial_dust3r_seattle_medium}{locations}{79}
\setresult{v032_axis_aerial_dust3r_seattle_medium}{groups}{156}
\setresult{v032_axis_aerial_dust3r_seattle_medium}{pixels}{4898636}
\setresult{v032_axis_aerial_dust3r_seattle_high}{point3d_m}{48.452}
\setresult{v032_axis_aerial_dust3r_seattle_high}{vertical_m}{42.696}
\setresult{v032_axis_aerial_dust3r_seattle_high}{horizontal_m}{16.711}
\setresult{v032_axis_aerial_dust3r_seattle_high}{locations}{40}
\setresult{v032_axis_aerial_dust3r_seattle_high}{groups}{80}
\setresult{v032_axis_aerial_dust3r_seattle_high}{pixels}{1953989}
\setresult{v032_axis_aerial_mast3r_seattle_all}{point3d_m}{9.353}
\setresult{v032_axis_aerial_mast3r_seattle_all}{vertical_m}{7.696}
\setresult{v032_axis_aerial_mast3r_seattle_all}{horizontal_m}{4.056}
\setresult{v032_axis_aerial_mast3r_seattle_all}{locations}{90}
\setresult{v032_axis_aerial_mast3r_seattle_all}{groups}{180}
\setresult{v032_axis_aerial_mast3r_seattle_all}{pixels}{21192720}
\setresult{v032_axis_aerial_mast3r_seattle_low}{point3d_m}{6.440}
\setresult{v032_axis_aerial_mast3r_seattle_low}{vertical_m}{5.182}
\setresult{v032_axis_aerial_mast3r_seattle_low}{horizontal_m}{2.961}
\setresult{v032_axis_aerial_mast3r_seattle_low}{locations}{90}
\setresult{v032_axis_aerial_mast3r_seattle_low}{groups}{180}
\setresult{v032_axis_aerial_mast3r_seattle_low}{pixels}{14340095}
\setresult{v032_axis_aerial_mast3r_seattle_medium}{point3d_m}{14.181}
\setresult{v032_axis_aerial_mast3r_seattle_medium}{vertical_m}{12.132}
\setresult{v032_axis_aerial_mast3r_seattle_medium}{horizontal_m}{5.700}
\setresult{v032_axis_aerial_mast3r_seattle_medium}{locations}{79}
\setresult{v032_axis_aerial_mast3r_seattle_medium}{groups}{156}
\setresult{v032_axis_aerial_mast3r_seattle_medium}{pixels}{4898636}
\setresult{v032_axis_aerial_mast3r_seattle_high}{point3d_m}{45.517}
\setresult{v032_axis_aerial_mast3r_seattle_high}{vertical_m}{40.500}
\setresult{v032_axis_aerial_mast3r_seattle_high}{horizontal_m}{15.473}
\setresult{v032_axis_aerial_mast3r_seattle_high}{locations}{40}
\setresult{v032_axis_aerial_mast3r_seattle_high}{groups}{80}
\setresult{v032_axis_aerial_mast3r_seattle_high}{pixels}{1953989}
\setresult{v032_axis_main_us3d_all}{point3d_m}{1.826}
\setresult{v032_axis_main_us3d_all}{vertical_m}{1.550}
\setresult{v032_axis_main_us3d_all}{horizontal_m}{0.799}
\setresult{v032_axis_main_us3d_all}{locations}{262}
\setresult{v032_axis_main_us3d_all}{groups}{524}
\setresult{v032_axis_main_us3d_all}{pixels}{26792113}
\setresult{v032_axis_main_us3d_low}{point3d_m}{1.943}
\setresult{v032_axis_main_us3d_low}{vertical_m}{1.631}
\setresult{v032_axis_main_us3d_low}{horizontal_m}{0.894}
\setresult{v032_axis_main_us3d_low}{locations}{262}
\setresult{v032_axis_main_us3d_low}{groups}{524}
\setresult{v032_axis_main_us3d_low}{pixels}{22816507}
\setresult{v032_support_ATL_low}{groups}{344}
\setresult{v032_support_ATL_low}{scenes}{172}
\setresult{v032_support_ATL_low}{pixels}{15691747}
\setresult{v032_support_JAX_low}{groups}{116}
\setresult{v032_support_JAX_low}{scenes}{58}
\setresult{v032_support_JAX_low}{pixels}{4472796}
\setresult{v032_support_OMA_low}{groups}{64}
\setresult{v032_support_OMA_low}{scenes}{32}
\setresult{v032_support_OMA_low}{pixels}{2651964}
\setresult{v032_axis_main_us3d_medium}{point3d_m}{4.470}
\setresult{v032_axis_main_us3d_medium}{vertical_m}{3.804}
\setresult{v032_axis_main_us3d_medium}{horizontal_m}{2.006}
\setresult{v032_axis_main_us3d_medium}{locations}{179}
\setresult{v032_axis_main_us3d_medium}{groups}{354}
\setresult{v032_axis_main_us3d_medium}{pixels}{3250830}
\setresult{v032_support_ATL_medium}{groups}{261}
\setresult{v032_support_ATL_medium}{scenes}{131}
\setresult{v032_support_ATL_medium}{pixels}{2503910}
\setresult{v032_support_JAX_medium}{groups}{63}
\setresult{v032_support_JAX_medium}{scenes}{32}
\setresult{v032_support_JAX_medium}{pixels}{359107}
\setresult{v032_support_OMA_medium}{groups}{30}
\setresult{v032_support_OMA_medium}{scenes}{16}
\setresult{v032_support_OMA_medium}{pixels}{387813}
\setresult{v032_axis_main_us3d_high}{point3d_m}{11.674}
\setresult{v032_axis_main_us3d_high}{vertical_m}{8.986}
\setresult{v032_axis_main_us3d_high}{horizontal_m}{6.589}
\setresult{v032_axis_main_us3d_high}{locations}{23}
\setresult{v032_axis_main_us3d_high}{groups}{45}
\setresult{v032_axis_main_us3d_high}{pixels}{724776}
\setresult{v032_support_ATL_high}{groups}{35}
\setresult{v032_support_ATL_high}{scenes}{18}
\setresult{v032_support_ATL_high}{pixels}{636115}
\setresult{v032_support_JAX_high}{groups}{8}
\setresult{v032_support_JAX_high}{scenes}{4}
\setresult{v032_support_JAX_high}{pixels}{81674}
\setresult{v032_support_OMA_high}{groups}{2}
\setresult{v032_support_OMA_high}{scenes}{1}
\setresult{v032_support_OMA_high}{pixels}{6987}
\setresult{v032_axis_omega_us3d_all}{point3d_m}{22.519}
\setresult{v032_axis_omega_us3d_all}{vertical_m}{17.743}
\setresult{v032_axis_omega_us3d_all}{horizontal_m}{10.734}
\setresult{v032_axis_omega_us3d_all}{locations}{262}
\setresult{v032_axis_omega_us3d_all}{groups}{524}
\setresult{v032_axis_omega_us3d_all}{pixels}{26792113}
\setresult{v032_axis_omega_us3d_low}{point3d_m}{25.709}
\setresult{v032_axis_omega_us3d_low}{vertical_m}{20.283}
\setresult{v032_axis_omega_us3d_low}{horizontal_m}{12.570}
\setresult{v032_axis_omega_us3d_low}{locations}{262}
\setresult{v032_axis_omega_us3d_low}{groups}{524}
\setresult{v032_axis_omega_us3d_low}{pixels}{22816507}
\setresult{v032_axis_omega_us3d_medium}{point3d_m}{44.046}
\setresult{v032_axis_omega_us3d_medium}{vertical_m}{37.047}
\setresult{v032_axis_omega_us3d_medium}{horizontal_m}{18.710}
\setresult{v032_axis_omega_us3d_medium}{locations}{179}
\setresult{v032_axis_omega_us3d_medium}{groups}{354}
\setresult{v032_axis_omega_us3d_medium}{pixels}{3250830}
\setresult{v032_axis_omega_us3d_high}{point3d_m}{95.758}
\setresult{v032_axis_omega_us3d_high}{vertical_m}{83.043}
\setresult{v032_axis_omega_us3d_high}{horizontal_m}{38.863}
\setresult{v032_axis_omega_us3d_high}{locations}{23}
\setresult{v032_axis_omega_us3d_high}{groups}{45}
\setresult{v032_axis_omega_us3d_high}{pixels}{724776}
\setresult{v032_axis_vggt_us3d_all}{point3d_m}{20.398}
\setresult{v032_axis_vggt_us3d_all}{vertical_m}{7.277}
\setresult{v032_axis_vggt_us3d_all}{horizontal_m}{16.889}
\setresult{v032_axis_vggt_us3d_all}{locations}{262}
\setresult{v032_axis_vggt_us3d_all}{groups}{524}
\setresult{v032_axis_vggt_us3d_all}{pixels}{26792113}
\setresult{v032_axis_vggt_us3d_low}{point3d_m}{14.881}
\setresult{v032_axis_vggt_us3d_low}{vertical_m}{8.090}
\setresult{v032_axis_vggt_us3d_low}{horizontal_m}{10.482}
\setresult{v032_axis_vggt_us3d_low}{locations}{262}
\setresult{v032_axis_vggt_us3d_low}{groups}{524}
\setresult{v032_axis_vggt_us3d_low}{pixels}{22816507}
\setresult{v032_axis_vggt_us3d_medium}{point3d_m}{25.134}
\setresult{v032_axis_vggt_us3d_medium}{vertical_m}{14.792}
\setresult{v032_axis_vggt_us3d_medium}{horizontal_m}{17.806}
\setresult{v032_axis_vggt_us3d_medium}{locations}{179}
\setresult{v032_axis_vggt_us3d_medium}{groups}{354}
\setresult{v032_axis_vggt_us3d_medium}{pixels}{3250830}
\setresult{v032_axis_vggt_us3d_high}{point3d_m}{62.599}
\setresult{v032_axis_vggt_us3d_high}{vertical_m}{37.738}
\setresult{v032_axis_vggt_us3d_high}{horizontal_m}{42.345}
\setresult{v032_axis_vggt_us3d_high}{locations}{23}
\setresult{v032_axis_vggt_us3d_high}{groups}{45}
\setresult{v032_axis_vggt_us3d_high}{pixels}{724776}
\setresult{v032_axis_pi3_us3d_all}{point3d_m}{18.080}
\setresult{v032_axis_pi3_us3d_all}{vertical_m}{5.389}
\setresult{v032_axis_pi3_us3d_all}{horizontal_m}{15.738}
\setresult{v032_axis_pi3_us3d_all}{locations}{262}
\setresult{v032_axis_pi3_us3d_all}{groups}{524}
\setresult{v032_axis_pi3_us3d_all}{pixels}{26792113}
\setresult{v032_axis_pi3_us3d_low}{point3d_m}{13.491}
\setresult{v032_axis_pi3_us3d_low}{vertical_m}{6.284}
\setresult{v032_axis_pi3_us3d_low}{horizontal_m}{10.230}
\setresult{v032_axis_pi3_us3d_low}{locations}{262}
\setresult{v032_axis_pi3_us3d_low}{groups}{524}
\setresult{v032_axis_pi3_us3d_low}{pixels}{22816507}
\setresult{v032_axis_pi3_us3d_medium}{point3d_m}{23.976}
\setresult{v032_axis_pi3_us3d_medium}{vertical_m}{14.248}
\setresult{v032_axis_pi3_us3d_medium}{horizontal_m}{16.960}
\setresult{v032_axis_pi3_us3d_medium}{locations}{179}
\setresult{v032_axis_pi3_us3d_medium}{groups}{354}
\setresult{v032_axis_pi3_us3d_medium}{pixels}{3250830}
\setresult{v032_axis_pi3_us3d_high}{point3d_m}{62.020}
\setresult{v032_axis_pi3_us3d_high}{vertical_m}{34.737}
\setresult{v032_axis_pi3_us3d_high}{horizontal_m}{45.519}
\setresult{v032_axis_pi3_us3d_high}{locations}{23}
\setresult{v032_axis_pi3_us3d_high}{groups}{45}
\setresult{v032_axis_pi3_us3d_high}{pixels}{724776}
\setresult{v032_axis_da3_us3d_all}{point3d_m}{20.089}
\setresult{v032_axis_da3_us3d_all}{vertical_m}{14.583}
\setresult{v032_axis_da3_us3d_all}{horizontal_m}{11.715}
\setresult{v032_axis_da3_us3d_all}{locations}{262}
\setresult{v032_axis_da3_us3d_all}{groups}{524}
\setresult{v032_axis_da3_us3d_all}{pixels}{26792113}
\setresult{v032_axis_da3_us3d_low}{point3d_m}{21.320}
\setresult{v032_axis_da3_us3d_low}{vertical_m}{16.229}
\setresult{v032_axis_da3_us3d_low}{horizontal_m}{11.914}
\setresult{v032_axis_da3_us3d_low}{locations}{262}
\setresult{v032_axis_da3_us3d_low}{groups}{524}
\setresult{v032_axis_da3_us3d_low}{pixels}{22816507}
\setresult{v032_axis_da3_us3d_medium}{point3d_m}{31.959}
\setresult{v032_axis_da3_us3d_medium}{vertical_m}{22.953}
\setresult{v032_axis_da3_us3d_medium}{horizontal_m}{19.439}
\setresult{v032_axis_da3_us3d_medium}{locations}{179}
\setresult{v032_axis_da3_us3d_medium}{groups}{354}
\setresult{v032_axis_da3_us3d_medium}{pixels}{3250830}
\setresult{v032_axis_da3_us3d_high}{point3d_m}{65.762}
\setresult{v032_axis_da3_us3d_high}{vertical_m}{41.087}
\setresult{v032_axis_da3_us3d_high}{horizontal_m}{45.446}
\setresult{v032_axis_da3_us3d_high}{locations}{23}
\setresult{v032_axis_da3_us3d_high}{groups}{45}
\setresult{v032_axis_da3_us3d_high}{pixels}{724776}
\setresult{v032_axis_mapanything_us3d_all}{point3d_m}{12.387}
\setresult{v032_axis_mapanything_us3d_all}{vertical_m}{4.948}
\setresult{v032_axis_mapanything_us3d_all}{horizontal_m}{10.066}
\setresult{v032_axis_mapanything_us3d_all}{locations}{262}
\setresult{v032_axis_mapanything_us3d_all}{groups}{524}
\setresult{v032_axis_mapanything_us3d_all}{pixels}{26792113}
\setresult{v032_axis_mapanything_us3d_low}{point3d_m}{9.115}
\setresult{v032_axis_mapanything_us3d_low}{vertical_m}{5.128}
\setresult{v032_axis_mapanything_us3d_low}{horizontal_m}{6.321}
\setresult{v032_axis_mapanything_us3d_low}{locations}{262}
\setresult{v032_axis_mapanything_us3d_low}{groups}{524}
\setresult{v032_axis_mapanything_us3d_low}{pixels}{22816507}
\setresult{v032_axis_mapanything_us3d_medium}{point3d_m}{19.451}
\setresult{v032_axis_mapanything_us3d_medium}{vertical_m}{12.343}
\setresult{v032_axis_mapanything_us3d_medium}{horizontal_m}{13.130}
\setresult{v032_axis_mapanything_us3d_medium}{locations}{179}
\setresult{v032_axis_mapanything_us3d_medium}{groups}{354}
\setresult{v032_axis_mapanything_us3d_medium}{pixels}{3250830}
\setresult{v032_axis_mapanything_us3d_high}{point3d_m}{56.426}
\setresult{v032_axis_mapanything_us3d_high}{vertical_m}{34.866}
\setresult{v032_axis_mapanything_us3d_high}{horizontal_m}{39.062}
\setresult{v032_axis_mapanything_us3d_high}{locations}{23}
\setresult{v032_axis_mapanything_us3d_high}{groups}{45}
\setresult{v032_axis_mapanything_us3d_high}{pixels}{724776}
\setresult{v032_axis_aerial_dust3r_us3d_all}{point3d_m}{11.538}
\setresult{v032_axis_aerial_dust3r_us3d_all}{vertical_m}{8.003}
\setresult{v032_axis_aerial_dust3r_us3d_all}{horizontal_m}{7.105}
\setresult{v032_axis_aerial_dust3r_us3d_all}{locations}{262}
\setresult{v032_axis_aerial_dust3r_us3d_all}{groups}{524}
\setresult{v032_axis_aerial_dust3r_us3d_all}{pixels}{26792113}
\setresult{v032_axis_aerial_dust3r_us3d_low}{point3d_m}{11.964}
\setresult{v032_axis_aerial_dust3r_us3d_low}{vertical_m}{9.117}
\setresult{v032_axis_aerial_dust3r_us3d_low}{horizontal_m}{6.569}
\setresult{v032_axis_aerial_dust3r_us3d_low}{locations}{262}
\setresult{v032_axis_aerial_dust3r_us3d_low}{groups}{524}
\setresult{v032_axis_aerial_dust3r_us3d_low}{pixels}{22816507}
\setresult{v032_axis_aerial_dust3r_us3d_medium}{point3d_m}{21.621}
\setresult{v032_axis_aerial_dust3r_us3d_medium}{vertical_m}{15.348}
\setresult{v032_axis_aerial_dust3r_us3d_medium}{horizontal_m}{13.378}
\setresult{v032_axis_aerial_dust3r_us3d_medium}{locations}{179}
\setresult{v032_axis_aerial_dust3r_us3d_medium}{groups}{354}
\setresult{v032_axis_aerial_dust3r_us3d_medium}{pixels}{3250830}
\setresult{v032_axis_aerial_dust3r_us3d_high}{point3d_m}{58.778}
\setresult{v032_axis_aerial_dust3r_us3d_high}{vertical_m}{38.854}
\setresult{v032_axis_aerial_dust3r_us3d_high}{horizontal_m}{38.551}
\setresult{v032_axis_aerial_dust3r_us3d_high}{locations}{23}
\setresult{v032_axis_aerial_dust3r_us3d_high}{groups}{45}
\setresult{v032_axis_aerial_dust3r_us3d_high}{pixels}{724776}
\setresult{v032_axis_aerial_mast3r_us3d_all}{point3d_m}{8.632}
\setresult{v032_axis_aerial_mast3r_us3d_all}{vertical_m}{6.502}
\setresult{v032_axis_aerial_mast3r_us3d_all}{horizontal_m}{4.622}
\setresult{v032_axis_aerial_mast3r_us3d_all}{locations}{262}
\setresult{v032_axis_aerial_mast3r_us3d_all}{groups}{524}
\setresult{v032_axis_aerial_mast3r_us3d_all}{pixels}{26792113}
\setresult{v032_axis_aerial_mast3r_us3d_low}{point3d_m}{10.170}
\setresult{v032_axis_aerial_mast3r_us3d_low}{vertical_m}{8.178}
\setresult{v032_axis_aerial_mast3r_us3d_low}{horizontal_m}{4.792}
\setresult{v032_axis_aerial_mast3r_us3d_low}{locations}{262}
\setresult{v032_axis_aerial_mast3r_us3d_low}{groups}{524}
\setresult{v032_axis_aerial_mast3r_us3d_low}{pixels}{22816507}
\setresult{v032_axis_aerial_mast3r_us3d_medium}{point3d_m}{19.697}
\setresult{v032_axis_aerial_mast3r_us3d_medium}{vertical_m}{14.361}
\setresult{v032_axis_aerial_mast3r_us3d_medium}{horizontal_m}{11.594}
\setresult{v032_axis_aerial_mast3r_us3d_medium}{locations}{179}
\setresult{v032_axis_aerial_mast3r_us3d_medium}{groups}{354}
\setresult{v032_axis_aerial_mast3r_us3d_medium}{pixels}{3250830}
\setresult{v032_axis_aerial_mast3r_us3d_high}{point3d_m}{61.633}
\setresult{v032_axis_aerial_mast3r_us3d_high}{vertical_m}{45.479}
\setresult{v032_axis_aerial_mast3r_us3d_high}{horizontal_m}{35.782}
\setresult{v032_axis_aerial_mast3r_us3d_high}{locations}{23}
\setresult{v032_axis_aerial_mast3r_us3d_high}{groups}{45}
\setresult{v032_axis_aerial_mast3r_us3d_high}{pixels}{724776}
\setresult{v032_joint_seattle_independent_se3}{reference_building_m}{5.701}
\setresult{v032_joint_seattle_independent_se3}{group_building_m}{5.742}
\setresult{v032_joint_seattle_independent_se3}{group_all_m}{4.874}
\setresult{v032_joint_seattle_independent_se3}{reference_fit_building_m}{5.306}
\setresult{v032_joint_seattle_independent_se3}{accuracy_m}{2.492}
\setresult{v032_joint_seattle_independent_se3}{completeness_m}{1.790}
\setresult{v032_joint_seattle_independent_se3}{precision_0.5m}{0.194}
\setresult{v032_joint_seattle_independent_se3}{coverage_0.5m}{0.385}
\setresult{v032_joint_seattle_independent_se3}{fscore_0.5m}{0.256}
\setresult{v032_joint_seattle_independent_se3}{precision_1m}{0.375}
\setresult{v032_joint_seattle_independent_se3}{coverage_1m}{0.586}
\setresult{v032_joint_seattle_independent_se3}{fscore_1m}{0.455}
\setresult{v032_joint_seattle_independent_se3}{precision_2m}{0.609}
\setresult{v032_joint_seattle_independent_se3}{coverage_2m}{0.761}
\setresult{v032_joint_seattle_independent_se3}{fscore_2m}{0.674}
\setresult{v032_joint_seattle_joint_se3}{reference_building_m}{3.938}
\setresult{v032_joint_seattle_joint_se3}{group_building_m}{3.979}
\setresult{v032_joint_seattle_joint_se3}{group_all_m}{3.597}
\setresult{v032_joint_seattle_joint_se3}{reference_fit_building_m}{3.740}
\setresult{v032_joint_seattle_joint_se3}{accuracy_m}{1.806}
\setresult{v032_joint_seattle_joint_se3}{completeness_m}{1.762}
\setresult{v032_joint_seattle_joint_se3}{precision_0.5m}{0.244}
\setresult{v032_joint_seattle_joint_se3}{coverage_0.5m}{0.355}
\setresult{v032_joint_seattle_joint_se3}{fscore_0.5m}{0.288}
\setresult{v032_joint_seattle_joint_se3}{precision_1m}{0.464}
\setresult{v032_joint_seattle_joint_se3}{coverage_1m}{0.562}
\setresult{v032_joint_seattle_joint_se3}{fscore_1m}{0.508}
\setresult{v032_joint_seattle_joint_se3}{precision_2m}{0.712}
\setresult{v032_joint_seattle_joint_se3}{coverage_2m}{0.754}
\setresult{v032_joint_seattle_joint_se3}{fscore_2m}{0.732}
\setresult{v032_pair_seattle_se3_reference_building_m}{gain}{1.762}
\setresult{v032_pair_seattle_se3_reference_building_m}{ci_low}{1.390}
\setresult{v032_pair_seattle_se3_reference_building_m}{ci_high}{2.176}
\setresult{v032_pair_seattle_se3_reference_building_m}{improved_n}{89}
\setresult{v032_pair_seattle_se3_reference_building_m}{locations}{90}
\setresult{v032_pair_seattle_se3_reference_building_m}{improved_pct}{98.9}
\setresult{v032_pair_seattle_se3_reference_building_m}{reduction_pct}{30.9}
\setresult{v032_pair_seattle_se3_group_building_m}{gain}{1.762}
\setresult{v032_pair_seattle_se3_group_building_m}{ci_low}{1.394}
\setresult{v032_pair_seattle_se3_group_building_m}{ci_high}{2.177}
\setresult{v032_pair_seattle_se3_group_building_m}{improved_n}{89}
\setresult{v032_pair_seattle_se3_group_building_m}{locations}{90}
\setresult{v032_pair_seattle_se3_group_building_m}{improved_pct}{98.9}
\setresult{v032_pair_seattle_se3_group_building_m}{reduction_pct}{30.7}
\setresult{v032_pair_seattle_se3_group_all_m}{gain}{1.278}
\setresult{v032_pair_seattle_se3_group_all_m}{ci_low}{0.978}
\setresult{v032_pair_seattle_se3_group_all_m}{ci_high}{1.609}
\setresult{v032_pair_seattle_se3_group_all_m}{improved_n}{90}
\setresult{v032_pair_seattle_se3_group_all_m}{locations}{90}
\setresult{v032_pair_seattle_se3_group_all_m}{improved_pct}{100.0}
\setresult{v032_pair_seattle_se3_group_all_m}{reduction_pct}{26.2}
\setresult{v032_pair_seattle_se3_reference_fit_building_m}{gain}{1.566}
\setresult{v032_pair_seattle_se3_reference_fit_building_m}{ci_low}{1.220}
\setresult{v032_pair_seattle_se3_reference_fit_building_m}{ci_high}{1.945}
\setresult{v032_pair_seattle_se3_reference_fit_building_m}{improved_n}{89}
\setresult{v032_pair_seattle_se3_reference_fit_building_m}{locations}{90}
\setresult{v032_pair_seattle_se3_reference_fit_building_m}{improved_pct}{98.9}
\setresult{v032_pair_seattle_se3_reference_fit_building_m}{reduction_pct}{29.5}
\setresult{v032_pair_seattle_se3_accuracy_m}{gain}{0.687}
\setresult{v032_pair_seattle_se3_accuracy_m}{ci_low}{0.548}
\setresult{v032_pair_seattle_se3_accuracy_m}{ci_high}{0.840}
\setresult{v032_pair_seattle_se3_accuracy_m}{improved_n}{88}
\setresult{v032_pair_seattle_se3_accuracy_m}{locations}{90}
\setresult{v032_pair_seattle_se3_accuracy_m}{improved_pct}{97.8}
\setresult{v032_pair_seattle_se3_completeness_m}{gain}{0.027}
\setresult{v032_pair_seattle_se3_completeness_m}{ci_low}{-0.074}
\setresult{v032_pair_seattle_se3_completeness_m}{ci_high}{0.130}
\setresult{v032_pair_seattle_se3_completeness_m}{improved_n}{34}
\setresult{v032_pair_seattle_se3_completeness_m}{locations}{90}
\setresult{v032_pair_seattle_se3_completeness_m}{improved_pct}{37.8}
\setresult{v032_pair_seattle_se3_precision_0.5m}{gain}{0.050}
\setresult{v032_pair_seattle_se3_precision_0.5m}{ci_low}{0.039}
\setresult{v032_pair_seattle_se3_precision_0.5m}{ci_high}{0.062}
\setresult{v032_pair_seattle_se3_precision_0.5m}{improved_n}{78}
\setresult{v032_pair_seattle_se3_precision_0.5m}{locations}{90}
\setresult{v032_pair_seattle_se3_precision_0.5m}{improved_pct}{86.7}
\setresult{v032_pair_seattle_se3_coverage_0.5m}{gain}{-0.030}
\setresult{v032_pair_seattle_se3_coverage_0.5m}{ci_low}{-0.047}
\setresult{v032_pair_seattle_se3_coverage_0.5m}{ci_high}{-0.013}
\setresult{v032_pair_seattle_se3_coverage_0.5m}{improved_n}{30}
\setresult{v032_pair_seattle_se3_coverage_0.5m}{locations}{90}
\setresult{v032_pair_seattle_se3_coverage_0.5m}{improved_pct}{33.3}
\setresult{v032_pair_seattle_se3_fscore_0.5m}{gain}{0.032}
\setresult{v032_pair_seattle_se3_fscore_0.5m}{ci_low}{0.019}
\setresult{v032_pair_seattle_se3_fscore_0.5m}{ci_high}{0.044}
\setresult{v032_pair_seattle_se3_fscore_0.5m}{improved_n}{64}
\setresult{v032_pair_seattle_se3_fscore_0.5m}{locations}{90}
\setresult{v032_pair_seattle_se3_fscore_0.5m}{improved_pct}{71.1}
\setresult{v032_pair_seattle_se3_precision_1m}{gain}{0.090}
\setresult{v032_pair_seattle_se3_precision_1m}{ci_low}{0.074}
\setresult{v032_pair_seattle_se3_precision_1m}{ci_high}{0.106}
\setresult{v032_pair_seattle_se3_precision_1m}{improved_n}{82}
\setresult{v032_pair_seattle_se3_precision_1m}{locations}{90}
\setresult{v032_pair_seattle_se3_precision_1m}{improved_pct}{91.1}
\setresult{v032_pair_seattle_se3_coverage_1m}{gain}{-0.025}
\setresult{v032_pair_seattle_se3_coverage_1m}{ci_low}{-0.043}
\setresult{v032_pair_seattle_se3_coverage_1m}{ci_high}{-0.005}
\setresult{v032_pair_seattle_se3_coverage_1m}{improved_n}{29}
\setresult{v032_pair_seattle_se3_coverage_1m}{locations}{90}
\setresult{v032_pair_seattle_se3_coverage_1m}{improved_pct}{32.2}
\setresult{v032_pair_seattle_se3_fscore_1m}{gain}{0.053}
\setresult{v032_pair_seattle_se3_fscore_1m}{ci_low}{0.037}
\setresult{v032_pair_seattle_se3_fscore_1m}{ci_high}{0.069}
\setresult{v032_pair_seattle_se3_fscore_1m}{improved_n}{68}
\setresult{v032_pair_seattle_se3_fscore_1m}{locations}{90}
\setresult{v032_pair_seattle_se3_fscore_1m}{improved_pct}{75.6}
\setresult{v032_pair_seattle_se3_precision_2m}{gain}{0.103}
\setresult{v032_pair_seattle_se3_precision_2m}{ci_low}{0.087}
\setresult{v032_pair_seattle_se3_precision_2m}{ci_high}{0.120}
\setresult{v032_pair_seattle_se3_precision_2m}{improved_n}{85}
\setresult{v032_pair_seattle_se3_precision_2m}{locations}{90}
\setresult{v032_pair_seattle_se3_precision_2m}{improved_pct}{94.4}
\setresult{v032_pair_seattle_se3_coverage_2m}{gain}{-0.007}
\setresult{v032_pair_seattle_se3_coverage_2m}{ci_low}{-0.023}
\setresult{v032_pair_seattle_se3_coverage_2m}{ci_high}{0.009}
\setresult{v032_pair_seattle_se3_coverage_2m}{improved_n}{33}
\setresult{v032_pair_seattle_se3_coverage_2m}{locations}{90}
\setresult{v032_pair_seattle_se3_coverage_2m}{improved_pct}{36.7}
\setresult{v032_pair_seattle_se3_fscore_2m}{gain}{0.058}
\setresult{v032_pair_seattle_se3_fscore_2m}{ci_low}{0.042}
\setresult{v032_pair_seattle_se3_fscore_2m}{ci_high}{0.075}
\setresult{v032_pair_seattle_se3_fscore_2m}{improved_n}{74}
\setresult{v032_pair_seattle_se3_fscore_2m}{locations}{90}
\setresult{v032_pair_seattle_se3_fscore_2m}{improved_pct}{82.2}
\setresult{v032_joint_seattle_independent_sim3}{reference_building_m}{5.731}
\setresult{v032_joint_seattle_independent_sim3}{group_building_m}{5.760}
\setresult{v032_joint_seattle_independent_sim3}{group_all_m}{4.876}
\setresult{v032_joint_seattle_independent_sim3}{reference_fit_building_m}{5.329}
\setresult{v032_joint_seattle_independent_sim3}{accuracy_m}{2.484}
\setresult{v032_joint_seattle_independent_sim3}{completeness_m}{1.731}
\setresult{v032_joint_seattle_independent_sim3}{precision_0.5m}{0.194}
\setresult{v032_joint_seattle_independent_sim3}{coverage_0.5m}{0.385}
\setresult{v032_joint_seattle_independent_sim3}{fscore_0.5m}{0.257}
\setresult{v032_joint_seattle_independent_sim3}{precision_1m}{0.375}
\setresult{v032_joint_seattle_independent_sim3}{coverage_1m}{0.587}
\setresult{v032_joint_seattle_independent_sim3}{fscore_1m}{0.455}
\setresult{v032_joint_seattle_independent_sim3}{precision_2m}{0.609}
\setresult{v032_joint_seattle_independent_sim3}{coverage_2m}{0.763}
\setresult{v032_joint_seattle_independent_sim3}{fscore_2m}{0.674}
\setresult{v032_joint_seattle_joint_sim3}{reference_building_m}{3.944}
\setresult{v032_joint_seattle_joint_sim3}{group_building_m}{3.984}
\setresult{v032_joint_seattle_joint_sim3}{group_all_m}{3.584}
\setresult{v032_joint_seattle_joint_sim3}{reference_fit_building_m}{3.753}
\setresult{v032_joint_seattle_joint_sim3}{accuracy_m}{1.790}
\setresult{v032_joint_seattle_joint_sim3}{completeness_m}{1.698}
\setresult{v032_joint_seattle_joint_sim3}{precision_0.5m}{0.243}
\setresult{v032_joint_seattle_joint_sim3}{coverage_0.5m}{0.355}
\setresult{v032_joint_seattle_joint_sim3}{fscore_0.5m}{0.288}
\setresult{v032_joint_seattle_joint_sim3}{precision_1m}{0.464}
\setresult{v032_joint_seattle_joint_sim3}{coverage_1m}{0.562}
\setresult{v032_joint_seattle_joint_sim3}{fscore_1m}{0.507}
\setresult{v032_joint_seattle_joint_sim3}{precision_2m}{0.711}
\setresult{v032_joint_seattle_joint_sim3}{coverage_2m}{0.756}
\setresult{v032_joint_seattle_joint_sim3}{fscore_2m}{0.733}
\setresult{v032_pair_seattle_sim3_reference_building_m}{gain}{1.787}
\setresult{v032_pair_seattle_sim3_reference_building_m}{ci_low}{1.405}
\setresult{v032_pair_seattle_sim3_reference_building_m}{ci_high}{2.211}
\setresult{v032_pair_seattle_sim3_reference_building_m}{improved_n}{89}
\setresult{v032_pair_seattle_sim3_reference_building_m}{locations}{90}
\setresult{v032_pair_seattle_sim3_reference_building_m}{improved_pct}{98.9}
\setresult{v032_pair_seattle_sim3_reference_building_m}{reduction_pct}{31.2}
\setresult{v032_pair_seattle_sim3_group_building_m}{gain}{1.777}
\setresult{v032_pair_seattle_sim3_group_building_m}{ci_low}{1.401}
\setresult{v032_pair_seattle_sim3_group_building_m}{ci_high}{2.197}
\setresult{v032_pair_seattle_sim3_group_building_m}{improved_n}{89}
\setresult{v032_pair_seattle_sim3_group_building_m}{locations}{90}
\setresult{v032_pair_seattle_sim3_group_building_m}{improved_pct}{98.9}
\setresult{v032_pair_seattle_sim3_group_building_m}{reduction_pct}{30.8}
\setresult{v032_pair_seattle_sim3_group_all_m}{gain}{1.292}
\setresult{v032_pair_seattle_sim3_group_all_m}{ci_low}{0.986}
\setresult{v032_pair_seattle_sim3_group_all_m}{ci_high}{1.628}
\setresult{v032_pair_seattle_sim3_group_all_m}{improved_n}{89}
\setresult{v032_pair_seattle_sim3_group_all_m}{locations}{90}
\setresult{v032_pair_seattle_sim3_group_all_m}{improved_pct}{98.9}
\setresult{v032_pair_seattle_sim3_group_all_m}{reduction_pct}{26.5}
\setresult{v032_pair_seattle_sim3_reference_fit_building_m}{gain}{1.576}
\setresult{v032_pair_seattle_sim3_reference_fit_building_m}{ci_low}{1.228}
\setresult{v032_pair_seattle_sim3_reference_fit_building_m}{ci_high}{1.957}
\setresult{v032_pair_seattle_sim3_reference_fit_building_m}{improved_n}{89}
\setresult{v032_pair_seattle_sim3_reference_fit_building_m}{locations}{90}
\setresult{v032_pair_seattle_sim3_reference_fit_building_m}{improved_pct}{98.9}
\setresult{v032_pair_seattle_sim3_reference_fit_building_m}{reduction_pct}{29.6}
\setresult{v032_pair_seattle_sim3_accuracy_m}{gain}{0.695}
\setresult{v032_pair_seattle_sim3_accuracy_m}{ci_low}{0.555}
\setresult{v032_pair_seattle_sim3_accuracy_m}{ci_high}{0.851}
\setresult{v032_pair_seattle_sim3_accuracy_m}{improved_n}{89}
\setresult{v032_pair_seattle_sim3_accuracy_m}{locations}{90}
\setresult{v032_pair_seattle_sim3_accuracy_m}{improved_pct}{98.9}
\setresult{v032_pair_seattle_sim3_completeness_m}{gain}{0.033}
\setresult{v032_pair_seattle_sim3_completeness_m}{ci_low}{-0.067}
\setresult{v032_pair_seattle_sim3_completeness_m}{ci_high}{0.137}
\setresult{v032_pair_seattle_sim3_completeness_m}{improved_n}{35}
\setresult{v032_pair_seattle_sim3_completeness_m}{locations}{90}
\setresult{v032_pair_seattle_sim3_completeness_m}{improved_pct}{38.9}
\setresult{v032_pair_seattle_sim3_precision_0.5m}{gain}{0.050}
\setresult{v032_pair_seattle_sim3_precision_0.5m}{ci_low}{0.039}
\setresult{v032_pair_seattle_sim3_precision_0.5m}{ci_high}{0.061}
\setresult{v032_pair_seattle_sim3_precision_0.5m}{improved_n}{78}
\setresult{v032_pair_seattle_sim3_precision_0.5m}{locations}{90}
\setresult{v032_pair_seattle_sim3_precision_0.5m}{improved_pct}{86.7}
\setresult{v032_pair_seattle_sim3_coverage_0.5m}{gain}{-0.030}
\setresult{v032_pair_seattle_sim3_coverage_0.5m}{ci_low}{-0.047}
\setresult{v032_pair_seattle_sim3_coverage_0.5m}{ci_high}{-0.013}
\setresult{v032_pair_seattle_sim3_coverage_0.5m}{improved_n}{28}
\setresult{v032_pair_seattle_sim3_coverage_0.5m}{locations}{90}
\setresult{v032_pair_seattle_sim3_coverage_0.5m}{improved_pct}{31.1}
\setresult{v032_pair_seattle_sim3_fscore_0.5m}{gain}{0.031}
\setresult{v032_pair_seattle_sim3_fscore_0.5m}{ci_low}{0.019}
\setresult{v032_pair_seattle_sim3_fscore_0.5m}{ci_high}{0.044}
\setresult{v032_pair_seattle_sim3_fscore_0.5m}{improved_n}{64}
\setresult{v032_pair_seattle_sim3_fscore_0.5m}{locations}{90}
\setresult{v032_pair_seattle_sim3_fscore_0.5m}{improved_pct}{71.1}
\setresult{v032_pair_seattle_sim3_precision_1m}{gain}{0.089}
\setresult{v032_pair_seattle_sim3_precision_1m}{ci_low}{0.073}
\setresult{v032_pair_seattle_sim3_precision_1m}{ci_high}{0.105}
\setresult{v032_pair_seattle_sim3_precision_1m}{improved_n}{83}
\setresult{v032_pair_seattle_sim3_precision_1m}{locations}{90}
\setresult{v032_pair_seattle_sim3_precision_1m}{improved_pct}{92.2}
\setresult{v032_pair_seattle_sim3_coverage_1m}{gain}{-0.025}
\setresult{v032_pair_seattle_sim3_coverage_1m}{ci_low}{-0.043}
\setresult{v032_pair_seattle_sim3_coverage_1m}{ci_high}{-0.006}
\setresult{v032_pair_seattle_sim3_coverage_1m}{improved_n}{28}
\setresult{v032_pair_seattle_sim3_coverage_1m}{locations}{90}
\setresult{v032_pair_seattle_sim3_coverage_1m}{improved_pct}{31.1}
\setresult{v032_pair_seattle_sim3_fscore_1m}{gain}{0.052}
\setresult{v032_pair_seattle_sim3_fscore_1m}{ci_low}{0.036}
\setresult{v032_pair_seattle_sim3_fscore_1m}{ci_high}{0.069}
\setresult{v032_pair_seattle_sim3_fscore_1m}{improved_n}{68}
\setresult{v032_pair_seattle_sim3_fscore_1m}{locations}{90}
\setresult{v032_pair_seattle_sim3_fscore_1m}{improved_pct}{75.6}
\setresult{v032_pair_seattle_sim3_precision_2m}{gain}{0.102}
\setresult{v032_pair_seattle_sim3_precision_2m}{ci_low}{0.087}
\setresult{v032_pair_seattle_sim3_precision_2m}{ci_high}{0.119}
\setresult{v032_pair_seattle_sim3_precision_2m}{improved_n}{84}
\setresult{v032_pair_seattle_sim3_precision_2m}{locations}{90}
\setresult{v032_pair_seattle_sim3_precision_2m}{improved_pct}{93.3}
\setresult{v032_pair_seattle_sim3_coverage_2m}{gain}{-0.007}
\setresult{v032_pair_seattle_sim3_coverage_2m}{ci_low}{-0.023}
\setresult{v032_pair_seattle_sim3_coverage_2m}{ci_high}{0.009}
\setresult{v032_pair_seattle_sim3_coverage_2m}{improved_n}{32}
\setresult{v032_pair_seattle_sim3_coverage_2m}{locations}{90}
\setresult{v032_pair_seattle_sim3_coverage_2m}{improved_pct}{35.6}
\setresult{v032_pair_seattle_sim3_fscore_2m}{gain}{0.058}
\setresult{v032_pair_seattle_sim3_fscore_2m}{ci_low}{0.043}
\setresult{v032_pair_seattle_sim3_fscore_2m}{ci_high}{0.075}
\setresult{v032_pair_seattle_sim3_fscore_2m}{improved_n}{74}
\setresult{v032_pair_seattle_sim3_fscore_2m}{locations}{90}
\setresult{v032_pair_seattle_sim3_fscore_2m}{improved_pct}{82.2}
\setresult{v032_joint_us3d_independent_se3}{reference_building_m}{3.410}
\setresult{v032_joint_us3d_independent_se3}{group_building_m}{3.369}
\setresult{v032_joint_us3d_independent_se3}{group_all_m}{3.335}
\setresult{v032_joint_us3d_independent_se3}{reference_fit_building_m}{3.243}
\setresult{v032_joint_us3d_independent_se3}{accuracy_m}{1.580}
\setresult{v032_joint_us3d_independent_se3}{completeness_m}{1.405}
\setresult{v032_joint_us3d_independent_se3}{precision_0.5m}{0.256}
\setresult{v032_joint_us3d_independent_se3}{coverage_0.5m}{0.377}
\setresult{v032_joint_us3d_independent_se3}{fscore_0.5m}{0.304}
\setresult{v032_joint_us3d_independent_se3}{precision_1m}{0.484}
\setresult{v032_joint_us3d_independent_se3}{coverage_1m}{0.587}
\setresult{v032_joint_us3d_independent_se3}{fscore_1m}{0.529}
\setresult{v032_joint_us3d_independent_se3}{precision_2m}{0.741}
\setresult{v032_joint_us3d_independent_se3}{coverage_2m}{0.786}
\setresult{v032_joint_us3d_independent_se3}{fscore_2m}{0.762}
\setresult{v032_joint_us3d_joint_se3}{reference_building_m}{2.088}
\setresult{v032_joint_us3d_joint_se3}{group_building_m}{2.096}
\setresult{v032_joint_us3d_joint_se3}{group_all_m}{2.681}
\setresult{v032_joint_us3d_joint_se3}{reference_fit_building_m}{2.076}
\setresult{v032_joint_us3d_joint_se3}{accuracy_m}{1.265}
\setresult{v032_joint_us3d_joint_se3}{completeness_m}{1.414}
\setresult{v032_joint_us3d_joint_se3}{precision_0.5m}{0.313}
\setresult{v032_joint_us3d_joint_se3}{coverage_0.5m}{0.380}
\setresult{v032_joint_us3d_joint_se3}{fscore_0.5m}{0.343}
\setresult{v032_joint_us3d_joint_se3}{precision_1m}{0.569}
\setresult{v032_joint_us3d_joint_se3}{coverage_1m}{0.585}
\setresult{v032_joint_us3d_joint_se3}{fscore_1m}{0.577}
\setresult{v032_joint_us3d_joint_se3}{precision_2m}{0.817}
\setresult{v032_joint_us3d_joint_se3}{coverage_2m}{0.781}
\setresult{v032_joint_us3d_joint_se3}{fscore_2m}{0.798}
\setresult{v032_pair_us3d_se3_reference_building_m}{gain}{1.322}
\setresult{v032_pair_us3d_se3_reference_building_m}{ci_low}{1.169}
\setresult{v032_pair_us3d_se3_reference_building_m}{ci_high}{1.490}
\setresult{v032_pair_us3d_se3_reference_building_m}{improved_n}{260}
\setresult{v032_pair_us3d_se3_reference_building_m}{locations}{262}
\setresult{v032_pair_us3d_se3_reference_building_m}{improved_pct}{99.2}
\setresult{v032_pair_us3d_se3_reference_building_m}{reduction_pct}{38.8}
\setresult{v032_pair_us3d_se3_group_building_m}{gain}{1.273}
\setresult{v032_pair_us3d_se3_group_building_m}{ci_low}{1.137}
\setresult{v032_pair_us3d_se3_group_building_m}{ci_high}{1.419}
\setresult{v032_pair_us3d_se3_group_building_m}{improved_n}{261}
\setresult{v032_pair_us3d_se3_group_building_m}{locations}{262}
\setresult{v032_pair_us3d_se3_group_building_m}{improved_pct}{99.6}
\setresult{v032_pair_us3d_se3_group_building_m}{reduction_pct}{37.8}
\setresult{v032_pair_us3d_se3_group_all_m}{gain}{0.654}
\setresult{v032_pair_us3d_se3_group_all_m}{ci_low}{0.577}
\setresult{v032_pair_us3d_se3_group_all_m}{ci_high}{0.742}
\setresult{v032_pair_us3d_se3_group_all_m}{improved_n}{259}
\setresult{v032_pair_us3d_se3_group_all_m}{locations}{262}
\setresult{v032_pair_us3d_se3_group_all_m}{improved_pct}{98.9}
\setresult{v032_pair_us3d_se3_group_all_m}{reduction_pct}{19.6}
\setresult{v032_pair_us3d_se3_reference_fit_building_m}{gain}{1.166}
\setresult{v032_pair_us3d_se3_reference_fit_building_m}{ci_low}{1.038}
\setresult{v032_pair_us3d_se3_reference_fit_building_m}{ci_high}{1.307}
\setresult{v032_pair_us3d_se3_reference_fit_building_m}{improved_n}{258}
\setresult{v032_pair_us3d_se3_reference_fit_building_m}{locations}{262}
\setresult{v032_pair_us3d_se3_reference_fit_building_m}{improved_pct}{98.5}
\setresult{v032_pair_us3d_se3_reference_fit_building_m}{reduction_pct}{36.0}
\setresult{v032_pair_us3d_se3_accuracy_m}{gain}{0.315}
\setresult{v032_pair_us3d_se3_accuracy_m}{ci_low}{0.279}
\setresult{v032_pair_us3d_se3_accuracy_m}{ci_high}{0.353}
\setresult{v032_pair_us3d_se3_accuracy_m}{improved_n}{254}
\setresult{v032_pair_us3d_se3_accuracy_m}{locations}{262}
\setresult{v032_pair_us3d_se3_accuracy_m}{improved_pct}{96.9}
\setresult{v032_pair_us3d_se3_completeness_m}{gain}{-0.009}
\setresult{v032_pair_us3d_se3_completeness_m}{ci_low}{-0.034}
\setresult{v032_pair_us3d_se3_completeness_m}{ci_high}{0.018}
\setresult{v032_pair_us3d_se3_completeness_m}{improved_n}{91}
\setresult{v032_pair_us3d_se3_completeness_m}{locations}{262}
\setresult{v032_pair_us3d_se3_completeness_m}{improved_pct}{34.7}
\setresult{v032_pair_us3d_se3_precision_0.5m}{gain}{0.058}
\setresult{v032_pair_us3d_se3_precision_0.5m}{ci_low}{0.053}
\setresult{v032_pair_us3d_se3_precision_0.5m}{ci_high}{0.063}
\setresult{v032_pair_us3d_se3_precision_0.5m}{improved_n}{251}
\setresult{v032_pair_us3d_se3_precision_0.5m}{locations}{262}
\setresult{v032_pair_us3d_se3_precision_0.5m}{improved_pct}{95.8}
\setresult{v032_pair_us3d_se3_coverage_0.5m}{gain}{0.003}
\setresult{v032_pair_us3d_se3_coverage_0.5m}{ci_low}{-0.003}
\setresult{v032_pair_us3d_se3_coverage_0.5m}{ci_high}{0.009}
\setresult{v032_pair_us3d_se3_coverage_0.5m}{improved_n}{129}
\setresult{v032_pair_us3d_se3_coverage_0.5m}{locations}{262}
\setresult{v032_pair_us3d_se3_coverage_0.5m}{improved_pct}{49.2}
\setresult{v032_pair_us3d_se3_fscore_0.5m}{gain}{0.039}
\setresult{v032_pair_us3d_se3_fscore_0.5m}{ci_low}{0.034}
\setresult{v032_pair_us3d_se3_fscore_0.5m}{ci_high}{0.044}
\setresult{v032_pair_us3d_se3_fscore_0.5m}{improved_n}{221}
\setresult{v032_pair_us3d_se3_fscore_0.5m}{locations}{262}
\setresult{v032_pair_us3d_se3_fscore_0.5m}{improved_pct}{84.4}
\setresult{v032_pair_us3d_se3_precision_1m}{gain}{0.085}
\setresult{v032_pair_us3d_se3_precision_1m}{ci_low}{0.079}
\setresult{v032_pair_us3d_se3_precision_1m}{ci_high}{0.092}
\setresult{v032_pair_us3d_se3_precision_1m}{improved_n}{256}
\setresult{v032_pair_us3d_se3_precision_1m}{locations}{262}
\setresult{v032_pair_us3d_se3_precision_1m}{improved_pct}{97.7}
\setresult{v032_pair_us3d_se3_coverage_1m}{gain}{-0.002}
\setresult{v032_pair_us3d_se3_coverage_1m}{ci_low}{-0.009}
\setresult{v032_pair_us3d_se3_coverage_1m}{ci_high}{0.004}
\setresult{v032_pair_us3d_se3_coverage_1m}{improved_n}{99}
\setresult{v032_pair_us3d_se3_coverage_1m}{locations}{262}
\setresult{v032_pair_us3d_se3_coverage_1m}{improved_pct}{37.8}
\setresult{v032_pair_us3d_se3_fscore_1m}{gain}{0.048}
\setresult{v032_pair_us3d_se3_fscore_1m}{ci_low}{0.041}
\setresult{v032_pair_us3d_se3_fscore_1m}{ci_high}{0.054}
\setresult{v032_pair_us3d_se3_fscore_1m}{improved_n}{220}
\setresult{v032_pair_us3d_se3_fscore_1m}{locations}{262}
\setresult{v032_pair_us3d_se3_fscore_1m}{improved_pct}{84.0}
\setresult{v032_pair_us3d_se3_precision_2m}{gain}{0.076}
\setresult{v032_pair_us3d_se3_precision_2m}{ci_low}{0.070}
\setresult{v032_pair_us3d_se3_precision_2m}{ci_high}{0.083}
\setresult{v032_pair_us3d_se3_precision_2m}{improved_n}{254}
\setresult{v032_pair_us3d_se3_precision_2m}{locations}{262}
\setresult{v032_pair_us3d_se3_precision_2m}{improved_pct}{96.9}
\setresult{v032_pair_us3d_se3_coverage_2m}{gain}{-0.005}
\setresult{v032_pair_us3d_se3_coverage_2m}{ci_low}{-0.010}
\setresult{v032_pair_us3d_se3_coverage_2m}{ci_high}{0.000}
\setresult{v032_pair_us3d_se3_coverage_2m}{improved_n}{91}
\setresult{v032_pair_us3d_se3_coverage_2m}{locations}{262}
\setresult{v032_pair_us3d_se3_coverage_2m}{improved_pct}{34.7}
\setresult{v032_pair_us3d_se3_fscore_2m}{gain}{0.037}
\setresult{v032_pair_us3d_se3_fscore_2m}{ci_low}{0.031}
\setresult{v032_pair_us3d_se3_fscore_2m}{ci_high}{0.043}
\setresult{v032_pair_us3d_se3_fscore_2m}{improved_n}{227}
\setresult{v032_pair_us3d_se3_fscore_2m}{locations}{262}
\setresult{v032_pair_us3d_se3_fscore_2m}{improved_pct}{86.6}
\setresult{v032_joint_us3d_independent_sim3}{reference_building_m}{3.396}
\setresult{v032_joint_us3d_independent_sim3}{group_building_m}{3.366}
\setresult{v032_joint_us3d_independent_sim3}{group_all_m}{3.336}
\setresult{v032_joint_us3d_independent_sim3}{reference_fit_building_m}{3.217}
\setresult{v032_joint_us3d_independent_sim3}{accuracy_m}{1.577}
\setresult{v032_joint_us3d_independent_sim3}{completeness_m}{1.399}
\setresult{v032_joint_us3d_independent_sim3}{precision_0.5m}{0.256}
\setresult{v032_joint_us3d_independent_sim3}{coverage_0.5m}{0.377}
\setresult{v032_joint_us3d_independent_sim3}{fscore_0.5m}{0.304}
\setresult{v032_joint_us3d_independent_sim3}{precision_1m}{0.484}
\setresult{v032_joint_us3d_independent_sim3}{coverage_1m}{0.588}
\setresult{v032_joint_us3d_independent_sim3}{fscore_1m}{0.529}
\setresult{v032_joint_us3d_independent_sim3}{precision_2m}{0.741}
\setresult{v032_joint_us3d_independent_sim3}{coverage_2m}{0.787}
\setresult{v032_joint_us3d_independent_sim3}{fscore_2m}{0.762}
\setresult{v032_joint_us3d_joint_sim3}{reference_building_m}{2.079}
\setresult{v032_joint_us3d_joint_sim3}{group_building_m}{2.089}
\setresult{v032_joint_us3d_joint_sim3}{group_all_m}{2.678}
\setresult{v032_joint_us3d_joint_sim3}{reference_fit_building_m}{2.064}
\setresult{v032_joint_us3d_joint_sim3}{accuracy_m}{1.262}
\setresult{v032_joint_us3d_joint_sim3}{completeness_m}{1.408}
\setresult{v032_joint_us3d_joint_sim3}{precision_0.5m}{0.314}
\setresult{v032_joint_us3d_joint_sim3}{coverage_0.5m}{0.380}
\setresult{v032_joint_us3d_joint_sim3}{fscore_0.5m}{0.343}
\setresult{v032_joint_us3d_joint_sim3}{precision_1m}{0.570}
\setresult{v032_joint_us3d_joint_sim3}{coverage_1m}{0.585}
\setresult{v032_joint_us3d_joint_sim3}{fscore_1m}{0.577}
\setresult{v032_joint_us3d_joint_sim3}{precision_2m}{0.818}
\setresult{v032_joint_us3d_joint_sim3}{coverage_2m}{0.782}
\setresult{v032_joint_us3d_joint_sim3}{fscore_2m}{0.799}
\setresult{v032_pair_us3d_sim3_reference_building_m}{gain}{1.317}
\setresult{v032_pair_us3d_sim3_reference_building_m}{ci_low}{1.166}
\setresult{v032_pair_us3d_sim3_reference_building_m}{ci_high}{1.480}
\setresult{v032_pair_us3d_sim3_reference_building_m}{improved_n}{260}
\setresult{v032_pair_us3d_sim3_reference_building_m}{locations}{262}
\setresult{v032_pair_us3d_sim3_reference_building_m}{improved_pct}{99.2}
\setresult{v032_pair_us3d_sim3_reference_building_m}{reduction_pct}{38.8}
\setresult{v032_pair_us3d_sim3_group_building_m}{gain}{1.277}
\setresult{v032_pair_us3d_sim3_group_building_m}{ci_low}{1.138}
\setresult{v032_pair_us3d_sim3_group_building_m}{ci_high}{1.426}
\setresult{v032_pair_us3d_sim3_group_building_m}{improved_n}{260}
\setresult{v032_pair_us3d_sim3_group_building_m}{locations}{262}
\setresult{v032_pair_us3d_sim3_group_building_m}{improved_pct}{99.2}
\setresult{v032_pair_us3d_sim3_group_building_m}{reduction_pct}{37.9}
\setresult{v032_pair_us3d_sim3_group_all_m}{gain}{0.659}
\setresult{v032_pair_us3d_sim3_group_all_m}{ci_low}{0.580}
\setresult{v032_pair_us3d_sim3_group_all_m}{ci_high}{0.748}
\setresult{v032_pair_us3d_sim3_group_all_m}{improved_n}{259}
\setresult{v032_pair_us3d_sim3_group_all_m}{locations}{262}
\setresult{v032_pair_us3d_sim3_group_all_m}{improved_pct}{98.9}
\setresult{v032_pair_us3d_sim3_group_all_m}{reduction_pct}{19.7}
\setresult{v032_pair_us3d_sim3_reference_fit_building_m}{gain}{1.153}
\setresult{v032_pair_us3d_sim3_reference_fit_building_m}{ci_low}{1.027}
\setresult{v032_pair_us3d_sim3_reference_fit_building_m}{ci_high}{1.292}
\setresult{v032_pair_us3d_sim3_reference_fit_building_m}{improved_n}{258}
\setresult{v032_pair_us3d_sim3_reference_fit_building_m}{locations}{262}
\setresult{v032_pair_us3d_sim3_reference_fit_building_m}{improved_pct}{98.5}
\setresult{v032_pair_us3d_sim3_reference_fit_building_m}{reduction_pct}{35.8}
\setresult{v032_pair_us3d_sim3_accuracy_m}{gain}{0.315}
\setresult{v032_pair_us3d_sim3_accuracy_m}{ci_low}{0.278}
\setresult{v032_pair_us3d_sim3_accuracy_m}{ci_high}{0.353}
\setresult{v032_pair_us3d_sim3_accuracy_m}{improved_n}{254}
\setresult{v032_pair_us3d_sim3_accuracy_m}{locations}{262}
\setresult{v032_pair_us3d_sim3_accuracy_m}{improved_pct}{96.9}
\setresult{v032_pair_us3d_sim3_completeness_m}{gain}{-0.010}
\setresult{v032_pair_us3d_sim3_completeness_m}{ci_low}{-0.036}
\setresult{v032_pair_us3d_sim3_completeness_m}{ci_high}{0.018}
\setresult{v032_pair_us3d_sim3_completeness_m}{improved_n}{91}
\setresult{v032_pair_us3d_sim3_completeness_m}{locations}{262}
\setresult{v032_pair_us3d_sim3_completeness_m}{improved_pct}{34.7}
\setresult{v032_pair_us3d_sim3_precision_0.5m}{gain}{0.058}
\setresult{v032_pair_us3d_sim3_precision_0.5m}{ci_low}{0.053}
\setresult{v032_pair_us3d_sim3_precision_0.5m}{ci_high}{0.063}
\setresult{v032_pair_us3d_sim3_precision_0.5m}{improved_n}{250}
\setresult{v032_pair_us3d_sim3_precision_0.5m}{locations}{262}
\setresult{v032_pair_us3d_sim3_precision_0.5m}{improved_pct}{95.4}
\setresult{v032_pair_us3d_sim3_coverage_0.5m}{gain}{0.003}
\setresult{v032_pair_us3d_sim3_coverage_0.5m}{ci_low}{-0.003}
\setresult{v032_pair_us3d_sim3_coverage_0.5m}{ci_high}{0.009}
\setresult{v032_pair_us3d_sim3_coverage_0.5m}{improved_n}{129}
\setresult{v032_pair_us3d_sim3_coverage_0.5m}{locations}{262}
\setresult{v032_pair_us3d_sim3_coverage_0.5m}{improved_pct}{49.2}
\setresult{v032_pair_us3d_sim3_fscore_0.5m}{gain}{0.039}
\setresult{v032_pair_us3d_sim3_fscore_0.5m}{ci_low}{0.034}
\setresult{v032_pair_us3d_sim3_fscore_0.5m}{ci_high}{0.045}
\setresult{v032_pair_us3d_sim3_fscore_0.5m}{improved_n}{223}
\setresult{v032_pair_us3d_sim3_fscore_0.5m}{locations}{262}
\setresult{v032_pair_us3d_sim3_fscore_0.5m}{improved_pct}{85.1}
\setresult{v032_pair_us3d_sim3_precision_1m}{gain}{0.086}
\setresult{v032_pair_us3d_sim3_precision_1m}{ci_low}{0.079}
\setresult{v032_pair_us3d_sim3_precision_1m}{ci_high}{0.093}
\setresult{v032_pair_us3d_sim3_precision_1m}{improved_n}{256}
\setresult{v032_pair_us3d_sim3_precision_1m}{locations}{262}
\setresult{v032_pair_us3d_sim3_precision_1m}{improved_pct}{97.7}
\setresult{v032_pair_us3d_sim3_coverage_1m}{gain}{-0.002}
\setresult{v032_pair_us3d_sim3_coverage_1m}{ci_low}{-0.008}
\setresult{v032_pair_us3d_sim3_coverage_1m}{ci_high}{0.004}
\setresult{v032_pair_us3d_sim3_coverage_1m}{improved_n}{99}
\setresult{v032_pair_us3d_sim3_coverage_1m}{locations}{262}
\setresult{v032_pair_us3d_sim3_coverage_1m}{improved_pct}{37.8}
\setresult{v032_pair_us3d_sim3_fscore_1m}{gain}{0.048}
\setresult{v032_pair_us3d_sim3_fscore_1m}{ci_low}{0.041}
\setresult{v032_pair_us3d_sim3_fscore_1m}{ci_high}{0.055}
\setresult{v032_pair_us3d_sim3_fscore_1m}{improved_n}{221}
\setresult{v032_pair_us3d_sim3_fscore_1m}{locations}{262}
\setresult{v032_pair_us3d_sim3_fscore_1m}{improved_pct}{84.4}
\setresult{v032_pair_us3d_sim3_precision_2m}{gain}{0.076}
\setresult{v032_pair_us3d_sim3_precision_2m}{ci_low}{0.070}
\setresult{v032_pair_us3d_sim3_precision_2m}{ci_high}{0.083}
\setresult{v032_pair_us3d_sim3_precision_2m}{improved_n}{255}
\setresult{v032_pair_us3d_sim3_precision_2m}{locations}{262}
\setresult{v032_pair_us3d_sim3_precision_2m}{improved_pct}{97.3}
\setresult{v032_pair_us3d_sim3_coverage_2m}{gain}{-0.005}
\setresult{v032_pair_us3d_sim3_coverage_2m}{ci_low}{-0.010}
\setresult{v032_pair_us3d_sim3_coverage_2m}{ci_high}{0.001}
\setresult{v032_pair_us3d_sim3_coverage_2m}{improved_n}{91}
\setresult{v032_pair_us3d_sim3_coverage_2m}{locations}{262}
\setresult{v032_pair_us3d_sim3_coverage_2m}{improved_pct}{34.7}
\setresult{v032_pair_us3d_sim3_fscore_2m}{gain}{0.037}
\setresult{v032_pair_us3d_sim3_fscore_2m}{ci_low}{0.031}
\setresult{v032_pair_us3d_sim3_fscore_2m}{ci_high}{0.043}
\setresult{v032_pair_us3d_sim3_fscore_2m}{improved_n}{228}
\setresult{v032_pair_us3d_sim3_fscore_2m}{locations}{262}
\setresult{v032_pair_us3d_sim3_fscore_2m}{improved_pct}{87.0}

%% file: results/result_values_v036.tex
\setresult{v036_main_seattle_s4_n1}{se3}{5.288}
\setresult{v036_main_seattle_s4_n1}{sim3}{5.306}
\setresult{v036_main_seattle_s4_n1}{normal}{24.491}
\setresult{v036_main_seattle_s4_n1}{coverage_pct}{91.0}
\setresult{v036_main_seattle_s4_n1}{scale_pct}{1.2}
\setresult{v036_region_seattle_s4_n1}{se3_all}{4.504}
\setresult{v036_region_seattle_s4_n1}{se3_building}{5.288}
\setresult{v036_region_seattle_s4_n1}{se3_nonbuilding}{3.593}
\setresult{v036_region_seattle_s4_n1}{sim3_all}{4.508}
\setresult{v036_region_seattle_s4_n1}{sim3_building}{5.306}
\setresult{v036_region_seattle_s4_n1}{sim3_nonbuilding}{3.562}
\setresult{v036_main_seattle_s4_n2}{se3}{4.080}
\setresult{v036_main_seattle_s4_n2}{sim3}{4.089}
\setresult{v036_main_seattle_s4_n2}{normal}{23.883}
\setresult{v036_main_seattle_s4_n2}{coverage_pct}{91.0}
\setresult{v036_main_seattle_s4_n2}{scale_pct}{1.0}
\setresult{v036_region_seattle_s4_n2}{se3_all}{3.565}
\setresult{v036_region_seattle_s4_n2}{se3_building}{4.080}
\setresult{v036_region_seattle_s4_n2}{se3_nonbuilding}{3.065}
\setresult{v036_region_seattle_s4_n2}{sim3_all}{3.561}
\setresult{v036_region_seattle_s4_n2}{sim3_building}{4.089}
\setresult{v036_region_seattle_s4_n2}{sim3_nonbuilding}{3.031}
\setresult{v036_main_seattle_s4_n4}{se3}{3.764}
\setresult{v036_main_seattle_s4_n4}{sim3}{3.768}
\setresult{v036_main_seattle_s4_n4}{normal}{23.636}
\setresult{v036_main_seattle_s4_n4}{coverage_pct}{91.0}
\setresult{v036_main_seattle_s4_n4}{scale_pct}{1.0}
\setresult{v036_region_seattle_s4_n4}{se3_all}{3.347}
\setresult{v036_region_seattle_s4_n4}{se3_building}{3.764}
\setresult{v036_region_seattle_s4_n4}{se3_nonbuilding}{2.961}
\setresult{v036_region_seattle_s4_n4}{sim3_all}{3.336}
\setresult{v036_region_seattle_s4_n4}{sim3_building}{3.768}
\setresult{v036_region_seattle_s4_n4}{sim3_nonbuilding}{2.910}
\setresult{v036_main_seattle_s6_n1}{se3}{4.989}
\setresult{v036_main_seattle_s6_n1}{sim3}{5.003}
\setresult{v036_main_seattle_s6_n1}{normal}{24.274}
\setresult{v036_main_seattle_s6_n1}{coverage_pct}{91.0}
\setresult{v036_main_seattle_s6_n1}{scale_pct}{1.2}
\setresult{v036_region_seattle_s6_n1}{se3_all}{4.231}
\setresult{v036_region_seattle_s6_n1}{se3_building}{4.989}
\setresult{v036_region_seattle_s6_n1}{se3_nonbuilding}{3.407}
\setresult{v036_region_seattle_s6_n1}{sim3_all}{4.231}
\setresult{v036_region_seattle_s6_n1}{sim3_building}{5.003}
\setresult{v036_region_seattle_s6_n1}{sim3_nonbuilding}{3.378}
\setresult{v036_main_seattle_s6_n2}{se3}{3.907}
\setresult{v036_main_seattle_s6_n2}{sim3}{3.912}
\setresult{v036_main_seattle_s6_n2}{normal}{23.665}
\setresult{v036_main_seattle_s6_n2}{coverage_pct}{91.0}
\setresult{v036_main_seattle_s6_n2}{scale_pct}{1.0}
\setresult{v036_region_seattle_s6_n2}{se3_all}{3.408}
\setresult{v036_region_seattle_s6_n2}{se3_building}{3.907}
\setresult{v036_region_seattle_s6_n2}{se3_nonbuilding}{2.967}
\setresult{v036_region_seattle_s6_n2}{sim3_all}{3.399}
\setresult{v036_region_seattle_s6_n2}{sim3_building}{3.912}
\setresult{v036_region_seattle_s6_n2}{sim3_nonbuilding}{2.924}
\setresult{v036_main_seattle_s6_n4}{se3}{3.613}
\setresult{v036_main_seattle_s6_n4}{sim3}{3.615}
\setresult{v036_main_seattle_s6_n4}{normal}{23.404}
\setresult{v036_main_seattle_s6_n4}{coverage_pct}{91.0}
\setresult{v036_main_seattle_s6_n4}{scale_pct}{1.0}
\setresult{v036_region_seattle_s6_n4}{se3_all}{3.208}
\setresult{v036_region_seattle_s6_n4}{se3_building}{3.613}
\setresult{v036_region_seattle_s6_n4}{se3_nonbuilding}{2.870}
\setresult{v036_region_seattle_s6_n4}{sim3_all}{3.194}
\setresult{v036_region_seattle_s6_n4}{sim3_building}{3.615}
\setresult{v036_region_seattle_s6_n4}{sim3_nonbuilding}{2.812}
\setresult{v036_main_seattle_s6_n6}{se3}{3.524}
\setresult{v036_main_seattle_s6_n6}{sim3}{3.530}
\setresult{v036_main_seattle_s6_n6}{normal}{23.295}
\setresult{v036_main_seattle_s6_n6}{coverage_pct}{91.0}
\setresult{v036_main_seattle_s6_n6}{scale_pct}{0.9}
\setresult{v036_region_seattle_s6_n6}{se3_all}{3.144}
\setresult{v036_region_seattle_s6_n6}{se3_building}{3.524}
\setresult{v036_region_seattle_s6_n6}{se3_nonbuilding}{2.836}
\setresult{v036_region_seattle_s6_n6}{sim3_all}{3.132}
\setresult{v036_region_seattle_s6_n6}{sim3_building}{3.530}
\setresult{v036_region_seattle_s6_n6}{sim3_nonbuilding}{2.777}
\setresult{v036_main_synthetic_s4_n1}{se3}{4.742}
\setresult{v036_main_synthetic_s4_n1}{sim3}{4.717}
\setresult{v036_main_synthetic_s4_n1}{normal}{26.698}
\setresult{v036_main_synthetic_s4_n1}{coverage_pct}{88.7}
\setresult{v036_main_synthetic_s4_n1}{scale_pct}{0.9}
\setresult{v036_region_synthetic_s4_n1}{se3_all}{3.873}
\setresult{v036_region_synthetic_s4_n1}{se3_building}{4.742}
\setresult{v036_region_synthetic_s4_n1}{se3_nonbuilding}{2.751}
\setresult{v036_region_synthetic_s4_n1}{sim3_all}{3.853}
\setresult{v036_region_synthetic_s4_n1}{sim3_building}{4.717}
\setresult{v036_region_synthetic_s4_n1}{sim3_nonbuilding}{2.714}
\setresult{v036_main_synthetic_s4_n2}{se3}{3.207}
\setresult{v036_main_synthetic_s4_n2}{sim3}{3.195}
\setresult{v036_main_synthetic_s4_n2}{normal}{26.029}
\setresult{v036_main_synthetic_s4_n2}{coverage_pct}{88.7}
\setresult{v036_main_synthetic_s4_n2}{scale_pct}{0.8}
\setresult{v036_region_synthetic_s4_n2}{se3_all}{2.793}
\setresult{v036_region_synthetic_s4_n2}{se3_building}{3.207}
\setresult{v036_region_synthetic_s4_n2}{se3_nonbuilding}{2.263}
\setresult{v036_region_synthetic_s4_n2}{sim3_all}{2.783}
\setresult{v036_region_synthetic_s4_n2}{sim3_building}{3.195}
\setresult{v036_region_synthetic_s4_n2}{sim3_nonbuilding}{2.235}
\setresult{v036_main_synthetic_s4_n4}{se3}{2.879}
\setresult{v036_main_synthetic_s4_n4}{sim3}{2.870}
\setresult{v036_main_synthetic_s4_n4}{normal}{25.916}
\setresult{v036_main_synthetic_s4_n4}{coverage_pct}{88.7}
\setresult{v036_main_synthetic_s4_n4}{scale_pct}{0.8}
\setresult{v036_region_synthetic_s4_n4}{se3_all}{2.560}
\setresult{v036_region_synthetic_s4_n4}{se3_building}{2.879}
\setresult{v036_region_synthetic_s4_n4}{se3_nonbuilding}{2.126}
\setresult{v036_region_synthetic_s4_n4}{sim3_all}{2.554}
\setresult{v036_region_synthetic_s4_n4}{sim3_building}{2.870}
\setresult{v036_region_synthetic_s4_n4}{sim3_nonbuilding}{2.103}
\setresult{v036_main_us3d_s2_n1}{se3}{2.738}
\setresult{v036_main_us3d_s2_n1}{sim3}{2.718}
\setresult{v036_main_us3d_s2_n1}{normal}{26.204}
\setresult{v036_main_us3d_s2_n1}{coverage_pct}{83.7}
\setresult{v036_main_us3d_s2_n1}{scale_pct}{0.4}
\setresult{v036_region_us3d_s2_n1}{se3_all}{2.733}
\setresult{v036_region_us3d_s2_n1}{se3_building}{2.738}
\setresult{v036_region_us3d_s2_n1}{se3_nonbuilding}{2.696}
\setresult{v036_region_us3d_s2_n1}{sim3_all}{2.726}
\setresult{v036_region_us3d_s2_n1}{sim3_building}{2.718}
\setresult{v036_region_us3d_s2_n1}{sim3_nonbuilding}{2.692}
\setresult{v036_main_us3d_s2_n2}{se3}{2.108}
\setresult{v036_main_us3d_s2_n2}{sim3}{2.098}
\setresult{v036_main_us3d_s2_n2}{normal}{25.786}
\setresult{v036_main_us3d_s2_n2}{coverage_pct}{83.7}
\setresult{v036_main_us3d_s2_n2}{scale_pct}{0.3}
\setresult{v036_region_us3d_s2_n2}{se3_all}{2.430}
\setresult{v036_region_us3d_s2_n2}{se3_building}{2.108}
\setresult{v036_region_us3d_s2_n2}{se3_nonbuilding}{2.490}
\setresult{v036_region_us3d_s2_n2}{sim3_all}{2.425}
\setresult{v036_region_us3d_s2_n2}{sim3_building}{2.098}
\setresult{v036_region_us3d_s2_n2}{sim3_nonbuilding}{2.484}
\setresult{v036_main_us3d_s4_n1}{se3}{2.796}
\setresult{v036_main_us3d_s4_n1}{sim3}{2.773}
\setresult{v036_main_us3d_s4_n1}{normal}{25.890}
\setresult{v036_main_us3d_s4_n1}{coverage_pct}{82.6}
\setresult{v036_main_us3d_s4_n1}{scale_pct}{0.4}
\setresult{v036_region_us3d_s4_n1}{se3_all}{2.740}
\setresult{v036_region_us3d_s4_n1}{se3_building}{2.796}
\setresult{v036_region_us3d_s4_n1}{se3_nonbuilding}{2.689}
\setresult{v036_region_us3d_s4_n1}{sim3_all}{2.734}
\setresult{v036_region_us3d_s4_n1}{sim3_building}{2.773}
\setresult{v036_region_us3d_s4_n1}{sim3_nonbuilding}{2.685}
\setresult{v036_main_us3d_s4_n2}{se3}{2.119}
\setresult{v036_main_us3d_s4_n2}{sim3}{2.108}
\setresult{v036_main_us3d_s4_n2}{normal}{25.475}
\setresult{v036_main_us3d_s4_n2}{coverage_pct}{82.6}
\setresult{v036_main_us3d_s4_n2}{scale_pct}{0.3}
\setresult{v036_region_us3d_s4_n2}{se3_all}{2.413}
\setresult{v036_region_us3d_s4_n2}{se3_building}{2.119}
\setresult{v036_region_us3d_s4_n2}{se3_nonbuilding}{2.473}
\setresult{v036_region_us3d_s4_n2}{sim3_all}{2.408}
\setresult{v036_region_us3d_s4_n2}{sim3_building}{2.108}
\setresult{v036_region_us3d_s4_n2}{sim3_nonbuilding}{2.465}
\setresult{v036_main_us3d_s4_n4}{se3}{1.862}
\setresult{v036_main_us3d_s4_n4}{sim3}{1.856}
\setresult{v036_main_us3d_s4_n4}{normal}{25.203}
\setresult{v036_main_us3d_s4_n4}{coverage_pct}{82.6}
\setresult{v036_main_us3d_s4_n4}{scale_pct}{0.3}
\setresult{v036_region_us3d_s4_n4}{se3_all}{2.258}
\setresult{v036_region_us3d_s4_n4}{se3_building}{1.862}
\setresult{v036_region_us3d_s4_n4}{se3_nonbuilding}{2.340}
\setresult{v036_region_us3d_s4_n4}{sim3_all}{2.256}
\setresult{v036_region_us3d_s4_n4}{sim3_building}{1.856}
\setresult{v036_region_us3d_s4_n4}{sim3_nonbuilding}{2.338}
\setresult{v036_main_us3d_s6_n1}{se3}{2.783}
\setresult{v036_main_us3d_s6_n1}{sim3}{2.762}
\setresult{v036_main_us3d_s6_n1}{normal}{25.832}
\setresult{v036_main_us3d_s6_n1}{coverage_pct}{82.3}
\setresult{v036_main_us3d_s6_n1}{scale_pct}{0.4}
\setresult{v036_region_us3d_s6_n1}{se3_all}{2.711}
\setresult{v036_region_us3d_s6_n1}{se3_building}{2.783}
\setresult{v036_region_us3d_s6_n1}{se3_nonbuilding}{2.666}
\setresult{v036_region_us3d_s6_n1}{sim3_all}{2.703}
\setresult{v036_region_us3d_s6_n1}{sim3_building}{2.762}
\setresult{v036_region_us3d_s6_n1}{sim3_nonbuilding}{2.660}
\setresult{v036_main_us3d_s6_n2}{se3}{2.090}
\setresult{v036_main_us3d_s6_n2}{sim3}{2.079}
\setresult{v036_main_us3d_s6_n2}{normal}{25.403}
\setresult{v036_main_us3d_s6_n2}{coverage_pct}{82.3}
\setresult{v036_main_us3d_s6_n2}{scale_pct}{0.3}
\setresult{v036_region_us3d_s6_n2}{se3_all}{2.374}
\setresult{v036_region_us3d_s6_n2}{se3_building}{2.090}
\setresult{v036_region_us3d_s6_n2}{se3_nonbuilding}{2.445}
\setresult{v036_region_us3d_s6_n2}{sim3_all}{2.368}
\setresult{v036_region_us3d_s6_n2}{sim3_building}{2.079}
\setresult{v036_region_us3d_s6_n2}{sim3_nonbuilding}{2.437}
\setresult{v036_main_us3d_s6_n4}{se3}{1.827}
\setresult{v036_main_us3d_s6_n4}{sim3}{1.821}
\setresult{v036_main_us3d_s6_n4}{normal}{25.128}
\setresult{v036_main_us3d_s6_n4}{coverage_pct}{82.3}
\setresult{v036_main_us3d_s6_n4}{scale_pct}{0.3}
\setresult{v036_region_us3d_s6_n4}{se3_all}{2.215}
\setresult{v036_region_us3d_s6_n4}{se3_building}{1.827}
\setresult{v036_region_us3d_s6_n4}{se3_nonbuilding}{2.309}
\setresult{v036_region_us3d_s6_n4}{sim3_all}{2.213}
\setresult{v036_region_us3d_s6_n4}{sim3_building}{1.821}
\setresult{v036_region_us3d_s6_n4}{sim3_nonbuilding}{2.307}
\setresult{v036_main_us3d_s6_n6}{se3}{1.764}
\setresult{v036_main_us3d_s6_n6}{sim3}{1.762}
\setresult{v036_main_us3d_s6_n6}{normal}{25.050}
\setresult{v036_main_us3d_s6_n6}{coverage_pct}{82.3}
\setresult{v036_main_us3d_s6_n6}{scale_pct}{0.3}
\setresult{v036_region_us3d_s6_n6}{se3_all}{2.173}
\setresult{v036_region_us3d_s6_n6}{se3_building}{1.764}
\setresult{v036_region_us3d_s6_n6}{se3_nonbuilding}{2.275}
\setresult{v036_region_us3d_s6_n6}{sim3_all}{2.173}
\setresult{v036_region_us3d_s6_n6}{sim3_building}{1.762}
\setresult{v036_region_us3d_s6_n6}{sim3_nonbuilding}{2.276}
\setresult{v036_main_val_s4_n1}{se3}{5.490}
\setresult{v036_main_val_s4_n1}{sim3}{5.484}
\setresult{v036_main_val_s4_n1}{normal}{28.720}
\setresult{v036_main_val_s4_n1}{coverage_pct}{87.5}
\setresult{v036_main_val_s4_n1}{scale_pct}{0.8}
\setresult{v036_region_val_s4_n1}{se3_all}{4.556}
\setresult{v036_region_val_s4_n1}{se3_building}{5.490}
\setresult{v036_region_val_s4_n1}{se3_nonbuilding}{3.161}
\setresult{v036_region_val_s4_n1}{sim3_all}{4.580}
\setresult{v036_region_val_s4_n1}{sim3_building}{5.484}
\setresult{v036_region_val_s4_n1}{sim3_nonbuilding}{3.218}
\setresult{v036_main_val_s4_n2}{se3}{4.105}
\setresult{v036_main_val_s4_n2}{sim3}{4.093}
\setresult{v036_main_val_s4_n2}{normal}{28.239}
\setresult{v036_main_val_s4_n2}{coverage_pct}{87.5}
\setresult{v036_main_val_s4_n2}{scale_pct}{0.5}
\setresult{v036_region_val_s4_n2}{se3_all}{3.505}
\setresult{v036_region_val_s4_n2}{se3_building}{4.105}
\setresult{v036_region_val_s4_n2}{se3_nonbuilding}{2.723}
\setresult{v036_region_val_s4_n2}{sim3_all}{3.524}
\setresult{v036_region_val_s4_n2}{sim3_building}{4.093}
\setresult{v036_region_val_s4_n2}{sim3_nonbuilding}{2.772}
\setresult{v036_main_val_s4_n4}{se3}{3.606}
\setresult{v036_main_val_s4_n4}{sim3}{3.595}
\setresult{v036_main_val_s4_n4}{normal}{28.093}
\setresult{v036_main_val_s4_n4}{coverage_pct}{87.5}
\setresult{v036_main_val_s4_n4}{scale_pct}{0.6}
\setresult{v036_region_val_s4_n4}{se3_all}{3.176}
\setresult{v036_region_val_s4_n4}{se3_building}{3.606}
\setresult{v036_region_val_s4_n4}{se3_nonbuilding}{2.543}
\setresult{v036_region_val_s4_n4}{sim3_all}{3.192}
\setresult{v036_region_val_s4_n4}{sim3_building}{3.595}
\setresult{v036_region_val_s4_n4}{sim3_nonbuilding}{2.601}
\setresult{v036_axis_main_seattle_all}{point3d_m}{3.768}
\setresult{v036_axis_main_seattle_all}{vertical_m}{3.234}
\setresult{v036_axis_main_seattle_all}{horizontal_m}{1.444}
\setresult{v036_axis_main_seattle_all}{locations}{90}
\setresult{v036_axis_main_seattle_low}{point3d_m}{3.055}
\setresult{v036_axis_main_seattle_low}{vertical_m}{2.559}
\setresult{v036_axis_main_seattle_low}{horizontal_m}{1.244}
\setresult{v036_axis_main_seattle_low}{locations}{90}
\setresult{v036_axis_main_seattle_medium}{point3d_m}{5.896}
\setresult{v036_axis_main_seattle_medium}{vertical_m}{4.998}
\setresult{v036_axis_main_seattle_medium}{horizontal_m}{2.418}
\setresult{v036_axis_main_seattle_medium}{locations}{79}
\setresult{v036_axis_main_seattle_high}{point3d_m}{12.746}
\setresult{v036_axis_main_seattle_high}{vertical_m}{11.725}
\setresult{v036_axis_main_seattle_high}{horizontal_m}{3.694}
\setresult{v036_axis_main_seattle_high}{locations}{40}
\setresult{v036_axis_main_us3d_all}{point3d_m}{1.856}
\setresult{v036_axis_main_us3d_all}{vertical_m}{1.557}
\setresult{v036_axis_main_us3d_all}{horizontal_m}{0.835}
\setresult{v036_axis_main_us3d_all}{locations}{262}
\setresult{v036_axis_main_us3d_low}{point3d_m}{1.979}
\setresult{v036_axis_main_us3d_low}{vertical_m}{1.644}
\setresult{v036_axis_main_us3d_low}{horizontal_m}{0.931}
\setresult{v036_axis_main_us3d_low}{locations}{262}
\setresult{v036_axis_main_us3d_medium}{point3d_m}{4.321}
\setresult{v036_axis_main_us3d_medium}{vertical_m}{3.650}
\setresult{v036_axis_main_us3d_medium}{horizontal_m}{1.959}
\setresult{v036_axis_main_us3d_medium}{locations}{179}
\setresult{v036_axis_main_us3d_high}{point3d_m}{11.690}
\setresult{v036_axis_main_us3d_high}{vertical_m}{8.821}
\setresult{v036_axis_main_us3d_high}{horizontal_m}{6.775}
\setresult{v036_axis_main_us3d_high}{locations}{23}
\setresult{v036_seattle_derived}{gain14_pct}{28.8}
\setresult{v036_seattle_derived}{gain46_pct}{2.4}
\setresult{v036_seattle_derived}{improved_locations_14}{83}
\setresult{v036_seattle_derived}{total_locations}{90}
\setresult{v036_seattle_derived}{sim3_gap_aerial_mast3r_pct}{59.7}
\setresult{v036_us3d_derived}{gain14_pct}{33.4}
\setresult{v036_us3d_derived}{gain46_pct}{3.5}
\setresult{v036_us3d_derived}{improved_locations_14}{256}
\setresult{v036_us3d_derived}{total_locations}{262}
\setresult{v036_us3d_derived}{sim3_gap_aerial_mast3r_pct}{78.5}
\setresult{v036_pair_main_seattle}{group_gain}{1.583}
\setresult{v036_pair_main_seattle}{group_ci_low}{1.185}
\setresult{v036_pair_main_seattle}{group_ci_high}{2.027}
\setresult{v036_pair_main_seattle}{group_real}{3.763}
\setresult{v036_pair_main_seattle}{group_repeat}{5.346}
\setresult{v036_pair_main_us3d}{group_gain}{1.146}
\setresult{v036_pair_main_us3d}{group_ci_low}{1.013}
\setresult{v036_pair_main_us3d}{group_ci_high}{1.291}
\setresult{v036_pair_main_us3d}{group_real}{2.113}
\setresult{v036_pair_main_us3d}{group_repeat}{3.259}
\setresult{v036_rot_main_Seattle_N4}{se3_original}{3.758}
\setresult{v036_rot_main_Seattle_N4}{se3_rot_mean}{3.793}
\setresult{v036_rot_main_US3D_N4}{se3_original}{2.119}
\setresult{v036_rot_main_US3D_N4}{se3_rot_mean}{2.105}
\setresult{v036_rot_main_US3D_N3}{se3_original}{2.416}
\setresult{v036_rot_main_US3D_N3}{se3_rot_mean}{2.410}
\setresult{v036_rot_main_US3D_N2}{se3_original}{2.689}
\setresult{v036_rot_main_US3D_N2}{se3_rot_mean}{2.687}
\setresult{v036_crop_gsd_1024_base}{reference_building_se3_m}{3.404}
\setresult{v036_crop_gsd_1024_base}{group_building_se3_m}{3.438}
\setresult{v036_crop_gsd_1024_main}{reference_building_se3_m}{3.211}
\setresult{v036_crop_gsd_1024_main}{group_building_se3_m}{3.244}
\setresult{v036_crop_gsd_1024_zero}{reference_building_se3_m}{3.380}
\setresult{v036_crop_gsd_1024_zero}{group_building_se3_m}{3.401}
\setresult{v036_crop_gsd_768_base}{reference_building_se3_m}{4.136}
\setresult{v036_crop_gsd_768_base}{group_building_se3_m}{4.176}
\setresult{v036_crop_gsd_768_main}{reference_building_se3_m}{3.679}
\setresult{v036_crop_gsd_768_main}{group_building_se3_m}{3.728}
\setresult{v036_crop_gsd_768_zero}{reference_building_se3_m}{3.828}
\setresult{v036_crop_gsd_768_zero}{group_building_se3_m}{3.868}
\setresult{v036_crop_gsd_512_base}{reference_building_se3_m}{5.443}
\setresult{v036_crop_gsd_512_base}{group_building_se3_m}{5.519}
\setresult{v036_crop_gsd_512_main}{reference_building_se3_m}{4.737}
\setresult{v036_crop_gsd_512_main}{group_building_se3_m}{4.847}
\setresult{v036_crop_gsd_512_zero}{reference_building_se3_m}{4.872}
\setresult{v036_crop_gsd_512_zero}{group_building_se3_m}{4.971}
\setresult{v036_crop_shift_center_base}{reference_building_se3_m}{3.557}
\setresult{v036_crop_shift_center_base}{group_building_se3_m}{3.598}
\setresult{v036_crop_shift_center_main}{reference_building_se3_m}{3.295}
\setresult{v036_crop_shift_center_main}{group_building_se3_m}{3.340}
\setresult{v036_crop_shift_center_zero}{reference_building_se3_m}{3.464}
\setresult{v036_crop_shift_center_zero}{group_building_se3_m}{3.495}
\setresult{v036_crop_shift_aux_native4_base}{reference_building_se3_m}{3.574}
\setresult{v036_crop_shift_aux_native4_base}{group_building_se3_m}{3.704}
\setresult{v036_crop_shift_aux_native4_main}{reference_building_se3_m}{3.298}
\setresult{v036_crop_shift_aux_native4_main}{group_building_se3_m}{3.341}
\setresult{v036_crop_shift_aux_native4_zero}{reference_building_se3_m}{3.469}
\setresult{v036_crop_shift_aux_native4_zero}{group_building_se3_m}{3.601}
\setresult{v036_crop_shift_aux_native8_base}{reference_building_se3_m}{3.618}
\setresult{v036_crop_shift_aux_native8_base}{group_building_se3_m}{4.007}
\setresult{v036_crop_shift_aux_native8_main}{reference_building_se3_m}{3.309}
\setresult{v036_crop_shift_aux_native8_main}{group_building_se3_m}{3.361}
\setresult{v036_crop_shift_aux_native8_zero}{reference_building_se3_m}{3.503}
\setresult{v036_crop_shift_aux_native8_zero}{group_building_se3_m}{3.905}
\setresult{v036_crop_shift_aux_native16_base}{reference_building_se3_m}{3.782}
\setresult{v036_crop_shift_aux_native16_base}{group_building_se3_m}{4.926}
\setresult{v036_crop_shift_aux_native16_main}{reference_building_se3_m}{3.326}
\setresult{v036_crop_shift_aux_native16_main}{group_building_se3_m}{3.460}
\setresult{v036_crop_shift_aux_native16_zero}{reference_building_se3_m}{3.628}
\setresult{v036_crop_shift_aux_native16_zero}{group_building_se3_m}{4.789}
\setresult{v036_crop_shift_common_native16_base}{reference_building_se3_m}{3.553}
\setresult{v036_crop_shift_common_native16_base}{group_building_se3_m}{3.580}
\setresult{v036_crop_shift_common_native16_main}{reference_building_se3_m}{3.316}
\setresult{v036_crop_shift_common_native16_main}{group_building_se3_m}{3.351}
\setresult{v036_crop_shift_common_native16_zero}{reference_building_se3_m}{3.477}
\setresult{v036_crop_shift_common_native16_zero}{group_building_se3_m}{3.502}
\setresult{v036_joint_seattle_independent_se3}{reference_building_m}{5.691}
\setresult{v036_joint_seattle_independent_se3}{group_building_m}{5.698}
\setresult{v036_joint_seattle_independent_se3}{group_all_m}{4.834}
\setresult{v036_joint_seattle_independent_se3}{reference_fit_building_m}{5.286}
\setresult{v036_joint_seattle_independent_se3}{accuracy_m}{2.456}
\setresult{v036_joint_seattle_independent_se3}{completeness_m}{1.731}
\setresult{v036_joint_seattle_independent_se3}{precision_0.5m}{0.194}
\setresult{v036_joint_seattle_independent_se3}{coverage_0.5m}{0.388}
\setresult{v036_joint_seattle_independent_se3}{fscore_0.5m}{0.257}
\setresult{v036_joint_seattle_independent_se3}{precision_1m}{0.376}
\setresult{v036_joint_seattle_independent_se3}{coverage_1m}{0.590}
\setresult{v036_joint_seattle_independent_se3}{fscore_1m}{0.457}
\setresult{v036_joint_seattle_independent_se3}{precision_2m}{0.614}
\setresult{v036_joint_seattle_independent_se3}{coverage_2m}{0.764}
\setresult{v036_joint_seattle_independent_se3}{fscore_2m}{0.678}
\setresult{v036_joint_seattle_joint_se3}{reference_building_m}{3.758}
\setresult{v036_joint_seattle_joint_se3}{group_building_m}{3.798}
\setresult{v036_joint_seattle_joint_se3}{group_all_m}{3.378}
\setresult{v036_joint_seattle_joint_se3}{reference_fit_building_m}{3.654}
\setresult{v036_joint_seattle_joint_se3}{accuracy_m}{1.725}
\setresult{v036_joint_seattle_joint_se3}{completeness_m}{1.672}
\setresult{v036_joint_seattle_joint_se3}{precision_0.5m}{0.253}
\setresult{v036_joint_seattle_joint_se3}{coverage_0.5m}{0.357}
\setresult{v036_joint_seattle_joint_se3}{fscore_0.5m}{0.296}
\setresult{v036_joint_seattle_joint_se3}{precision_1m}{0.480}
\setresult{v036_joint_seattle_joint_se3}{coverage_1m}{0.566}
\setresult{v036_joint_seattle_joint_se3}{fscore_1m}{0.519}
\setresult{v036_joint_seattle_joint_se3}{precision_2m}{0.727}
\setresult{v036_joint_seattle_joint_se3}{coverage_2m}{0.762}
\setresult{v036_joint_seattle_joint_se3}{fscore_2m}{0.744}
\setresult{v036_pair_seattle_se3_reference_building_m}{gain}{1.933}
\setresult{v036_pair_seattle_se3_reference_building_m}{ci_low}{1.537}
\setresult{v036_pair_seattle_se3_reference_building_m}{ci_high}{2.374}
\setresult{v036_pair_seattle_se3_reference_building_m}{improved_n}{88}
\setresult{v036_pair_seattle_se3_reference_building_m}{locations}{90}
\setresult{v036_pair_seattle_se3_reference_building_m}{reduction_pct}{34.0}
\setresult{v036_pair_seattle_se3_group_building_m}{gain}{1.899}
\setresult{v036_pair_seattle_se3_group_building_m}{ci_low}{1.519}
\setresult{v036_pair_seattle_se3_group_building_m}{ci_high}{2.330}
\setresult{v036_pair_seattle_se3_group_building_m}{improved_n}{90}
\setresult{v036_pair_seattle_se3_group_building_m}{locations}{90}
\setresult{v036_pair_seattle_se3_group_building_m}{reduction_pct}{33.3}
\setresult{v036_pair_seattle_se3_group_all_m}{gain}{1.455}
\setresult{v036_pair_seattle_se3_group_all_m}{ci_low}{1.146}
\setresult{v036_pair_seattle_se3_group_all_m}{ci_high}{1.798}
\setresult{v036_pair_seattle_se3_group_all_m}{improved_n}{89}
\setresult{v036_pair_seattle_se3_group_all_m}{locations}{90}
\setresult{v036_pair_seattle_se3_group_all_m}{reduction_pct}{30.1}
\setresult{v036_pair_seattle_se3_reference_fit_building_m}{gain}{1.632}
\setresult{v036_pair_seattle_se3_reference_fit_building_m}{ci_low}{1.260}
\setresult{v036_pair_seattle_se3_reference_fit_building_m}{ci_high}{2.046}
\setresult{v036_pair_seattle_se3_reference_fit_building_m}{improved_n}{89}
\setresult{v036_pair_seattle_se3_reference_fit_building_m}{locations}{90}
\setresult{v036_pair_seattle_se3_reference_fit_building_m}{reduction_pct}{30.9}
\setresult{v036_pair_seattle_se3_accuracy_m}{gain}{0.731}
\setresult{v036_pair_seattle_se3_accuracy_m}{ci_low}{0.588}
\setresult{v036_pair_seattle_se3_accuracy_m}{ci_high}{0.890}
\setresult{v036_pair_seattle_se3_accuracy_m}{improved_n}{88}
\setresult{v036_pair_seattle_se3_accuracy_m}{locations}{90}
\setresult{v036_pair_seattle_se3_accuracy_m}{reduction_pct}{29.8}
\setresult{v036_pair_seattle_se3_completeness_m}{gain}{0.059}
\setresult{v036_pair_seattle_se3_completeness_m}{ci_low}{-0.047}
\setresult{v036_pair_seattle_se3_completeness_m}{ci_high}{0.171}
\setresult{v036_pair_seattle_se3_completeness_m}{improved_n}{35}
\setresult{v036_pair_seattle_se3_completeness_m}{locations}{90}
\setresult{v036_pair_seattle_se3_completeness_m}{reduction_pct}{3.4}
\setresult{v036_pair_seattle_se3_precision_0.5m}{gain}{0.059}
\setresult{v036_pair_seattle_se3_precision_0.5m}{ci_low}{0.047}
\setresult{v036_pair_seattle_se3_precision_0.5m}{ci_high}{0.072}
\setresult{v036_pair_seattle_se3_precision_0.5m}{improved_n}{77}
\setresult{v036_pair_seattle_se3_precision_0.5m}{locations}{90}
\setresult{v036_pair_seattle_se3_precision_0.5m}{reduction_pct}{30.4}
\setresult{v036_pair_seattle_se3_coverage_0.5m}{gain}{-0.030}
\setresult{v036_pair_seattle_se3_coverage_0.5m}{ci_low}{-0.049}
\setresult{v036_pair_seattle_se3_coverage_0.5m}{ci_high}{-0.011}
\setresult{v036_pair_seattle_se3_coverage_0.5m}{improved_n}{30}
\setresult{v036_pair_seattle_se3_coverage_0.5m}{locations}{90}
\setresult{v036_pair_seattle_se3_coverage_0.5m}{reduction_pct}{-7.8}
\setresult{v036_pair_seattle_se3_fscore_0.5m}{gain}{0.038}
\setresult{v036_pair_seattle_se3_fscore_0.5m}{ci_low}{0.024}
\setresult{v036_pair_seattle_se3_fscore_0.5m}{ci_high}{0.052}
\setresult{v036_pair_seattle_se3_fscore_0.5m}{improved_n}{65}
\setresult{v036_pair_seattle_se3_fscore_0.5m}{locations}{90}
\setresult{v036_pair_seattle_se3_fscore_0.5m}{reduction_pct}{14.9}
\setresult{v036_pair_seattle_se3_precision_1m}{gain}{0.104}
\setresult{v036_pair_seattle_se3_precision_1m}{ci_low}{0.087}
\setresult{v036_pair_seattle_se3_precision_1m}{ci_high}{0.122}
\setresult{v036_pair_seattle_se3_precision_1m}{improved_n}{83}
\setresult{v036_pair_seattle_se3_precision_1m}{locations}{90}
\setresult{v036_pair_seattle_se3_precision_1m}{reduction_pct}{27.6}
\setresult{v036_pair_seattle_se3_coverage_1m}{gain}{-0.023}
\setresult{v036_pair_seattle_se3_coverage_1m}{ci_low}{-0.043}
\setresult{v036_pair_seattle_se3_coverage_1m}{ci_high}{-0.002}
\setresult{v036_pair_seattle_se3_coverage_1m}{improved_n}{29}
\setresult{v036_pair_seattle_se3_coverage_1m}{locations}{90}
\setresult{v036_pair_seattle_se3_coverage_1m}{reduction_pct}{-4.0}
\setresult{v036_pair_seattle_se3_fscore_1m}{gain}{0.062}
\setresult{v036_pair_seattle_se3_fscore_1m}{ci_low}{0.045}
\setresult{v036_pair_seattle_se3_fscore_1m}{ci_high}{0.081}
\setresult{v036_pair_seattle_se3_fscore_1m}{improved_n}{69}
\setresult{v036_pair_seattle_se3_fscore_1m}{locations}{90}
\setresult{v036_pair_seattle_se3_fscore_1m}{reduction_pct}{13.6}
\setresult{v036_pair_seattle_se3_precision_2m}{gain}{0.113}
\setresult{v036_pair_seattle_se3_precision_2m}{ci_low}{0.097}
\setresult{v036_pair_seattle_se3_precision_2m}{ci_high}{0.131}
\setresult{v036_pair_seattle_se3_precision_2m}{improved_n}{86}
\setresult{v036_pair_seattle_se3_precision_2m}{locations}{90}
\setresult{v036_pair_seattle_se3_precision_2m}{reduction_pct}{18.4}
\setresult{v036_pair_seattle_se3_coverage_2m}{gain}{-0.002}
\setresult{v036_pair_seattle_se3_coverage_2m}{ci_low}{-0.018}
\setresult{v036_pair_seattle_se3_coverage_2m}{ci_high}{0.015}
\setresult{v036_pair_seattle_se3_coverage_2m}{improved_n}{36}
\setresult{v036_pair_seattle_se3_coverage_2m}{locations}{90}
\setresult{v036_pair_seattle_se3_coverage_2m}{reduction_pct}{-0.2}
\setresult{v036_pair_seattle_se3_fscore_2m}{gain}{0.066}
\setresult{v036_pair_seattle_se3_fscore_2m}{ci_low}{0.049}
\setresult{v036_pair_seattle_se3_fscore_2m}{ci_high}{0.083}
\setresult{v036_pair_seattle_se3_fscore_2m}{improved_n}{78}
\setresult{v036_pair_seattle_se3_fscore_2m}{locations}{90}
\setresult{v036_pair_seattle_se3_fscore_2m}{reduction_pct}{9.7}
\setresult{v036_joint_seattle_independent_sim3}{reference_building_m}{5.717}
\setresult{v036_joint_seattle_independent_sim3}{group_building_m}{5.714}
\setresult{v036_joint_seattle_independent_sim3}{group_all_m}{4.834}
\setresult{v036_joint_seattle_independent_sim3}{reference_fit_building_m}{5.303}
\setresult{v036_joint_seattle_independent_sim3}{accuracy_m}{2.449}
\setresult{v036_joint_seattle_independent_sim3}{completeness_m}{1.681}
\setresult{v036_joint_seattle_independent_sim3}{precision_0.5m}{0.194}
\setresult{v036_joint_seattle_independent_sim3}{coverage_0.5m}{0.388}
\setresult{v036_joint_seattle_independent_sim3}{fscore_0.5m}{0.257}
\setresult{v036_joint_seattle_independent_sim3}{precision_1m}{0.376}
\setresult{v036_joint_seattle_independent_sim3}{coverage_1m}{0.590}
\setresult{v036_joint_seattle_independent_sim3}{fscore_1m}{0.457}
\setresult{v036_joint_seattle_independent_sim3}{precision_2m}{0.613}
\setresult{v036_joint_seattle_independent_sim3}{coverage_2m}{0.765}
\setresult{v036_joint_seattle_independent_sim3}{fscore_2m}{0.679}
\setresult{v036_joint_seattle_joint_sim3}{reference_building_m}{3.763}
\setresult{v036_joint_seattle_joint_sim3}{group_building_m}{3.803}
\setresult{v036_joint_seattle_joint_sim3}{group_all_m}{3.367}
\setresult{v036_joint_seattle_joint_sim3}{reference_fit_building_m}{3.663}
\setresult{v036_joint_seattle_joint_sim3}{accuracy_m}{1.711}
\setresult{v036_joint_seattle_joint_sim3}{completeness_m}{1.620}
\setresult{v036_joint_seattle_joint_sim3}{precision_0.5m}{0.253}
\setresult{v036_joint_seattle_joint_sim3}{coverage_0.5m}{0.358}
\setresult{v036_joint_seattle_joint_sim3}{fscore_0.5m}{0.296}
\setresult{v036_joint_seattle_joint_sim3}{precision_1m}{0.480}
\setresult{v036_joint_seattle_joint_sim3}{coverage_1m}{0.566}
\setresult{v036_joint_seattle_joint_sim3}{fscore_1m}{0.519}
\setresult{v036_joint_seattle_joint_sim3}{precision_2m}{0.727}
\setresult{v036_joint_seattle_joint_sim3}{coverage_2m}{0.764}
\setresult{v036_joint_seattle_joint_sim3}{fscore_2m}{0.744}
\setresult{v036_pair_seattle_sim3_reference_building_m}{gain}{1.954}
\setresult{v036_pair_seattle_sim3_reference_building_m}{ci_low}{1.548}
\setresult{v036_pair_seattle_sim3_reference_building_m}{ci_high}{2.402}
\setresult{v036_pair_seattle_sim3_reference_building_m}{improved_n}{88}
\setresult{v036_pair_seattle_sim3_reference_building_m}{locations}{90}
\setresult{v036_pair_seattle_sim3_reference_building_m}{reduction_pct}{34.2}
\setresult{v036_pair_seattle_sim3_group_building_m}{gain}{1.912}
\setresult{v036_pair_seattle_sim3_group_building_m}{ci_low}{1.526}
\setresult{v036_pair_seattle_sim3_group_building_m}{ci_high}{2.351}
\setresult{v036_pair_seattle_sim3_group_building_m}{improved_n}{90}
\setresult{v036_pair_seattle_sim3_group_building_m}{locations}{90}
\setresult{v036_pair_seattle_sim3_group_building_m}{reduction_pct}{33.5}
\setresult{v036_pair_seattle_sim3_group_all_m}{gain}{1.466}
\setresult{v036_pair_seattle_sim3_group_all_m}{ci_low}{1.153}
\setresult{v036_pair_seattle_sim3_group_all_m}{ci_high}{1.812}
\setresult{v036_pair_seattle_sim3_group_all_m}{improved_n}{89}
\setresult{v036_pair_seattle_sim3_group_all_m}{locations}{90}
\setresult{v036_pair_seattle_sim3_group_all_m}{reduction_pct}{30.3}
\setresult{v036_pair_seattle_sim3_reference_fit_building_m}{gain}{1.640}
\setresult{v036_pair_seattle_sim3_reference_fit_building_m}{ci_low}{1.265}
\setresult{v036_pair_seattle_sim3_reference_fit_building_m}{ci_high}{2.056}
\setresult{v036_pair_seattle_sim3_reference_fit_building_m}{improved_n}{89}
\setresult{v036_pair_seattle_sim3_reference_fit_building_m}{locations}{90}
\setresult{v036_pair_seattle_sim3_reference_fit_building_m}{reduction_pct}{30.9}
\setresult{v036_pair_seattle_sim3_accuracy_m}{gain}{0.737}
\setresult{v036_pair_seattle_sim3_accuracy_m}{ci_low}{0.593}
\setresult{v036_pair_seattle_sim3_accuracy_m}{ci_high}{0.898}
\setresult{v036_pair_seattle_sim3_accuracy_m}{improved_n}{88}
\setresult{v036_pair_seattle_sim3_accuracy_m}{locations}{90}
\setresult{v036_pair_seattle_sim3_accuracy_m}{reduction_pct}{30.1}
\setresult{v036_pair_seattle_sim3_completeness_m}{gain}{0.061}
\setresult{v036_pair_seattle_sim3_completeness_m}{ci_low}{-0.042}
\setresult{v036_pair_seattle_sim3_completeness_m}{ci_high}{0.172}
\setresult{v036_pair_seattle_sim3_completeness_m}{improved_n}{36}
\setresult{v036_pair_seattle_sim3_completeness_m}{locations}{90}
\setresult{v036_pair_seattle_sim3_completeness_m}{reduction_pct}{3.6}
\setresult{v036_pair_seattle_sim3_precision_0.5m}{gain}{0.059}
\setresult{v036_pair_seattle_sim3_precision_0.5m}{ci_low}{0.047}
\setresult{v036_pair_seattle_sim3_precision_0.5m}{ci_high}{0.072}
\setresult{v036_pair_seattle_sim3_precision_0.5m}{improved_n}{77}
\setresult{v036_pair_seattle_sim3_precision_0.5m}{locations}{90}
\setresult{v036_pair_seattle_sim3_precision_0.5m}{reduction_pct}{30.3}
\setresult{v036_pair_seattle_sim3_coverage_0.5m}{gain}{-0.030}
\setresult{v036_pair_seattle_sim3_coverage_0.5m}{ci_low}{-0.049}
\setresult{v036_pair_seattle_sim3_coverage_0.5m}{ci_high}{-0.011}
\setresult{v036_pair_seattle_sim3_coverage_0.5m}{improved_n}{30}
\setresult{v036_pair_seattle_sim3_coverage_0.5m}{locations}{90}
\setresult{v036_pair_seattle_sim3_coverage_0.5m}{reduction_pct}{-7.7}
\setresult{v036_pair_seattle_sim3_fscore_0.5m}{gain}{0.038}
\setresult{v036_pair_seattle_sim3_fscore_0.5m}{ci_low}{0.024}
\setresult{v036_pair_seattle_sim3_fscore_0.5m}{ci_high}{0.052}
\setresult{v036_pair_seattle_sim3_fscore_0.5m}{improved_n}{64}
\setresult{v036_pair_seattle_sim3_fscore_0.5m}{locations}{90}
\setresult{v036_pair_seattle_sim3_fscore_0.5m}{reduction_pct}{14.9}
\setresult{v036_pair_seattle_sim3_precision_1m}{gain}{0.104}
\setresult{v036_pair_seattle_sim3_precision_1m}{ci_low}{0.087}
\setresult{v036_pair_seattle_sim3_precision_1m}{ci_high}{0.122}
\setresult{v036_pair_seattle_sim3_precision_1m}{improved_n}{83}
\setresult{v036_pair_seattle_sim3_precision_1m}{locations}{90}
\setresult{v036_pair_seattle_sim3_precision_1m}{reduction_pct}{27.5}
\setresult{v036_pair_seattle_sim3_coverage_1m}{gain}{-0.024}
\setresult{v036_pair_seattle_sim3_coverage_1m}{ci_low}{-0.043}
\setresult{v036_pair_seattle_sim3_coverage_1m}{ci_high}{-0.003}
\setresult{v036_pair_seattle_sim3_coverage_1m}{improved_n}{31}
\setresult{v036_pair_seattle_sim3_coverage_1m}{locations}{90}
\setresult{v036_pair_seattle_sim3_coverage_1m}{reduction_pct}{-4.0}
\setresult{v036_pair_seattle_sim3_fscore_1m}{gain}{0.062}
\setresult{v036_pair_seattle_sim3_fscore_1m}{ci_low}{0.044}
\setresult{v036_pair_seattle_sim3_fscore_1m}{ci_high}{0.080}
\setresult{v036_pair_seattle_sim3_fscore_1m}{improved_n}{69}
\setresult{v036_pair_seattle_sim3_fscore_1m}{locations}{90}
\setresult{v036_pair_seattle_sim3_fscore_1m}{reduction_pct}{13.5}
\setresult{v036_pair_seattle_sim3_precision_2m}{gain}{0.113}
\setresult{v036_pair_seattle_sim3_precision_2m}{ci_low}{0.096}
\setresult{v036_pair_seattle_sim3_precision_2m}{ci_high}{0.131}
\setresult{v036_pair_seattle_sim3_precision_2m}{improved_n}{86}
\setresult{v036_pair_seattle_sim3_precision_2m}{locations}{90}
\setresult{v036_pair_seattle_sim3_precision_2m}{reduction_pct}{18.4}
\setresult{v036_pair_seattle_sim3_coverage_2m}{gain}{-0.002}
\setresult{v036_pair_seattle_sim3_coverage_2m}{ci_low}{-0.018}
\setresult{v036_pair_seattle_sim3_coverage_2m}{ci_high}{0.016}
\setresult{v036_pair_seattle_sim3_coverage_2m}{improved_n}{34}
\setresult{v036_pair_seattle_sim3_coverage_2m}{locations}{90}
\setresult{v036_pair_seattle_sim3_coverage_2m}{reduction_pct}{-0.2}
\setresult{v036_pair_seattle_sim3_fscore_2m}{gain}{0.066}
\setresult{v036_pair_seattle_sim3_fscore_2m}{ci_low}{0.049}
\setresult{v036_pair_seattle_sim3_fscore_2m}{ci_high}{0.084}
\setresult{v036_pair_seattle_sim3_fscore_2m}{improved_n}{78}
\setresult{v036_pair_seattle_sim3_fscore_2m}{locations}{90}
\setresult{v036_pair_seattle_sim3_fscore_2m}{reduction_pct}{9.7}
\setresult{v036_joint_us3d_independent_se3}{reference_building_m}{3.419}
\setresult{v036_joint_us3d_independent_se3}{group_building_m}{3.379}
\setresult{v036_joint_us3d_independent_se3}{group_all_m}{3.338}
\setresult{v036_joint_us3d_independent_se3}{reference_fit_building_m}{3.251}
\setresult{v036_joint_us3d_independent_se3}{accuracy_m}{1.581}
\setresult{v036_joint_us3d_independent_se3}{completeness_m}{1.397}
\setresult{v036_joint_us3d_independent_se3}{precision_0.5m}{0.256}
\setresult{v036_joint_us3d_independent_se3}{coverage_0.5m}{0.378}
\setresult{v036_joint_us3d_independent_se3}{fscore_0.5m}{0.304}
\setresult{v036_joint_us3d_independent_se3}{precision_1m}{0.484}
\setresult{v036_joint_us3d_independent_se3}{coverage_1m}{0.588}
\setresult{v036_joint_us3d_independent_se3}{fscore_1m}{0.530}
\setresult{v036_joint_us3d_independent_se3}{precision_2m}{0.742}
\setresult{v036_joint_us3d_independent_se3}{coverage_2m}{0.788}
\setresult{v036_joint_us3d_independent_se3}{fscore_2m}{0.763}
\setresult{v036_joint_us3d_joint_se3}{reference_building_m}{2.119}
\setresult{v036_joint_us3d_joint_se3}{group_building_m}{2.130}
\setresult{v036_joint_us3d_joint_se3}{group_all_m}{2.704}
\setresult{v036_joint_us3d_joint_se3}{reference_fit_building_m}{2.087}
\setresult{v036_joint_us3d_joint_se3}{accuracy_m}{1.267}
\setresult{v036_joint_us3d_joint_se3}{completeness_m}{1.421}
\setresult{v036_joint_us3d_joint_se3}{precision_0.5m}{0.312}
\setresult{v036_joint_us3d_joint_se3}{coverage_0.5m}{0.377}
\setresult{v036_joint_us3d_joint_se3}{fscore_0.5m}{0.341}
\setresult{v036_joint_us3d_joint_se3}{precision_1m}{0.569}
\setresult{v036_joint_us3d_joint_se3}{coverage_1m}{0.582}
\setresult{v036_joint_us3d_joint_se3}{fscore_1m}{0.575}
\setresult{v036_joint_us3d_joint_se3}{precision_2m}{0.817}
\setresult{v036_joint_us3d_joint_se3}{coverage_2m}{0.780}
\setresult{v036_joint_us3d_joint_se3}{fscore_2m}{0.797}
\setresult{v036_pair_us3d_se3_reference_building_m}{gain}{1.300}
\setresult{v036_pair_us3d_se3_reference_building_m}{ci_low}{1.148}
\setresult{v036_pair_us3d_se3_reference_building_m}{ci_high}{1.468}
\setresult{v036_pair_us3d_se3_reference_building_m}{improved_n}{258}
\setresult{v036_pair_us3d_se3_reference_building_m}{locations}{262}
\setresult{v036_pair_us3d_se3_reference_building_m}{reduction_pct}{38.0}
\setresult{v036_pair_us3d_se3_group_building_m}{gain}{1.249}
\setresult{v036_pair_us3d_se3_group_building_m}{ci_low}{1.114}
\setresult{v036_pair_us3d_se3_group_building_m}{ci_high}{1.393}
\setresult{v036_pair_us3d_se3_group_building_m}{improved_n}{261}
\setresult{v036_pair_us3d_se3_group_building_m}{locations}{262}
\setresult{v036_pair_us3d_se3_group_building_m}{reduction_pct}{37.0}
\setresult{v036_pair_us3d_se3_group_all_m}{gain}{0.634}
\setresult{v036_pair_us3d_se3_group_all_m}{ci_low}{0.557}
\setresult{v036_pair_us3d_se3_group_all_m}{ci_high}{0.721}
\setresult{v036_pair_us3d_se3_group_all_m}{improved_n}{256}
\setresult{v036_pair_us3d_se3_group_all_m}{locations}{262}
\setresult{v036_pair_us3d_se3_group_all_m}{reduction_pct}{19.0}
\setresult{v036_pair_us3d_se3_reference_fit_building_m}{gain}{1.164}
\setresult{v036_pair_us3d_se3_reference_fit_building_m}{ci_low}{1.036}
\setresult{v036_pair_us3d_se3_reference_fit_building_m}{ci_high}{1.301}
\setresult{v036_pair_us3d_se3_reference_fit_building_m}{improved_n}{258}
\setresult{v036_pair_us3d_se3_reference_fit_building_m}{locations}{262}
\setresult{v036_pair_us3d_se3_reference_fit_building_m}{reduction_pct}{35.8}
\setresult{v036_pair_us3d_se3_accuracy_m}{gain}{0.314}
\setresult{v036_pair_us3d_se3_accuracy_m}{ci_low}{0.277}
\setresult{v036_pair_us3d_se3_accuracy_m}{ci_high}{0.352}
\setresult{v036_pair_us3d_se3_accuracy_m}{improved_n}{254}
\setresult{v036_pair_us3d_se3_accuracy_m}{locations}{262}
\setresult{v036_pair_us3d_se3_accuracy_m}{reduction_pct}{19.9}
\setresult{v036_pair_us3d_se3_completeness_m}{gain}{-0.024}
\setresult{v036_pair_us3d_se3_completeness_m}{ci_low}{-0.050}
\setresult{v036_pair_us3d_se3_completeness_m}{ci_high}{0.002}
\setresult{v036_pair_us3d_se3_completeness_m}{improved_n}{81}
\setresult{v036_pair_us3d_se3_completeness_m}{locations}{262}
\setresult{v036_pair_us3d_se3_completeness_m}{reduction_pct}{-1.7}
\setresult{v036_pair_us3d_se3_precision_0.5m}{gain}{0.056}
\setresult{v036_pair_us3d_se3_precision_0.5m}{ci_low}{0.051}
\setresult{v036_pair_us3d_se3_precision_0.5m}{ci_high}{0.061}
\setresult{v036_pair_us3d_se3_precision_0.5m}{improved_n}{248}
\setresult{v036_pair_us3d_se3_precision_0.5m}{locations}{262}
\setresult{v036_pair_us3d_se3_precision_0.5m}{reduction_pct}{21.9}
\setresult{v036_pair_us3d_se3_coverage_0.5m}{gain}{-0.001}
\setresult{v036_pair_us3d_se3_coverage_0.5m}{ci_low}{-0.007}
\setresult{v036_pair_us3d_se3_coverage_0.5m}{ci_high}{0.005}
\setresult{v036_pair_us3d_se3_coverage_0.5m}{improved_n}{124}
\setresult{v036_pair_us3d_se3_coverage_0.5m}{locations}{262}
\setresult{v036_pair_us3d_se3_coverage_0.5m}{reduction_pct}{-0.4}
\setresult{v036_pair_us3d_se3_fscore_0.5m}{gain}{0.037}
\setresult{v036_pair_us3d_se3_fscore_0.5m}{ci_low}{0.031}
\setresult{v036_pair_us3d_se3_fscore_0.5m}{ci_high}{0.042}
\setresult{v036_pair_us3d_se3_fscore_0.5m}{improved_n}{211}
\setresult{v036_pair_us3d_se3_fscore_0.5m}{locations}{262}
\setresult{v036_pair_us3d_se3_fscore_0.5m}{reduction_pct}{12.0}
\setresult{v036_pair_us3d_se3_precision_1m}{gain}{0.084}
\setresult{v036_pair_us3d_se3_precision_1m}{ci_low}{0.078}
\setresult{v036_pair_us3d_se3_precision_1m}{ci_high}{0.091}
\setresult{v036_pair_us3d_se3_precision_1m}{improved_n}{255}
\setresult{v036_pair_us3d_se3_precision_1m}{locations}{262}
\setresult{v036_pair_us3d_se3_precision_1m}{reduction_pct}{17.4}
\setresult{v036_pair_us3d_se3_coverage_1m}{gain}{-0.006}
\setresult{v036_pair_us3d_se3_coverage_1m}{ci_low}{-0.013}
\setresult{v036_pair_us3d_se3_coverage_1m}{ci_high}{-0.000}
\setresult{v036_pair_us3d_se3_coverage_1m}{improved_n}{89}
\setresult{v036_pair_us3d_se3_coverage_1m}{locations}{262}
\setresult{v036_pair_us3d_se3_coverage_1m}{reduction_pct}{-1.1}
\setresult{v036_pair_us3d_se3_fscore_1m}{gain}{0.045}
\setresult{v036_pair_us3d_se3_fscore_1m}{ci_low}{0.039}
\setresult{v036_pair_us3d_se3_fscore_1m}{ci_high}{0.052}
\setresult{v036_pair_us3d_se3_fscore_1m}{improved_n}{225}
\setresult{v036_pair_us3d_se3_fscore_1m}{locations}{262}
\setresult{v036_pair_us3d_se3_fscore_1m}{reduction_pct}{8.5}
\setresult{v036_pair_us3d_se3_precision_2m}{gain}{0.075}
\setresult{v036_pair_us3d_se3_precision_2m}{ci_low}{0.069}
\setresult{v036_pair_us3d_se3_precision_2m}{ci_high}{0.082}
\setresult{v036_pair_us3d_se3_precision_2m}{improved_n}{254}
\setresult{v036_pair_us3d_se3_precision_2m}{locations}{262}
\setresult{v036_pair_us3d_se3_precision_2m}{reduction_pct}{10.2}
\setresult{v036_pair_us3d_se3_coverage_2m}{gain}{-0.008}
\setresult{v036_pair_us3d_se3_coverage_2m}{ci_low}{-0.013}
\setresult{v036_pair_us3d_se3_coverage_2m}{ci_high}{-0.003}
\setresult{v036_pair_us3d_se3_coverage_2m}{improved_n}{82}
\setresult{v036_pair_us3d_se3_coverage_2m}{locations}{262}
\setresult{v036_pair_us3d_se3_coverage_2m}{reduction_pct}{-1.0}
\setresult{v036_pair_us3d_se3_fscore_2m}{gain}{0.035}
\setresult{v036_pair_us3d_se3_fscore_2m}{ci_low}{0.029}
\setresult{v036_pair_us3d_se3_fscore_2m}{ci_high}{0.041}
\setresult{v036_pair_us3d_se3_fscore_2m}{improved_n}{228}
\setresult{v036_pair_us3d_se3_fscore_2m}{locations}{262}
\setresult{v036_pair_us3d_se3_fscore_2m}{reduction_pct}{4.5}
\setresult{v036_joint_us3d_independent_sim3}{reference_building_m}{3.407}
\setresult{v036_joint_us3d_independent_sim3}{group_building_m}{3.378}
\setresult{v036_joint_us3d_independent_sim3}{group_all_m}{3.341}
\setresult{v036_joint_us3d_independent_sim3}{reference_fit_building_m}{3.225}
\setresult{v036_joint_us3d_independent_sim3}{accuracy_m}{1.579}
\setresult{v036_joint_us3d_independent_sim3}{completeness_m}{1.392}
\setresult{v036_joint_us3d_independent_sim3}{precision_0.5m}{0.256}
\setresult{v036_joint_us3d_independent_sim3}{coverage_0.5m}{0.378}
\setresult{v036_joint_us3d_independent_sim3}{fscore_0.5m}{0.304}
\setresult{v036_joint_us3d_independent_sim3}{precision_1m}{0.485}
\setresult{v036_joint_us3d_independent_sim3}{coverage_1m}{0.588}
\setresult{v036_joint_us3d_independent_sim3}{fscore_1m}{0.530}
\setresult{v036_joint_us3d_independent_sim3}{precision_2m}{0.742}
\setresult{v036_joint_us3d_independent_sim3}{coverage_2m}{0.788}
\setresult{v036_joint_us3d_independent_sim3}{fscore_2m}{0.763}
\setresult{v036_joint_us3d_joint_sim3}{reference_building_m}{2.113}
\setresult{v036_joint_us3d_joint_sim3}{group_building_m}{2.124}
\setresult{v036_joint_us3d_joint_sim3}{group_all_m}{2.702}
\setresult{v036_joint_us3d_joint_sim3}{reference_fit_building_m}{2.075}
\setresult{v036_joint_us3d_joint_sim3}{accuracy_m}{1.264}
\setresult{v036_joint_us3d_joint_sim3}{completeness_m}{1.417}
\setresult{v036_joint_us3d_joint_sim3}{precision_0.5m}{0.312}
\setresult{v036_joint_us3d_joint_sim3}{coverage_0.5m}{0.377}
\setresult{v036_joint_us3d_joint_sim3}{fscore_0.5m}{0.341}
\setresult{v036_joint_us3d_joint_sim3}{precision_1m}{0.569}
\setresult{v036_joint_us3d_joint_sim3}{coverage_1m}{0.582}
\setresult{v036_joint_us3d_joint_sim3}{fscore_1m}{0.575}
\setresult{v036_joint_us3d_joint_sim3}{precision_2m}{0.818}
\setresult{v036_joint_us3d_joint_sim3}{coverage_2m}{0.780}
\setresult{v036_joint_us3d_joint_sim3}{fscore_2m}{0.798}
\setresult{v036_pair_us3d_sim3_reference_building_m}{gain}{1.294}
\setresult{v036_pair_us3d_sim3_reference_building_m}{ci_low}{1.144}
\setresult{v036_pair_us3d_sim3_reference_building_m}{ci_high}{1.458}
\setresult{v036_pair_us3d_sim3_reference_building_m}{improved_n}{258}
\setresult{v036_pair_us3d_sim3_reference_building_m}{locations}{262}
\setresult{v036_pair_us3d_sim3_reference_building_m}{reduction_pct}{38.0}
\setresult{v036_pair_us3d_sim3_group_building_m}{gain}{1.254}
\setresult{v036_pair_us3d_sim3_group_building_m}{ci_low}{1.115}
\setresult{v036_pair_us3d_sim3_group_building_m}{ci_high}{1.403}
\setresult{v036_pair_us3d_sim3_group_building_m}{improved_n}{261}
\setresult{v036_pair_us3d_sim3_group_building_m}{locations}{262}
\setresult{v036_pair_us3d_sim3_group_building_m}{reduction_pct}{37.1}
\setresult{v036_pair_us3d_sim3_group_all_m}{gain}{0.639}
\setresult{v036_pair_us3d_sim3_group_all_m}{ci_low}{0.560}
\setresult{v036_pair_us3d_sim3_group_all_m}{ci_high}{0.730}
\setresult{v036_pair_us3d_sim3_group_all_m}{improved_n}{256}
\setresult{v036_pair_us3d_sim3_group_all_m}{locations}{262}
\setresult{v036_pair_us3d_sim3_group_all_m}{reduction_pct}{19.1}
\setresult{v036_pair_us3d_sim3_reference_fit_building_m}{gain}{1.150}
\setresult{v036_pair_us3d_sim3_reference_fit_building_m}{ci_low}{1.026}
\setresult{v036_pair_us3d_sim3_reference_fit_building_m}{ci_high}{1.285}
\setresult{v036_pair_us3d_sim3_reference_fit_building_m}{improved_n}{258}
\setresult{v036_pair_us3d_sim3_reference_fit_building_m}{locations}{262}
\setresult{v036_pair_us3d_sim3_reference_fit_building_m}{reduction_pct}{35.7}
\setresult{v036_pair_us3d_sim3_accuracy_m}{gain}{0.315}
\setresult{v036_pair_us3d_sim3_accuracy_m}{ci_low}{0.277}
\setresult{v036_pair_us3d_sim3_accuracy_m}{ci_high}{0.353}
\setresult{v036_pair_us3d_sim3_accuracy_m}{improved_n}{253}
\setresult{v036_pair_us3d_sim3_accuracy_m}{locations}{262}
\setresult{v036_pair_us3d_sim3_accuracy_m}{reduction_pct}{19.9}
\setresult{v036_pair_us3d_sim3_completeness_m}{gain}{-0.024}
\setresult{v036_pair_us3d_sim3_completeness_m}{ci_low}{-0.051}
\setresult{v036_pair_us3d_sim3_completeness_m}{ci_high}{0.002}
\setresult{v036_pair_us3d_sim3_completeness_m}{improved_n}{82}
\setresult{v036_pair_us3d_sim3_completeness_m}{locations}{262}
\setresult{v036_pair_us3d_sim3_completeness_m}{reduction_pct}{-1.8}
\setresult{v036_pair_us3d_sim3_precision_0.5m}{gain}{0.056}
\setresult{v036_pair_us3d_sim3_precision_0.5m}{ci_low}{0.051}
\setresult{v036_pair_us3d_sim3_precision_0.5m}{ci_high}{0.062}
\setresult{v036_pair_us3d_sim3_precision_0.5m}{improved_n}{249}
\setresult{v036_pair_us3d_sim3_precision_0.5m}{locations}{262}
\setresult{v036_pair_us3d_sim3_precision_0.5m}{reduction_pct}{22.0}
\setresult{v036_pair_us3d_sim3_coverage_0.5m}{gain}{-0.001}
\setresult{v036_pair_us3d_sim3_coverage_0.5m}{ci_low}{-0.007}
\setresult{v036_pair_us3d_sim3_coverage_0.5m}{ci_high}{0.005}
\setresult{v036_pair_us3d_sim3_coverage_0.5m}{improved_n}{122}
\setresult{v036_pair_us3d_sim3_coverage_0.5m}{locations}{262}
\setresult{v036_pair_us3d_sim3_coverage_0.5m}{reduction_pct}{-0.3}
\setresult{v036_pair_us3d_sim3_fscore_0.5m}{gain}{0.037}
\setresult{v036_pair_us3d_sim3_fscore_0.5m}{ci_low}{0.031}
\setresult{v036_pair_us3d_sim3_fscore_0.5m}{ci_high}{0.043}
\setresult{v036_pair_us3d_sim3_fscore_0.5m}{improved_n}{211}
\setresult{v036_pair_us3d_sim3_fscore_0.5m}{locations}{262}
\setresult{v036_pair_us3d_sim3_fscore_0.5m}{reduction_pct}{12.1}
\setresult{v036_pair_us3d_sim3_precision_1m}{gain}{0.085}
\setresult{v036_pair_us3d_sim3_precision_1m}{ci_low}{0.078}
\setresult{v036_pair_us3d_sim3_precision_1m}{ci_high}{0.092}
\setresult{v036_pair_us3d_sim3_precision_1m}{improved_n}{255}
\setresult{v036_pair_us3d_sim3_precision_1m}{locations}{262}
\setresult{v036_pair_us3d_sim3_precision_1m}{reduction_pct}{17.5}
\setresult{v036_pair_us3d_sim3_coverage_1m}{gain}{-0.006}
\setresult{v036_pair_us3d_sim3_coverage_1m}{ci_low}{-0.012}
\setresult{v036_pair_us3d_sim3_coverage_1m}{ci_high}{0.000}
\setresult{v036_pair_us3d_sim3_coverage_1m}{improved_n}{90}
\setresult{v036_pair_us3d_sim3_coverage_1m}{locations}{262}
\setresult{v036_pair_us3d_sim3_coverage_1m}{reduction_pct}{-1.0}
\setresult{v036_pair_us3d_sim3_fscore_1m}{gain}{0.046}
\setresult{v036_pair_us3d_sim3_fscore_1m}{ci_low}{0.039}
\setresult{v036_pair_us3d_sim3_fscore_1m}{ci_high}{0.052}
\setresult{v036_pair_us3d_sim3_fscore_1m}{improved_n}{225}
\setresult{v036_pair_us3d_sim3_fscore_1m}{locations}{262}
\setresult{v036_pair_us3d_sim3_fscore_1m}{reduction_pct}{8.6}
\setresult{v036_pair_us3d_sim3_precision_2m}{gain}{0.076}
\setresult{v036_pair_us3d_sim3_precision_2m}{ci_low}{0.069}
\setresult{v036_pair_us3d_sim3_precision_2m}{ci_high}{0.083}
\setresult{v036_pair_us3d_sim3_precision_2m}{improved_n}{254}
\setresult{v036_pair_us3d_sim3_precision_2m}{locations}{262}
\setresult{v036_pair_us3d_sim3_precision_2m}{reduction_pct}{10.2}
\setresult{v036_pair_us3d_sim3_coverage_2m}{gain}{-0.008}
\setresult{v036_pair_us3d_sim3_coverage_2m}{ci_low}{-0.013}
\setresult{v036_pair_us3d_sim3_coverage_2m}{ci_high}{-0.002}
\setresult{v036_pair_us3d_sim3_coverage_2m}{improved_n}{82}
\setresult{v036_pair_us3d_sim3_coverage_2m}{locations}{262}
\setresult{v036_pair_us3d_sim3_coverage_2m}{reduction_pct}{-1.0}
\setresult{v036_pair_us3d_sim3_fscore_2m}{gain}{0.035}
\setresult{v036_pair_us3d_sim3_fscore_2m}{ci_low}{0.029}
\setresult{v036_pair_us3d_sim3_fscore_2m}{ci_high}{0.041}
\setresult{v036_pair_us3d_sim3_fscore_2m}{improved_n}{228}
\setresult{v036_pair_us3d_sim3_fscore_2m}{locations}{262}
\setresult{v036_pair_us3d_sim3_fscore_2m}{reduction_pct}{4.6}

%% file: results/result_values_v037.tex
\setresult{v037_free_seattle_s4_n1}{se3}{6.599}
\setresult{v037_free_seattle_s4_n1}{sim3}{6.575}
\setresult{v037_free_seattle_s4_n1}{normal}{37.243}
\setresult{v037_free_seattle_s4_n1}{coverage_pct}{91.0}
\setresult{v037_free_seattle_s4_n1}{scale_pct}{1.2}
\setresult{v037_free_seattle_s4_n1}{locations}{90}
\setresult{v037_free_seattle_s4_n1}{targets}{180}
\setresult{v037_region_free_seattle_s4_n1}{se3_all}{5.657}
\setresult{v037_region_free_seattle_s4_n1}{se3_building}{6.599}
\setresult{v037_region_free_seattle_s4_n1}{se3_nonbuilding}{4.349}
\setresult{v037_region_free_seattle_s4_n1}{sim3_all}{5.620}
\setresult{v037_region_free_seattle_s4_n1}{sim3_building}{6.575}
\setresult{v037_region_free_seattle_s4_n1}{sim3_nonbuilding}{4.296}
\setresult{v037_free_seattle_s4_n2}{se3}{5.270}
\setresult{v037_free_seattle_s4_n2}{sim3}{5.245}
\setresult{v037_free_seattle_s4_n2}{normal}{37.043}
\setresult{v037_free_seattle_s4_n2}{coverage_pct}{91.0}
\setresult{v037_free_seattle_s4_n2}{scale_pct}{1.0}
\setresult{v037_free_seattle_s4_n2}{locations}{90}
\setresult{v037_free_seattle_s4_n2}{targets}{180}
\setresult{v037_region_free_seattle_s4_n2}{se3_all}{4.640}
\setresult{v037_region_free_seattle_s4_n2}{se3_building}{5.270}
\setresult{v037_region_free_seattle_s4_n2}{se3_nonbuilding}{3.845}
\setresult{v037_region_free_seattle_s4_n2}{sim3_all}{4.608}
\setresult{v037_region_free_seattle_s4_n2}{sim3_building}{5.245}
\setresult{v037_region_free_seattle_s4_n2}{sim3_nonbuilding}{3.800}
\setresult{v037_free_seattle_s4_n4}{se3}{4.939}
\setresult{v037_free_seattle_s4_n4}{sim3}{4.916}
\setresult{v037_free_seattle_s4_n4}{normal}{37.148}
\setresult{v037_free_seattle_s4_n4}{coverage_pct}{91.0}
\setresult{v037_free_seattle_s4_n4}{scale_pct}{1.0}
\setresult{v037_free_seattle_s4_n4}{locations}{90}
\setresult{v037_free_seattle_s4_n4}{targets}{180}
\setresult{v037_region_free_seattle_s4_n4}{se3_all}{4.428}
\setresult{v037_region_free_seattle_s4_n4}{se3_building}{4.939}
\setresult{v037_region_free_seattle_s4_n4}{se3_nonbuilding}{3.748}
\setresult{v037_region_free_seattle_s4_n4}{sim3_all}{4.395}
\setresult{v037_region_free_seattle_s4_n4}{sim3_building}{4.916}
\setresult{v037_region_free_seattle_s4_n4}{sim3_nonbuilding}{3.694}
\setresult{v037_free_seattle_s6_n1}{se3}{6.197}
\setresult{v037_free_seattle_s6_n1}{sim3}{6.170}
\setresult{v037_free_seattle_s6_n1}{normal}{36.775}
\setresult{v037_free_seattle_s6_n1}{coverage_pct}{91.0}
\setresult{v037_free_seattle_s6_n1}{scale_pct}{1.1}
\setresult{v037_free_seattle_s6_n1}{locations}{86}
\setresult{v037_free_seattle_s6_n1}{targets}{172}
\setresult{v037_region_free_seattle_s6_n1}{se3_all}{5.307}
\setresult{v037_region_free_seattle_s6_n1}{se3_building}{6.197}
\setresult{v037_region_free_seattle_s6_n1}{se3_nonbuilding}{4.140}
\setresult{v037_region_free_seattle_s6_n1}{sim3_all}{5.269}
\setresult{v037_region_free_seattle_s6_n1}{sim3_building}{6.170}
\setresult{v037_region_free_seattle_s6_n1}{sim3_nonbuilding}{4.090}
\setresult{v037_free_seattle_s6_n2}{se3}{5.030}
\setresult{v037_free_seattle_s6_n2}{sim3}{5.002}
\setresult{v037_free_seattle_s6_n2}{normal}{36.527}
\setresult{v037_free_seattle_s6_n2}{coverage_pct}{91.0}
\setresult{v037_free_seattle_s6_n2}{scale_pct}{1.0}
\setresult{v037_free_seattle_s6_n2}{locations}{86}
\setresult{v037_free_seattle_s6_n2}{targets}{172}
\setresult{v037_region_free_seattle_s6_n2}{se3_all}{4.427}
\setresult{v037_region_free_seattle_s6_n2}{se3_building}{5.030}
\setresult{v037_region_free_seattle_s6_n2}{se3_nonbuilding}{3.714}
\setresult{v037_region_free_seattle_s6_n2}{sim3_all}{4.393}
\setresult{v037_region_free_seattle_s6_n2}{sim3_building}{5.002}
\setresult{v037_region_free_seattle_s6_n2}{sim3_nonbuilding}{3.669}
\setresult{v037_free_seattle_s6_n4}{se3}{4.697}
\setresult{v037_free_seattle_s6_n4}{sim3}{4.675}
\setresult{v037_free_seattle_s6_n4}{normal}{36.613}
\setresult{v037_free_seattle_s6_n4}{coverage_pct}{91.0}
\setresult{v037_free_seattle_s6_n4}{scale_pct}{1.0}
\setresult{v037_free_seattle_s6_n4}{locations}{86}
\setresult{v037_free_seattle_s6_n4}{targets}{172}
\setresult{v037_region_free_seattle_s6_n4}{se3_all}{4.217}
\setresult{v037_region_free_seattle_s6_n4}{se3_building}{4.697}
\setresult{v037_region_free_seattle_s6_n4}{se3_nonbuilding}{3.631}
\setresult{v037_region_free_seattle_s6_n4}{sim3_all}{4.183}
\setresult{v037_region_free_seattle_s6_n4}{sim3_building}{4.675}
\setresult{v037_region_free_seattle_s6_n4}{sim3_nonbuilding}{3.571}
\setresult{v037_free_seattle_s6_n6}{se3}{4.523}
\setresult{v037_free_seattle_s6_n6}{sim3}{4.505}
\setresult{v037_free_seattle_s6_n6}{normal}{36.659}
\setresult{v037_free_seattle_s6_n6}{coverage_pct}{91.0}
\setresult{v037_free_seattle_s6_n6}{scale_pct}{0.9}
\setresult{v037_free_seattle_s6_n6}{locations}{86}
\setresult{v037_free_seattle_s6_n6}{targets}{172}
\setresult{v037_region_free_seattle_s6_n6}{se3_all}{4.084}
\setresult{v037_region_free_seattle_s6_n6}{se3_building}{4.523}
\setresult{v037_region_free_seattle_s6_n6}{se3_nonbuilding}{3.557}
\setresult{v037_region_free_seattle_s6_n6}{sim3_all}{4.055}
\setresult{v037_region_free_seattle_s6_n6}{sim3_building}{4.505}
\setresult{v037_region_free_seattle_s6_n6}{sim3_nonbuilding}{3.499}
\setresult{v037_free_synthetic_s4_n1}{se3}{6.735}
\setresult{v037_free_synthetic_s4_n1}{sim3}{6.690}
\setresult{v037_free_synthetic_s4_n1}{normal}{41.740}
\setresult{v037_free_synthetic_s4_n1}{coverage_pct}{88.7}
\setresult{v037_free_synthetic_s4_n1}{scale_pct}{1.4}
\setresult{v037_free_synthetic_s4_n1}{locations}{30}
\setresult{v037_free_synthetic_s4_n1}{targets}{60}
\setresult{v037_region_free_synthetic_s4_n1}{se3_all}{5.815}
\setresult{v037_region_free_synthetic_s4_n1}{se3_building}{6.735}
\setresult{v037_region_free_synthetic_s4_n1}{se3_nonbuilding}{4.640}
\setresult{v037_region_free_synthetic_s4_n1}{sim3_all}{5.749}
\setresult{v037_region_free_synthetic_s4_n1}{sim3_building}{6.690}
\setresult{v037_region_free_synthetic_s4_n1}{sim3_nonbuilding}{4.511}
\setresult{v037_free_synthetic_s4_n2}{se3}{5.204}
\setresult{v037_free_synthetic_s4_n2}{sim3}{5.178}
\setresult{v037_free_synthetic_s4_n2}{normal}{41.447}
\setresult{v037_free_synthetic_s4_n2}{coverage_pct}{88.7}
\setresult{v037_free_synthetic_s4_n2}{scale_pct}{1.4}
\setresult{v037_free_synthetic_s4_n2}{locations}{30}
\setresult{v037_free_synthetic_s4_n2}{targets}{60}
\setresult{v037_region_free_synthetic_s4_n2}{se3_all}{4.690}
\setresult{v037_region_free_synthetic_s4_n2}{se3_building}{5.204}
\setresult{v037_region_free_synthetic_s4_n2}{se3_nonbuilding}{4.063}
\setresult{v037_region_free_synthetic_s4_n2}{sim3_all}{4.648}
\setresult{v037_region_free_synthetic_s4_n2}{sim3_building}{5.178}
\setresult{v037_region_free_synthetic_s4_n2}{sim3_nonbuilding}{3.984}
\setresult{v037_free_synthetic_s4_n4}{se3}{4.886}
\setresult{v037_free_synthetic_s4_n4}{sim3}{4.848}
\setresult{v037_free_synthetic_s4_n4}{normal}{41.750}
\setresult{v037_free_synthetic_s4_n4}{coverage_pct}{88.7}
\setresult{v037_free_synthetic_s4_n4}{scale_pct}{1.2}
\setresult{v037_free_synthetic_s4_n4}{locations}{30}
\setresult{v037_free_synthetic_s4_n4}{targets}{60}
\setresult{v037_region_free_synthetic_s4_n4}{se3_all}{4.352}
\setresult{v037_region_free_synthetic_s4_n4}{se3_building}{4.886}
\setresult{v037_region_free_synthetic_s4_n4}{se3_nonbuilding}{3.644}
\setresult{v037_region_free_synthetic_s4_n4}{sim3_all}{4.326}
\setresult{v037_region_free_synthetic_s4_n4}{sim3_building}{4.848}
\setresult{v037_region_free_synthetic_s4_n4}{sim3_nonbuilding}{3.620}
\setresult{v037_free_us3d_s2_n1}{se3}{3.627}
\setresult{v037_free_us3d_s2_n1}{sim3}{3.569}
\setresult{v037_free_us3d_s2_n1}{normal}{36.127}
\setresult{v037_free_us3d_s2_n1}{coverage_pct}{83.7}
\setresult{v037_free_us3d_s2_n1}{scale_pct}{0.6}
\setresult{v037_free_us3d_s2_n1}{locations}{384}
\setresult{v037_free_us3d_s2_n1}{targets}{768}
\setresult{v037_region_free_us3d_s2_n1}{se3_all}{3.498}
\setresult{v037_region_free_us3d_s2_n1}{se3_building}{3.627}
\setresult{v037_region_free_us3d_s2_n1}{se3_nonbuilding}{3.426}
\setresult{v037_region_free_us3d_s2_n1}{sim3_all}{3.447}
\setresult{v037_region_free_us3d_s2_n1}{sim3_building}{3.569}
\setresult{v037_region_free_us3d_s2_n1}{sim3_nonbuilding}{3.374}
\setresult{v037_free_us3d_s2_n2}{se3}{3.128}
\setresult{v037_free_us3d_s2_n2}{sim3}{3.091}
\setresult{v037_free_us3d_s2_n2}{normal}{36.050}
\setresult{v037_free_us3d_s2_n2}{coverage_pct}{83.7}
\setresult{v037_free_us3d_s2_n2}{scale_pct}{0.5}
\setresult{v037_free_us3d_s2_n2}{locations}{384}
\setresult{v037_free_us3d_s2_n2}{targets}{768}
\setresult{v037_region_free_us3d_s2_n2}{se3_all}{3.241}
\setresult{v037_region_free_us3d_s2_n2}{se3_building}{3.128}
\setresult{v037_region_free_us3d_s2_n2}{se3_nonbuilding}{3.240}
\setresult{v037_region_free_us3d_s2_n2}{sim3_all}{3.210}
\setresult{v037_region_free_us3d_s2_n2}{sim3_building}{3.091}
\setresult{v037_region_free_us3d_s2_n2}{sim3_nonbuilding}{3.208}
\setresult{v037_free_us3d_s4_n1}{se3}{3.738}
\setresult{v037_free_us3d_s4_n1}{sim3}{3.671}
\setresult{v037_free_us3d_s4_n1}{normal}{35.982}
\setresult{v037_free_us3d_s4_n1}{coverage_pct}{82.6}
\setresult{v037_free_us3d_s4_n1}{scale_pct}{0.6}
\setresult{v037_free_us3d_s4_n1}{locations}{262}
\setresult{v037_free_us3d_s4_n1}{targets}{524}
\setresult{v037_region_free_us3d_s4_n1}{se3_all}{3.542}
\setresult{v037_region_free_us3d_s4_n1}{se3_building}{3.738}
\setresult{v037_region_free_us3d_s4_n1}{se3_nonbuilding}{3.445}
\setresult{v037_region_free_us3d_s4_n1}{sim3_all}{3.490}
\setresult{v037_region_free_us3d_s4_n1}{sim3_building}{3.671}
\setresult{v037_region_free_us3d_s4_n1}{sim3_nonbuilding}{3.392}
\setresult{v037_free_us3d_s4_n2}{se3}{3.203}
\setresult{v037_free_us3d_s4_n2}{sim3}{3.161}
\setresult{v037_free_us3d_s4_n2}{normal}{35.929}
\setresult{v037_free_us3d_s4_n2}{coverage_pct}{82.6}
\setresult{v037_free_us3d_s4_n2}{scale_pct}{0.5}
\setresult{v037_free_us3d_s4_n2}{locations}{262}
\setresult{v037_free_us3d_s4_n2}{targets}{524}
\setresult{v037_region_free_us3d_s4_n2}{se3_all}{3.266}
\setresult{v037_region_free_us3d_s4_n2}{se3_building}{3.203}
\setresult{v037_region_free_us3d_s4_n2}{se3_nonbuilding}{3.250}
\setresult{v037_region_free_us3d_s4_n2}{sim3_all}{3.232}
\setresult{v037_region_free_us3d_s4_n2}{sim3_building}{3.161}
\setresult{v037_region_free_us3d_s4_n2}{sim3_nonbuilding}{3.215}
\setresult{v037_free_us3d_s4_n4}{se3}{2.995}
\setresult{v037_free_us3d_s4_n4}{sim3}{2.966}
\setresult{v037_free_us3d_s4_n4}{normal}{36.087}
\setresult{v037_free_us3d_s4_n4}{coverage_pct}{82.6}
\setresult{v037_free_us3d_s4_n4}{scale_pct}{0.4}
\setresult{v037_free_us3d_s4_n4}{locations}{262}
\setresult{v037_free_us3d_s4_n4}{targets}{524}
\setresult{v037_region_free_us3d_s4_n4}{se3_all}{3.137}
\setresult{v037_region_free_us3d_s4_n4}{se3_building}{2.995}
\setresult{v037_region_free_us3d_s4_n4}{se3_nonbuilding}{3.137}
\setresult{v037_region_free_us3d_s4_n4}{sim3_all}{3.114}
\setresult{v037_region_free_us3d_s4_n4}{sim3_building}{2.966}
\setresult{v037_region_free_us3d_s4_n4}{sim3_nonbuilding}{3.117}
\setresult{v037_free_us3d_s6_n1}{se3}{3.712}
\setresult{v037_free_us3d_s6_n1}{sim3}{3.647}
\setresult{v037_free_us3d_s6_n1}{normal}{35.943}
\setresult{v037_free_us3d_s6_n1}{coverage_pct}{82.3}
\setresult{v037_free_us3d_s6_n1}{scale_pct}{0.6}
\setresult{v037_free_us3d_s6_n1}{locations}{235}
\setresult{v037_free_us3d_s6_n1}{targets}{470}
\setresult{v037_region_free_us3d_s6_n1}{se3_all}{3.506}
\setresult{v037_region_free_us3d_s6_n1}{se3_building}{3.712}
\setresult{v037_region_free_us3d_s6_n1}{se3_nonbuilding}{3.417}
\setresult{v037_region_free_us3d_s6_n1}{sim3_all}{3.454}
\setresult{v037_region_free_us3d_s6_n1}{sim3_building}{3.647}
\setresult{v037_region_free_us3d_s6_n1}{sim3_nonbuilding}{3.364}
\setresult{v037_free_us3d_s6_n2}{se3}{3.179}
\setresult{v037_free_us3d_s6_n2}{sim3}{3.134}
\setresult{v037_free_us3d_s6_n2}{normal}{35.886}
\setresult{v037_free_us3d_s6_n2}{coverage_pct}{82.3}
\setresult{v037_free_us3d_s6_n2}{scale_pct}{0.5}
\setresult{v037_free_us3d_s6_n2}{locations}{235}
\setresult{v037_free_us3d_s6_n2}{targets}{470}
\setresult{v037_region_free_us3d_s6_n2}{se3_all}{3.230}
\setresult{v037_region_free_us3d_s6_n2}{se3_building}{3.179}
\setresult{v037_region_free_us3d_s6_n2}{se3_nonbuilding}{3.224}
\setresult{v037_region_free_us3d_s6_n2}{sim3_all}{3.195}
\setresult{v037_region_free_us3d_s6_n2}{sim3_building}{3.134}
\setresult{v037_region_free_us3d_s6_n2}{sim3_nonbuilding}{3.187}
\setresult{v037_free_us3d_s6_n4}{se3}{2.960}
\setresult{v037_free_us3d_s6_n4}{sim3}{2.932}
\setresult{v037_free_us3d_s6_n4}{normal}{36.054}
\setresult{v037_free_us3d_s6_n4}{coverage_pct}{82.3}
\setresult{v037_free_us3d_s6_n4}{scale_pct}{0.4}
\setresult{v037_free_us3d_s6_n4}{locations}{235}
\setresult{v037_free_us3d_s6_n4}{targets}{470}
\setresult{v037_region_free_us3d_s6_n4}{se3_all}{3.095}
\setresult{v037_region_free_us3d_s6_n4}{se3_building}{2.960}
\setresult{v037_region_free_us3d_s6_n4}{se3_nonbuilding}{3.105}
\setresult{v037_region_free_us3d_s6_n4}{sim3_all}{3.072}
\setresult{v037_region_free_us3d_s6_n4}{sim3_building}{2.932}
\setresult{v037_region_free_us3d_s6_n4}{sim3_nonbuilding}{3.085}
\setresult{v037_free_us3d_s6_n6}{se3}{2.884}
\setresult{v037_free_us3d_s6_n6}{sim3}{2.866}
\setresult{v037_free_us3d_s6_n6}{normal}{36.164}
\setresult{v037_free_us3d_s6_n6}{coverage_pct}{82.3}
\setresult{v037_free_us3d_s6_n6}{scale_pct}{0.4}
\setresult{v037_free_us3d_s6_n6}{locations}{235}
\setresult{v037_free_us3d_s6_n6}{targets}{470}
\setresult{v037_region_free_us3d_s6_n6}{se3_all}{3.061}
\setresult{v037_region_free_us3d_s6_n6}{se3_building}{2.884}
\setresult{v037_region_free_us3d_s6_n6}{se3_nonbuilding}{3.080}
\setresult{v037_region_free_us3d_s6_n6}{sim3_all}{3.046}
\setresult{v037_region_free_us3d_s6_n6}{sim3_building}{2.866}
\setresult{v037_region_free_us3d_s6_n6}{sim3_nonbuilding}{3.068}
\setresult{v037_free_val_s4_n1}{se3}{7.215}
\setresult{v037_free_val_s4_n1}{sim3}{7.180}
\setresult{v037_free_val_s4_n1}{normal}{41.589}
\setresult{v037_free_val_s4_n1}{coverage_pct}{87.5}
\setresult{v037_free_val_s4_n1}{scale_pct}{1.3}
\setresult{v037_free_val_s4_n1}{locations}{30}
\setresult{v037_free_val_s4_n1}{targets}{60}
\setresult{v037_region_free_val_s4_n1}{se3_all}{6.104}
\setresult{v037_region_free_val_s4_n1}{se3_building}{7.215}
\setresult{v037_region_free_val_s4_n1}{se3_nonbuilding}{4.533}
\setresult{v037_region_free_val_s4_n1}{sim3_all}{6.086}
\setresult{v037_region_free_val_s4_n1}{sim3_building}{7.180}
\setresult{v037_region_free_val_s4_n1}{sim3_nonbuilding}{4.571}
\setresult{v037_free_val_s4_n2}{se3}{5.922}
\setresult{v037_free_val_s4_n2}{sim3}{5.891}
\setresult{v037_free_val_s4_n2}{normal}{41.545}
\setresult{v037_free_val_s4_n2}{coverage_pct}{87.5}
\setresult{v037_free_val_s4_n2}{scale_pct}{0.9}
\setresult{v037_free_val_s4_n2}{locations}{30}
\setresult{v037_free_val_s4_n2}{targets}{60}
\setresult{v037_region_free_val_s4_n2}{se3_all}{5.127}
\setresult{v037_region_free_val_s4_n2}{se3_building}{5.922}
\setresult{v037_region_free_val_s4_n2}{se3_nonbuilding}{4.078}
\setresult{v037_region_free_val_s4_n2}{sim3_all}{5.115}
\setresult{v037_region_free_val_s4_n2}{sim3_building}{5.891}
\setresult{v037_region_free_val_s4_n2}{sim3_nonbuilding}{4.081}
\setresult{v037_free_val_s4_n4}{se3}{5.328}
\setresult{v037_free_val_s4_n4}{sim3}{5.274}
\setresult{v037_free_val_s4_n4}{normal}{41.501}
\setresult{v037_free_val_s4_n4}{coverage_pct}{87.5}
\setresult{v037_free_val_s4_n4}{scale_pct}{0.9}
\setresult{v037_free_val_s4_n4}{locations}{30}
\setresult{v037_free_val_s4_n4}{targets}{60}
\setresult{v037_region_free_val_s4_n4}{se3_all}{4.732}
\setresult{v037_region_free_val_s4_n4}{se3_building}{5.328}
\setresult{v037_region_free_val_s4_n4}{se3_nonbuilding}{3.927}
\setresult{v037_region_free_val_s4_n4}{sim3_all}{4.687}
\setresult{v037_region_free_val_s4_n4}{sim3_building}{5.274}
\setresult{v037_region_free_val_s4_n4}{sim3_nonbuilding}{3.888}
\setresult{v037_axis_free_seattle_all}{point3d_m}{4.916}
\setresult{v037_axis_free_seattle_all}{vertical_m}{3.989}
\setresult{v037_axis_free_seattle_all}{horizontal_m}{2.221}
\setresult{v037_axis_free_seattle_all}{locations}{90}
\setresult{v037_axis_free_seattle_low}{point3d_m}{3.934}
\setresult{v037_axis_free_seattle_low}{vertical_m}{3.152}
\setresult{v037_axis_free_seattle_low}{horizontal_m}{1.825}
\setresult{v037_axis_free_seattle_low}{locations}{90}
\setresult{v037_axis_free_seattle_medium}{point3d_m}{7.399}
\setresult{v037_axis_free_seattle_medium}{vertical_m}{6.136}
\setresult{v037_axis_free_seattle_medium}{horizontal_m}{3.278}
\setresult{v037_axis_free_seattle_medium}{locations}{79}
\setresult{v037_axis_free_seattle_high}{point3d_m}{16.010}
\setresult{v037_axis_free_seattle_high}{vertical_m}{13.633}
\setresult{v037_axis_free_seattle_high}{horizontal_m}{6.353}
\setresult{v037_axis_free_seattle_high}{locations}{40}
\setresult{v037_axis_free_us3d_all}{point3d_m}{2.966}
\setresult{v037_axis_free_us3d_all}{vertical_m}{2.184}
\setresult{v037_axis_free_us3d_all}{horizontal_m}{1.666}
\setresult{v037_axis_free_us3d_all}{locations}{262}
\setresult{v037_axis_free_us3d_low}{point3d_m}{3.127}
\setresult{v037_axis_free_us3d_low}{vertical_m}{2.296}
\setresult{v037_axis_free_us3d_low}{horizontal_m}{1.784}
\setresult{v037_axis_free_us3d_low}{locations}{262}
\setresult{v037_axis_free_us3d_medium}{point3d_m}{6.392}
\setresult{v037_axis_free_us3d_medium}{vertical_m}{4.854}
\setresult{v037_axis_free_us3d_medium}{horizontal_m}{3.411}
\setresult{v037_axis_free_us3d_medium}{locations}{179}
\setresult{v037_axis_free_us3d_high}{point3d_m}{21.831}
\setresult{v037_axis_free_us3d_high}{vertical_m}{14.547}
\setresult{v037_axis_free_us3d_high}{horizontal_m}{14.278}
\setresult{v037_axis_free_us3d_high}{locations}{23}
\setresult{v037_seattle_derived}{main_se3_gain_pct}{23.8}
\setresult{v037_seattle_derived}{main_sim3_gain_pct}{23.3}
\setresult{v037_seattle_derived}{main_vertical_gain_pct}{18.9}
\setresult{v037_seattle_derived}{main_horizontal_gain_pct}{35.0}
\setresult{v037_seattle_derived}{free_gain14_pct}{25.2}
\setresult{v037_us3d_derived}{main_se3_gain_pct}{37.8}
\setresult{v037_us3d_derived}{main_sim3_gain_pct}{37.4}
\setresult{v037_us3d_derived}{main_vertical_gain_pct}{28.7}
\setresult{v037_us3d_derived}{main_horizontal_gain_pct}{49.9}
\setresult{v037_us3d_derived}{free_gain14_pct}{19.9}
\setresult{v037_repeat_free_seattle}{group_repeat}{6.639}
\setresult{v037_repeat_free_seattle}{group_real}{4.915}
\setresult{v037_repeat_free_seattle}{group_gain}{1.724}
\setresult{v037_repeat_free_seattle}{group_ci_low}{1.246}
\setresult{v037_repeat_free_seattle}{group_ci_high}{2.287}
\setresult{v037_repeat_free_seattle}{improved_n}{80}
\setresult{v037_repeat_free_seattle}{locations}{90}
\setresult{v037_repeat_free_us3d}{group_repeat}{4.368}
\setresult{v037_repeat_free_us3d}{group_real}{3.397}
\setresult{v037_repeat_free_us3d}{group_gain}{0.971}
\setresult{v037_repeat_free_us3d}{group_ci_low}{0.824}
\setresult{v037_repeat_free_us3d}{group_ci_high}{1.136}
\setresult{v037_repeat_free_us3d}{improved_n}{236}
\setresult{v037_repeat_free_us3d}{locations}{262}
\setresult{v037_rot_free_Seattle_N4}{se3_original}{4.939}
\setresult{v037_rot_free_Seattle_N4}{se3_rot_mean}{4.921}
\setresult{v037_rot_free_Seattle_N4}{angle_0}{4.939}
\setresult{v037_rot_free_Seattle_N4}{angle_90}{4.834}
\setresult{v037_rot_free_Seattle_N4}{angle_180}{4.873}
\setresult{v037_rot_free_Seattle_N4}{angle_270}{5.035}
\setresult{v037_rot_free_US3D_N4}{se3_original}{3.430}
\setresult{v037_rot_free_US3D_N4}{se3_rot_mean}{3.371}
\setresult{v037_rot_free_US3D_N4}{angle_0}{3.430}
\setresult{v037_rot_free_US3D_N4}{angle_90}{3.325}
\setresult{v037_rot_free_US3D_N4}{angle_180}{3.312}
\setresult{v037_rot_free_US3D_N4}{angle_270}{3.415}
\setresult{v037_rot_free_US3D_N3}{se3_original}{3.498}
\setresult{v037_rot_free_US3D_N3}{se3_rot_mean}{3.480}
\setresult{v037_rot_free_US3D_N3}{angle_0}{3.498}
\setresult{v037_rot_free_US3D_N3}{angle_90}{3.472}
\setresult{v037_rot_free_US3D_N3}{angle_180}{3.448}
\setresult{v037_rot_free_US3D_N3}{angle_270}{3.503}
\setresult{v037_rot_free_US3D_N2}{se3_original}{3.641}
\setresult{v037_rot_free_US3D_N2}{se3_rot_mean}{3.635}
\setresult{v037_rot_free_US3D_N2}{angle_0}{3.641}
\setresult{v037_rot_free_US3D_N2}{angle_90}{3.666}
\setresult{v037_rot_free_US3D_N2}{angle_180}{3.580}
\setresult{v037_rot_free_US3D_N2}{angle_270}{3.651}
\setresult{v037_crop_gsd_1024_free}{reference_building_se3_m}{4.091}
\setresult{v037_crop_gsd_1024_free}{group_building_se3_m}{4.118}
\setresult{v037_crop_gsd_1024_free}{reference_building_sim3_m}{3.998}
\setresult{v037_crop_gsd_1024_free}{group_building_sim3_m}{4.032}
\setresult{v037_crop_gsd_1024_free}{reference_fit_building_se3_m}{3.948}
\setresult{v037_crop_gsd_1024_paired}{gain}{0.874}
\setresult{v037_crop_gsd_1024_paired}{ci_low}{0.643}
\setresult{v037_crop_gsd_1024_paired}{ci_high}{1.125}
\setresult{v037_crop_gsd_1024_paired}{improved_n}{84}
\setresult{v037_crop_gsd_1024_paired}{locations}{90}
\setresult{v037_crop_gsd_512_free}{reference_building_se3_m}{5.484}
\setresult{v037_crop_gsd_512_free}{group_building_se3_m}{5.579}
\setresult{v037_crop_gsd_512_free}{reference_building_sim3_m}{5.492}
\setresult{v037_crop_gsd_512_free}{group_building_sim3_m}{5.531}
\setresult{v037_crop_gsd_512_free}{reference_fit_building_se3_m}{5.281}
\setresult{v037_crop_gsd_512_paired}{gain}{0.732}
\setresult{v037_crop_gsd_512_paired}{ci_low}{0.511}
\setresult{v037_crop_gsd_512_paired}{ci_high}{1.000}
\setresult{v037_crop_gsd_512_paired}{improved_n}{83}
\setresult{v037_crop_gsd_512_paired}{locations}{90}
\setresult{v037_crop_gsd_768_free}{reference_building_se3_m}{4.338}
\setresult{v037_crop_gsd_768_free}{group_building_se3_m}{4.391}
\setresult{v037_crop_gsd_768_free}{reference_building_sim3_m}{4.230}
\setresult{v037_crop_gsd_768_free}{group_building_sim3_m}{4.254}
\setresult{v037_crop_gsd_768_free}{reference_fit_building_se3_m}{4.187}
\setresult{v037_crop_gsd_768_paired}{gain}{0.663}
\setresult{v037_crop_gsd_768_paired}{ci_low}{0.488}
\setresult{v037_crop_gsd_768_paired}{ci_high}{0.864}
\setresult{v037_crop_gsd_768_paired}{improved_n}{84}
\setresult{v037_crop_gsd_768_paired}{locations}{90}
\setresult{v037_crop_shift_aux_native16_free}{reference_building_se3_m}{4.143}
\setresult{v037_crop_shift_aux_native16_free}{group_building_se3_m}{4.466}
\setresult{v037_crop_shift_aux_native16_free}{reference_building_sim3_m}{4.055}
\setresult{v037_crop_shift_aux_native16_free}{group_building_sim3_m}{4.372}
\setresult{v037_crop_shift_aux_native16_free}{reference_fit_building_se3_m}{3.979}
\setresult{v037_crop_shift_aux_native16_paired}{gain}{1.006}
\setresult{v037_crop_shift_aux_native16_paired}{ci_low}{0.804}
\setresult{v037_crop_shift_aux_native16_paired}{ci_high}{1.236}
\setresult{v037_crop_shift_aux_native16_paired}{improved_n}{88}
\setresult{v037_crop_shift_aux_native16_paired}{locations}{90}
\setresult{v037_crop_shift_aux_native4_free}{reference_building_se3_m}{4.131}
\setresult{v037_crop_shift_aux_native4_free}{group_building_se3_m}{4.204}
\setresult{v037_crop_shift_aux_native4_free}{reference_building_sim3_m}{4.025}
\setresult{v037_crop_shift_aux_native4_free}{group_building_sim3_m}{4.094}
\setresult{v037_crop_shift_aux_native4_free}{reference_fit_building_se3_m}{3.995}
\setresult{v037_crop_shift_aux_native4_paired}{gain}{0.863}
\setresult{v037_crop_shift_aux_native4_paired}{ci_low}{0.661}
\setresult{v037_crop_shift_aux_native4_paired}{ci_high}{1.085}
\setresult{v037_crop_shift_aux_native4_paired}{improved_n}{87}
\setresult{v037_crop_shift_aux_native4_paired}{locations}{90}
\setresult{v037_crop_shift_aux_native8_free}{reference_building_se3_m}{4.128}
\setresult{v037_crop_shift_aux_native8_free}{group_building_se3_m}{4.249}
\setresult{v037_crop_shift_aux_native8_free}{reference_building_sim3_m}{4.034}
\setresult{v037_crop_shift_aux_native8_free}{group_building_sim3_m}{4.151}
\setresult{v037_crop_shift_aux_native8_free}{reference_fit_building_se3_m}{3.986}
\setresult{v037_crop_shift_aux_native8_paired}{gain}{0.888}
\setresult{v037_crop_shift_aux_native8_paired}{ci_low}{0.689}
\setresult{v037_crop_shift_aux_native8_paired}{ci_high}{1.109}
\setresult{v037_crop_shift_aux_native8_paired}{improved_n}{87}
\setresult{v037_crop_shift_aux_native8_paired}{locations}{90}
\setresult{v037_crop_shift_center_free}{reference_building_se3_m}{4.126}
\setresult{v037_crop_shift_center_free}{group_building_se3_m}{4.169}
\setresult{v037_crop_shift_center_free}{reference_building_sim3_m}{4.022}
\setresult{v037_crop_shift_center_free}{group_building_sim3_m}{4.068}
\setresult{v037_crop_shift_center_free}{reference_fit_building_se3_m}{3.989}
\setresult{v037_crop_shift_center_paired}{gain}{0.829}
\setresult{v037_crop_shift_center_paired}{ci_low}{0.618}
\setresult{v037_crop_shift_center_paired}{ci_high}{1.064}
\setresult{v037_crop_shift_center_paired}{improved_n}{84}
\setresult{v037_crop_shift_center_paired}{locations}{90}
\setresult{v037_crop_shift_common_native16_free}{reference_building_se3_m}{4.120}
\setresult{v037_crop_shift_common_native16_free}{group_building_se3_m}{4.146}
\setresult{v037_crop_shift_common_native16_free}{reference_building_sim3_m}{4.036}
\setresult{v037_crop_shift_common_native16_free}{group_building_sim3_m}{4.065}
\setresult{v037_crop_shift_common_native16_free}{reference_fit_building_se3_m}{3.986}
\setresult{v037_crop_shift_common_native16_paired}{gain}{0.795}
\setresult{v037_crop_shift_common_native16_paired}{ci_low}{0.594}
\setresult{v037_crop_shift_common_native16_paired}{ci_high}{1.020}
\setresult{v037_crop_shift_common_native16_paired}{improved_n}{86}
\setresult{v037_crop_shift_common_native16_paired}{locations}{90}
\setresult{v037_joint_free_seattle_independent_se3}{reference_building_m}{7.095}
\setresult{v037_joint_free_seattle_independent_se3}{group_building_m}{7.145}
\setresult{v037_joint_free_seattle_independent_se3}{group_all_m}{6.039}
\setresult{v037_joint_free_seattle_independent_se3}{reference_fit_building_m}{6.602}
\setresult{v037_joint_free_seattle_independent_se3}{accuracy_m}{2.966}
\setresult{v037_joint_free_seattle_independent_se3}{completeness_m}{1.658}
\setresult{v037_joint_free_seattle_independent_se3}{precision_0.5m}{0.153}
\setresult{v037_joint_free_seattle_independent_se3}{coverage_0.5m}{0.374}
\setresult{v037_joint_free_seattle_independent_se3}{fscore_0.5m}{0.216}
\setresult{v037_joint_free_seattle_independent_se3}{precision_1m}{0.311}
\setresult{v037_joint_free_seattle_independent_se3}{coverage_1m}{0.591}
\setresult{v037_joint_free_seattle_independent_se3}{fscore_1m}{0.405}
\setresult{v037_joint_free_seattle_independent_se3}{precision_2m}{0.546}
\setresult{v037_joint_free_seattle_independent_se3}{coverage_2m}{0.776}
\setresult{v037_joint_free_seattle_independent_se3}{fscore_2m}{0.636}
\setresult{v037_joint_free_seattle_joint_se3}{reference_building_m}{4.939}
\setresult{v037_joint_free_seattle_joint_se3}{group_building_m}{4.962}
\setresult{v037_joint_free_seattle_joint_se3}{group_all_m}{4.457}
\setresult{v037_joint_free_seattle_joint_se3}{reference_fit_building_m}{4.818}
\setresult{v037_joint_free_seattle_joint_se3}{accuracy_m}{2.175}
\setresult{v037_joint_free_seattle_joint_se3}{completeness_m}{1.656}
\setresult{v037_joint_free_seattle_joint_se3}{precision_0.5m}{0.191}
\setresult{v037_joint_free_seattle_joint_se3}{coverage_0.5m}{0.366}
\setresult{v037_joint_free_seattle_joint_se3}{fscore_0.5m}{0.250}
\setresult{v037_joint_free_seattle_joint_se3}{precision_1m}{0.379}
\setresult{v037_joint_free_seattle_joint_se3}{coverage_1m}{0.562}
\setresult{v037_joint_free_seattle_joint_se3}{fscore_1m}{0.451}
\setresult{v037_joint_free_seattle_joint_se3}{precision_2m}{0.637}
\setresult{v037_joint_free_seattle_joint_se3}{coverage_2m}{0.758}
\setresult{v037_joint_free_seattle_joint_se3}{fscore_2m}{0.690}
\setresult{v037_pair_free_seattle_se3_reference_building_m}{gain}{2.156}
\setresult{v037_pair_free_seattle_se3_reference_building_m}{ci_low}{1.667}
\setresult{v037_pair_free_seattle_se3_reference_building_m}{ci_high}{2.714}
\setresult{v037_pair_free_seattle_se3_reference_building_m}{improved_n}{87}
\setresult{v037_pair_free_seattle_se3_reference_building_m}{locations}{90}
\setresult{v037_pair_free_seattle_se3_reference_building_m}{reduction_pct}{30.4}
\setresult{v037_pair_free_seattle_se3_group_building_m}{gain}{2.183}
\setresult{v037_pair_free_seattle_se3_group_building_m}{ci_low}{1.699}
\setresult{v037_pair_free_seattle_se3_group_building_m}{ci_high}{2.723}
\setresult{v037_pair_free_seattle_se3_group_building_m}{improved_n}{87}
\setresult{v037_pair_free_seattle_se3_group_building_m}{locations}{90}
\setresult{v037_pair_free_seattle_se3_group_building_m}{reduction_pct}{30.6}
\setresult{v037_pair_free_seattle_se3_group_all_m}{gain}{1.582}
\setresult{v037_pair_free_seattle_se3_group_all_m}{ci_low}{1.220}
\setresult{v037_pair_free_seattle_se3_group_all_m}{ci_high}{1.982}
\setresult{v037_pair_free_seattle_se3_group_all_m}{improved_n}{86}
\setresult{v037_pair_free_seattle_se3_group_all_m}{locations}{90}
\setresult{v037_pair_free_seattle_se3_group_all_m}{reduction_pct}{26.2}
\setresult{v037_pair_free_seattle_se3_reference_fit_building_m}{gain}{1.783}
\setresult{v037_pair_free_seattle_se3_reference_fit_building_m}{ci_low}{1.310}
\setresult{v037_pair_free_seattle_se3_reference_fit_building_m}{ci_high}{2.329}
\setresult{v037_pair_free_seattle_se3_reference_fit_building_m}{improved_n}{85}
\setresult{v037_pair_free_seattle_se3_reference_fit_building_m}{locations}{90}
\setresult{v037_pair_free_seattle_se3_reference_fit_building_m}{reduction_pct}{27.0}
\setresult{v037_pair_free_seattle_se3_accuracy_m}{gain}{0.790}
\setresult{v037_pair_free_seattle_se3_accuracy_m}{ci_low}{0.617}
\setresult{v037_pair_free_seattle_se3_accuracy_m}{ci_high}{0.980}
\setresult{v037_pair_free_seattle_se3_accuracy_m}{improved_n}{85}
\setresult{v037_pair_free_seattle_se3_accuracy_m}{locations}{90}
\setresult{v037_pair_free_seattle_se3_accuracy_m}{reduction_pct}{26.6}
\setresult{v037_pair_free_seattle_se3_completeness_m}{gain}{0.003}
\setresult{v037_pair_free_seattle_se3_completeness_m}{ci_low}{-0.093}
\setresult{v037_pair_free_seattle_se3_completeness_m}{ci_high}{0.106}
\setresult{v037_pair_free_seattle_se3_completeness_m}{improved_n}{34}
\setresult{v037_pair_free_seattle_se3_completeness_m}{locations}{90}
\setresult{v037_pair_free_seattle_se3_completeness_m}{reduction_pct}{0.2}
\setresult{v037_pair_free_seattle_se3_precision_0.5m}{gain}{0.038}
\setresult{v037_pair_free_seattle_se3_precision_0.5m}{ci_low}{0.029}
\setresult{v037_pair_free_seattle_se3_precision_0.5m}{ci_high}{0.048}
\setresult{v037_pair_free_seattle_se3_precision_0.5m}{improved_n}{76}
\setresult{v037_pair_free_seattle_se3_precision_0.5m}{locations}{90}
\setresult{v037_pair_free_seattle_se3_precision_0.5m}{reduction_pct}{24.9}
\setresult{v037_pair_free_seattle_se3_coverage_0.5m}{gain}{-0.009}
\setresult{v037_pair_free_seattle_se3_coverage_0.5m}{ci_low}{-0.028}
\setresult{v037_pair_free_seattle_se3_coverage_0.5m}{ci_high}{0.011}
\setresult{v037_pair_free_seattle_se3_coverage_0.5m}{improved_n}{37}
\setresult{v037_pair_free_seattle_se3_coverage_0.5m}{locations}{90}
\setresult{v037_pair_free_seattle_se3_coverage_0.5m}{reduction_pct}{-2.4}
\setresult{v037_pair_free_seattle_se3_fscore_0.5m}{gain}{0.033}
\setresult{v037_pair_free_seattle_se3_fscore_0.5m}{ci_low}{0.022}
\setresult{v037_pair_free_seattle_se3_fscore_0.5m}{ci_high}{0.046}
\setresult{v037_pair_free_seattle_se3_fscore_0.5m}{improved_n}{63}
\setresult{v037_pair_free_seattle_se3_fscore_0.5m}{locations}{90}
\setresult{v037_pair_free_seattle_se3_fscore_0.5m}{reduction_pct}{15.5}
\setresult{v037_pair_free_seattle_se3_precision_1m}{gain}{0.068}
\setresult{v037_pair_free_seattle_se3_precision_1m}{ci_low}{0.052}
\setresult{v037_pair_free_seattle_se3_precision_1m}{ci_high}{0.083}
\setresult{v037_pair_free_seattle_se3_precision_1m}{improved_n}{77}
\setresult{v037_pair_free_seattle_se3_precision_1m}{locations}{90}
\setresult{v037_pair_free_seattle_se3_precision_1m}{reduction_pct}{21.7}
\setresult{v037_pair_free_seattle_se3_coverage_1m}{gain}{-0.029}
\setresult{v037_pair_free_seattle_se3_coverage_1m}{ci_low}{-0.052}
\setresult{v037_pair_free_seattle_se3_coverage_1m}{ci_high}{-0.006}
\setresult{v037_pair_free_seattle_se3_coverage_1m}{improved_n}{33}
\setresult{v037_pair_free_seattle_se3_coverage_1m}{locations}{90}
\setresult{v037_pair_free_seattle_se3_coverage_1m}{reduction_pct}{-4.9}
\setresult{v037_pair_free_seattle_se3_fscore_1m}{gain}{0.045}
\setresult{v037_pair_free_seattle_se3_fscore_1m}{ci_low}{0.028}
\setresult{v037_pair_free_seattle_se3_fscore_1m}{ci_high}{0.063}
\setresult{v037_pair_free_seattle_se3_fscore_1m}{improved_n}{59}
\setresult{v037_pair_free_seattle_se3_fscore_1m}{locations}{90}
\setresult{v037_pair_free_seattle_se3_fscore_1m}{reduction_pct}{11.2}
\setresult{v037_pair_free_seattle_se3_precision_2m}{gain}{0.091}
\setresult{v037_pair_free_seattle_se3_precision_2m}{ci_low}{0.073}
\setresult{v037_pair_free_seattle_se3_precision_2m}{ci_high}{0.109}
\setresult{v037_pair_free_seattle_se3_precision_2m}{improved_n}{79}
\setresult{v037_pair_free_seattle_se3_precision_2m}{locations}{90}
\setresult{v037_pair_free_seattle_se3_precision_2m}{reduction_pct}{16.6}
\setresult{v037_pair_free_seattle_se3_coverage_2m}{gain}{-0.019}
\setresult{v037_pair_free_seattle_se3_coverage_2m}{ci_low}{-0.037}
\setresult{v037_pair_free_seattle_se3_coverage_2m}{ci_high}{0.000}
\setresult{v037_pair_free_seattle_se3_coverage_2m}{improved_n}{30}
\setresult{v037_pair_free_seattle_se3_coverage_2m}{locations}{90}
\setresult{v037_pair_free_seattle_se3_coverage_2m}{reduction_pct}{-2.4}
\setresult{v037_pair_free_seattle_se3_fscore_2m}{gain}{0.054}
\setresult{v037_pair_free_seattle_se3_fscore_2m}{ci_low}{0.036}
\setresult{v037_pair_free_seattle_se3_fscore_2m}{ci_high}{0.072}
\setresult{v037_pair_free_seattle_se3_fscore_2m}{improved_n}{69}
\setresult{v037_pair_free_seattle_se3_fscore_2m}{locations}{90}
\setresult{v037_pair_free_seattle_se3_fscore_2m}{reduction_pct}{8.5}
\setresult{v037_joint_free_seattle_independent_sim3}{reference_building_m}{7.098}
\setresult{v037_joint_free_seattle_independent_sim3}{group_building_m}{7.140}
\setresult{v037_joint_free_seattle_independent_sim3}{group_all_m}{6.027}
\setresult{v037_joint_free_seattle_independent_sim3}{reference_fit_building_m}{6.578}
\setresult{v037_joint_free_seattle_independent_sim3}{accuracy_m}{2.958}
\setresult{v037_joint_free_seattle_independent_sim3}{completeness_m}{1.621}
\setresult{v037_joint_free_seattle_independent_sim3}{precision_0.5m}{0.153}
\setresult{v037_joint_free_seattle_independent_sim3}{coverage_0.5m}{0.375}
\setresult{v037_joint_free_seattle_independent_sim3}{fscore_0.5m}{0.217}
\setresult{v037_joint_free_seattle_independent_sim3}{precision_1m}{0.312}
\setresult{v037_joint_free_seattle_independent_sim3}{coverage_1m}{0.593}
\setresult{v037_joint_free_seattle_independent_sim3}{fscore_1m}{0.406}
\setresult{v037_joint_free_seattle_independent_sim3}{precision_2m}{0.547}
\setresult{v037_joint_free_seattle_independent_sim3}{coverage_2m}{0.778}
\setresult{v037_joint_free_seattle_independent_sim3}{fscore_2m}{0.637}
\setresult{v037_joint_free_seattle_joint_sim3}{reference_building_m}{4.915}
\setresult{v037_joint_free_seattle_joint_sim3}{group_building_m}{4.928}
\setresult{v037_joint_free_seattle_joint_sim3}{group_all_m}{4.412}
\setresult{v037_joint_free_seattle_joint_sim3}{reference_fit_building_m}{4.789}
\setresult{v037_joint_free_seattle_joint_sim3}{accuracy_m}{2.157}
\setresult{v037_joint_free_seattle_joint_sim3}{completeness_m}{1.596}
\setresult{v037_joint_free_seattle_joint_sim3}{precision_0.5m}{0.191}
\setresult{v037_joint_free_seattle_joint_sim3}{coverage_0.5m}{0.367}
\setresult{v037_joint_free_seattle_joint_sim3}{fscore_0.5m}{0.251}
\setresult{v037_joint_free_seattle_joint_sim3}{precision_1m}{0.380}
\setresult{v037_joint_free_seattle_joint_sim3}{coverage_1m}{0.565}
\setresult{v037_joint_free_seattle_joint_sim3}{fscore_1m}{0.452}
\setresult{v037_joint_free_seattle_joint_sim3}{precision_2m}{0.638}
\setresult{v037_joint_free_seattle_joint_sim3}{coverage_2m}{0.761}
\setresult{v037_joint_free_seattle_joint_sim3}{fscore_2m}{0.692}
\setresult{v037_pair_free_seattle_sim3_reference_building_m}{gain}{2.183}
\setresult{v037_pair_free_seattle_sim3_reference_building_m}{ci_low}{1.686}
\setresult{v037_pair_free_seattle_sim3_reference_building_m}{ci_high}{2.751}
\setresult{v037_pair_free_seattle_sim3_reference_building_m}{improved_n}{86}
\setresult{v037_pair_free_seattle_sim3_reference_building_m}{locations}{90}
\setresult{v037_pair_free_seattle_sim3_reference_building_m}{reduction_pct}{30.8}
\setresult{v037_pair_free_seattle_sim3_group_building_m}{gain}{2.212}
\setresult{v037_pair_free_seattle_sim3_group_building_m}{ci_low}{1.719}
\setresult{v037_pair_free_seattle_sim3_group_building_m}{ci_high}{2.764}
\setresult{v037_pair_free_seattle_sim3_group_building_m}{improved_n}{88}
\setresult{v037_pair_free_seattle_sim3_group_building_m}{locations}{90}
\setresult{v037_pair_free_seattle_sim3_group_building_m}{reduction_pct}{31.0}
\setresult{v037_pair_free_seattle_sim3_group_all_m}{gain}{1.614}
\setresult{v037_pair_free_seattle_sim3_group_all_m}{ci_low}{1.243}
\setresult{v037_pair_free_seattle_sim3_group_all_m}{ci_high}{2.028}
\setresult{v037_pair_free_seattle_sim3_group_all_m}{improved_n}{86}
\setresult{v037_pair_free_seattle_sim3_group_all_m}{locations}{90}
\setresult{v037_pair_free_seattle_sim3_group_all_m}{reduction_pct}{26.8}
\setresult{v037_pair_free_seattle_sim3_reference_fit_building_m}{gain}{1.789}
\setresult{v037_pair_free_seattle_sim3_reference_fit_building_m}{ci_low}{1.312}
\setresult{v037_pair_free_seattle_sim3_reference_fit_building_m}{ci_high}{2.340}
\setresult{v037_pair_free_seattle_sim3_reference_fit_building_m}{improved_n}{83}
\setresult{v037_pair_free_seattle_sim3_reference_fit_building_m}{locations}{90}
\setresult{v037_pair_free_seattle_sim3_reference_fit_building_m}{reduction_pct}{27.2}
\setresult{v037_pair_free_seattle_sim3_accuracy_m}{gain}{0.800}
\setresult{v037_pair_free_seattle_sim3_accuracy_m}{ci_low}{0.627}
\setresult{v037_pair_free_seattle_sim3_accuracy_m}{ci_high}{0.989}
\setresult{v037_pair_free_seattle_sim3_accuracy_m}{improved_n}{84}
\setresult{v037_pair_free_seattle_sim3_accuracy_m}{locations}{90}
\setresult{v037_pair_free_seattle_sim3_accuracy_m}{reduction_pct}{27.1}
\setresult{v037_pair_free_seattle_sim3_completeness_m}{gain}{0.025}
\setresult{v037_pair_free_seattle_sim3_completeness_m}{ci_low}{-0.075}
\setresult{v037_pair_free_seattle_sim3_completeness_m}{ci_high}{0.134}
\setresult{v037_pair_free_seattle_sim3_completeness_m}{improved_n}{35}
\setresult{v037_pair_free_seattle_sim3_completeness_m}{locations}{90}
\setresult{v037_pair_free_seattle_sim3_completeness_m}{reduction_pct}{1.5}
\setresult{v037_pair_free_seattle_sim3_precision_0.5m}{gain}{0.038}
\setresult{v037_pair_free_seattle_sim3_precision_0.5m}{ci_low}{0.029}
\setresult{v037_pair_free_seattle_sim3_precision_0.5m}{ci_high}{0.048}
\setresult{v037_pair_free_seattle_sim3_precision_0.5m}{improved_n}{75}
\setresult{v037_pair_free_seattle_sim3_precision_0.5m}{locations}{90}
\setresult{v037_pair_free_seattle_sim3_precision_0.5m}{reduction_pct}{25.1}
\setresult{v037_pair_free_seattle_sim3_coverage_0.5m}{gain}{-0.008}
\setresult{v037_pair_free_seattle_sim3_coverage_0.5m}{ci_low}{-0.027}
\setresult{v037_pair_free_seattle_sim3_coverage_0.5m}{ci_high}{0.012}
\setresult{v037_pair_free_seattle_sim3_coverage_0.5m}{improved_n}{37}
\setresult{v037_pair_free_seattle_sim3_coverage_0.5m}{locations}{90}
\setresult{v037_pair_free_seattle_sim3_coverage_0.5m}{reduction_pct}{-2.1}
\setresult{v037_pair_free_seattle_sim3_fscore_0.5m}{gain}{0.034}
\setresult{v037_pair_free_seattle_sim3_fscore_0.5m}{ci_low}{0.022}
\setresult{v037_pair_free_seattle_sim3_fscore_0.5m}{ci_high}{0.046}
\setresult{v037_pair_free_seattle_sim3_fscore_0.5m}{improved_n}{63}
\setresult{v037_pair_free_seattle_sim3_fscore_0.5m}{locations}{90}
\setresult{v037_pair_free_seattle_sim3_fscore_0.5m}{reduction_pct}{15.7}
\setresult{v037_pair_free_seattle_sim3_precision_1m}{gain}{0.068}
\setresult{v037_pair_free_seattle_sim3_precision_1m}{ci_low}{0.053}
\setresult{v037_pair_free_seattle_sim3_precision_1m}{ci_high}{0.084}
\setresult{v037_pair_free_seattle_sim3_precision_1m}{improved_n}{77}
\setresult{v037_pair_free_seattle_sim3_precision_1m}{locations}{90}
\setresult{v037_pair_free_seattle_sim3_precision_1m}{reduction_pct}{21.9}
\setresult{v037_pair_free_seattle_sim3_coverage_1m}{gain}{-0.027}
\setresult{v037_pair_free_seattle_sim3_coverage_1m}{ci_low}{-0.051}
\setresult{v037_pair_free_seattle_sim3_coverage_1m}{ci_high}{-0.004}
\setresult{v037_pair_free_seattle_sim3_coverage_1m}{improved_n}{32}
\setresult{v037_pair_free_seattle_sim3_coverage_1m}{locations}{90}
\setresult{v037_pair_free_seattle_sim3_coverage_1m}{reduction_pct}{-4.6}
\setresult{v037_pair_free_seattle_sim3_fscore_1m}{gain}{0.046}
\setresult{v037_pair_free_seattle_sim3_fscore_1m}{ci_low}{0.029}
\setresult{v037_pair_free_seattle_sim3_fscore_1m}{ci_high}{0.064}
\setresult{v037_pair_free_seattle_sim3_fscore_1m}{improved_n}{60}
\setresult{v037_pair_free_seattle_sim3_fscore_1m}{locations}{90}
\setresult{v037_pair_free_seattle_sim3_fscore_1m}{reduction_pct}{11.4}
\setresult{v037_pair_free_seattle_sim3_precision_2m}{gain}{0.091}
\setresult{v037_pair_free_seattle_sim3_precision_2m}{ci_low}{0.074}
\setresult{v037_pair_free_seattle_sim3_precision_2m}{ci_high}{0.110}
\setresult{v037_pair_free_seattle_sim3_precision_2m}{improved_n}{80}
\setresult{v037_pair_free_seattle_sim3_precision_2m}{locations}{90}
\setresult{v037_pair_free_seattle_sim3_precision_2m}{reduction_pct}{16.7}
\setresult{v037_pair_free_seattle_sim3_coverage_2m}{gain}{-0.017}
\setresult{v037_pair_free_seattle_sim3_coverage_2m}{ci_low}{-0.035}
\setresult{v037_pair_free_seattle_sim3_coverage_2m}{ci_high}{0.002}
\setresult{v037_pair_free_seattle_sim3_coverage_2m}{improved_n}{30}
\setresult{v037_pair_free_seattle_sim3_coverage_2m}{locations}{90}
\setresult{v037_pair_free_seattle_sim3_coverage_2m}{reduction_pct}{-2.2}
\setresult{v037_pair_free_seattle_sim3_fscore_2m}{gain}{0.055}
\setresult{v037_pair_free_seattle_sim3_fscore_2m}{ci_low}{0.037}
\setresult{v037_pair_free_seattle_sim3_fscore_2m}{ci_high}{0.073}
\setresult{v037_pair_free_seattle_sim3_fscore_2m}{improved_n}{69}
\setresult{v037_pair_free_seattle_sim3_fscore_2m}{locations}{90}
\setresult{v037_pair_free_seattle_sim3_fscore_2m}{reduction_pct}{8.6}
\setresult{v037_joint_free_us3d_independent_se3}{reference_building_m}{4.687}
\setresult{v037_joint_free_us3d_independent_se3}{group_building_m}{4.682}
\setresult{v037_joint_free_us3d_independent_se3}{group_all_m}{4.445}
\setresult{v037_joint_free_us3d_independent_se3}{reference_fit_building_m}{4.378}
\setresult{v037_joint_free_us3d_independent_se3}{accuracy_m}{1.951}
\setresult{v037_joint_free_us3d_independent_se3}{completeness_m}{1.427}
\setresult{v037_joint_free_us3d_independent_se3}{precision_0.5m}{0.198}
\setresult{v037_joint_free_us3d_independent_se3}{coverage_0.5m}{0.385}
\setresult{v037_joint_free_us3d_independent_se3}{fscore_0.5m}{0.261}
\setresult{v037_joint_free_us3d_independent_se3}{precision_1m}{0.402}
\setresult{v037_joint_free_us3d_independent_se3}{coverage_1m}{0.610}
\setresult{v037_joint_free_us3d_independent_se3}{fscore_1m}{0.482}
\setresult{v037_joint_free_us3d_independent_se3}{precision_2m}{0.666}
\setresult{v037_joint_free_us3d_independent_se3}{coverage_2m}{0.797}
\setresult{v037_joint_free_us3d_independent_se3}{fscore_2m}{0.723}
\setresult{v037_joint_free_us3d_joint_se3}{reference_building_m}{3.430}
\setresult{v037_joint_free_us3d_joint_se3}{group_building_m}{3.453}
\setresult{v037_joint_free_us3d_joint_se3}{group_all_m}{3.712}
\setresult{v037_joint_free_us3d_joint_se3}{reference_fit_building_m}{3.379}
\setresult{v037_joint_free_us3d_joint_se3}{accuracy_m}{1.580}
\setresult{v037_joint_free_us3d_joint_se3}{completeness_m}{1.558}
\setresult{v037_joint_free_us3d_joint_se3}{precision_0.5m}{0.235}
\setresult{v037_joint_free_us3d_joint_se3}{coverage_0.5m}{0.368}
\setresult{v037_joint_free_us3d_joint_se3}{fscore_0.5m}{0.286}
\setresult{v037_joint_free_us3d_joint_se3}{precision_1m}{0.468}
\setresult{v037_joint_free_us3d_joint_se3}{coverage_1m}{0.569}
\setresult{v037_joint_free_us3d_joint_se3}{fscore_1m}{0.512}
\setresult{v037_joint_free_us3d_joint_se3}{precision_2m}{0.744}
\setresult{v037_joint_free_us3d_joint_se3}{coverage_2m}{0.759}
\setresult{v037_joint_free_us3d_joint_se3}{fscore_2m}{0.751}
\setresult{v037_pair_free_us3d_se3_reference_building_m}{gain}{1.256}
\setresult{v037_pair_free_us3d_se3_reference_building_m}{ci_low}{1.045}
\setresult{v037_pair_free_us3d_se3_reference_building_m}{ci_high}{1.501}
\setresult{v037_pair_free_us3d_se3_reference_building_m}{improved_n}{247}
\setresult{v037_pair_free_us3d_se3_reference_building_m}{locations}{262}
\setresult{v037_pair_free_us3d_se3_reference_building_m}{reduction_pct}{26.8}
\setresult{v037_pair_free_us3d_se3_group_building_m}{gain}{1.229}
\setresult{v037_pair_free_us3d_se3_group_building_m}{ci_low}{1.045}
\setresult{v037_pair_free_us3d_se3_group_building_m}{ci_high}{1.430}
\setresult{v037_pair_free_us3d_se3_group_building_m}{improved_n}{254}
\setresult{v037_pair_free_us3d_se3_group_building_m}{locations}{262}
\setresult{v037_pair_free_us3d_se3_group_building_m}{reduction_pct}{26.3}
\setresult{v037_pair_free_us3d_se3_group_all_m}{gain}{0.733}
\setresult{v037_pair_free_us3d_se3_group_all_m}{ci_low}{0.631}
\setresult{v037_pair_free_us3d_se3_group_all_m}{ci_high}{0.852}
\setresult{v037_pair_free_us3d_se3_group_all_m}{improved_n}{251}
\setresult{v037_pair_free_us3d_se3_group_all_m}{locations}{262}
\setresult{v037_pair_free_us3d_se3_group_all_m}{reduction_pct}{16.5}
\setresult{v037_pair_free_us3d_se3_reference_fit_building_m}{gain}{0.998}
\setresult{v037_pair_free_us3d_se3_reference_fit_building_m}{ci_low}{0.832}
\setresult{v037_pair_free_us3d_se3_reference_fit_building_m}{ci_high}{1.194}
\setresult{v037_pair_free_us3d_se3_reference_fit_building_m}{improved_n}{241}
\setresult{v037_pair_free_us3d_se3_reference_fit_building_m}{locations}{262}
\setresult{v037_pair_free_us3d_se3_reference_fit_building_m}{reduction_pct}{22.8}
\setresult{v037_pair_free_us3d_se3_accuracy_m}{gain}{0.372}
\setresult{v037_pair_free_us3d_se3_accuracy_m}{ci_low}{0.324}
\setresult{v037_pair_free_us3d_se3_accuracy_m}{ci_high}{0.426}
\setresult{v037_pair_free_us3d_se3_accuracy_m}{improved_n}{253}
\setresult{v037_pair_free_us3d_se3_accuracy_m}{locations}{262}
\setresult{v037_pair_free_us3d_se3_accuracy_m}{reduction_pct}{19.0}
\setresult{v037_pair_free_us3d_se3_completeness_m}{gain}{-0.131}
\setresult{v037_pair_free_us3d_se3_completeness_m}{ci_low}{-0.171}
\setresult{v037_pair_free_us3d_se3_completeness_m}{ci_high}{-0.088}
\setresult{v037_pair_free_us3d_se3_completeness_m}{improved_n}{39}
\setresult{v037_pair_free_us3d_se3_completeness_m}{locations}{262}
\setresult{v037_pair_free_us3d_se3_completeness_m}{reduction_pct}{-9.2}
\setresult{v037_pair_free_us3d_se3_precision_0.5m}{gain}{0.037}
\setresult{v037_pair_free_us3d_se3_precision_0.5m}{ci_low}{0.033}
\setresult{v037_pair_free_us3d_se3_precision_0.5m}{ci_high}{0.041}
\setresult{v037_pair_free_us3d_se3_precision_0.5m}{improved_n}{237}
\setresult{v037_pair_free_us3d_se3_precision_0.5m}{locations}{262}
\setresult{v037_pair_free_us3d_se3_precision_0.5m}{reduction_pct}{18.7}
\setresult{v037_pair_free_us3d_se3_coverage_0.5m}{gain}{-0.017}
\setresult{v037_pair_free_us3d_se3_coverage_0.5m}{ci_low}{-0.024}
\setresult{v037_pair_free_us3d_se3_coverage_0.5m}{ci_high}{-0.011}
\setresult{v037_pair_free_us3d_se3_coverage_0.5m}{improved_n}{88}
\setresult{v037_pair_free_us3d_se3_coverage_0.5m}{locations}{262}
\setresult{v037_pair_free_us3d_se3_coverage_0.5m}{reduction_pct}{-4.5}
\setresult{v037_pair_free_us3d_se3_fscore_0.5m}{gain}{0.026}
\setresult{v037_pair_free_us3d_se3_fscore_0.5m}{ci_low}{0.021}
\setresult{v037_pair_free_us3d_se3_fscore_0.5m}{ci_high}{0.030}
\setresult{v037_pair_free_us3d_se3_fscore_0.5m}{improved_n}{201}
\setresult{v037_pair_free_us3d_se3_fscore_0.5m}{locations}{262}
\setresult{v037_pair_free_us3d_se3_fscore_0.5m}{reduction_pct}{9.8}
\setresult{v037_pair_free_us3d_se3_precision_1m}{gain}{0.066}
\setresult{v037_pair_free_us3d_se3_precision_1m}{ci_low}{0.060}
\setresult{v037_pair_free_us3d_se3_precision_1m}{ci_high}{0.072}
\setresult{v037_pair_free_us3d_se3_precision_1m}{improved_n}{244}
\setresult{v037_pair_free_us3d_se3_precision_1m}{locations}{262}
\setresult{v037_pair_free_us3d_se3_precision_1m}{reduction_pct}{16.4}
\setresult{v037_pair_free_us3d_se3_coverage_1m}{gain}{-0.042}
\setresult{v037_pair_free_us3d_se3_coverage_1m}{ci_low}{-0.049}
\setresult{v037_pair_free_us3d_se3_coverage_1m}{ci_high}{-0.035}
\setresult{v037_pair_free_us3d_se3_coverage_1m}{improved_n}{38}
\setresult{v037_pair_free_us3d_se3_coverage_1m}{locations}{262}
\setresult{v037_pair_free_us3d_se3_coverage_1m}{reduction_pct}{-6.9}
\setresult{v037_pair_free_us3d_se3_fscore_1m}{gain}{0.030}
\setresult{v037_pair_free_us3d_se3_fscore_1m}{ci_low}{0.024}
\setresult{v037_pair_free_us3d_se3_fscore_1m}{ci_high}{0.036}
\setresult{v037_pair_free_us3d_se3_fscore_1m}{improved_n}{196}
\setresult{v037_pair_free_us3d_se3_fscore_1m}{locations}{262}
\setresult{v037_pair_free_us3d_se3_fscore_1m}{reduction_pct}{6.2}
\setresult{v037_pair_free_us3d_se3_precision_2m}{gain}{0.078}
\setresult{v037_pair_free_us3d_se3_precision_2m}{ci_low}{0.071}
\setresult{v037_pair_free_us3d_se3_precision_2m}{ci_high}{0.085}
\setresult{v037_pair_free_us3d_se3_precision_2m}{improved_n}{255}
\setresult{v037_pair_free_us3d_se3_precision_2m}{locations}{262}
\setresult{v037_pair_free_us3d_se3_precision_2m}{reduction_pct}{11.7}
\setresult{v037_pair_free_us3d_se3_coverage_2m}{gain}{-0.037}
\setresult{v037_pair_free_us3d_se3_coverage_2m}{ci_low}{-0.044}
\setresult{v037_pair_free_us3d_se3_coverage_2m}{ci_high}{-0.031}
\setresult{v037_pair_free_us3d_se3_coverage_2m}{improved_n}{35}
\setresult{v037_pair_free_us3d_se3_coverage_2m}{locations}{262}
\setresult{v037_pair_free_us3d_se3_coverage_2m}{reduction_pct}{-4.7}
\setresult{v037_pair_free_us3d_se3_fscore_2m}{gain}{0.028}
\setresult{v037_pair_free_us3d_se3_fscore_2m}{ci_low}{0.021}
\setresult{v037_pair_free_us3d_se3_fscore_2m}{ci_high}{0.034}
\setresult{v037_pair_free_us3d_se3_fscore_2m}{improved_n}{188}
\setresult{v037_pair_free_us3d_se3_fscore_2m}{locations}{262}
\setresult{v037_pair_free_us3d_se3_fscore_2m}{reduction_pct}{3.8}
\setresult{v037_joint_free_us3d_independent_sim3}{reference_building_m}{4.652}
\setresult{v037_joint_free_us3d_independent_sim3}{group_building_m}{4.658}
\setresult{v037_joint_free_us3d_independent_sim3}{group_all_m}{4.427}
\setresult{v037_joint_free_us3d_independent_sim3}{reference_fit_building_m}{4.293}
\setresult{v037_joint_free_us3d_independent_sim3}{accuracy_m}{1.948}
\setresult{v037_joint_free_us3d_independent_sim3}{completeness_m}{1.417}
\setresult{v037_joint_free_us3d_independent_sim3}{precision_0.5m}{0.199}
\setresult{v037_joint_free_us3d_independent_sim3}{coverage_0.5m}{0.386}
\setresult{v037_joint_free_us3d_independent_sim3}{fscore_0.5m}{0.261}
\setresult{v037_joint_free_us3d_independent_sim3}{precision_1m}{0.403}
\setresult{v037_joint_free_us3d_independent_sim3}{coverage_1m}{0.611}
\setresult{v037_joint_free_us3d_independent_sim3}{fscore_1m}{0.483}
\setresult{v037_joint_free_us3d_independent_sim3}{precision_2m}{0.667}
\setresult{v037_joint_free_us3d_independent_sim3}{coverage_2m}{0.798}
\setresult{v037_joint_free_us3d_independent_sim3}{fscore_2m}{0.724}
\setresult{v037_joint_free_us3d_joint_sim3}{reference_building_m}{3.397}
\setresult{v037_joint_free_us3d_joint_sim3}{group_building_m}{3.421}
\setresult{v037_joint_free_us3d_joint_sim3}{group_all_m}{3.692}
\setresult{v037_joint_free_us3d_joint_sim3}{reference_fit_building_m}{3.331}
\setresult{v037_joint_free_us3d_joint_sim3}{accuracy_m}{1.576}
\setresult{v037_joint_free_us3d_joint_sim3}{completeness_m}{1.550}
\setresult{v037_joint_free_us3d_joint_sim3}{precision_0.5m}{0.236}
\setresult{v037_joint_free_us3d_joint_sim3}{coverage_0.5m}{0.369}
\setresult{v037_joint_free_us3d_joint_sim3}{fscore_0.5m}{0.287}
\setresult{v037_joint_free_us3d_joint_sim3}{precision_1m}{0.469}
\setresult{v037_joint_free_us3d_joint_sim3}{coverage_1m}{0.570}
\setresult{v037_joint_free_us3d_joint_sim3}{fscore_1m}{0.513}
\setresult{v037_joint_free_us3d_joint_sim3}{precision_2m}{0.745}
\setresult{v037_joint_free_us3d_joint_sim3}{coverage_2m}{0.761}
\setresult{v037_joint_free_us3d_joint_sim3}{fscore_2m}{0.752}
\setresult{v037_pair_free_us3d_sim3_reference_building_m}{gain}{1.255}
\setresult{v037_pair_free_us3d_sim3_reference_building_m}{ci_low}{1.051}
\setresult{v037_pair_free_us3d_sim3_reference_building_m}{ci_high}{1.493}
\setresult{v037_pair_free_us3d_sim3_reference_building_m}{improved_n}{248}
\setresult{v037_pair_free_us3d_sim3_reference_building_m}{locations}{262}
\setresult{v037_pair_free_us3d_sim3_reference_building_m}{reduction_pct}{27.0}
\setresult{v037_pair_free_us3d_sim3_group_building_m}{gain}{1.237}
\setresult{v037_pair_free_us3d_sim3_group_building_m}{ci_low}{1.050}
\setresult{v037_pair_free_us3d_sim3_group_building_m}{ci_high}{1.440}
\setresult{v037_pair_free_us3d_sim3_group_building_m}{improved_n}{256}
\setresult{v037_pair_free_us3d_sim3_group_building_m}{locations}{262}
\setresult{v037_pair_free_us3d_sim3_group_building_m}{reduction_pct}{26.6}
\setresult{v037_pair_free_us3d_sim3_group_all_m}{gain}{0.735}
\setresult{v037_pair_free_us3d_sim3_group_all_m}{ci_low}{0.632}
\setresult{v037_pair_free_us3d_sim3_group_all_m}{ci_high}{0.854}
\setresult{v037_pair_free_us3d_sim3_group_all_m}{improved_n}{252}
\setresult{v037_pair_free_us3d_sim3_group_all_m}{locations}{262}
\setresult{v037_pair_free_us3d_sim3_group_all_m}{reduction_pct}{16.6}
\setresult{v037_pair_free_us3d_sim3_reference_fit_building_m}{gain}{0.962}
\setresult{v037_pair_free_us3d_sim3_reference_fit_building_m}{ci_low}{0.809}
\setresult{v037_pair_free_us3d_sim3_reference_fit_building_m}{ci_high}{1.137}
\setresult{v037_pair_free_us3d_sim3_reference_fit_building_m}{improved_n}{239}
\setresult{v037_pair_free_us3d_sim3_reference_fit_building_m}{locations}{262}
\setresult{v037_pair_free_us3d_sim3_reference_fit_building_m}{reduction_pct}{22.4}
\setresult{v037_pair_free_us3d_sim3_accuracy_m}{gain}{0.372}
\setresult{v037_pair_free_us3d_sim3_accuracy_m}{ci_low}{0.325}
\setresult{v037_pair_free_us3d_sim3_accuracy_m}{ci_high}{0.426}
\setresult{v037_pair_free_us3d_sim3_accuracy_m}{improved_n}{253}
\setresult{v037_pair_free_us3d_sim3_accuracy_m}{locations}{262}
\setresult{v037_pair_free_us3d_sim3_accuracy_m}{reduction_pct}{19.1}
\setresult{v037_pair_free_us3d_sim3_completeness_m}{gain}{-0.133}
\setresult{v037_pair_free_us3d_sim3_completeness_m}{ci_low}{-0.172}
\setresult{v037_pair_free_us3d_sim3_completeness_m}{ci_high}{-0.092}
\setresult{v037_pair_free_us3d_sim3_completeness_m}{improved_n}{39}
\setresult{v037_pair_free_us3d_sim3_completeness_m}{locations}{262}
\setresult{v037_pair_free_us3d_sim3_completeness_m}{reduction_pct}{-9.4}
\setresult{v037_pair_free_us3d_sim3_precision_0.5m}{gain}{0.037}
\setresult{v037_pair_free_us3d_sim3_precision_0.5m}{ci_low}{0.033}
\setresult{v037_pair_free_us3d_sim3_precision_0.5m}{ci_high}{0.041}
\setresult{v037_pair_free_us3d_sim3_precision_0.5m}{improved_n}{238}
\setresult{v037_pair_free_us3d_sim3_precision_0.5m}{locations}{262}
\setresult{v037_pair_free_us3d_sim3_precision_0.5m}{reduction_pct}{18.7}
\setresult{v037_pair_free_us3d_sim3_coverage_0.5m}{gain}{-0.017}
\setresult{v037_pair_free_us3d_sim3_coverage_0.5m}{ci_low}{-0.024}
\setresult{v037_pair_free_us3d_sim3_coverage_0.5m}{ci_high}{-0.010}
\setresult{v037_pair_free_us3d_sim3_coverage_0.5m}{improved_n}{87}
\setresult{v037_pair_free_us3d_sim3_coverage_0.5m}{locations}{262}
\setresult{v037_pair_free_us3d_sim3_coverage_0.5m}{reduction_pct}{-4.4}
\setresult{v037_pair_free_us3d_sim3_fscore_0.5m}{gain}{0.026}
\setresult{v037_pair_free_us3d_sim3_fscore_0.5m}{ci_low}{0.021}
\setresult{v037_pair_free_us3d_sim3_fscore_0.5m}{ci_high}{0.030}
\setresult{v037_pair_free_us3d_sim3_fscore_0.5m}{improved_n}{200}
\setresult{v037_pair_free_us3d_sim3_fscore_0.5m}{locations}{262}
\setresult{v037_pair_free_us3d_sim3_fscore_0.5m}{reduction_pct}{9.8}
\setresult{v037_pair_free_us3d_sim3_precision_1m}{gain}{0.066}
\setresult{v037_pair_free_us3d_sim3_precision_1m}{ci_low}{0.060}
\setresult{v037_pair_free_us3d_sim3_precision_1m}{ci_high}{0.072}
\setresult{v037_pair_free_us3d_sim3_precision_1m}{improved_n}{244}
\setresult{v037_pair_free_us3d_sim3_precision_1m}{locations}{262}
\setresult{v037_pair_free_us3d_sim3_precision_1m}{reduction_pct}{16.4}
\setresult{v037_pair_free_us3d_sim3_coverage_1m}{gain}{-0.041}
\setresult{v037_pair_free_us3d_sim3_coverage_1m}{ci_low}{-0.049}
\setresult{v037_pair_free_us3d_sim3_coverage_1m}{ci_high}{-0.034}
\setresult{v037_pair_free_us3d_sim3_coverage_1m}{improved_n}{41}
\setresult{v037_pair_free_us3d_sim3_coverage_1m}{locations}{262}
\setresult{v037_pair_free_us3d_sim3_coverage_1m}{reduction_pct}{-6.8}
\setresult{v037_pair_free_us3d_sim3_fscore_1m}{gain}{0.030}
\setresult{v037_pair_free_us3d_sim3_fscore_1m}{ci_low}{0.024}
\setresult{v037_pair_free_us3d_sim3_fscore_1m}{ci_high}{0.036}
\setresult{v037_pair_free_us3d_sim3_fscore_1m}{improved_n}{195}
\setresult{v037_pair_free_us3d_sim3_fscore_1m}{locations}{262}
\setresult{v037_pair_free_us3d_sim3_fscore_1m}{reduction_pct}{6.2}
\setresult{v037_pair_free_us3d_sim3_precision_2m}{gain}{0.078}
\setresult{v037_pair_free_us3d_sim3_precision_2m}{ci_low}{0.071}
\setresult{v037_pair_free_us3d_sim3_precision_2m}{ci_high}{0.085}
\setresult{v037_pair_free_us3d_sim3_precision_2m}{improved_n}{252}
\setresult{v037_pair_free_us3d_sim3_precision_2m}{locations}{262}
\setresult{v037_pair_free_us3d_sim3_precision_2m}{reduction_pct}{11.7}
\setresult{v037_pair_free_us3d_sim3_coverage_2m}{gain}{-0.037}
\setresult{v037_pair_free_us3d_sim3_coverage_2m}{ci_low}{-0.043}
\setresult{v037_pair_free_us3d_sim3_coverage_2m}{ci_high}{-0.030}
\setresult{v037_pair_free_us3d_sim3_coverage_2m}{improved_n}{34}
\setresult{v037_pair_free_us3d_sim3_coverage_2m}{locations}{262}
\setresult{v037_pair_free_us3d_sim3_coverage_2m}{reduction_pct}{-4.6}
\setresult{v037_pair_free_us3d_sim3_fscore_2m}{gain}{0.028}
\setresult{v037_pair_free_us3d_sim3_fscore_2m}{ci_low}{0.022}
\setresult{v037_pair_free_us3d_sim3_fscore_2m}{ci_high}{0.035}
\setresult{v037_pair_free_us3d_sim3_fscore_2m}{improved_n}{191}
\setresult{v037_pair_free_us3d_sim3_fscore_2m}{locations}{262}
\setresult{v037_pair_free_us3d_sim3_fscore_2m}{reduction_pct}{3.8}
\setresult{v037_validation_500}{n1}{10.808}
\setresult{v037_validation_500}{n2}{9.824}
\setresult{v037_validation_500}{n4}{9.236}
\setresult{v037_validation_500}{mean}{9.956}
\setresult{v037_validation_3000}{n1}{8.089}
\setresult{v037_validation_3000}{n2}{6.741}
\setresult{v037_validation_3000}{n4}{5.969}
\setresult{v037_validation_3000}{mean}{6.933}
\setresult{v037_validation_6000}{n1}{7.215}
\setresult{v037_validation_6000}{n2}{5.922}
\setresult{v037_validation_6000}{n4}{5.328}
\setresult{v037_validation_6000}{mean}{6.155}

%% file: results/result_values_v040.tex
\setresult{v040_threecity_seattle_s4_n1}{se3}{5.238}
\setresult{v040_threecity_seattle_s4_n1}{sim3}{5.256}
\setresult{v040_threecity_seattle_s4_n1}{normal}{25.274}
\setresult{v040_threecity_seattle_s4_n1}{scale_pct}{1.0}
\setresult{v040_threecity_seattle_s4_n1}{locations}{90}
\setresult{v040_threecity_seattle_s4_n1}{targets}{180}
\setresult{v040_trainpair_seattle_s4_n1}{gain}{-0.050}
\setresult{v040_trainpair_seattle_s4_n1}{ci_low}{-0.151}
\setresult{v040_trainpair_seattle_s4_n1}{ci_high}{0.051}
\setresult{v040_trainpair_seattle_s4_n1}{improved_n}{44}
\setresult{v040_trainpair_seattle_s4_n1}{locations}{90}
\setresult{v040_threecity_seattle_s4_n2}{se3}{4.078}
\setresult{v040_threecity_seattle_s4_n2}{sim3}{4.082}
\setresult{v040_threecity_seattle_s4_n2}{normal}{24.580}
\setresult{v040_threecity_seattle_s4_n2}{scale_pct}{0.8}
\setresult{v040_threecity_seattle_s4_n2}{locations}{90}
\setresult{v040_threecity_seattle_s4_n2}{targets}{180}
\setresult{v040_trainpair_seattle_s4_n2}{gain}{-0.001}
\setresult{v040_trainpair_seattle_s4_n2}{ci_low}{-0.091}
\setresult{v040_trainpair_seattle_s4_n2}{ci_high}{0.095}
\setresult{v040_trainpair_seattle_s4_n2}{improved_n}{44}
\setresult{v040_trainpair_seattle_s4_n2}{locations}{90}
\setresult{v040_threecity_seattle_s4_n4}{se3}{3.711}
\setresult{v040_threecity_seattle_s4_n4}{sim3}{3.714}
\setresult{v040_threecity_seattle_s4_n4}{normal}{24.365}
\setresult{v040_threecity_seattle_s4_n4}{scale_pct}{0.8}
\setresult{v040_threecity_seattle_s4_n4}{locations}{90}
\setresult{v040_threecity_seattle_s4_n4}{targets}{180}
\setresult{v040_trainpair_seattle_s4_n4}{gain}{-0.053}
\setresult{v040_trainpair_seattle_s4_n4}{ci_low}{-0.128}
\setresult{v040_trainpair_seattle_s4_n4}{ci_high}{0.028}
\setresult{v040_trainpair_seattle_s4_n4}{improved_n}{31}
\setresult{v040_trainpair_seattle_s4_n4}{locations}{90}
\setresult{v040_threecity_seattle_s6_n1}{se3}{4.977}
\setresult{v040_threecity_seattle_s6_n1}{sim3}{4.991}
\setresult{v040_threecity_seattle_s6_n1}{normal}{25.066}
\setresult{v040_threecity_seattle_s6_n1}{scale_pct}{1.0}
\setresult{v040_threecity_seattle_s6_n1}{locations}{86}
\setresult{v040_threecity_seattle_s6_n1}{targets}{172}
\setresult{v040_trainpair_seattle_s6_n1}{gain}{-0.012}
\setresult{v040_trainpair_seattle_s6_n1}{ci_low}{-0.111}
\setresult{v040_trainpair_seattle_s6_n1}{ci_high}{0.087}
\setresult{v040_trainpair_seattle_s6_n1}{improved_n}{44}
\setresult{v040_trainpair_seattle_s6_n1}{locations}{86}
\setresult{v040_threecity_seattle_s6_n2}{se3}{3.883}
\setresult{v040_threecity_seattle_s6_n2}{sim3}{3.883}
\setresult{v040_threecity_seattle_s6_n2}{normal}{24.359}
\setresult{v040_threecity_seattle_s6_n2}{scale_pct}{0.8}
\setresult{v040_threecity_seattle_s6_n2}{locations}{86}
\setresult{v040_threecity_seattle_s6_n2}{targets}{172}
\setresult{v040_trainpair_seattle_s6_n2}{gain}{-0.024}
\setresult{v040_trainpair_seattle_s6_n2}{ci_low}{-0.108}
\setresult{v040_trainpair_seattle_s6_n2}{ci_high}{0.062}
\setresult{v040_trainpair_seattle_s6_n2}{improved_n}{41}
\setresult{v040_trainpair_seattle_s6_n2}{locations}{86}
\setresult{v040_threecity_seattle_s6_n4}{se3}{3.558}
\setresult{v040_threecity_seattle_s6_n4}{sim3}{3.558}
\setresult{v040_threecity_seattle_s6_n4}{normal}{24.137}
\setresult{v040_threecity_seattle_s6_n4}{scale_pct}{0.7}
\setresult{v040_threecity_seattle_s6_n4}{locations}{86}
\setresult{v040_threecity_seattle_s6_n4}{targets}{172}
\setresult{v040_trainpair_seattle_s6_n4}{gain}{-0.055}
\setresult{v040_trainpair_seattle_s6_n4}{ci_low}{-0.130}
\setresult{v040_trainpair_seattle_s6_n4}{ci_high}{0.030}
\setresult{v040_trainpair_seattle_s6_n4}{improved_n}{29}
\setresult{v040_trainpair_seattle_s6_n4}{locations}{86}
\setresult{v040_threecity_seattle_s6_n6}{se3}{3.472}
\setresult{v040_threecity_seattle_s6_n6}{sim3}{3.472}
\setresult{v040_threecity_seattle_s6_n6}{normal}{24.010}
\setresult{v040_threecity_seattle_s6_n6}{scale_pct}{0.8}
\setresult{v040_threecity_seattle_s6_n6}{locations}{86}
\setresult{v040_threecity_seattle_s6_n6}{targets}{172}
\setresult{v040_trainpair_seattle_s6_n6}{gain}{-0.052}
\setresult{v040_trainpair_seattle_s6_n6}{ci_low}{-0.126}
\setresult{v040_trainpair_seattle_s6_n6}{ci_high}{0.035}
\setresult{v040_trainpair_seattle_s6_n6}{improved_n}{26}
\setresult{v040_trainpair_seattle_s6_n6}{locations}{86}
\setresult{v040_threecity_synthetic_s4_n1}{se3}{4.541}
\setresult{v040_threecity_synthetic_s4_n1}{sim3}{4.531}
\setresult{v040_threecity_synthetic_s4_n1}{normal}{26.965}
\setresult{v040_threecity_synthetic_s4_n1}{scale_pct}{0.8}
\setresult{v040_threecity_synthetic_s4_n1}{locations}{30}
\setresult{v040_threecity_synthetic_s4_n1}{targets}{60}
\setresult{v040_trainpair_synthetic_s4_n1}{gain}{-0.202}
\setresult{v040_trainpair_synthetic_s4_n1}{ci_low}{-0.477}
\setresult{v040_trainpair_synthetic_s4_n1}{ci_high}{0.058}
\setresult{v040_trainpair_synthetic_s4_n1}{improved_n}{7}
\setresult{v040_trainpair_synthetic_s4_n1}{locations}{30}
\setresult{v040_threecity_synthetic_s4_n2}{se3}{3.059}
\setresult{v040_threecity_synthetic_s4_n2}{sim3}{3.047}
\setresult{v040_threecity_synthetic_s4_n2}{normal}{26.230}
\setresult{v040_threecity_synthetic_s4_n2}{scale_pct}{0.7}
\setresult{v040_threecity_synthetic_s4_n2}{locations}{30}
\setresult{v040_threecity_synthetic_s4_n2}{targets}{60}
\setresult{v040_trainpair_synthetic_s4_n2}{gain}{-0.148}
\setresult{v040_trainpair_synthetic_s4_n2}{ci_low}{-0.446}
\setresult{v040_trainpair_synthetic_s4_n2}{ci_high}{0.090}
\setresult{v040_trainpair_synthetic_s4_n2}{improved_n}{10}
\setresult{v040_trainpair_synthetic_s4_n2}{locations}{30}
\setresult{v040_threecity_synthetic_s4_n4}{se3}{2.734}
\setresult{v040_threecity_synthetic_s4_n4}{sim3}{2.726}
\setresult{v040_threecity_synthetic_s4_n4}{normal}{26.173}
\setresult{v040_threecity_synthetic_s4_n4}{scale_pct}{0.7}
\setresult{v040_threecity_synthetic_s4_n4}{locations}{30}
\setresult{v040_threecity_synthetic_s4_n4}{targets}{60}
\setresult{v040_trainpair_synthetic_s4_n4}{gain}{-0.146}
\setresult{v040_trainpair_synthetic_s4_n4}{ci_low}{-0.366}
\setresult{v040_trainpair_synthetic_s4_n4}{ci_high}{0.045}
\setresult{v040_trainpair_synthetic_s4_n4}{improved_n}{11}
\setresult{v040_trainpair_synthetic_s4_n4}{locations}{30}
\setresult{v040_threecity_us3d_s2_n1}{se3}{3.543}
\setresult{v040_threecity_us3d_s2_n1}{sim3}{3.520}
\setresult{v040_threecity_us3d_s2_n1}{normal}{28.842}
\setresult{v040_threecity_us3d_s2_n1}{scale_pct}{1.5}
\setresult{v040_threecity_us3d_s2_n1}{locations}{384}
\setresult{v040_threecity_us3d_s2_n1}{targets}{768}
\setresult{v040_trainpair_us3d_s2_n1}{gain}{1.013}
\setresult{v040_trainpair_us3d_s2_n1}{ci_low}{0.909}
\setresult{v040_trainpair_us3d_s2_n1}{ci_high}{1.116}
\setresult{v040_trainpair_us3d_s2_n1}{improved_n}{353}
\setresult{v040_trainpair_us3d_s2_n1}{locations}{384}
\setresult{v040_threecity_us3d_s2_n2}{se3}{2.897}
\setresult{v040_threecity_us3d_s2_n2}{sim3}{2.888}
\setresult{v040_threecity_us3d_s2_n2}{normal}{28.009}
\setresult{v040_threecity_us3d_s2_n2}{scale_pct}{1.4}
\setresult{v040_threecity_us3d_s2_n2}{locations}{384}
\setresult{v040_threecity_us3d_s2_n2}{targets}{768}
\setresult{v040_trainpair_us3d_s2_n2}{gain}{1.002}
\setresult{v040_trainpair_us3d_s2_n2}{ci_low}{0.914}
\setresult{v040_trainpair_us3d_s2_n2}{ci_high}{1.094}
\setresult{v040_trainpair_us3d_s2_n2}{improved_n}{366}
\setresult{v040_trainpair_us3d_s2_n2}{locations}{384}
\setresult{v040_threecity_us3d_s4_n1}{se3}{3.611}
\setresult{v040_threecity_us3d_s4_n1}{sim3}{3.582}
\setresult{v040_threecity_us3d_s4_n1}{normal}{28.508}
\setresult{v040_threecity_us3d_s4_n1}{scale_pct}{1.4}
\setresult{v040_threecity_us3d_s4_n1}{locations}{262}
\setresult{v040_threecity_us3d_s4_n1}{targets}{524}
\setresult{v040_trainpair_us3d_s4_n1}{gain}{0.978}
\setresult{v040_trainpair_us3d_s4_n1}{ci_low}{0.859}
\setresult{v040_trainpair_us3d_s4_n1}{ci_high}{1.107}
\setresult{v040_trainpair_us3d_s4_n1}{improved_n}{238}
\setresult{v040_trainpair_us3d_s4_n1}{locations}{262}
\setresult{v040_threecity_us3d_s4_n2}{se3}{2.916}
\setresult{v040_threecity_us3d_s4_n2}{sim3}{2.905}
\setresult{v040_threecity_us3d_s4_n2}{normal}{27.678}
\setresult{v040_threecity_us3d_s4_n2}{scale_pct}{1.3}
\setresult{v040_threecity_us3d_s4_n2}{locations}{262}
\setresult{v040_threecity_us3d_s4_n2}{targets}{524}
\setresult{v040_trainpair_us3d_s4_n2}{gain}{0.960}
\setresult{v040_trainpair_us3d_s4_n2}{ci_low}{0.859}
\setresult{v040_trainpair_us3d_s4_n2}{ci_high}{1.063}
\setresult{v040_trainpair_us3d_s4_n2}{improved_n}{250}
\setresult{v040_trainpair_us3d_s4_n2}{locations}{262}
\setresult{v040_threecity_us3d_s4_n4}{se3}{2.650}
\setresult{v040_threecity_us3d_s4_n4}{sim3}{2.643}
\setresult{v040_threecity_us3d_s4_n4}{normal}{27.328}
\setresult{v040_threecity_us3d_s4_n4}{scale_pct}{1.3}
\setresult{v040_threecity_us3d_s4_n4}{locations}{262}
\setresult{v040_threecity_us3d_s4_n4}{targets}{524}
\setresult{v040_trainpair_us3d_s4_n4}{gain}{0.970}
\setresult{v040_trainpair_us3d_s4_n4}{ci_low}{0.876}
\setresult{v040_trainpair_us3d_s4_n4}{ci_high}{1.066}
\setresult{v040_trainpair_us3d_s4_n4}{improved_n}{252}
\setresult{v040_trainpair_us3d_s4_n4}{locations}{262}
\setresult{v040_threecity_us3d_s6_n1}{se3}{3.597}
\setresult{v040_threecity_us3d_s6_n1}{sim3}{3.575}
\setresult{v040_threecity_us3d_s6_n1}{normal}{28.430}
\setresult{v040_threecity_us3d_s6_n1}{scale_pct}{1.4}
\setresult{v040_threecity_us3d_s6_n1}{locations}{235}
\setresult{v040_threecity_us3d_s6_n1}{targets}{470}
\setresult{v040_trainpair_us3d_s6_n1}{gain}{0.954}
\setresult{v040_trainpair_us3d_s6_n1}{ci_low}{0.827}
\setresult{v040_trainpair_us3d_s6_n1}{ci_high}{1.081}
\setresult{v040_trainpair_us3d_s6_n1}{improved_n}{212}
\setresult{v040_trainpair_us3d_s6_n1}{locations}{235}
\setresult{v040_threecity_us3d_s6_n2}{se3}{2.904}
\setresult{v040_threecity_us3d_s6_n2}{sim3}{2.892}
\setresult{v040_threecity_us3d_s6_n2}{normal}{27.602}
\setresult{v040_threecity_us3d_s6_n2}{scale_pct}{1.3}
\setresult{v040_threecity_us3d_s6_n2}{locations}{235}
\setresult{v040_threecity_us3d_s6_n2}{targets}{470}
\setresult{v040_trainpair_us3d_s6_n2}{gain}{0.970}
\setresult{v040_trainpair_us3d_s6_n2}{ci_low}{0.863}
\setresult{v040_trainpair_us3d_s6_n2}{ci_high}{1.078}
\setresult{v040_trainpair_us3d_s6_n2}{improved_n}{224}
\setresult{v040_trainpair_us3d_s6_n2}{locations}{235}
\setresult{v040_threecity_us3d_s6_n4}{se3}{2.630}
\setresult{v040_threecity_us3d_s6_n4}{sim3}{2.623}
\setresult{v040_threecity_us3d_s6_n4}{normal}{27.250}
\setresult{v040_threecity_us3d_s6_n4}{scale_pct}{1.2}
\setresult{v040_threecity_us3d_s6_n4}{locations}{235}
\setresult{v040_threecity_us3d_s6_n4}{targets}{470}
\setresult{v040_trainpair_us3d_s6_n4}{gain}{0.972}
\setresult{v040_trainpair_us3d_s6_n4}{ci_low}{0.878}
\setresult{v040_trainpair_us3d_s6_n4}{ci_high}{1.073}
\setresult{v040_trainpair_us3d_s6_n4}{improved_n}{227}
\setresult{v040_trainpair_us3d_s6_n4}{locations}{235}
\setresult{v040_threecity_us3d_s6_n6}{se3}{2.552}
\setresult{v040_threecity_us3d_s6_n6}{sim3}{2.547}
\setresult{v040_threecity_us3d_s6_n6}{normal}{27.159}
\setresult{v040_threecity_us3d_s6_n6}{scale_pct}{1.2}
\setresult{v040_threecity_us3d_s6_n6}{locations}{235}
\setresult{v040_threecity_us3d_s6_n6}{targets}{470}
\setresult{v040_trainpair_us3d_s6_n6}{gain}{0.970}
\setresult{v040_trainpair_us3d_s6_n6}{ci_low}{0.875}
\setresult{v040_trainpair_us3d_s6_n6}{ci_high}{1.074}
\setresult{v040_trainpair_us3d_s6_n6}{improved_n}{229}
\setresult{v040_trainpair_us3d_s6_n6}{locations}{235}
\setresult{v040_threecity_val_s4_n1}{se3}{5.368}
\setresult{v040_threecity_val_s4_n1}{sim3}{5.360}
\setresult{v040_threecity_val_s4_n1}{normal}{29.146}
\setresult{v040_threecity_val_s4_n1}{scale_pct}{0.8}
\setresult{v040_threecity_val_s4_n1}{locations}{30}
\setresult{v040_threecity_val_s4_n1}{targets}{60}
\setresult{v040_trainpair_val_s4_n1}{gain}{-0.122}
\setresult{v040_trainpair_val_s4_n1}{ci_low}{-0.364}
\setresult{v040_trainpair_val_s4_n1}{ci_high}{0.185}
\setresult{v040_trainpair_val_s4_n1}{improved_n}{7}
\setresult{v040_trainpair_val_s4_n1}{locations}{30}
\setresult{v040_threecity_val_s4_n2}{se3}{3.937}
\setresult{v040_threecity_val_s4_n2}{sim3}{3.930}
\setresult{v040_threecity_val_s4_n2}{normal}{28.504}
\setresult{v040_threecity_val_s4_n2}{scale_pct}{0.6}
\setresult{v040_threecity_val_s4_n2}{locations}{30}
\setresult{v040_threecity_val_s4_n2}{targets}{60}
\setresult{v040_trainpair_val_s4_n2}{gain}{-0.168}
\setresult{v040_trainpair_val_s4_n2}{ci_low}{-0.298}
\setresult{v040_trainpair_val_s4_n2}{ci_high}{-0.051}
\setresult{v040_trainpair_val_s4_n2}{improved_n}{8}
\setresult{v040_trainpair_val_s4_n2}{locations}{30}
\setresult{v040_threecity_val_s4_n4}{se3}{3.481}
\setresult{v040_threecity_val_s4_n4}{sim3}{3.480}
\setresult{v040_threecity_val_s4_n4}{normal}{28.375}
\setresult{v040_threecity_val_s4_n4}{scale_pct}{0.5}
\setresult{v040_threecity_val_s4_n4}{locations}{30}
\setresult{v040_threecity_val_s4_n4}{targets}{60}
\setresult{v040_trainpair_val_s4_n4}{gain}{-0.125}
\setresult{v040_trainpair_val_s4_n4}{ci_low}{-0.222}
\setresult{v040_trainpair_val_s4_n4}{ci_high}{-0.033}
\setresult{v040_trainpair_val_s4_n4}{improved_n}{8}
\setresult{v040_trainpair_val_s4_n4}{locations}{30}
\setresult{v040_axis_threecity_seattle_all}{point3d_m}{3.714}
\setresult{v040_axis_threecity_seattle_all}{vertical_m}{3.184}
\setresult{v040_axis_threecity_seattle_all}{horizontal_m}{1.423}
\setresult{v040_axis_threecity_seattle_all}{locations}{90}
\setresult{v040_axis_threecity_seattle_low}{point3d_m}{3.022}
\setresult{v040_axis_threecity_seattle_low}{vertical_m}{2.536}
\setresult{v040_axis_threecity_seattle_low}{horizontal_m}{1.220}
\setresult{v040_axis_threecity_seattle_low}{locations}{90}
\setresult{v040_axis_threecity_seattle_medium}{point3d_m}{5.999}
\setresult{v040_axis_threecity_seattle_medium}{vertical_m}{5.130}
\setresult{v040_axis_threecity_seattle_medium}{horizontal_m}{2.443}
\setresult{v040_axis_threecity_seattle_medium}{locations}{79}
\setresult{v040_axis_threecity_seattle_high}{point3d_m}{12.450}
\setresult{v040_axis_threecity_seattle_high}{vertical_m}{11.413}
\setresult{v040_axis_threecity_seattle_high}{horizontal_m}{3.705}
\setresult{v040_axis_threecity_seattle_high}{locations}{40}
\setresult{v040_axis_threecity_us3d_all}{point3d_m}{2.643}
\setresult{v040_axis_threecity_us3d_all}{vertical_m}{2.160}
\setresult{v040_axis_threecity_us3d_all}{horizontal_m}{1.219}
\setresult{v040_axis_threecity_us3d_all}{locations}{262}
\setresult{v040_axis_threecity_us3d_low}{point3d_m}{2.865}
\setresult{v040_axis_threecity_us3d_low}{vertical_m}{2.352}
\setresult{v040_axis_threecity_us3d_low}{horizontal_m}{1.330}
\setresult{v040_axis_threecity_us3d_low}{locations}{262}
\setresult{v040_axis_threecity_us3d_medium}{point3d_m}{7.249}
\setresult{v040_axis_threecity_us3d_medium}{vertical_m}{5.715}
\setresult{v040_axis_threecity_us3d_medium}{horizontal_m}{3.750}
\setresult{v040_axis_threecity_us3d_medium}{locations}{179}
\setresult{v040_axis_threecity_us3d_high}{point3d_m}{17.437}
\setresult{v040_axis_threecity_us3d_high}{vertical_m}{14.027}
\setresult{v040_axis_threecity_us3d_high}{horizontal_m}{8.566}
\setresult{v040_axis_threecity_us3d_high}{locations}{23}
\setresult{v040_seattle_derived}{se3_change_pct}{-1.4}
\setresult{v040_seattle_derived}{gain16_pct}{30.2}
\setresult{v040_us3d_derived}{se3_change_pct}{42.4}
\setresult{v040_us3d_derived}{gain16_pct}{29.1}
\setresult{v040_repeat_threecity_seattle}{repeat}{5.313}
\setresult{v040_repeat_threecity_seattle}{real}{3.708}
\setresult{v040_repeat_threecity_seattle}{gain}{1.605}
\setresult{v040_repeat_threecity_seattle}{ci_low}{1.218}
\setresult{v040_repeat_threecity_seattle}{ci_high}{2.035}
\setresult{v040_repeat_threecity_seattle}{improved_n}{85}
\setresult{v040_repeat_threecity_seattle}{locations}{90}
\setresult{v040_repeat_threecity_us3d}{repeat}{4.237}
\setresult{v040_repeat_threecity_us3d}{real}{3.080}
\setresult{v040_repeat_threecity_us3d}{gain}{1.157}
\setresult{v040_repeat_threecity_us3d}{ci_low}{0.985}
\setresult{v040_repeat_threecity_us3d}{ci_high}{1.342}
\setresult{v040_repeat_threecity_us3d}{improved_n}{238}
\setresult{v040_repeat_threecity_us3d}{locations}{262}
\setresult{v040_joint_threecity_seattle_independent_se3}{reference_building_m}{5.604}
\setresult{v040_joint_threecity_seattle_independent_se3}{group_building_m}{5.580}
\setresult{v040_joint_threecity_seattle_independent_se3}{group_all_m}{4.749}
\setresult{v040_joint_threecity_seattle_independent_se3}{reference_fit_building_m}{5.237}
\setresult{v040_joint_threecity_seattle_independent_se3}{accuracy_m}{2.442}
\setresult{v040_joint_threecity_seattle_independent_se3}{completeness_m}{1.627}
\setresult{v040_joint_threecity_seattle_independent_se3}{precision_0.5m}{0.186}
\setresult{v040_joint_threecity_seattle_independent_se3}{coverage_0.5m}{0.387}
\setresult{v040_joint_threecity_seattle_independent_se3}{fscore_0.5m}{0.250}
\setresult{v040_joint_threecity_seattle_independent_se3}{precision_1m}{0.371}
\setresult{v040_joint_threecity_seattle_independent_se3}{coverage_1m}{0.594}
\setresult{v040_joint_threecity_seattle_independent_se3}{fscore_1m}{0.454}
\setresult{v040_joint_threecity_seattle_independent_se3}{precision_2m}{0.614}
\setresult{v040_joint_threecity_seattle_independent_se3}{coverage_2m}{0.775}
\setresult{v040_joint_threecity_seattle_independent_se3}{fscore_2m}{0.682}
\setresult{v040_joint_threecity_seattle_joint_se3}{reference_building_m}{3.705}
\setresult{v040_joint_threecity_seattle_joint_se3}{group_building_m}{3.746}
\setresult{v040_joint_threecity_seattle_joint_se3}{group_all_m}{3.316}
\setresult{v040_joint_threecity_seattle_joint_se3}{reference_fit_building_m}{3.611}
\setresult{v040_joint_threecity_seattle_joint_se3}{accuracy_m}{1.714}
\setresult{v040_joint_threecity_seattle_joint_se3}{completeness_m}{1.621}
\setresult{v040_joint_threecity_seattle_joint_se3}{precision_0.5m}{0.248}
\setresult{v040_joint_threecity_seattle_joint_se3}{coverage_0.5m}{0.358}
\setresult{v040_joint_threecity_seattle_joint_se3}{fscore_0.5m}{0.293}
\setresult{v040_joint_threecity_seattle_joint_se3}{precision_1m}{0.476}
\setresult{v040_joint_threecity_seattle_joint_se3}{coverage_1m}{0.569}
\setresult{v040_joint_threecity_seattle_joint_se3}{fscore_1m}{0.518}
\setresult{v040_joint_threecity_seattle_joint_se3}{precision_2m}{0.729}
\setresult{v040_joint_threecity_seattle_joint_se3}{coverage_2m}{0.770}
\setresult{v040_joint_threecity_seattle_joint_se3}{fscore_2m}{0.748}
\setresult{v040_pair_threecity_seattle_se3_reference_building_m}{gain}{1.899}
\setresult{v040_pair_threecity_seattle_se3_reference_building_m}{ci_low}{1.536}
\setresult{v040_pair_threecity_seattle_se3_reference_building_m}{ci_high}{2.299}
\setresult{v040_pair_threecity_seattle_se3_reference_building_m}{improved_n}{90}
\setresult{v040_pair_threecity_seattle_se3_reference_building_m}{locations}{90}
\setresult{v040_pair_threecity_seattle_se3_reference_building_m}{reduction_pct}{33.9}
\setresult{v040_pair_threecity_seattle_se3_group_building_m}{gain}{1.834}
\setresult{v040_pair_threecity_seattle_se3_group_building_m}{ci_low}{1.482}
\setresult{v040_pair_threecity_seattle_se3_group_building_m}{ci_high}{2.234}
\setresult{v040_pair_threecity_seattle_se3_group_building_m}{improved_n}{89}
\setresult{v040_pair_threecity_seattle_se3_group_building_m}{locations}{90}
\setresult{v040_pair_threecity_seattle_se3_group_building_m}{reduction_pct}{32.9}
\setresult{v040_pair_threecity_seattle_se3_group_all_m}{gain}{1.432}
\setresult{v040_pair_threecity_seattle_se3_group_all_m}{ci_low}{1.131}
\setresult{v040_pair_threecity_seattle_se3_group_all_m}{ci_high}{1.766}
\setresult{v040_pair_threecity_seattle_se3_group_all_m}{improved_n}{89}
\setresult{v040_pair_threecity_seattle_se3_group_all_m}{locations}{90}
\setresult{v040_pair_threecity_seattle_se3_group_all_m}{reduction_pct}{30.2}
\setresult{v040_pair_threecity_seattle_se3_reference_fit_building_m}{gain}{1.626}
\setresult{v040_pair_threecity_seattle_se3_reference_fit_building_m}{ci_low}{1.276}
\setresult{v040_pair_threecity_seattle_se3_reference_fit_building_m}{ci_high}{2.007}
\setresult{v040_pair_threecity_seattle_se3_reference_fit_building_m}{improved_n}{90}
\setresult{v040_pair_threecity_seattle_se3_reference_fit_building_m}{locations}{90}
\setresult{v040_pair_threecity_seattle_se3_reference_fit_building_m}{reduction_pct}{31.0}
\setresult{v040_pair_threecity_seattle_se3_accuracy_m}{gain}{0.728}
\setresult{v040_pair_threecity_seattle_se3_accuracy_m}{ci_low}{0.585}
\setresult{v040_pair_threecity_seattle_se3_accuracy_m}{ci_high}{0.883}
\setresult{v040_pair_threecity_seattle_se3_accuracy_m}{improved_n}{90}
\setresult{v040_pair_threecity_seattle_se3_accuracy_m}{locations}{90}
\setresult{v040_pair_threecity_seattle_se3_accuracy_m}{reduction_pct}{29.8}
\setresult{v040_pair_threecity_seattle_se3_completeness_m}{gain}{0.007}
\setresult{v040_pair_threecity_seattle_se3_completeness_m}{ci_low}{-0.097}
\setresult{v040_pair_threecity_seattle_se3_completeness_m}{ci_high}{0.117}
\setresult{v040_pair_threecity_seattle_se3_completeness_m}{improved_n}{32}
\setresult{v040_pair_threecity_seattle_se3_completeness_m}{locations}{90}
\setresult{v040_pair_threecity_seattle_se3_completeness_m}{reduction_pct}{0.4}
\setresult{v040_pair_threecity_seattle_se3_precision_0.5m}{gain}{0.063}
\setresult{v040_pair_threecity_seattle_se3_precision_0.5m}{ci_low}{0.051}
\setresult{v040_pair_threecity_seattle_se3_precision_0.5m}{ci_high}{0.076}
\setresult{v040_pair_threecity_seattle_se3_precision_0.5m}{improved_n}{79}
\setresult{v040_pair_threecity_seattle_se3_precision_0.5m}{locations}{90}
\setresult{v040_pair_threecity_seattle_se3_precision_0.5m}{reduction_pct}{33.8}
\setresult{v040_pair_threecity_seattle_se3_coverage_0.5m}{gain}{-0.029}
\setresult{v040_pair_threecity_seattle_se3_coverage_0.5m}{ci_low}{-0.048}
\setresult{v040_pair_threecity_seattle_se3_coverage_0.5m}{ci_high}{-0.009}
\setresult{v040_pair_threecity_seattle_se3_coverage_0.5m}{improved_n}{30}
\setresult{v040_pair_threecity_seattle_se3_coverage_0.5m}{locations}{90}
\setresult{v040_pair_threecity_seattle_se3_coverage_0.5m}{reduction_pct}{-7.5}
\setresult{v040_pair_threecity_seattle_se3_fscore_0.5m}{gain}{0.043}
\setresult{v040_pair_threecity_seattle_se3_fscore_0.5m}{ci_low}{0.029}
\setresult{v040_pair_threecity_seattle_se3_fscore_0.5m}{ci_high}{0.057}
\setresult{v040_pair_threecity_seattle_se3_fscore_0.5m}{improved_n}{64}
\setresult{v040_pair_threecity_seattle_se3_fscore_0.5m}{locations}{90}
\setresult{v040_pair_threecity_seattle_se3_fscore_0.5m}{reduction_pct}{17.1}
\setresult{v040_pair_threecity_seattle_se3_precision_1m}{gain}{0.105}
\setresult{v040_pair_threecity_seattle_se3_precision_1m}{ci_low}{0.088}
\setresult{v040_pair_threecity_seattle_se3_precision_1m}{ci_high}{0.124}
\setresult{v040_pair_threecity_seattle_se3_precision_1m}{improved_n}{86}
\setresult{v040_pair_threecity_seattle_se3_precision_1m}{locations}{90}
\setresult{v040_pair_threecity_seattle_se3_precision_1m}{reduction_pct}{28.4}
\setresult{v040_pair_threecity_seattle_se3_coverage_1m}{gain}{-0.025}
\setresult{v040_pair_threecity_seattle_se3_coverage_1m}{ci_low}{-0.047}
\setresult{v040_pair_threecity_seattle_se3_coverage_1m}{ci_high}{-0.003}
\setresult{v040_pair_threecity_seattle_se3_coverage_1m}{improved_n}{31}
\setresult{v040_pair_threecity_seattle_se3_coverage_1m}{locations}{90}
\setresult{v040_pair_threecity_seattle_se3_coverage_1m}{reduction_pct}{-4.2}
\setresult{v040_pair_threecity_seattle_se3_fscore_1m}{gain}{0.064}
\setresult{v040_pair_threecity_seattle_se3_fscore_1m}{ci_low}{0.046}
\setresult{v040_pair_threecity_seattle_se3_fscore_1m}{ci_high}{0.083}
\setresult{v040_pair_threecity_seattle_se3_fscore_1m}{improved_n}{68}
\setresult{v040_pair_threecity_seattle_se3_fscore_1m}{locations}{90}
\setresult{v040_pair_threecity_seattle_se3_fscore_1m}{reduction_pct}{14.0}
\setresult{v040_pair_threecity_seattle_se3_precision_2m}{gain}{0.115}
\setresult{v040_pair_threecity_seattle_se3_precision_2m}{ci_low}{0.096}
\setresult{v040_pair_threecity_seattle_se3_precision_2m}{ci_high}{0.136}
\setresult{v040_pair_threecity_seattle_se3_precision_2m}{improved_n}{85}
\setresult{v040_pair_threecity_seattle_se3_precision_2m}{locations}{90}
\setresult{v040_pair_threecity_seattle_se3_precision_2m}{reduction_pct}{18.8}
\setresult{v040_pair_threecity_seattle_se3_coverage_2m}{gain}{-0.004}
\setresult{v040_pair_threecity_seattle_se3_coverage_2m}{ci_low}{-0.022}
\setresult{v040_pair_threecity_seattle_se3_coverage_2m}{ci_high}{0.014}
\setresult{v040_pair_threecity_seattle_se3_coverage_2m}{improved_n}{33}
\setresult{v040_pair_threecity_seattle_se3_coverage_2m}{locations}{90}
\setresult{v040_pair_threecity_seattle_se3_coverage_2m}{reduction_pct}{-0.6}
\setresult{v040_pair_threecity_seattle_se3_fscore_2m}{gain}{0.067}
\setresult{v040_pair_threecity_seattle_se3_fscore_2m}{ci_low}{0.048}
\setresult{v040_pair_threecity_seattle_se3_fscore_2m}{ci_high}{0.087}
\setresult{v040_pair_threecity_seattle_se3_fscore_2m}{improved_n}{73}
\setresult{v040_pair_threecity_seattle_se3_fscore_2m}{locations}{90}
\setresult{v040_pair_threecity_seattle_se3_fscore_2m}{reduction_pct}{9.8}
\setresult{v040_joint_threecity_seattle_independent_sim3}{reference_building_m}{5.626}
\setresult{v040_joint_threecity_seattle_independent_sim3}{group_building_m}{5.595}
\setresult{v040_joint_threecity_seattle_independent_sim3}{group_all_m}{4.750}
\setresult{v040_joint_threecity_seattle_independent_sim3}{reference_fit_building_m}{5.254}
\setresult{v040_joint_threecity_seattle_independent_sim3}{accuracy_m}{2.434}
\setresult{v040_joint_threecity_seattle_independent_sim3}{completeness_m}{1.585}
\setresult{v040_joint_threecity_seattle_independent_sim3}{precision_0.5m}{0.186}
\setresult{v040_joint_threecity_seattle_independent_sim3}{coverage_0.5m}{0.387}
\setresult{v040_joint_threecity_seattle_independent_sim3}{fscore_0.5m}{0.250}
\setresult{v040_joint_threecity_seattle_independent_sim3}{precision_1m}{0.371}
\setresult{v040_joint_threecity_seattle_independent_sim3}{coverage_1m}{0.595}
\setresult{v040_joint_threecity_seattle_independent_sim3}{fscore_1m}{0.454}
\setresult{v040_joint_threecity_seattle_independent_sim3}{precision_2m}{0.613}
\setresult{v040_joint_threecity_seattle_independent_sim3}{coverage_2m}{0.776}
\setresult{v040_joint_threecity_seattle_independent_sim3}{fscore_2m}{0.682}
\setresult{v040_joint_threecity_seattle_joint_sim3}{reference_building_m}{3.708}
\setresult{v040_joint_threecity_seattle_joint_sim3}{group_building_m}{3.749}
\setresult{v040_joint_threecity_seattle_joint_sim3}{group_all_m}{3.307}
\setresult{v040_joint_threecity_seattle_joint_sim3}{reference_fit_building_m}{3.616}
\setresult{v040_joint_threecity_seattle_joint_sim3}{accuracy_m}{1.697}
\setresult{v040_joint_threecity_seattle_joint_sim3}{completeness_m}{1.570}
\setresult{v040_joint_threecity_seattle_joint_sim3}{precision_0.5m}{0.249}
\setresult{v040_joint_threecity_seattle_joint_sim3}{coverage_0.5m}{0.359}
\setresult{v040_joint_threecity_seattle_joint_sim3}{fscore_0.5m}{0.293}
\setresult{v040_joint_threecity_seattle_joint_sim3}{precision_1m}{0.476}
\setresult{v040_joint_threecity_seattle_joint_sim3}{coverage_1m}{0.569}
\setresult{v040_joint_threecity_seattle_joint_sim3}{fscore_1m}{0.518}
\setresult{v040_joint_threecity_seattle_joint_sim3}{precision_2m}{0.729}
\setresult{v040_joint_threecity_seattle_joint_sim3}{coverage_2m}{0.772}
\setresult{v040_joint_threecity_seattle_joint_sim3}{fscore_2m}{0.750}
\setresult{v040_pair_threecity_seattle_sim3_reference_building_m}{gain}{1.918}
\setresult{v040_pair_threecity_seattle_sim3_reference_building_m}{ci_low}{1.545}
\setresult{v040_pair_threecity_seattle_sim3_reference_building_m}{ci_high}{2.327}
\setresult{v040_pair_threecity_seattle_sim3_reference_building_m}{improved_n}{90}
\setresult{v040_pair_threecity_seattle_sim3_reference_building_m}{locations}{90}
\setresult{v040_pair_threecity_seattle_sim3_reference_building_m}{reduction_pct}{34.1}
\setresult{v040_pair_threecity_seattle_sim3_group_building_m}{gain}{1.846}
\setresult{v040_pair_threecity_seattle_sim3_group_building_m}{ci_low}{1.487}
\setresult{v040_pair_threecity_seattle_sim3_group_building_m}{ci_high}{2.252}
\setresult{v040_pair_threecity_seattle_sim3_group_building_m}{improved_n}{89}
\setresult{v040_pair_threecity_seattle_sim3_group_building_m}{locations}{90}
\setresult{v040_pair_threecity_seattle_sim3_group_building_m}{reduction_pct}{33.0}
\setresult{v040_pair_threecity_seattle_sim3_group_all_m}{gain}{1.443}
\setresult{v040_pair_threecity_seattle_sim3_group_all_m}{ci_low}{1.136}
\setresult{v040_pair_threecity_seattle_sim3_group_all_m}{ci_high}{1.784}
\setresult{v040_pair_threecity_seattle_sim3_group_all_m}{improved_n}{89}
\setresult{v040_pair_threecity_seattle_sim3_group_all_m}{locations}{90}
\setresult{v040_pair_threecity_seattle_sim3_group_all_m}{reduction_pct}{30.4}
\setresult{v040_pair_threecity_seattle_sim3_reference_fit_building_m}{gain}{1.638}
\setresult{v040_pair_threecity_seattle_sim3_reference_fit_building_m}{ci_low}{1.281}
\setresult{v040_pair_threecity_seattle_sim3_reference_fit_building_m}{ci_high}{2.026}
\setresult{v040_pair_threecity_seattle_sim3_reference_fit_building_m}{improved_n}{90}
\setresult{v040_pair_threecity_seattle_sim3_reference_fit_building_m}{locations}{90}
\setresult{v040_pair_threecity_seattle_sim3_reference_fit_building_m}{reduction_pct}{31.2}
\setresult{v040_pair_threecity_seattle_sim3_accuracy_m}{gain}{0.737}
\setresult{v040_pair_threecity_seattle_sim3_accuracy_m}{ci_low}{0.592}
\setresult{v040_pair_threecity_seattle_sim3_accuracy_m}{ci_high}{0.895}
\setresult{v040_pair_threecity_seattle_sim3_accuracy_m}{improved_n}{90}
\setresult{v040_pair_threecity_seattle_sim3_accuracy_m}{locations}{90}
\setresult{v040_pair_threecity_seattle_sim3_accuracy_m}{reduction_pct}{30.3}
\setresult{v040_pair_threecity_seattle_sim3_completeness_m}{gain}{0.014}
\setresult{v040_pair_threecity_seattle_sim3_completeness_m}{ci_low}{-0.090}
\setresult{v040_pair_threecity_seattle_sim3_completeness_m}{ci_high}{0.125}
\setresult{v040_pair_threecity_seattle_sim3_completeness_m}{improved_n}{33}
\setresult{v040_pair_threecity_seattle_sim3_completeness_m}{locations}{90}
\setresult{v040_pair_threecity_seattle_sim3_completeness_m}{reduction_pct}{0.9}
\setresult{v040_pair_threecity_seattle_sim3_precision_0.5m}{gain}{0.063}
\setresult{v040_pair_threecity_seattle_sim3_precision_0.5m}{ci_low}{0.051}
\setresult{v040_pair_threecity_seattle_sim3_precision_0.5m}{ci_high}{0.076}
\setresult{v040_pair_threecity_seattle_sim3_precision_0.5m}{improved_n}{81}
\setresult{v040_pair_threecity_seattle_sim3_precision_0.5m}{locations}{90}
\setresult{v040_pair_threecity_seattle_sim3_precision_0.5m}{reduction_pct}{33.9}
\setresult{v040_pair_threecity_seattle_sim3_coverage_0.5m}{gain}{-0.028}
\setresult{v040_pair_threecity_seattle_sim3_coverage_0.5m}{ci_low}{-0.047}
\setresult{v040_pair_threecity_seattle_sim3_coverage_0.5m}{ci_high}{-0.008}
\setresult{v040_pair_threecity_seattle_sim3_coverage_0.5m}{improved_n}{29}
\setresult{v040_pair_threecity_seattle_sim3_coverage_0.5m}{locations}{90}
\setresult{v040_pair_threecity_seattle_sim3_coverage_0.5m}{reduction_pct}{-7.3}
\setresult{v040_pair_threecity_seattle_sim3_fscore_0.5m}{gain}{0.043}
\setresult{v040_pair_threecity_seattle_sim3_fscore_0.5m}{ci_low}{0.030}
\setresult{v040_pair_threecity_seattle_sim3_fscore_0.5m}{ci_high}{0.057}
\setresult{v040_pair_threecity_seattle_sim3_fscore_0.5m}{improved_n}{63}
\setresult{v040_pair_threecity_seattle_sim3_fscore_0.5m}{locations}{90}
\setresult{v040_pair_threecity_seattle_sim3_fscore_0.5m}{reduction_pct}{17.2}
\setresult{v040_pair_threecity_seattle_sim3_precision_1m}{gain}{0.105}
\setresult{v040_pair_threecity_seattle_sim3_precision_1m}{ci_low}{0.088}
\setresult{v040_pair_threecity_seattle_sim3_precision_1m}{ci_high}{0.124}
\setresult{v040_pair_threecity_seattle_sim3_precision_1m}{improved_n}{85}
\setresult{v040_pair_threecity_seattle_sim3_precision_1m}{locations}{90}
\setresult{v040_pair_threecity_seattle_sim3_precision_1m}{reduction_pct}{28.4}
\setresult{v040_pair_threecity_seattle_sim3_coverage_1m}{gain}{-0.025}
\setresult{v040_pair_threecity_seattle_sim3_coverage_1m}{ci_low}{-0.047}
\setresult{v040_pair_threecity_seattle_sim3_coverage_1m}{ci_high}{-0.003}
\setresult{v040_pair_threecity_seattle_sim3_coverage_1m}{improved_n}{31}
\setresult{v040_pair_threecity_seattle_sim3_coverage_1m}{locations}{90}
\setresult{v040_pair_threecity_seattle_sim3_coverage_1m}{reduction_pct}{-4.2}
\setresult{v040_pair_threecity_seattle_sim3_fscore_1m}{gain}{0.064}
\setresult{v040_pair_threecity_seattle_sim3_fscore_1m}{ci_low}{0.045}
\setresult{v040_pair_threecity_seattle_sim3_fscore_1m}{ci_high}{0.083}
\setresult{v040_pair_threecity_seattle_sim3_fscore_1m}{improved_n}{68}
\setresult{v040_pair_threecity_seattle_sim3_fscore_1m}{locations}{90}
\setresult{v040_pair_threecity_seattle_sim3_fscore_1m}{reduction_pct}{14.0}
\setresult{v040_pair_threecity_seattle_sim3_precision_2m}{gain}{0.116}
\setresult{v040_pair_threecity_seattle_sim3_precision_2m}{ci_low}{0.096}
\setresult{v040_pair_threecity_seattle_sim3_precision_2m}{ci_high}{0.137}
\setresult{v040_pair_threecity_seattle_sim3_precision_2m}{improved_n}{85}
\setresult{v040_pair_threecity_seattle_sim3_precision_2m}{locations}{90}
\setresult{v040_pair_threecity_seattle_sim3_precision_2m}{reduction_pct}{18.9}
\setresult{v040_pair_threecity_seattle_sim3_coverage_2m}{gain}{-0.004}
\setresult{v040_pair_threecity_seattle_sim3_coverage_2m}{ci_low}{-0.022}
\setresult{v040_pair_threecity_seattle_sim3_coverage_2m}{ci_high}{0.015}
\setresult{v040_pair_threecity_seattle_sim3_coverage_2m}{improved_n}{34}
\setresult{v040_pair_threecity_seattle_sim3_coverage_2m}{locations}{90}
\setresult{v040_pair_threecity_seattle_sim3_coverage_2m}{reduction_pct}{-0.5}
\setresult{v040_pair_threecity_seattle_sim3_fscore_2m}{gain}{0.068}
\setresult{v040_pair_threecity_seattle_sim3_fscore_2m}{ci_low}{0.049}
\setresult{v040_pair_threecity_seattle_sim3_fscore_2m}{ci_high}{0.088}
\setresult{v040_pair_threecity_seattle_sim3_fscore_2m}{improved_n}{73}
\setresult{v040_pair_threecity_seattle_sim3_fscore_2m}{locations}{90}
\setresult{v040_pair_threecity_seattle_sim3_fscore_2m}{reduction_pct}{9.9}
\setresult{v040_joint_threecity_us3d_independent_se3}{reference_building_m}{4.699}
\setresult{v040_joint_threecity_us3d_independent_se3}{group_building_m}{4.683}
\setresult{v040_joint_threecity_us3d_independent_se3}{group_all_m}{4.755}
\setresult{v040_joint_threecity_us3d_independent_se3}{reference_fit_building_m}{4.232}
\setresult{v040_joint_threecity_us3d_independent_se3}{accuracy_m}{2.065}
\setresult{v040_joint_threecity_us3d_independent_se3}{completeness_m}{1.683}
\setresult{v040_joint_threecity_us3d_independent_se3}{precision_0.5m}{0.179}
\setresult{v040_joint_threecity_us3d_independent_se3}{coverage_0.5m}{0.335}
\setresult{v040_joint_threecity_us3d_independent_se3}{fscore_0.5m}{0.233}
\setresult{v040_joint_threecity_us3d_independent_se3}{precision_1m}{0.369}
\setresult{v040_joint_threecity_us3d_independent_se3}{coverage_1m}{0.542}
\setresult{v040_joint_threecity_us3d_independent_se3}{fscore_1m}{0.437}
\setresult{v040_joint_threecity_us3d_independent_se3}{precision_2m}{0.634}
\setresult{v040_joint_threecity_us3d_independent_se3}{coverage_2m}{0.742}
\setresult{v040_joint_threecity_us3d_independent_se3}{fscore_2m}{0.682}
\setresult{v040_joint_threecity_us3d_joint_se3}{reference_building_m}{3.092}
\setresult{v040_joint_threecity_us3d_joint_se3}{group_building_m}{3.123}
\setresult{v040_joint_threecity_us3d_joint_se3}{group_all_m}{3.675}
\setresult{v040_joint_threecity_us3d_joint_se3}{reference_fit_building_m}{3.061}
\setresult{v040_joint_threecity_us3d_joint_se3}{accuracy_m}{1.627}
\setresult{v040_joint_threecity_us3d_joint_se3}{completeness_m}{1.878}
\setresult{v040_joint_threecity_us3d_joint_se3}{precision_0.5m}{0.222}
\setresult{v040_joint_threecity_us3d_joint_se3}{coverage_0.5m}{0.297}
\setresult{v040_joint_threecity_us3d_joint_se3}{fscore_0.5m}{0.254}
\setresult{v040_joint_threecity_us3d_joint_se3}{precision_1m}{0.445}
\setresult{v040_joint_threecity_us3d_joint_se3}{coverage_1m}{0.486}
\setresult{v040_joint_threecity_us3d_joint_se3}{fscore_1m}{0.463}
\setresult{v040_joint_threecity_us3d_joint_se3}{precision_2m}{0.726}
\setresult{v040_joint_threecity_us3d_joint_se3}{coverage_2m}{0.701}
\setresult{v040_joint_threecity_us3d_joint_se3}{fscore_2m}{0.712}
\setresult{v040_pair_threecity_us3d_se3_reference_building_m}{gain}{1.607}
\setresult{v040_pair_threecity_us3d_se3_reference_building_m}{ci_low}{1.412}
\setresult{v040_pair_threecity_us3d_se3_reference_building_m}{ci_high}{1.826}
\setresult{v040_pair_threecity_us3d_se3_reference_building_m}{improved_n}{253}
\setresult{v040_pair_threecity_us3d_se3_reference_building_m}{locations}{262}
\setresult{v040_pair_threecity_us3d_se3_reference_building_m}{reduction_pct}{34.2}
\setresult{v040_pair_threecity_us3d_se3_group_building_m}{gain}{1.560}
\setresult{v040_pair_threecity_us3d_se3_group_building_m}{ci_low}{1.385}
\setresult{v040_pair_threecity_us3d_se3_group_building_m}{ci_high}{1.747}
\setresult{v040_pair_threecity_us3d_se3_group_building_m}{improved_n}{256}
\setresult{v040_pair_threecity_us3d_se3_group_building_m}{locations}{262}
\setresult{v040_pair_threecity_us3d_se3_group_building_m}{reduction_pct}{33.3}
\setresult{v040_pair_threecity_us3d_se3_group_all_m}{gain}{1.079}
\setresult{v040_pair_threecity_us3d_se3_group_all_m}{ci_low}{0.949}
\setresult{v040_pair_threecity_us3d_se3_group_all_m}{ci_high}{1.224}
\setresult{v040_pair_threecity_us3d_se3_group_all_m}{improved_n}{256}
\setresult{v040_pair_threecity_us3d_se3_group_all_m}{locations}{262}
\setresult{v040_pair_threecity_us3d_se3_group_all_m}{reduction_pct}{22.7}
\setresult{v040_pair_threecity_us3d_se3_reference_fit_building_m}{gain}{1.171}
\setresult{v040_pair_threecity_us3d_se3_reference_fit_building_m}{ci_low}{1.022}
\setresult{v040_pair_threecity_us3d_se3_reference_fit_building_m}{ci_high}{1.333}
\setresult{v040_pair_threecity_us3d_se3_reference_fit_building_m}{improved_n}{246}
\setresult{v040_pair_threecity_us3d_se3_reference_fit_building_m}{locations}{262}
\setresult{v040_pair_threecity_us3d_se3_reference_fit_building_m}{reduction_pct}{27.7}
\setresult{v040_pair_threecity_us3d_se3_accuracy_m}{gain}{0.439}
\setresult{v040_pair_threecity_us3d_se3_accuracy_m}{ci_low}{0.397}
\setresult{v040_pair_threecity_us3d_se3_accuracy_m}{ci_high}{0.482}
\setresult{v040_pair_threecity_us3d_se3_accuracy_m}{improved_n}{253}
\setresult{v040_pair_threecity_us3d_se3_accuracy_m}{locations}{262}
\setresult{v040_pair_threecity_us3d_se3_accuracy_m}{reduction_pct}{21.2}
\setresult{v040_pair_threecity_us3d_se3_completeness_m}{gain}{-0.195}
\setresult{v040_pair_threecity_us3d_se3_completeness_m}{ci_low}{-0.232}
\setresult{v040_pair_threecity_us3d_se3_completeness_m}{ci_high}{-0.158}
\setresult{v040_pair_threecity_us3d_se3_completeness_m}{improved_n}{38}
\setresult{v040_pair_threecity_us3d_se3_completeness_m}{locations}{262}
\setresult{v040_pair_threecity_us3d_se3_completeness_m}{reduction_pct}{-11.6}
\setresult{v040_pair_threecity_us3d_se3_precision_0.5m}{gain}{0.043}
\setresult{v040_pair_threecity_us3d_se3_precision_0.5m}{ci_low}{0.037}
\setresult{v040_pair_threecity_us3d_se3_precision_0.5m}{ci_high}{0.048}
\setresult{v040_pair_threecity_us3d_se3_precision_0.5m}{improved_n}{237}
\setresult{v040_pair_threecity_us3d_se3_precision_0.5m}{locations}{262}
\setresult{v040_pair_threecity_us3d_se3_precision_0.5m}{reduction_pct}{23.8}
\setresult{v040_pair_threecity_us3d_se3_coverage_0.5m}{gain}{-0.038}
\setresult{v040_pair_threecity_us3d_se3_coverage_0.5m}{ci_low}{-0.046}
\setresult{v040_pair_threecity_us3d_se3_coverage_0.5m}{ci_high}{-0.031}
\setresult{v040_pair_threecity_us3d_se3_coverage_0.5m}{improved_n}{53}
\setresult{v040_pair_threecity_us3d_se3_coverage_0.5m}{locations}{262}
\setresult{v040_pair_threecity_us3d_se3_coverage_0.5m}{reduction_pct}{-11.4}
\setresult{v040_pair_threecity_us3d_se3_fscore_0.5m}{gain}{0.021}
\setresult{v040_pair_threecity_us3d_se3_fscore_0.5m}{ci_low}{0.015}
\setresult{v040_pair_threecity_us3d_se3_fscore_0.5m}{ci_high}{0.026}
\setresult{v040_pair_threecity_us3d_se3_fscore_0.5m}{improved_n}{195}
\setresult{v040_pair_threecity_us3d_se3_fscore_0.5m}{locations}{262}
\setresult{v040_pair_threecity_us3d_se3_fscore_0.5m}{reduction_pct}{8.9}
\setresult{v040_pair_threecity_us3d_se3_precision_1m}{gain}{0.076}
\setresult{v040_pair_threecity_us3d_se3_precision_1m}{ci_low}{0.069}
\setresult{v040_pair_threecity_us3d_se3_precision_1m}{ci_high}{0.083}
\setresult{v040_pair_threecity_us3d_se3_precision_1m}{improved_n}{246}
\setresult{v040_pair_threecity_us3d_se3_precision_1m}{locations}{262}
\setresult{v040_pair_threecity_us3d_se3_precision_1m}{reduction_pct}{20.5}
\setresult{v040_pair_threecity_us3d_se3_coverage_1m}{gain}{-0.056}
\setresult{v040_pair_threecity_us3d_se3_coverage_1m}{ci_low}{-0.065}
\setresult{v040_pair_threecity_us3d_se3_coverage_1m}{ci_high}{-0.048}
\setresult{v040_pair_threecity_us3d_se3_coverage_1m}{improved_n}{38}
\setresult{v040_pair_threecity_us3d_se3_coverage_1m}{locations}{262}
\setresult{v040_pair_threecity_us3d_se3_coverage_1m}{reduction_pct}{-10.4}
\setresult{v040_pair_threecity_us3d_se3_fscore_1m}{gain}{0.026}
\setresult{v040_pair_threecity_us3d_se3_fscore_1m}{ci_low}{0.019}
\setresult{v040_pair_threecity_us3d_se3_fscore_1m}{ci_high}{0.033}
\setresult{v040_pair_threecity_us3d_se3_fscore_1m}{improved_n}{182}
\setresult{v040_pair_threecity_us3d_se3_fscore_1m}{locations}{262}
\setresult{v040_pair_threecity_us3d_se3_fscore_1m}{reduction_pct}{5.9}
\setresult{v040_pair_threecity_us3d_se3_precision_2m}{gain}{0.092}
\setresult{v040_pair_threecity_us3d_se3_precision_2m}{ci_low}{0.085}
\setresult{v040_pair_threecity_us3d_se3_precision_2m}{ci_high}{0.099}
\setresult{v040_pair_threecity_us3d_se3_precision_2m}{improved_n}{249}
\setresult{v040_pair_threecity_us3d_se3_precision_2m}{locations}{262}
\setresult{v040_pair_threecity_us3d_se3_precision_2m}{reduction_pct}{14.4}
\setresult{v040_pair_threecity_us3d_se3_coverage_2m}{gain}{-0.041}
\setresult{v040_pair_threecity_us3d_se3_coverage_2m}{ci_low}{-0.048}
\setresult{v040_pair_threecity_us3d_se3_coverage_2m}{ci_high}{-0.034}
\setresult{v040_pair_threecity_us3d_se3_coverage_2m}{improved_n}{47}
\setresult{v040_pair_threecity_us3d_se3_coverage_2m}{locations}{262}
\setresult{v040_pair_threecity_us3d_se3_coverage_2m}{reduction_pct}{-5.5}
\setresult{v040_pair_threecity_us3d_se3_fscore_2m}{gain}{0.030}
\setresult{v040_pair_threecity_us3d_se3_fscore_2m}{ci_low}{0.023}
\setresult{v040_pair_threecity_us3d_se3_fscore_2m}{ci_high}{0.037}
\setresult{v040_pair_threecity_us3d_se3_fscore_2m}{improved_n}{191}
\setresult{v040_pair_threecity_us3d_se3_fscore_2m}{locations}{262}
\setresult{v040_pair_threecity_us3d_se3_fscore_2m}{reduction_pct}{4.4}
\setresult{v040_joint_threecity_us3d_independent_sim3}{reference_building_m}{4.689}
\setresult{v040_joint_threecity_us3d_independent_sim3}{group_building_m}{4.680}
\setresult{v040_joint_threecity_us3d_independent_sim3}{group_all_m}{4.749}
\setresult{v040_joint_threecity_us3d_independent_sim3}{reference_fit_building_m}{4.188}
\setresult{v040_joint_threecity_us3d_independent_sim3}{accuracy_m}{2.061}
\setresult{v040_joint_threecity_us3d_independent_sim3}{completeness_m}{1.676}
\setresult{v040_joint_threecity_us3d_independent_sim3}{precision_0.5m}{0.180}
\setresult{v040_joint_threecity_us3d_independent_sim3}{coverage_0.5m}{0.336}
\setresult{v040_joint_threecity_us3d_independent_sim3}{fscore_0.5m}{0.233}
\setresult{v040_joint_threecity_us3d_independent_sim3}{precision_1m}{0.370}
\setresult{v040_joint_threecity_us3d_independent_sim3}{coverage_1m}{0.542}
\setresult{v040_joint_threecity_us3d_independent_sim3}{fscore_1m}{0.438}
\setresult{v040_joint_threecity_us3d_independent_sim3}{precision_2m}{0.635}
\setresult{v040_joint_threecity_us3d_independent_sim3}{coverage_2m}{0.743}
\setresult{v040_joint_threecity_us3d_independent_sim3}{fscore_2m}{0.683}
\setresult{v040_joint_threecity_us3d_joint_sim3}{reference_building_m}{3.080}
\setresult{v040_joint_threecity_us3d_joint_sim3}{group_building_m}{3.112}
\setresult{v040_joint_threecity_us3d_joint_sim3}{group_all_m}{3.671}
\setresult{v040_joint_threecity_us3d_joint_sim3}{reference_fit_building_m}{3.039}
\setresult{v040_joint_threecity_us3d_joint_sim3}{accuracy_m}{1.622}
\setresult{v040_joint_threecity_us3d_joint_sim3}{completeness_m}{1.873}
\setresult{v040_joint_threecity_us3d_joint_sim3}{precision_0.5m}{0.222}
\setresult{v040_joint_threecity_us3d_joint_sim3}{coverage_0.5m}{0.297}
\setresult{v040_joint_threecity_us3d_joint_sim3}{fscore_0.5m}{0.254}
\setresult{v040_joint_threecity_us3d_joint_sim3}{precision_1m}{0.445}
\setresult{v040_joint_threecity_us3d_joint_sim3}{coverage_1m}{0.486}
\setresult{v040_joint_threecity_us3d_joint_sim3}{fscore_1m}{0.464}
\setresult{v040_joint_threecity_us3d_joint_sim3}{precision_2m}{0.726}
\setresult{v040_joint_threecity_us3d_joint_sim3}{coverage_2m}{0.702}
\setresult{v040_joint_threecity_us3d_joint_sim3}{fscore_2m}{0.713}
\setresult{v040_pair_threecity_us3d_sim3_reference_building_m}{gain}{1.608}
\setresult{v040_pair_threecity_us3d_sim3_reference_building_m}{ci_low}{1.417}
\setresult{v040_pair_threecity_us3d_sim3_reference_building_m}{ci_high}{1.825}
\setresult{v040_pair_threecity_us3d_sim3_reference_building_m}{improved_n}{253}
\setresult{v040_pair_threecity_us3d_sim3_reference_building_m}{locations}{262}
\setresult{v040_pair_threecity_us3d_sim3_reference_building_m}{reduction_pct}{34.3}
\setresult{v040_pair_threecity_us3d_sim3_group_building_m}{gain}{1.568}
\setresult{v040_pair_threecity_us3d_sim3_group_building_m}{ci_low}{1.389}
\setresult{v040_pair_threecity_us3d_sim3_group_building_m}{ci_high}{1.760}
\setresult{v040_pair_threecity_us3d_sim3_group_building_m}{improved_n}{256}
\setresult{v040_pair_threecity_us3d_sim3_group_building_m}{locations}{262}
\setresult{v040_pair_threecity_us3d_sim3_group_building_m}{reduction_pct}{33.5}
\setresult{v040_pair_threecity_us3d_sim3_group_all_m}{gain}{1.079}
\setresult{v040_pair_threecity_us3d_sim3_group_all_m}{ci_low}{0.948}
\setresult{v040_pair_threecity_us3d_sim3_group_all_m}{ci_high}{1.225}
\setresult{v040_pair_threecity_us3d_sim3_group_all_m}{improved_n}{254}
\setresult{v040_pair_threecity_us3d_sim3_group_all_m}{locations}{262}
\setresult{v040_pair_threecity_us3d_sim3_group_all_m}{reduction_pct}{22.7}
\setresult{v040_pair_threecity_us3d_sim3_reference_fit_building_m}{gain}{1.149}
\setresult{v040_pair_threecity_us3d_sim3_reference_fit_building_m}{ci_low}{1.004}
\setresult{v040_pair_threecity_us3d_sim3_reference_fit_building_m}{ci_high}{1.308}
\setresult{v040_pair_threecity_us3d_sim3_reference_fit_building_m}{improved_n}{247}
\setresult{v040_pair_threecity_us3d_sim3_reference_fit_building_m}{locations}{262}
\setresult{v040_pair_threecity_us3d_sim3_reference_fit_building_m}{reduction_pct}{27.4}
\setresult{v040_pair_threecity_us3d_sim3_accuracy_m}{gain}{0.439}
\setresult{v040_pair_threecity_us3d_sim3_accuracy_m}{ci_low}{0.398}
\setresult{v040_pair_threecity_us3d_sim3_accuracy_m}{ci_high}{0.483}
\setresult{v040_pair_threecity_us3d_sim3_accuracy_m}{improved_n}{252}
\setresult{v040_pair_threecity_us3d_sim3_accuracy_m}{locations}{262}
\setresult{v040_pair_threecity_us3d_sim3_accuracy_m}{reduction_pct}{21.3}
\setresult{v040_pair_threecity_us3d_sim3_completeness_m}{gain}{-0.197}
\setresult{v040_pair_threecity_us3d_sim3_completeness_m}{ci_low}{-0.234}
\setresult{v040_pair_threecity_us3d_sim3_completeness_m}{ci_high}{-0.160}
\setresult{v040_pair_threecity_us3d_sim3_completeness_m}{improved_n}{38}
\setresult{v040_pair_threecity_us3d_sim3_completeness_m}{locations}{262}
\setresult{v040_pair_threecity_us3d_sim3_completeness_m}{reduction_pct}{-11.8}
\setresult{v040_pair_threecity_us3d_sim3_precision_0.5m}{gain}{0.043}
\setresult{v040_pair_threecity_us3d_sim3_precision_0.5m}{ci_low}{0.037}
\setresult{v040_pair_threecity_us3d_sim3_precision_0.5m}{ci_high}{0.048}
\setresult{v040_pair_threecity_us3d_sim3_precision_0.5m}{improved_n}{237}
\setresult{v040_pair_threecity_us3d_sim3_precision_0.5m}{locations}{262}
\setresult{v040_pair_threecity_us3d_sim3_precision_0.5m}{reduction_pct}{23.7}
\setresult{v040_pair_threecity_us3d_sim3_coverage_0.5m}{gain}{-0.038}
\setresult{v040_pair_threecity_us3d_sim3_coverage_0.5m}{ci_low}{-0.046}
\setresult{v040_pair_threecity_us3d_sim3_coverage_0.5m}{ci_high}{-0.031}
\setresult{v040_pair_threecity_us3d_sim3_coverage_0.5m}{improved_n}{50}
\setresult{v040_pair_threecity_us3d_sim3_coverage_0.5m}{locations}{262}
\setresult{v040_pair_threecity_us3d_sim3_coverage_0.5m}{reduction_pct}{-11.4}
\setresult{v040_pair_threecity_us3d_sim3_fscore_0.5m}{gain}{0.021}
\setresult{v040_pair_threecity_us3d_sim3_fscore_0.5m}{ci_low}{0.015}
\setresult{v040_pair_threecity_us3d_sim3_fscore_0.5m}{ci_high}{0.026}
\setresult{v040_pair_threecity_us3d_sim3_fscore_0.5m}{improved_n}{193}
\setresult{v040_pair_threecity_us3d_sim3_fscore_0.5m}{locations}{262}
\setresult{v040_pair_threecity_us3d_sim3_fscore_0.5m}{reduction_pct}{8.8}
\setresult{v040_pair_threecity_us3d_sim3_precision_1m}{gain}{0.076}
\setresult{v040_pair_threecity_us3d_sim3_precision_1m}{ci_low}{0.069}
\setresult{v040_pair_threecity_us3d_sim3_precision_1m}{ci_high}{0.083}
\setresult{v040_pair_threecity_us3d_sim3_precision_1m}{improved_n}{246}
\setresult{v040_pair_threecity_us3d_sim3_precision_1m}{locations}{262}
\setresult{v040_pair_threecity_us3d_sim3_precision_1m}{reduction_pct}{20.5}
\setresult{v040_pair_threecity_us3d_sim3_coverage_1m}{gain}{-0.056}
\setresult{v040_pair_threecity_us3d_sim3_coverage_1m}{ci_low}{-0.065}
\setresult{v040_pair_threecity_us3d_sim3_coverage_1m}{ci_high}{-0.048}
\setresult{v040_pair_threecity_us3d_sim3_coverage_1m}{improved_n}{38}
\setresult{v040_pair_threecity_us3d_sim3_coverage_1m}{locations}{262}
\setresult{v040_pair_threecity_us3d_sim3_coverage_1m}{reduction_pct}{-10.4}
\setresult{v040_pair_threecity_us3d_sim3_fscore_1m}{gain}{0.026}
\setresult{v040_pair_threecity_us3d_sim3_fscore_1m}{ci_low}{0.019}
\setresult{v040_pair_threecity_us3d_sim3_fscore_1m}{ci_high}{0.033}
\setresult{v040_pair_threecity_us3d_sim3_fscore_1m}{improved_n}{183}
\setresult{v040_pair_threecity_us3d_sim3_fscore_1m}{locations}{262}
\setresult{v040_pair_threecity_us3d_sim3_fscore_1m}{reduction_pct}{5.9}
\setresult{v040_pair_threecity_us3d_sim3_precision_2m}{gain}{0.091}
\setresult{v040_pair_threecity_us3d_sim3_precision_2m}{ci_low}{0.085}
\setresult{v040_pair_threecity_us3d_sim3_precision_2m}{ci_high}{0.099}
\setresult{v040_pair_threecity_us3d_sim3_precision_2m}{improved_n}{249}
\setresult{v040_pair_threecity_us3d_sim3_precision_2m}{locations}{262}
\setresult{v040_pair_threecity_us3d_sim3_precision_2m}{reduction_pct}{14.4}
\setresult{v040_pair_threecity_us3d_sim3_coverage_2m}{gain}{-0.041}
\setresult{v040_pair_threecity_us3d_sim3_coverage_2m}{ci_low}{-0.048}
\setresult{v040_pair_threecity_us3d_sim3_coverage_2m}{ci_high}{-0.034}
\setresult{v040_pair_threecity_us3d_sim3_coverage_2m}{improved_n}{45}
\setresult{v040_pair_threecity_us3d_sim3_coverage_2m}{locations}{262}
\setresult{v040_pair_threecity_us3d_sim3_coverage_2m}{reduction_pct}{-5.5}
\setresult{v040_pair_threecity_us3d_sim3_fscore_2m}{gain}{0.030}
\setresult{v040_pair_threecity_us3d_sim3_fscore_2m}{ci_low}{0.023}
\setresult{v040_pair_threecity_us3d_sim3_fscore_2m}{ci_high}{0.037}
\setresult{v040_pair_threecity_us3d_sim3_fscore_2m}{improved_n}{190}
\setresult{v040_pair_threecity_us3d_sim3_fscore_2m}{locations}{262}
\setresult{v040_pair_threecity_us3d_sim3_fscore_2m}{reduction_pct}{4.4}

%% file: results/result_values_v044.tex
\setresult{v044_height_seattle}{point3d_gain_pct}{20.4}
\setresult{v044_height_seattle}{horizontal_gain_pct}{41.9}
\setresult{v044_height_us3d}{point3d_gain_pct}{46.5}
\setresult{v044_height_us3d}{horizontal_gain_pct}{52.6}

%% file: authors.tex
\newcommand{\correspondingmark}{\textsuperscript{*}}
\author{Jingfeng Wang\quad Ganchao Liu\correspondingmark\quad Yichen Yang\quad Cheng Bi\quad Yang Zhao\\
{Northwestern Polytechnical University, China}\\
{\small \correspondingmark{}Corresponding author: \href{mailto:liuganchao@nwpu.edu.cn}{\texttt{liuganchao@nwpu.edu.cn}}}}
\hypersetup{pdfauthor={Jingfeng Wang, Ganchao Liu, Yichen Yang, Cheng Bi, Yang Zhao}}

%% file: sections/00_abstract.tex
\begin{abstract}
Overlapping satellite maps capture buildings from different viewing directions, offering a source of observations for urban 3D reconstruction.
Their geometry, however, differs from that of raw satellite images: terrain orthorectification aligns the ground while leaving elevated structures displaced in each view.
We present MapLift, which reconstructs dense building surfaces from overlapping map images.
The key is to model the residual displacement through building height and an image-wide projection vector.
MapLift jointly estimates these quantities and relative registration translations across views, combining them with the map grid and a shared scale to produce metric pointmaps in a common coordinate frame.
We construct Sat3D, a dataset of real and simulated maps with dense geometric labels, and train MapLift with this dataset and terrain-orthorectified US3D observations.
On held-out Seattle and US3D test locations, MapLift outperforms seven publicly released reconstruction models transferred to this task.
Increasing the input from one to four observations reduces building point error by \result{v036_seattle_derived}{gain14_pct}\% and \result{v036_us3d_derived}{gain14_pct}\%, respectively.
Controlled comparisons show that distinct source images improve reconstruction and that joint prediction produces more accurate pointmaps and higher fused-surface F1 than independent prediction with the same model.
We further demonstrate reconstruction over a $4.43\,\mathrm{km}^2$ area of London.
The code and model are available at \mbox{\url{https://github.com/duetfinder/MapLift}}.
\end{abstract}

%% file: sections/01_introduction.tex
\section{Introduction}
\label{sec:introduction}

\begin{figure}[t]
\centering
\includegraphics[width=\linewidth,trim=32bp 0bp 18bp 0bp,clip]{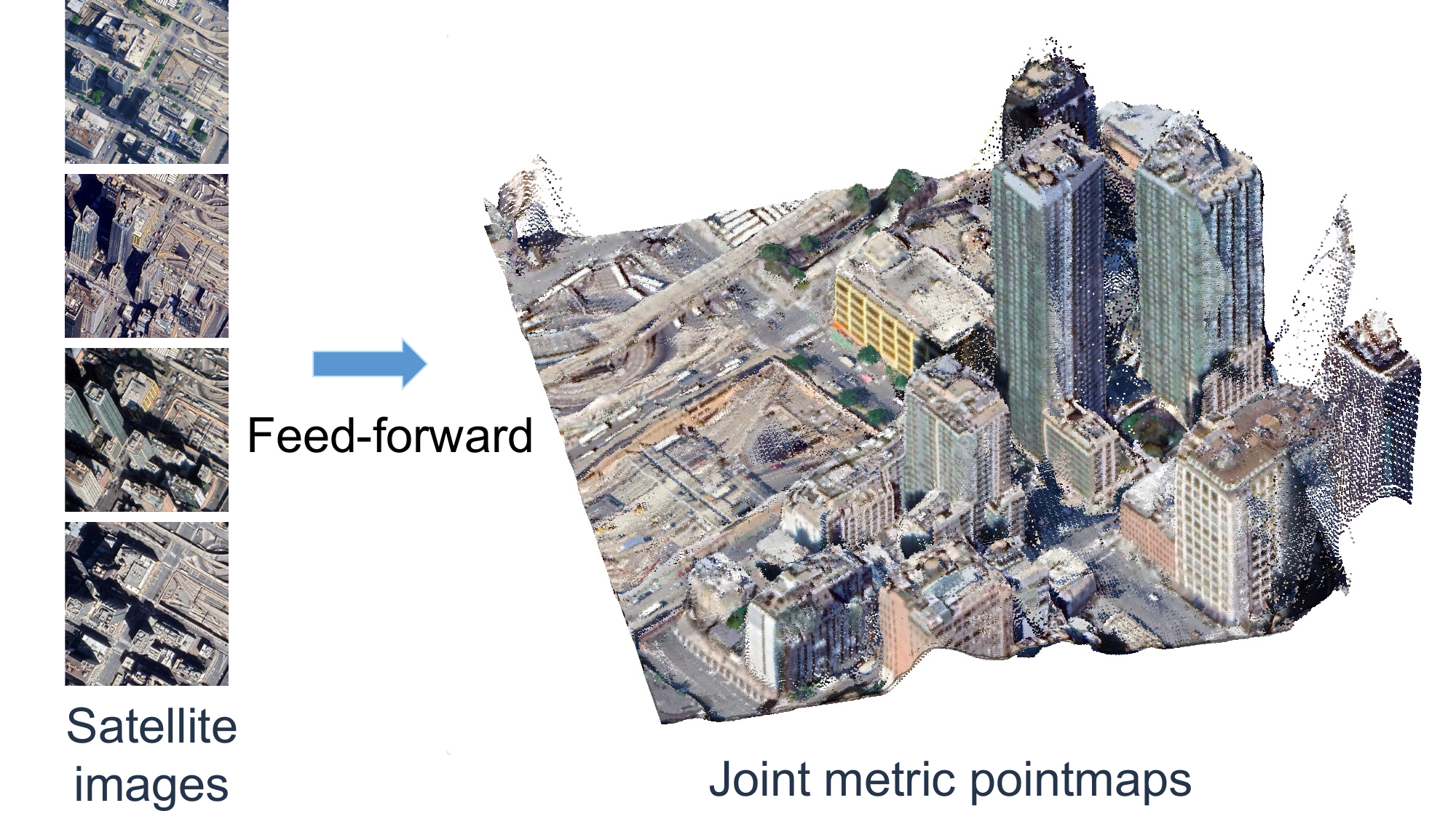}
\caption{MapLift takes overlapping map images and predicts dense visible surfaces in a shared frame.}
\label{fig:overview}
\end{figure}

Urban 3D reconstruction provides a geometric basis for spatial analysis, infrastructure planning, and scene simulation~\cite{zhu2025globalbuildingatlas,lin2022urbanscene3d}.
Satellite maps offer broad coverage of building roofs, facades, and spatial layouts.
Recovering 3D surfaces from these terrain-orthorectified images would make existing map imagery a resource for large-area urban modeling.
We study this setting: given overlapping terrain-orthorectified maps, predict dense, pixel-aligned surfaces in a common frame, using the accompanying ground sampling distance (GSD) as a metric scale reference (Fig.~\ref{fig:overview}).

The difficulty lies in what orthorectification preserves.
It places ground features on a map grid, but buildings rise above that ground and remain displaced according to the viewing direction.
A roof therefore appears at different map coordinates across observations, and its pixel location alone does not give its horizontal surface position.
At the same time, these displacements carry information about building height and viewing geometry.
Reconstruction requires both recovering this local structure and placing the surfaces observed in different images into a shared frame.

Existing reconstruction routes address parts of this problem.
Satellite stereo, such as SatMVS, uses supplied sensor models to relate image measurements to 3D points~\cite{gao2021satmvs}.
Instance-based approaches such as DualRecon exploit roof displacement to recover building footprints and heights~\cite{shao2025dualrecon}.
Recent feed-forward models recover dense geometry through pointmap prediction and cross-view feature aggregation~\cite{wang2024dust3r,leroy2024mast3r,cabon2025must3r,wang2025vggt}, with further developments in metric scale estimation and variable-view inputs~\cite{keetha2026mapanything,wang2025pi3,lin2025depthanything3}.
Reconstruction from terrain-orthorectified maps requires recovering roof relief and visible facades together with the residual displacement of elevated surfaces.
Our evaluation finds substantial errors in both local shape and cross-view placement when public reconstruction models are transferred directly to this setting.

MapLift uses the map grid as the starting point for reconstruction.
Under a local parallel projection, a surface point's height-dependent horizontal displacement is the product of its height and an image-wide projection vector~\cite{christie2020geocentric,christie2021wild}.
This relationship links roof displacement to vertical structure: estimating height determines both the elevation of a point and the height-dependent part of its horizontal correction.
MapLift aggregates evidence across views to predict dense heights, per-image projection vectors and relative registration translations, and a shared metric scale.
Combining these predictions with the GSD-derived grid produces pointmaps in a common local frame.
The representation gives the network a direct connection between map coordinates and the surfaces visible in the images.

Learning this mapping requires paired map imagery and dense surface geometry.
We construct Sat3D by calibrating real satellite maps against textured scene geometry and rendering additional maps with sampled viewing directions.
The dataset provides real and simulated observations with pixel-aligned geometric labels for multi-view learning.
We also prepare terrain-orthorectified observations from Urban Semantic 3D (US3D)~\cite{bosch2019semantic}, retaining its native surface labels.
Together, these data support training and evaluation across cities and image sources.

Experiments on the held-out city of Seattle and held-out US3D locations establish the value of this approach.
MapLift improves on seven public models transferred to this task and reduces four-view SE(3) building error by \result{v037_seattle_derived}{main_se3_gain_pct}\%/\result{v037_us3d_derived}{main_se3_gain_pct}\% over a task-adapted direct XYZ baseline.
More observations improve reconstruction, and repeated-image controls show that the gain comes from additional image content.
With the same weights and inputs, joint prediction also improves point accuracy and fused-surface F1 over reconstructing each image independently.
We demonstrate the resulting capability on a continuous London region, assembling local reconstructions into a city-scale point cloud.

Our contributions are:
\begin{itemize}
\item We formulate dense multi-view reconstruction from terrain-orthorectified maps and GSD, with pixel-aligned outputs in a shared metric frame.
\item We construct Sat3D, pairing real and simulated map observations with dense surface geometry for training and evaluation; the full dataset and its processing pipeline will be released.
\item We introduce MapLift, which combines predicted height and projection with the map grid to recover building surfaces from multiple observations.
\end{itemize}

%% file: sections/02_related_work.tex
\section{Related Work}
\label{sec:related}

\noindent\textbf{Satellite reconstruction.}\enspace
Satellite stereo links image observations through sensor geometry: classical pipelines use rational polynomial camera (RPC) models for rectification and triangulation~\cite{defranchis2014s2p,facciolo2017multidate}, while learned multi-view stereo performs feature warping with camera models, including RPC-based warping in SatMVS~\cite{yao2018mvsnet,gao2021satmvs}.
Neural radiance fields and Gaussian splatting incorporate satellite imaging geometry, illumination, and transient appearance into scene reconstruction~\cite{derksen2021snerf,mari2022satnerf,aira2025eogs}.
Recent work also injects RPC-derived rays into pretrained reconstruction models~\cite{luo2026eovggt}, studies ray correspondence and vertical-datum ambiguity~\cite{dong2026georay}, and explores reconstruction without externally supplied camera calibration~\cite{liu2026sat2mesh}.

\noindent\textbf{Height, displacement, and building structure.}\enspace
Single-image methods estimate surface height through image-to-DSM prediction, classification--regression, or adaptation of pretrained depth models~\cite{ghamisi2018img2dsm,chen2023htcdc,hong2025depth2elevation}.
Building reconstruction combines height, semantics, boundaries, and roof-to-footprint offsets to recover instance geometry~\cite{mahmud2020boundary,li2021mtbr,wang2022loft,li2024mlsbrn}; SpaceNet MVOI provides a benchmark for footprint detection across viewing angles~\cite{weir2019spacenet}.
DualRecon extends instance reconstruction to paired images by associating roofs and using their disparity to estimate height and recover footprints~\cite{shao2025dualrecon}.
Geocentric-pose estimation connects pixelwise height to displacement toward the ground~\cite{christie2020geocentric}; Christie et al.~\cite{christie2021wild} make this relationship explicit through image-wide affine parameters and evaluate terrain-orthorectified imagery.
We use this height--displacement relationship to jointly reconstruct dense visible surfaces from multiple maps in a shared metric frame.

\noindent\textbf{Feed-forward dense reconstruction.}\enspace
Pointmap prediction enables dense reconstruction directly from image pairs or collections~\cite{wang2024dust3r,leroy2024mast3r,cabon2025must3r}.
VGGT aggregates features across views for geometry prediction, and VGGT-$\Omega$ extends its training with correspondence-based feature supervision~\cite{wang2025vggt,wang2026omega}.
Complementary developments address metric scale, permutation equivariance, and variable-view geometry prediction~\cite{keetha2026mapanything,wang2025pi3,lin2025depthanything3}.
We build on pretrained multi-view features and compose pointmaps from height, projection, and relative registration on the map grid.

\noindent\textbf{Urban scene modeling and data.}\enspace
Large-scale scene reconstruction uses partitioned Gaussian representations for scalable rendering and surface recovery~\cite{liu2024citygaussian,liu2025citygaussianv2}.
Skyfall-GS combines calibrated satellite reconstruction with diffusion-guided refinement for low-altitude view synthesis~\cite{lee2026skyfall}.
Generative approaches learn urban 3D priors from satellite--street-view supervision or weakly aligned image--mesh pairs~\cite{qian2026sat3dgen,hua2026sat2cityv2}.
Datasets such as UrbanScene3D, OmniCity, and MatrixCity provide real or synthetic urban geometry, cross-view imagery, and semantic supervision~\cite{lin2022urbanscene3d,li2023omnicity,li2023matrixcity}.
Sat3D supplies real and simulated terrain-orthorectified maps paired with pixel-aligned surface geometry for multi-view reconstruction.

%% file: sections/03_problem_geometry.tex
\section{Task Definition and Benchmark}
\label{sec:geometry}
\label{sec:task}
Given $N$ terrain-orthorectified RGB images $I_i\in\R^{3\times H\times W}$ of the same location and their GSD $g_i\in\R$, we predict metric pointmaps $\vect P_i\in\R^{3\times H\times W}$ in a shared frame centered at the first view's ground center.

\subsection{Height and residual projection}
\label{sec:observation}
GSD defines the metric ground grid $\vect r_i=g_i\bar{\vect u}$, where $\bar{\vect u}$ denotes centered pixel coordinates.
Terrain orthorectification aligns the ground, while elevated surfaces retain view-dependent displacement.
Following the height--displacement representation in geocentric-pose estimation~\cite{christie2020geocentric,christie2021wild}, we use a local parallel projection with $\vect q_i=\tan\theta_i(\cos\phi_i,\sin\phi_i)$, where $\phi_i$ is the correction direction and $\theta_i$ its angle from vertical.
For height above ground $H_i$, ground elevation $G_i$, and registration offset $\vect b_i$, the surface point is approximated by
\begin{equation}
 \vect P_i(\vect u)\approx
 (\vect r_i(\vect u)+\vect b_i+H_i(\vect u)\vect q_i,\;G_i(\vect u)+H_i(\vect u)).
 \label{eq:heightcomposition}
\end{equation}
Height varies per pixel, while $\vect q_i$ and $\vect b_i$ are image-wide. Over local patches with little terrain relief, the terrain-orthorectified projection remains approximately affine~\cite{christie2021wild}.

\subsection{Data construction}
\label{sec:construction}
\begin{figure*}[t]
\centering
\includegraphics[width=\textwidth,trim=9bp 153bp 21bp 124bp,clip]{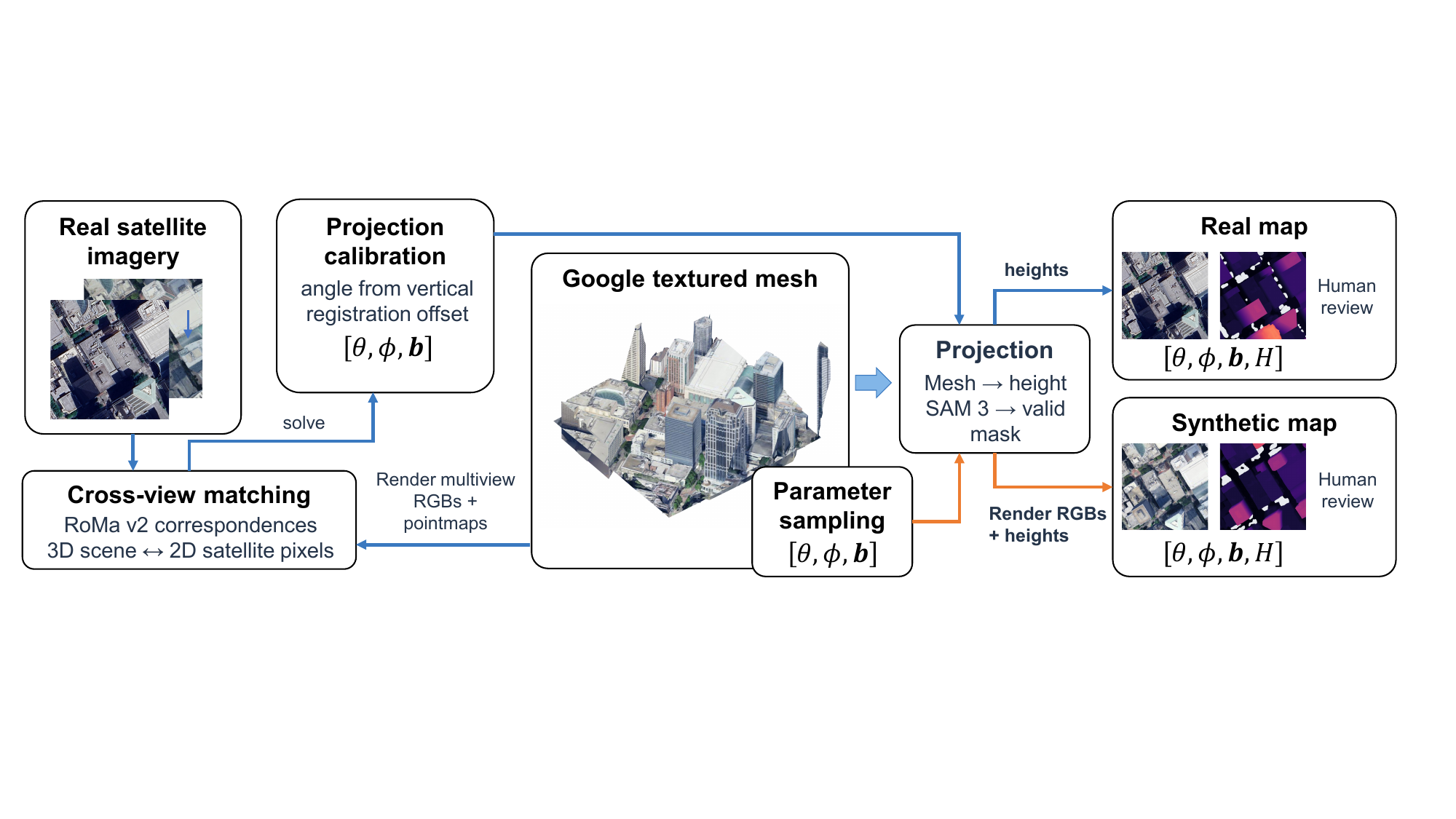}
\caption{Sat3D construction. Rendered views of textured scene geometry provide correspondences for calibrating real satellite maps. Projecting the visible mesh surface produces dense labels; sampling projection parameters produces simulated maps with corresponding RGB and geometry. Tree masking and human review filter unreliable labels and unsuitable observations.}
\label{fig:sat3d_construction}
\end{figure*}

\begin{figure}[t]
\centering
\includegraphics[width=\linewidth,trim=63bp 34bp 62bp 63bp,clip]{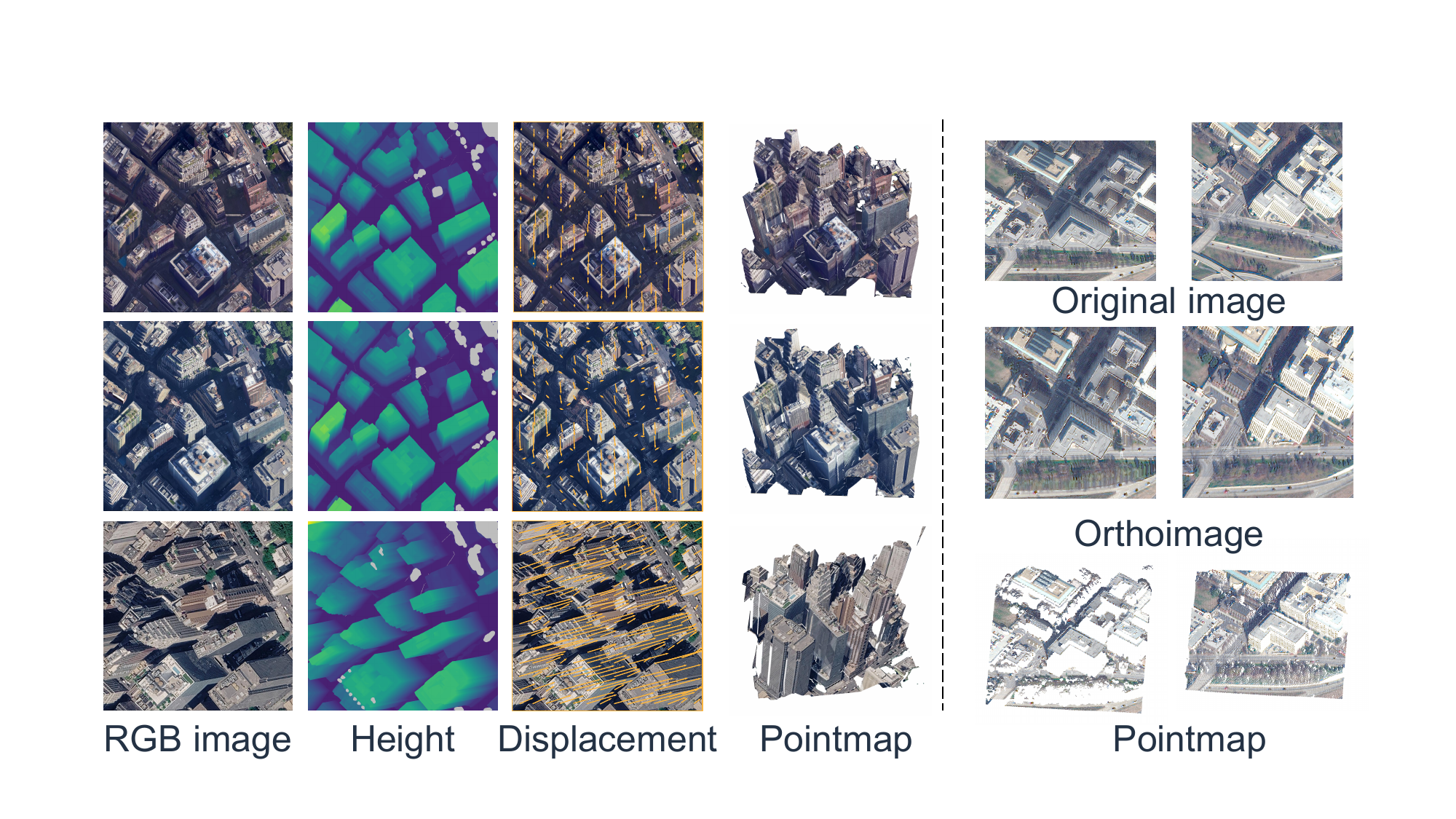}
\caption{Data examples. Left: Sat3D RGB, height, displacement, and point labels across observations of a location. Right: US3D views before and after terrain orthorectification, with the corresponding surface labels below. Terrain correction preserves building displacement.}
\label{fig:data}
\end{figure}

We construct Sat3D for reconstruction from satellite maps, providing real and simulated observations with pixel-aligned geometry.
We additionally prepare map-image groups from US3D~\cite{bosch2019semantic} while retaining its native surface labels.
Figure~\ref{fig:sat3d_construction} summarizes Sat3D construction; Table~\ref{tab:data} describes dataset coverage and height distributions, and Fig.~\ref{fig:data} shows examples.

\noindent\textbf{Sat3D: real maps.}\enspace
We collect satellite maps and their GSD at multiple locations, and render auxiliary views with surface coordinates from Google Photorealistic 3D Tiles~\cite{google2026photorealistic}.
RoMa v2~\cite{edstedt2025romav2} matches each map to the rendered views; the associated surface coordinates yield 2D--3D correspondences.
Minimizing reprojection residuals under Eq.~\eqref{eq:heightcomposition} estimates inclination $\theta_i$, correction azimuth $\phi_i$, and registration offset $\vect b_i$.
We then project continuous mesh triangles and select the visible surface at each pixel to obtain local elevation and height above a reference ground surface.
SAM 3~\cite{carion2025sam3} masks trees, whose mesh geometry is unreliable for supervision.
Calibrated displacement yields pixel-aligned point labels, stored with heights, valid masks, GSD, and projection parameters.
Human review checks registration and excludes projection-inconsistent mosaics, excessive relief or obliquity incompatible with reliable local calibration, and temporal geometry discrepancies.

\noindent\textbf{Sat3D: simulated maps.}\enspace
To vary viewing geometry beyond the available real observations, we render $10$ simulated maps per location, stratifying azimuth over $[0^\circ,360^\circ)$ and inclination over $[0^\circ,30^\circ]$.
Each location retains the physical extent of one real map and uses the same local projection model as real-map annotation. RGB and elevation are rendered from the same visible mesh surface, establishing pixel correspondence directly.
Light color augmentation varies appearance, and tree masking follows the real-map procedure.

\noindent\textbf{US3D.}\enspace
We construct terrain-orthorectified maps using the original rational polynomial camera (RPC) models and a terrain digital elevation model (DEM).
To reduce local warping, the sampling surface blends a shared DEM-fitted plane within building-mask regions into the surrounding terrain.
RGB, native XYZ, height above ground, and semantics are resampled using identical source-pixel indices, preserving the original surface geometry and its correspondence with the imagery.
Nonoverlapping $256\times256$\,m ground tiles use $512\times512$ pixels at $0.5$\,m GSD; each retains at least $2$ independent views.

\noindent\textbf{Validating the labeling geometry.}\enspace
Sat3D annotation uses the local projection model above.
To assess the model's geometric error, we use US3D's native 3D labels as a reference, retain their height and ground elevation, and reconstruct points using one local RPC-derived projection vector per image.
After shared rigid alignment, the mean building point error is $0.452$\,m, close to the ground-pixel size at $0.5$\,m GSD.
This result supports using the labeling model on Sat3D's screened patches with locally planar terrain and consistent projection. Additional error analysis is provided in the supplementary material.

\begin{table}[t]
\caption{Dataset statistics. Scene height is the $95$th percentile of valid building heights above ground in one fixed real view per location; P10/P50/P90 are its $10$th/$50$th/$90$th percentiles across locations.}
\label{tab:data}
\centering\small
\begin{tabular}{lrr}
\toprule
Characteristic & Sat3D & US3D\\
\midrule
Cities / locations & 4 / 1491 & 3 / 1917\\
Real images & 19342 & 20489\\
Simulated images & 14910 & --\\
Tile width (m) & 233.8--274.2 & 256.0\\
Tile-area sum (km$^2$) & 103.17 & 125.63\\
\midrule
Scene height P10 (m) & 11.1 & 8.5\\
Scene height P50 (m) & 30.9 & 15.3\\
Scene height P90 (m) & 136.0 & 31.9\\
\bottomrule
\end{tabular}
\end{table}

%% file: sections/04_method.tex
\section{\texorpdfstring{\raggedright MapLift: Projection-Composed Reconstruction}{MapLift: Projection-Composed Reconstruction}}
\label{sec:method}
\begin{figure*}[t]
\centering
\includegraphics[width=\textwidth,trim=5.5bp 131.5bp 15bp 109.5bp,clip]{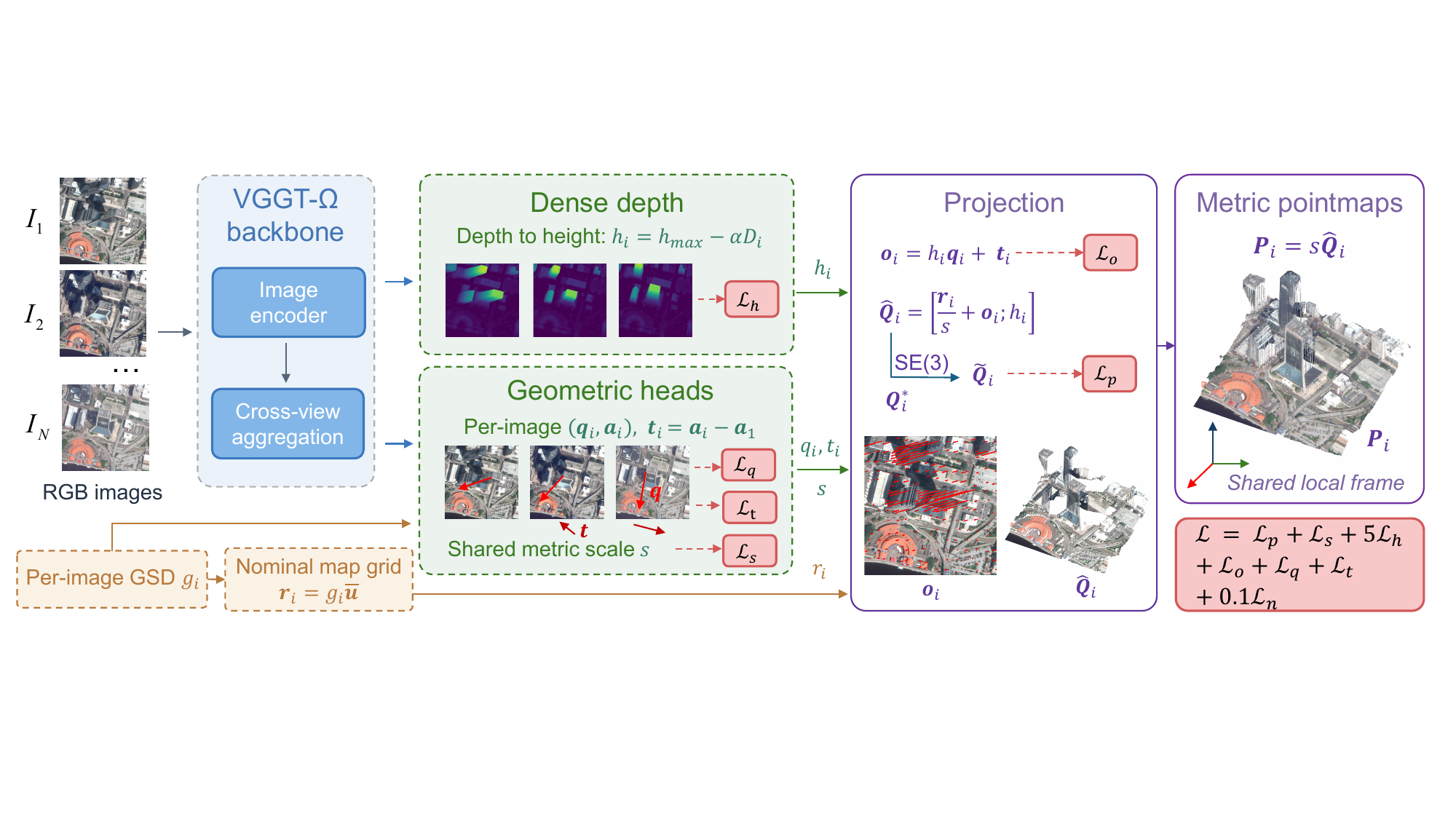}
\caption{MapLift. Multi-view features predict dense height, per-image projection and relative registration translation, and a shared scale. Height-dependent displacement and registration translation correct the GSD-derived grid to form pointmaps in a shared local frame. Confidence is used for point supervision.}
\label{fig:pipeline}
\end{figure*}

MapLift predicts a dense normalized height map $h_i$, an image-wide projection vector $\vect q_i$, a relative registration translation $\vect t_i$, and a group-shared metric scale $s$.
These quantities correct the GSD-derived grid to form metric pointmaps (Fig.~\ref{fig:pipeline}).

\subsection{Predicting geometric factors}
We fine-tune the pretrained VGGT-$\Omega$ backbone and its native head for depth and confidence~\cite{wang2026omega} to aggregate the input views and predict dense maps $D_i,c_i\in\R^{H\times W}$.
The depth readout becomes normalized height $h_i=h_{\max}-\alpha D_i$, with $h_{\max}=8$ and a fixed positive $\alpha$ calibrated on training groups.
Metric height is $H_i=s h_i$.

Two separately initialized multilayer perceptron (MLP) heads use pooled image features conditioned on GSD: one jointly predicts projection $\vect q_i\in\R^2$ and a translation output $\vect a_i\in\R^2$ for each view; the other uses the mean feature across views to predict a shared positive scale $s$.
We express translation relative to the first view as $\vect t_i=\vect a_i-\vect a_1$, so $\vect t_1=0$ in both training and inference.
The metric translation is $\vect T_i=s\vect t_i$.
The translation output layer is initialized to zero; all heads and the backbone are trained jointly.

\subsection{Composing the pointmap}
Height-dependent displacement and relative registration translation give the horizontal offset $\vect o_i=h_i\vect q_i+\vect t_i$.
We correct the GSD-derived ground grid $\vect r_i$ to form a normalized pointmap $\hat{\vect Q}_i\in\R^{3\times H\times W}$ and recover metric coordinates as
\begin{equation}
 \hat{\vect Q}_i=(\vect r_i/s+h_i\vect q_i+\vect t_i,\;h_i),
 \qquad \vect P_i=s\hat{\vect Q}_i.
 \label{eq:compose}
\end{equation}
The same height map determines vertical structure and height-dependent displacement, while $\vect t_i$ corrects an image-wide registration shift independently of height.
In the reference-centered frame, this implements Eq.~\eqref{eq:heightcomposition} with $\vect b_i=s\vect t_i$ and $G_i=0$.

%% file: sections/05_training.tex
\subsection{Training objectives}
\label{sec:training}
We supervise the reconstructed surface, its geometric factors, and local surface orientation:
$\mathcal{L}=\mathcal{L}_p+\mathcal{L}_s+5\mathcal{L}_h+\mathcal{L}_o+\mathcal{L}_q+\mathcal{L}_t+0.1\mathcal{L}_n$.
Pixelwise residuals use the Charbonnier penalty~\cite{charbonnier1997regularization} $\rho(\vect e)=\sqrt{\|\vect e\|_2^2+\varepsilon^2}-\varepsilon$, with $\varepsilon=10^{-3}$.
We denote by $\mathcal R$ averaging over valid pixels and views, balanced across building-height bins and building/background regions.

\noindent\textbf{Surface and scale.}\enspace
\label{sec:normalization}
We express ground-truth (GT) pointmaps relative to the first view's calibrated grid center, retaining its ground-height reference.
The GT scale $s^{*}$ is recomputed as the mean distance of valid group points from this origin, giving targets $\vect Q_i^{*}=\vect P_i^{*}/s^{*}$.
A single rigid fit over the group's valid points gives $\widetilde{\vect Q}_i=\vect R\hat{\vect Q}_i+\vect d$; the fitted transform is held fixed during backpropagation.
Point supervision is $\mathcal{L}_p=\mathcal R[c_i\rho(\widetilde{\vect Q}_i-\vect Q_i^{*})-0.2\log c_i]$.
$\mathcal{L}_s$ averages the log-scale error $|\log(s/s^{*})|$ over groups.

\noindent\textbf{Height, offset, and projection.}\enspace
The targets $h_i^{*}=H_i^{*}/s^{*}$ and $\vect o_i^{*}=(\vect P_{i,xy}^{*}-\vect r_i)/s^{*}$ yield $\mathcal{L}_h=\mathcal R[\rho(h_i-h_i^{*})]$ and $\mathcal{L}_o=\mathcal R[\rho(\vect o_i-\vect o_i^{*})]$.
These terms directly constrain height and horizontal correction, without rigid alignment.
Projection loss $\mathcal{L}_q$ averages the cosine distance between directions $(\vect q_i,1)$ and $(\vect q_i^{*},1)$ over labeled views, then groups.
Direction targets follow Sat3D's generation geometry or a local RPC approximation for US3D.

\noindent\textbf{Relative registration.}\enspace
The target $\vect t_i^{*}=\vect T_i^{*}/s^{*}$ uses the labeled metric grid translation relative to the first view, including crop-induced shifts.
$\mathcal{L}_t$ averages $\rho(\vect t_i-\vect t_i^{*})$ over nonreference views and groups, and is zero for single-view inputs.
Together with $\mathcal{L}_o$, it supervises the registration component and the total horizontal correction.

\noindent\textbf{Auxiliary normals.}\enspace
Following the cosine normal objective in the VGGT training implementation~\cite{wang2025vggt}, $\mathcal{L}_n$ compares predicted and GT normals on adjacent triangles, balancing building and background regions.
For Sat3D, an auxiliary surface combines predicted height with GT projection, scale, and ground slope, so this loss backpropagates through the height component only.
US3D instead uses the aligned predicted surface $\widetilde{\vect Q}_i$.

\noindent\textbf{Training setup.}\enspace
\label{sec:implementation}
We fully fine-tune VGGT-$\Omega$ with $512\times512$ inputs and the corresponding resized GSD for a fixed $6000$ updates.
Image exposure is split $50\%$/$40\%$/$10\%$ across US3D, real Sat3D, and simulated Sat3D.
Groups contain $1$--$6$ views of one training location, sampled without replacement; Sat3D groups can mix real and simulated views.
All views in a group share a uniformly sampled rotation from $\{0^\circ,90^\circ,180^\circ,270^\circ\}$.
With $50\%$ probability in multi-view training groups, we keep the reference image intact and independently crop each auxiliary view to $80\%$--$100\%$ of its native side length, then resize it to $512\times512$.
Crop centers vary by at most $2$ output pixels per axis; GSD and geometric labels are updated accordingly.
AdamW uses peak backbone/head rates $10^{-5}/10^{-4}$ with $100$ warm-up steps and cosine decay.
We evaluate the checkpoint at this fixed training endpoint.

%% file: sections/06_experiments.tex
\section{Experiments}
\label{sec:experiments}
We evaluate whether MapLift reconstructs accurate surfaces from map imagery, benefits from joint multi-view prediction, and generalizes across cities and input geometry.

\begin{table}[t]
\caption{Four-view reference-building errors (m$\downarrow$) after shared Sim(3). Overall scores use city means; the lower panel bins GT pixel height above ground and averages supported locations ($40$/$23$ in the highest bin). Public models use RGB-only transfer; MapLift variants use task training and GSD. $\dagger$: AerialMegaDepth weights; DA3: GIANT-1.1. $\ddagger$: Sat3D-only training; other MapLift rows use Sat3D + US3D.}
\label{tab:main}
\centering\small
\setlength{\tabcolsep}{1pt}
\begin{tabular}{@{}lrrr@{\hspace{2pt}}rrr@{}}
\toprule
& \multicolumn{3}{c}{Seattle} & \multicolumn{3}{c}{US3D}\\
\cmidrule(lr){2-4}\cmidrule(lr){5-7}
Method & $E_{\mathrm{3D}}\downarrow$ & $E_z\downarrow$ & $E_{xy}\downarrow$ & $E_{\mathrm{3D}}\downarrow$ & $E_z\downarrow$ & $E_{xy}\downarrow$\\
\midrule
VGGT & \result{v032_axis_vggt_seattle_all}{point3d_m} & \result{v032_axis_vggt_seattle_all}{vertical_m} & \result{v032_axis_vggt_seattle_all}{horizontal_m} & \result{v032_axis_vggt_us3d_all}{point3d_m} & \result{v032_axis_vggt_us3d_all}{vertical_m} & \result{v032_axis_vggt_us3d_all}{horizontal_m}\\
VGGT-$\Omega$ & \result{v032_axis_omega_seattle_all}{point3d_m} & \result{v032_axis_omega_seattle_all}{vertical_m} & \result{v032_axis_omega_seattle_all}{horizontal_m} & \result{v032_axis_omega_us3d_all}{point3d_m} & \result{v032_axis_omega_us3d_all}{vertical_m} & \result{v032_axis_omega_us3d_all}{horizontal_m}\\
$\pi^3$ & \result{v032_axis_pi3_seattle_all}{point3d_m} & \result{v032_axis_pi3_seattle_all}{vertical_m} & \result{v032_axis_pi3_seattle_all}{horizontal_m} & \result{v032_axis_pi3_us3d_all}{point3d_m} & \result{v032_axis_pi3_us3d_all}{vertical_m} & \result{v032_axis_pi3_us3d_all}{horizontal_m}\\
DA3 & \result{v032_axis_da3_seattle_all}{point3d_m} & \result{v032_axis_da3_seattle_all}{vertical_m} & \result{v032_axis_da3_seattle_all}{horizontal_m} & \result{v032_axis_da3_us3d_all}{point3d_m} & \result{v032_axis_da3_us3d_all}{vertical_m} & \result{v032_axis_da3_us3d_all}{horizontal_m}\\
MapAnything & \result{v032_axis_mapanything_seattle_all}{point3d_m} & \result{v032_axis_mapanything_seattle_all}{vertical_m} & \result{v032_axis_mapanything_seattle_all}{horizontal_m} & \result{v032_axis_mapanything_us3d_all}{point3d_m} & \result{v032_axis_mapanything_us3d_all}{vertical_m} & \result{v032_axis_mapanything_us3d_all}{horizontal_m}\\
DUSt3R$^{\dagger}$ & \result{v032_axis_aerial_dust3r_seattle_all}{point3d_m} & \result{v032_axis_aerial_dust3r_seattle_all}{vertical_m} & \result{v032_axis_aerial_dust3r_seattle_all}{horizontal_m} & \result{v032_axis_aerial_dust3r_us3d_all}{point3d_m} & \result{v032_axis_aerial_dust3r_us3d_all}{vertical_m} & \result{v032_axis_aerial_dust3r_us3d_all}{horizontal_m}\\
MASt3R$^{\dagger}$ & \result{v032_axis_aerial_mast3r_seattle_all}{point3d_m} & \result{v032_axis_aerial_mast3r_seattle_all}{vertical_m} & \result{v032_axis_aerial_mast3r_seattle_all}{horizontal_m} & \result{v032_axis_aerial_mast3r_us3d_all}{point3d_m} & \result{v032_axis_aerial_mast3r_us3d_all}{vertical_m} & \result{v032_axis_aerial_mast3r_us3d_all}{horizontal_m}\\
\midrule
MapLift (XYZ) & \result{v037_axis_free_seattle_all}{point3d_m} & \result{v037_axis_free_seattle_all}{vertical_m} & \result{v037_axis_free_seattle_all}{horizontal_m} & \result{v037_axis_free_us3d_all}{point3d_m} & \result{v037_axis_free_us3d_all}{vertical_m} & \result{v037_axis_free_us3d_all}{horizontal_m}\\
MapLift$^{\ddagger}$ & \textbf{\result{v040_axis_threecity_seattle_all}{point3d_m}} & \textbf{\result{v040_axis_threecity_seattle_all}{vertical_m}} & \textbf{\result{v040_axis_threecity_seattle_all}{horizontal_m}} & \underline{\result{v040_axis_threecity_us3d_all}{point3d_m}} & \underline{\result{v040_axis_threecity_us3d_all}{vertical_m}} & \underline{\result{v040_axis_threecity_us3d_all}{horizontal_m}}\\
MapLift & \underline{\result{v036_axis_main_seattle_all}{point3d_m}} & \underline{\result{v036_axis_main_seattle_all}{vertical_m}} & \underline{\result{v036_axis_main_seattle_all}{horizontal_m}} & \textbf{\result{v036_axis_main_us3d_all}{point3d_m}} & \textbf{\result{v036_axis_main_us3d_all}{vertical_m}} & \textbf{\result{v036_axis_main_us3d_all}{horizontal_m}}\\
\midrule
\multicolumn{7}{l}{$E_{\mathrm{3D}}\downarrow$ by GT height: $<20$ / $[20,60)$ / $\geq60$\,m}\\
Method & Low & Mid & High & Low & Mid & High\\
MapLift (XYZ) & \underline{\result{v037_axis_free_seattle_low}{point3d_m}} & \underline{\result{v037_axis_free_seattle_medium}{point3d_m}} & \underline{\result{v037_axis_free_seattle_high}{point3d_m}} & \underline{\result{v037_axis_free_us3d_low}{point3d_m}} & \underline{\result{v037_axis_free_us3d_medium}{point3d_m}} & \underline{\result{v037_axis_free_us3d_high}{point3d_m}}\\
MapLift & \textbf{\result{v036_axis_main_seattle_low}{point3d_m}} & \textbf{\result{v036_axis_main_seattle_medium}{point3d_m}} & \textbf{\result{v036_axis_main_seattle_high}{point3d_m}} & \textbf{\result{v036_axis_main_us3d_low}{point3d_m}} & \textbf{\result{v036_axis_main_us3d_medium}{point3d_m}} & \textbf{\result{v036_axis_main_us3d_high}{point3d_m}}\\
\bottomrule
\end{tabular}
\end{table}

\begin{figure}[t]
\centering
\includegraphics[width=\linewidth,trim=268bp 167bp 292bp 177bp,clip]{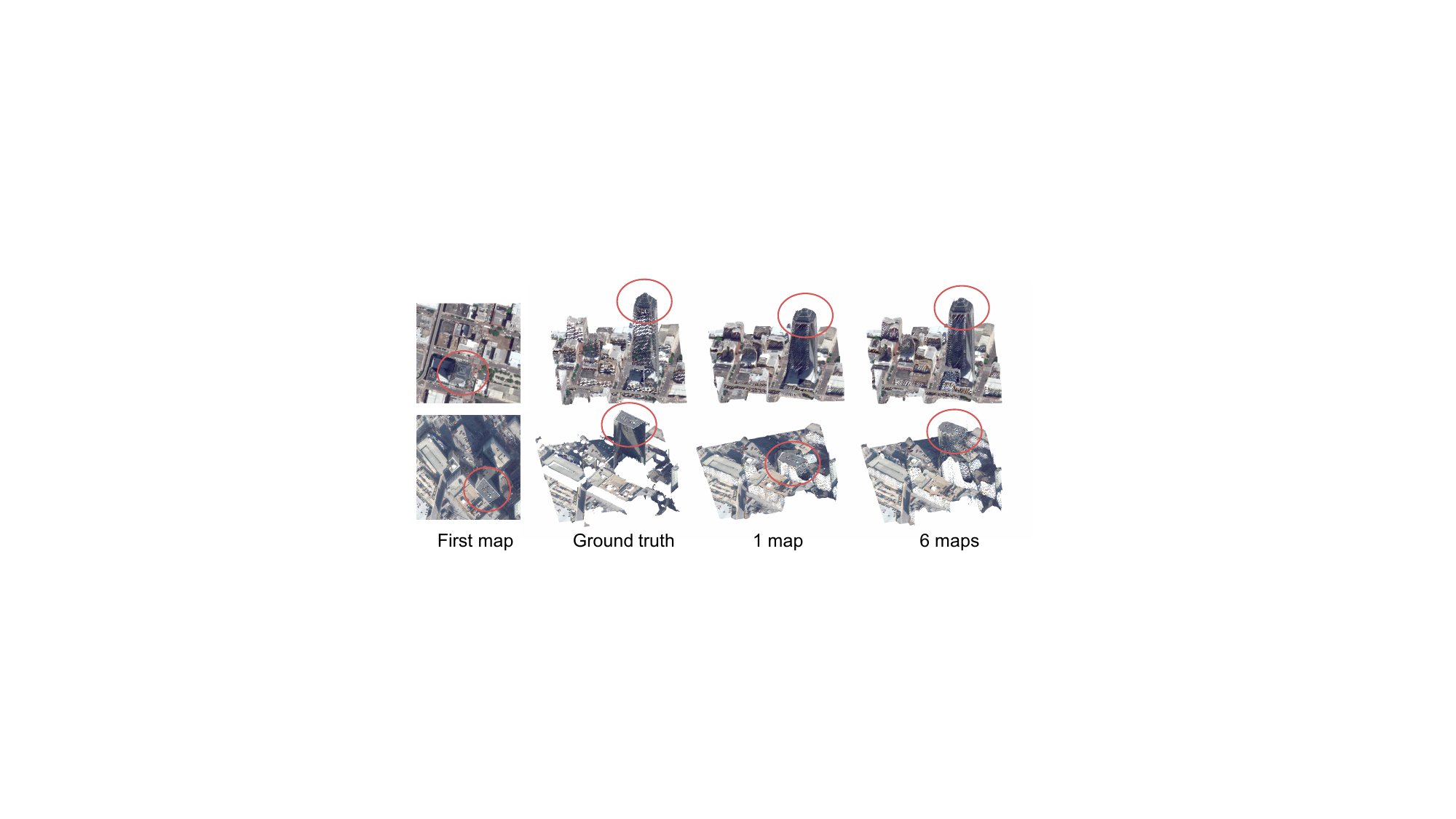}
\caption{Effect of view count in two examples. Columns show the first input map, GT, and MapLift reconstructions from $1$ and $6$ maps. Red circles highlight corresponding building structures.}
\label{fig:view_count_qualitative}
\end{figure}

\begin{figure}[t]
\centering
\includegraphics[width=\linewidth,trim=359bp 161bp 345bp 132bp,clip]{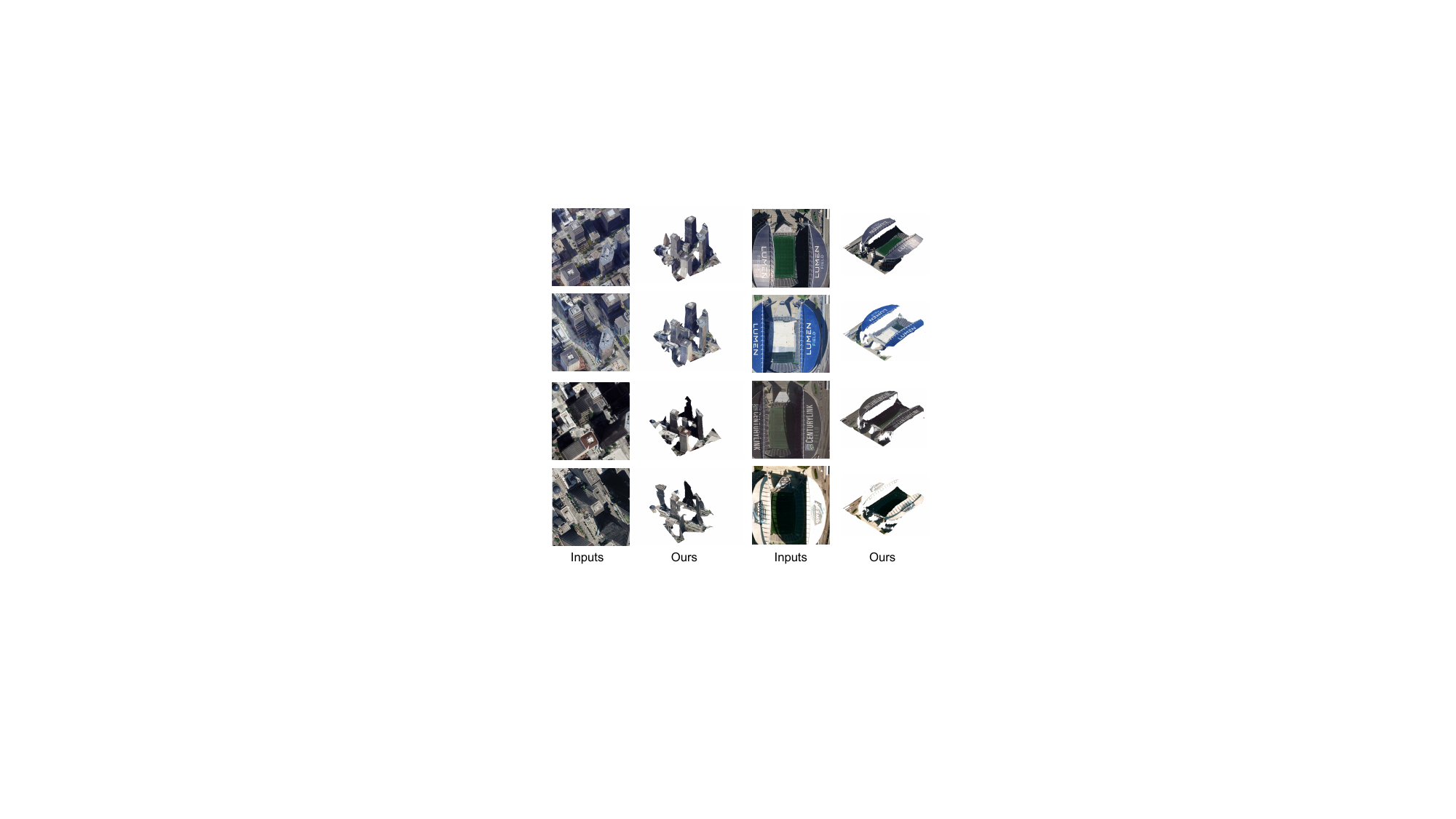}
\caption{Per-view reconstructions for two scenes. Within each scene, the left column shows four input maps and the right column shows the corresponding MapLift pointmaps.}
\label{fig:per_view}
\end{figure}

\begin{figure*}[t]
\centering
\includegraphics[width=\textwidth,trim=48bp 50bp 46bp 36bp,clip]{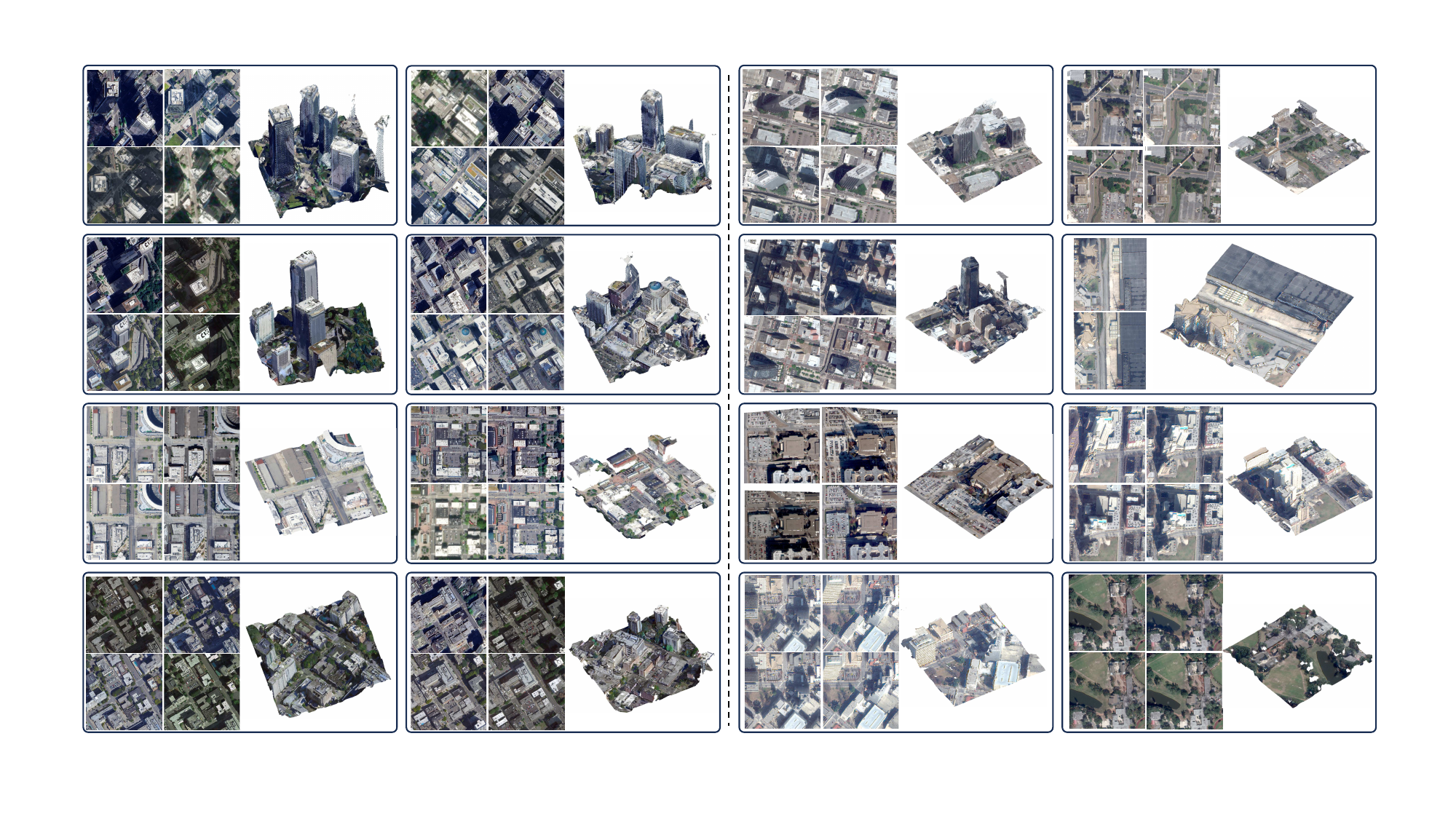}
\caption{MapLift reconstructions across scenes. Each panel pairs input maps with the reconstructed visible surfaces.}
\label{fig:results}
\end{figure*}

\begin{figure*}[t]
\centering
\includegraphics[width=\textwidth,trim=1bp 35bp 1bp 23.5bp,clip]{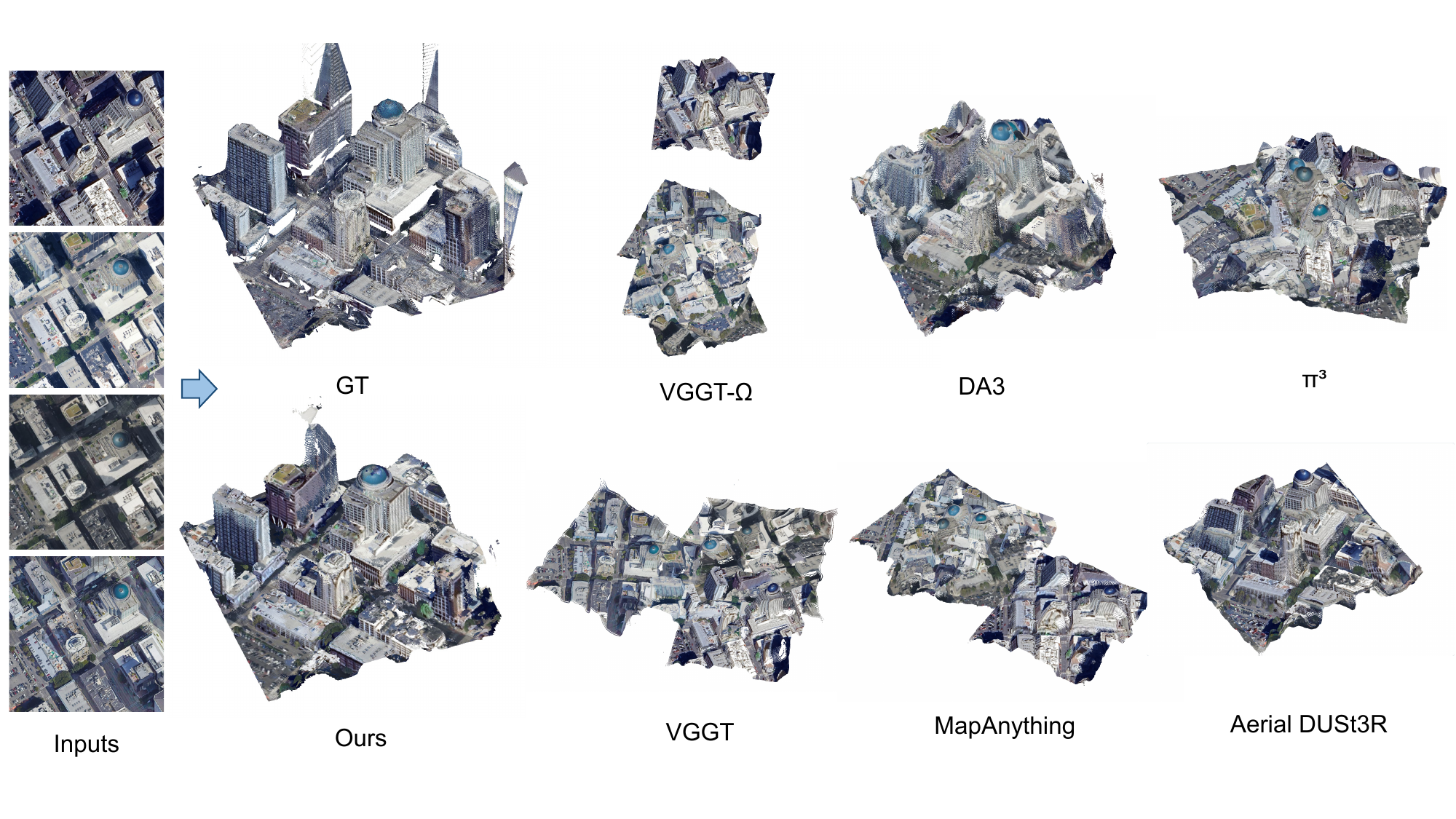}
\caption{Qualitative comparison. Public outputs exhibit misaligned surface groups and distorted building relief; MapLift more accurately preserves the building layout and visible surfaces in the illustrated scenes.}
\label{fig:qualitative}
\end{figure*}

\begin{figure}[t]
\centering
\includegraphics[width=\linewidth,trim=1bp 24bp 14bp 8bp,clip]{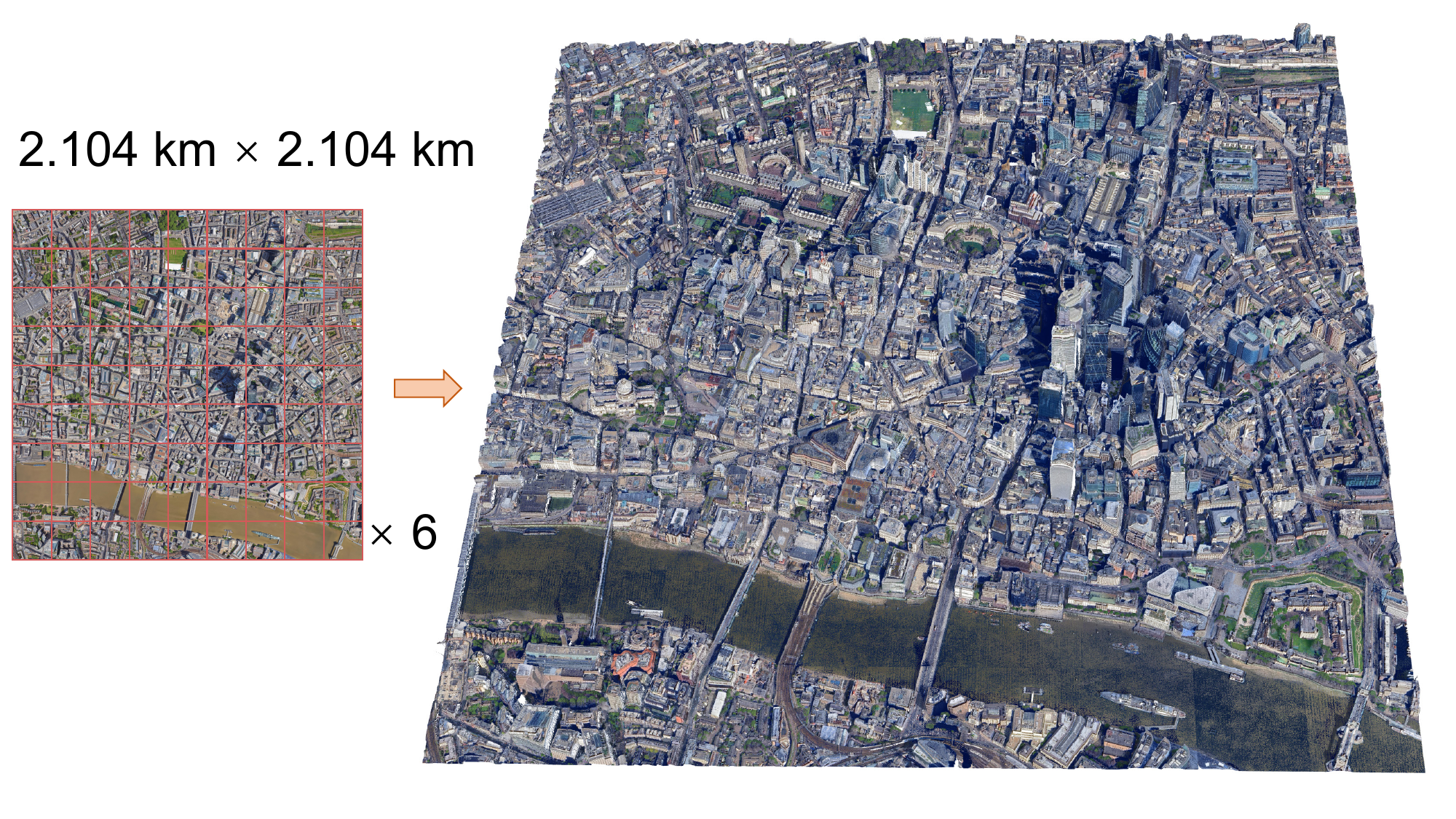}
\caption{Large-area reconstruction in London, covering approximately $4.43\,\mathrm{km}^2$. Left: six-view map input and tile layout. Right: the reconstructed scene point cloud.}
\label{fig:london}
\end{figure}

\subsection{Experimental setting}
\label{sec:data}
\label{sec:metrics}
Sat3D uses Chicago, New York, and San Francisco for training and validation, with Seattle held out for testing.
The Seattle test set is balanced by building height and favors locations with more observations.
US3D uses an approximately $80/20$ split by city and height stratum, keeping all observations of a location together.
Four-view evaluation covers $90$ Seattle and $262$ US3D locations: Seattle tests city transfer, while US3D tests held-out locations within its training cities.

We fit one transform to all GT-valid points in an input group and score reference-building pixels.
Sim(3) removes common pose and scale; SE(3) preserves metric scale.
For the aligned residual $\vect e=\widetilde{\vect P}-\vect P^{*}$, the metrics are $E_{\mathrm{3D}}=\langle\|\vect e\|_2\rangle$, $E_z=\langle|e_z|\rangle$, and $E_{xy}=\langle\sqrt{e_x^2+e_y^2}\rangle$, where $\langle\cdot\rangle$ averages scored pixels.
Accuracy comparisons average references within locations, locations within cities, and cities equally; paired controls use location means.
Additional experimental details and results are provided in the supplementary material.

\subsection{Reconstruction accuracy and generalization}
\label{sec:accuracy}
MapLift achieves lower building errors than the public models and the task-adapted direct pointmap baseline (Table~\ref{tab:main}).
The seven public checkpoints use RGB-only transfer, including the AerialMegaDepth versions of DUSt3R and MASt3R~\cite{vuong2025aerialmegadepth}.
Our direct pointmap baseline, MapLift (XYZ), shares MapLift's pretrained backbone, dense decoder, RGB/GSD inputs, training groups, augmentation, and $6{,}000$-step budget, but directly regresses signed XYZ and confidence with a GSD-conditioned scale head.
It uses point and scale supervision with adapted initialization and learning rates; MapLift uses geometric prediction with auxiliary supervision.

\label{sec:free_xyz}
Compared with direct XYZ prediction, MapLift reduces four-view SE(3) building error by \result{v037_seattle_derived}{main_se3_gain_pct}\% on Seattle and \result{v037_us3d_derived}{main_se3_gain_pct}\% on US3D.
Both vertical and horizontal errors remain lower after Sim(3) alignment, supporting the value of the geometric prediction formulation beyond recovery of a shared scale.
MapLift also recovers metric scale accurately: its SE(3) errors of \result{v036_main_seattle_s4_n4}{se3}/\result{v036_main_us3d_s4_n4}{se3}\,m are close to its Sim(3) scores in Table~\ref{tab:main}.

The advantage persists across GT pixel-height bins (Table~\ref{tab:main}, lower panel). For pixels at least $60$\,m above ground, MapLift reduces 3D error over direct XYZ prediction by \result{v044_height_seattle}{point3d_gain_pct}\%/\result{v044_height_us3d}{point3d_gain_pct}\% on Seattle/US3D, with horizontal reductions of \result{v044_height_seattle}{horizontal_gain_pct}\%/\result{v044_height_us3d}{horizontal_gain_pct}\%.

\label{sec:transfer}
To test transfer beyond the task-training dataset, we retrain MapLift using only the three Sat3D cities, excluding US3D from both task training and initialization calibration.
The architecture, losses, optimizer, and training-step budget are unchanged.
This model retains comparable Seattle accuracy and obtains \result{v040_axis_threecity_us3d_all}{point3d_m}\,m on US3D under Sim(3), below the strongest public transfer model, AerialMegaDepth (MASt3R), but above the mixed-training model's \result{v036_axis_main_us3d_all}{point3d_m}\,m.
It also retains gains from real source views and joint inference.
These results support transfer of Sat3D supervision to US3D's native surface labels, with a remaining benefit from target-dataset training.

Figure~\ref{fig:per_view} shows per-view outputs for two scenes, Fig.~\ref{fig:results} presents reconstructions across scenes, and Fig.~\ref{fig:qualitative} compares MapLift with public models.
In the illustrated comparison, MapLift better preserves building layout, roof relief, and visible facades, while public outputs exhibit displaced surface groups and distorted building shapes.

\subsection{The value of joint multi-view prediction}
\label{sec:views}
\label{sec:joint_fusion}
MapLift benefits from additional observations: increasing the input from one to four views reduces SE(3) error by \result{v036_seattle_derived}{gain14_pct}\%/\result{v036_us3d_derived}{gain14_pct}\% on Seattle/US3D.
Error decreases at every tested view count on the fixed six-view subsets, as illustrated qualitatively in Fig.~\ref{fig:view_count_qualitative}.
At a fixed count of four inputs, real observations outperform repeated copies of the reference, reducing shared-Sim(3) reference-building error by \result{v036_pair_main_seattle}{group_gain}/\result{v036_pair_main_us3d}{group_gain}\,m.
Thus the gain reflects useful source-image content.
MapLift (XYZ) also benefits from additional views; public models show dataset-dependent gains and degradations.

Joint prediction also outperforms independent per-image prediction followed by fusion (Table~\ref{tab:joint_fusion}).
Within each model, both routes use identical weights and input maps, followed by the same voxel fusion.
For MapLift, joint prediction reduces pooled four-view building error by \result{v036_pair_seattle_se3_group_building_m}{reduction_pct}\%/\result{v036_pair_us3d_se3_group_building_m}{reduction_pct}\% on Seattle/US3D, improving \result{v036_pair_seattle_se3_group_building_m}{improved_n}/\result{v036_pair_seattle_se3_group_building_m}{locations} and \result{v036_pair_us3d_se3_group_building_m}{improved_n}/\result{v036_pair_us3d_se3_group_building_m}{locations} locations, respectively.
Reference-only alignment also improves, so the benefit includes local shape.
The fused-surface F1 increases for both models, with MapLift achieving lower point errors and higher F1 under each matched route; coverage decreases, so the fusion gains concern accuracy rather than completeness.

\begin{table}[t]
\caption{Independent per-image prediction versus joint prediction, followed by identical fusion. Each model uses the same weights and four images for both routes. All views: pooled building error after group SE(3); Ref. fit: reference-building error after reference-only SE(3), both in meters. F1@1 measures fused visible surfaces at $1$\,m. Ranks compare rows within each dataset.}
\label{tab:joint_fusion}
\centering\small
\setlength{\tabcolsep}{3pt}
\begin{tabular}{@{}llrrr@{}}
\toprule
Model & Route & All views$\downarrow$ & Ref. fit$\downarrow$ & F1@1$\uparrow$\\
\midrule
\multicolumn{5}{l}{Seattle ($90$ locations)}\\
MapLift (XYZ) & Ind. & \result{v037_joint_free_seattle_independent_se3}{group_building_m} & \result{v037_joint_free_seattle_independent_se3}{reference_fit_building_m} & \result{v037_joint_free_seattle_independent_se3}{fscore_1m}\\
 & Joint & \underline{\result{v037_joint_free_seattle_joint_se3}{group_building_m}} & \underline{\result{v037_joint_free_seattle_joint_se3}{reference_fit_building_m}} & \result{v037_joint_free_seattle_joint_se3}{fscore_1m}\\
MapLift & Ind. & \result{v036_joint_seattle_independent_se3}{group_building_m} & \result{v036_joint_seattle_independent_se3}{reference_fit_building_m} & \underline{\result{v036_joint_seattle_independent_se3}{fscore_1m}}\\
 & Joint & \textbf{\result{v036_joint_seattle_joint_se3}{group_building_m}} & \textbf{\result{v036_joint_seattle_joint_se3}{reference_fit_building_m}} & \textbf{\result{v036_joint_seattle_joint_se3}{fscore_1m}}\\
\midrule
\multicolumn{5}{l}{US3D ($262$ locations)}\\
MapLift (XYZ) & Ind. & \result{v037_joint_free_us3d_independent_se3}{group_building_m} & \result{v037_joint_free_us3d_independent_se3}{reference_fit_building_m} & \result{v037_joint_free_us3d_independent_se3}{fscore_1m}\\
 & Joint & \result{v037_joint_free_us3d_joint_se3}{group_building_m} & \result{v037_joint_free_us3d_joint_se3}{reference_fit_building_m} & \result{v037_joint_free_us3d_joint_se3}{fscore_1m}\\
MapLift & Ind. & \underline{\result{v036_joint_us3d_independent_se3}{group_building_m}} & \underline{\result{v036_joint_us3d_independent_se3}{reference_fit_building_m}} & \underline{\result{v036_joint_us3d_independent_se3}{fscore_1m}}\\
 & Joint & \textbf{\result{v036_joint_us3d_joint_se3}{group_building_m}} & \textbf{\result{v036_joint_us3d_joint_se3}{reference_fit_building_m}} & \textbf{\result{v036_joint_us3d_joint_se3}{fscore_1m}}\\
\bottomrule
\end{tabular}
\end{table}

\subsection{Robustness and large-area reconstruction}
\label{sec:robustness}
We test reduced fields of view and relative registration errors while fixing the scored surface within each test (Table~\ref{tab:robustness}).
Base is the preceding rotation-augmented configuration without translation prediction or crop training; the configuration changes are detailed in the supplementary material.
On the smallest centered crop, MapLift reduces reference-building error from \result{v036_crop_gsd_512_base}{reference_building_se3_m} to \result{v036_crop_gsd_512_main}{reference_building_se3_m}\,m.
Under the strongest auxiliary-view offset, four-view building error decreases from \result{v036_crop_shift_aux_native16_base}{group_building_se3_m} to \result{v036_crop_shift_aux_native16_main}{group_building_se3_m}\,m.
Setting only the final model's predicted translations to zero ($T=0$), with its other predictions fixed, raises the latter error to \result{v036_crop_shift_aux_native16_zero}{group_building_se3_m}\,m, demonstrating that the predicted translations correct relative misregistration.

\begin{table}[t]
\caption{Robustness after shared SE(3) on $90$ Seattle locations. Each block fixes the GT scoring support; all inputs are resized to $512\times512$ with effective GSD. Base is the preceding configuration; $T=0$ removes only the final model's predicted translations at inference.}
\label{tab:robustness}
\centering\small
\setlength{\tabcolsep}{3pt}
\begin{tabular}{@{}lrrr@{}}
\toprule
Condition & Base & MapLift ($T=0$) & MapLift\\
\midrule
\multicolumn{4}{l}{Centered crop: reference-building error (m$\downarrow$)}\\
$1024\times1024$ & \result{v036_crop_gsd_1024_base}{reference_building_se3_m} & \underline{\result{v036_crop_gsd_1024_zero}{reference_building_se3_m}} & \textbf{\result{v036_crop_gsd_1024_main}{reference_building_se3_m}}\\
$512\times512$ & \result{v036_crop_gsd_512_base}{reference_building_se3_m} & \underline{\result{v036_crop_gsd_512_zero}{reference_building_se3_m}} & \textbf{\result{v036_crop_gsd_512_main}{reference_building_se3_m}}\\
\midrule
\multicolumn{4}{l}{Registration offset: four-view building error (m$\downarrow$)}\\
Centered & \result{v036_crop_shift_center_base}{group_building_se3_m} & \underline{\result{v036_crop_shift_center_zero}{group_building_se3_m}} & \textbf{\result{v036_crop_shift_center_main}{group_building_se3_m}}\\
Auxiliary: $8.53$ px & \result{v036_crop_shift_aux_native16_base}{group_building_se3_m} & \underline{\result{v036_crop_shift_aux_native16_zero}{group_building_se3_m}} & \textbf{\result{v036_crop_shift_aux_native16_main}{group_building_se3_m}}\\
\bottomrule
\end{tabular}
\end{table}

\label{sec:london}
We further apply MapLift to a continuous $4.43\,\mathrm{km}^2$ London region (Fig.~\ref{fig:london}).
Each of the $81$ tiles is reconstructed independently from five or six observations, then placed using known tile locations and an external bare-earth DTM.
A timing run with the earlier configuration required $9.14$\,s of network inference for the full region on one GPU.
This example illustrates how local multi-view prediction can be used for large-area reconstruction.

%% file: sections/07_limitations_conclusion.tex
\section{Conclusion}
\label{sec:conclusion}
We presented MapLift, a framework for jointly reconstructing dense urban surfaces from orthorectified satellite images and their GSD.
By linking surface height to the displacement left by orthorectification, MapLift connects map pixels to three-dimensional surfaces and couples vertical structure with horizontal placement.
Combining this representation with pretrained multi-view features produces metric pointmaps in a shared coordinate frame, with learned projection and relative registration corrections.
Sat3D provides the corresponding dense supervision and evaluation setting through real and simulated map observations.
Experiments show more accurate reconstruction than task-adapted XYZ regression and demonstrate that joint inference improves point geometry and fused-surface F1 over independently reconstructing the same images.
The gains from adding real observations show that the model draws on complementary scene evidence across views.
Transfer from Sat3D to US3D, robustness to input misregistration, and the London reconstruction extend these findings across data sources and spatial scales.
Together, the method, data, and evaluation protocol make satellite maps a practical source of observations for learning dense multi-view reconstruction and recovering urban structure.

%% file: sections/90_llm_usage.tex
\section*{LLM Usage Statement}
We used GPT models to assist with manuscript drafting and editing, literature and citation checks, code refinement, and experimental and data-processing planning and analysis.
GPT models also provided feedback on the manuscript's structure and arguments.
The authors take full responsibility for all submitted content, regardless of any LLM or AI-tool use.

%% file: sections/91_data_appendix.tex
\noindent\textbf{Overview.}\enspace Section~\ref{sec:data_appendix} describes how Sat3D maps and labels are generated, how US3D imagery is processed, and how the data are split. It also presents the geometric validation and release plan. Section~\ref{sec:evaluation_details} defines the metrics, compares MapLift with direct XYZ regression, and tests what additional views contribute by comparing independent and joint prediction. It examines how building height, cropping, and map misregistration affect reconstruction, then reports transfer from three-city training and compares reconstruction accuracy and processing time with remote sensing baselines.

\section{Dataset Construction and Quality}
\label{sec:data_appendix}

\subsection{Real-map acquisition and dense labeling}
\label{sec:data_quality}
\noindent\textbf{Sat3D acquisition and registration.}\enspace
Each real map is labeled against a common surface model for its location. The collection covers 500 randomly sampled locations in each of Chicago, New York, San Francisco, and Seattle. Each location includes Bing, Esri, and Google satellite maps and available historical Google Earth imagery of the same footprint. The corresponding textured triangle mesh comes from Google Photorealistic 3D Tiles~\cite{google2026photorealistic} and is registered in the local metric frame.

\noindent\textbf{Projection parameter estimation.}\enspace
Each registered mesh provides five reference renderings: one nadir view and four views tilted by $15^\circ$ toward the east, north, west, and south. Each valid reference pixel records the coordinates of the visible surface point. RoMa~v2~\cite{edstedt2025romav2} matches real maps to the renderings, establishing correspondences between map pixels and mesh points. For pixels with multiple valid matches, the highest-confidence match is retained. At fixed ground sampling distance (GSD), ground correspondences determine horizontal translation. A coarse-to-fine search over azimuth and tilt then minimizes the Huber reprojection loss on above-ground correspondences~\cite{huber1964robust}.

The Chicago check covered 50 locations and 694 maps, of which 693 had sufficient ground matches to assess the initial projection. The median reprojection error was $1.90$ native pixels, computed first over held-out matches per map and then across maps. It includes both matching and projection error.

\noindent\textbf{Manual screening and refinement.}\enspace
Reviewers overlaid mesh outlines on each map and adjusted azimuth, tilt, or translation to align visible roof edges. Temporal changes, unfavorable viewing geometry, or poor image quality could lead to rejection of a map or location. Of 53,000 candidates, manual screening excluded 23,470 maps. After all screening and parameter confirmation, 1,838 locations and 22,233 real maps remained.

\noindent\textbf{Dense labels.}\enspace
The full mesh is projected onto the original image grid with the confirmed parameters using Eq.~(1) of the main paper. Each pixel with a visible triangle receives its surface coordinates, local elevation, and height above the fitted ground plane. Tree pixels are masked during supervision. The final collection averages $12.1$ real maps per location, with $89.79\%$ valid pixels. Figure~\ref{fig:sat3d_four_views} shows real map observations from all four cities alongside the colored point clouds recovered from their dense labels.

\noindent\textbf{Simulated maps.}\enspace To extend the range of viewing directions, each site contributes $10$ mesh renderings with sampled azimuths and inclinations over the footprint of one real map. RGB and geometry come from the same visible surface. Examples from Chicago (Site 119) and San Francisco (Site 473) appear in Fig.~\ref{fig:sat3d_synthetic_views}.

\subsection{Experimental splits and US3D map construction}
\label{sec:data_statistics}
The location splits in Table~\ref{tab:data_splits} test transfer to Seattle after training on the other three Sat3D cities. Of the $437$ retained Seattle locations, the test split takes $30$ from each height stratum (boundaries $20/60$\,m), prioritizing locations with more distinct real observations within each stratum. The remaining $347$ Seattle locations ($2{,}891$ real maps) fall outside the experimental splits. Table~\ref{tab:data_splits} thus accounts for $1{,}491$ Sat3D locations and $19{,}342$ real maps. US3D uses $10/30$\,m boundaries, with $205/1153/175$ training and $52/288/44$ test locations across the low, middle, and high strata.

\begin{table}[htbp]
\centering\small
\begin{tabular}{lrrr}
\toprule
Split & Locations & Real & Simulated\\
\midrule
Three-city TRAIN & 1371 & 17577 & 13710\\
Three-city VAL & 30 & 416 & 300\\
Seattle TEST & 90 & 1349 & 900\\
US3D TRAIN & 1533 & 16300 & --\\
US3D TEST & 384 & 4189 & --\\
\bottomrule
\end{tabular}
\caption{Locations and real and simulated images in each experimental split. All observations of a location share a split.}
\label{tab:data_splits}
\end{table}

\noindent\textbf{US3D.}\enspace
The US3D maps preserve the correspondence between ground-orthorectified RGB and native geometry~\cite{bosch2019semantic}. For each tile, a plane fitted to the USGS $1$\,m bare-earth digital elevation model (DEM)~\cite{usgs1mdem} defines a common ground reference across views. Within the visible building masks, the sampling surface follows this plane and blends into the DEM over $4$\,m outside the masks. Each output pixel takes its RGB, XYZ, height, and class from the same nearest source pixel. XYZ is relative to the shared tile origin.

Of $2278$ candidate tiles, coverage checks, camera deduplication, and geographic quality checks retained $1917$ and excluded $361$. Each retained view has at least $90\%$ image coverage, $60\%$ valid XYZ and height coverage, and $1\%$ valid building pixels. Each retained tile has observations from at least $2$ independent cameras. Checks against the source pixel indices and stored label values confirmed that orthorectification preserves the correspondence between RGB and native surface geometry. Figure~\ref{fig:us3d_processed_views} shows the processed US3D maps and their native point clouds.

\subsection{Validation of the labeling geometry}
\label{sec:geometry_diagnostic}
Airborne LiDAR tests the final Sat3D surface labels in Seattle. Native US3D building points test the local projection model underlying those labels.
\subsubsection{Sat3D validation against airborne LiDAR}
The reference surface derives from the 2021 USGS 3DEP King County airborne LiDAR survey (Delivery 1)~\cite{nv5kingcounty2021}. Each $0.5$\,m cell retains the highest valid first return. For all real Seattle test maps, distances from Sat3D points to the nearest LiDAR surface points in shared cells are measured in the original geographic coordinates and averaged first over views within sites, then equally across sites (Table~\ref{tab:seattle_lidar}).

\begin{table}[htbp]
\centering\small
\setlength{\tabcolsep}{2.5pt}
\begin{tabular}{@{}lrrrr@{}}
\toprule
Height group & Sites & Real maps & 3D distance (m) & Coverage (\%)\\
\midrule
Low & 30 & 620 & 0.557 & 95.0\\
Middle & 30 & 455 & 0.615 & 94.9\\
High & 30 & 274 & 0.908 & 92.7\\
\midrule
All sites & 90 & 1,349 & 0.694 & 94.2\\
\bottomrule
\end{tabular}
\caption{Seattle test results by site height group. Coverage is the percentage of valid Sat3D cells with a LiDAR observation.}
\label{tab:seattle_lidar}
\end{table}

At a median native GSD of $0.228$\,m, the mean Seattle label-to-LiDAR distance is $0.694$\,m. The highest stratum has the lowest coverage ($92.7\%$) and the largest mean distance ($0.908$\,m). Thus all three strata show submeter mean agreement with the measured surface.

\subsubsection{Validation against native US3D geometry}
The US3D sample spans $3$ cities and $3$ height strata from the US3D training set, with $4$ locations per city and stratum, $36$ locations in total, and up to $4$ independent views per location. Each projection vector is obtained by differentiating the original rational polynomial camera model (RPC) locally, with a correction for the slope of the shared ground plane.

Let $\vect r$ denote the planar grid coordinates of a pixel, $h$ its native height above ground, $\vect q$ the projection vector for the view, and $z$ the native elevation. The local model gives the surface point
\[
\vect P=(\vect r+h\vect q,\;z).
\]
Height and projection direction determine horizontal displacement. The vertical coordinate retains the native elevation.
After a single SE(3) fit to all valid points in the group, the mean Euclidean residual over valid building pixels in the fixed reference view is averaged equally across locations.

\begin{table}[htbp]
\centering\small
\begin{tabular}{lr}
\toprule
City & Building point residual (m)\\
\midrule
Atlanta & 0.789\\
Jacksonville & 0.181\\
Omaha & 0.386\\
All locations & 0.452\\
\bottomrule
\end{tabular}
\caption{Mean building point residual of the local model against native US3D geometry at $12$ training locations per city.}
\label{tab:geometry_diagnostic}
\end{table}

The mean building point residual of $0.452$\,m is close to the $0.5$\,m US3D ground sampling interval (Table~\ref{tab:geometry_diagnostic}). The local projection captures building displacement at this resolution. Together with the Seattle LiDAR results, this supports Sat3D labels as a geometric reference for training and evaluating meter-scale reconstruction.

\subsection{Code and dataset release}
\label{sec:data_records}
\begingroup\small
\noindent\textbf{Benchmark.}\enspace The planned Sat3D index lists $1{,}838$ locations, marking the $1{,}491$ benchmark sites (Table~\ref{tab:data_splits}). Real and simulated RGB maps carry GSD, per-pixel XYZ, heights above ground, and validity masks. Processed US3D pairs orthorectified RGB with native geometry and semantics (Sec.~\ref{sec:data_statistics}). Companion materials include ordered view groups, processing and training/evaluation code, and trained checkpoints.

\noindent\textbf{Access.}\enspace The manifest lists sources, versions, licenses, and access routes. Maps, labels, and masks are distributed as permitted. For provider-hosted assets, authorized users match imagery by ID, date, bounds, and grid, and retrieve textured meshes at the recorded anchor and detail level~\cite{google2026photorealistic}. Checksums identify historical source versions.

\noindent\textbf{Reconstruction.}\enspace Mesh registration, reviewed azimuth, tilt, translation, and masks reproduce Sat3D labels on the original grid. Rendering parameters specify simulated views. US3D scripts rebuild aligned maps and labels from sensor imagery, camera models, and surface products.
\par\endgroup

\newcommand{\satfirstcaption}{Real Sat3D maps and colored point clouds. Chicago and New York each contribute four observations of one site. Each row pairs a real map (left) with its point cloud (right). Each 3D point takes its coordinates and color from the geometry label and RGB value of the same pixel.}
\newcommand{\satcontinuedcaption}{Figure~\ref*{fig:sat3d_four_views} (continued). Four observations each of a San Francisco site and a Seattle site. Each row pairs a real map (left) with its colored point cloud (right).}
\newcommand{\usprocessedcaption}{Processed US3D observations of two tiles in Atlanta. Each row corresponds to a separate camera acquisition. Each pair shows the terrain-orthorectified map (left) and its colored point cloud (right).}
\newcommand{\satsyntheticcaption}{Simulated Sat3D observations. Four sets of projection parameters define the renderings for each site in Chicago and San Francisco. Each pair shows the simulated map (left) and the point cloud recovered from its valid geometry labels and colored with its RGB values (right).}

%% file: sections/92_evaluation_details.tex
\section{Evaluation Protocols and Additional Results}
\label{sec:evaluation_details}

\subsection{3D point errors and public-model inference}
The main comparison scores the 3D positions of buildings visible in the reference map. Given an aligned point residual $\vect e=\widetilde{\vect P}-\vect P^{*}$, the mean point, vertical, and horizontal errors are $E_{\mathrm{3D}}=\langle\|\vect e\|_2\rangle$, $E_z=\langle|e_z|\rangle$, and $E_{xy}=\langle\sqrt{e_x^2+e_y^2}\rangle$, where $\langle\cdot\rangle$ averages the scored pixels.
All three metrics use the same transform and the same valid reference-building pixels. SE(3) aligns rotation and translation and preserves metric scale. Sim(3) also fits one common scale to measure shape. $E_z$ is the aligned vertical error. Height above ground uses the local ground surface as its reference. Scores are averaged over references within locations and locations within cities, with equal weight per city.

\noindent\textbf{Public models.}\enspace Inference with DUSt3R~\cite{wang2024dust3r} and MASt3R~\cite{leroy2024mast3r} uses the aerial checkpoints from AerialMegaDepth~\cite{vuong2025aerialmegadepth}, all bidirectional image pairs, and $300$ iterations of dense global alignment. MASt3R supplies pointmaps and confidence. A single-image run fills both input slots with the same observation. VGGT~\cite{wang2025vggt}, $\pi^3$~\cite{wang2025pi3}, DA3~\cite{lin2025depthanything3}, and MapAnything~\cite{keetha2026mapanything} take $518$-pixel inputs, with output pointmaps resampled to $512$ pixels. VGGT-$\Omega$~\cite{wang2026omega} and the aerial models take $512$-pixel inputs. Figures~\ref{fig:comparison_seattle} and~\ref{fig:comparison_us3d} show four-view reconstructions alongside ground truth (GT).

\newcommand{\seattlecomparisoncaption}{Four-view reconstruction in Seattle (rows 1--5 of 15). Each row shows four input maps (A--D), the ground-truth point cloud (GT), and the point clouds predicted by MapLift and six public models.}
\newcommand{\uscomparisoncaption}{Four-view reconstruction in US3D (rows 1--5 of 10, from Atlanta and Jacksonville). Each row shows the four input maps (A--D) and the corresponding ground-truth and predicted point clouds. Model columns follow the same order as in Figure~\ref{fig:comparison_seattle}.}
\newcommand{\comparisoncontinued}[3]{Figure~\ref*{#1} (continued). Four-view reconstruction in #2, rows #3.}

\subsection{Direct XYZ regression under matched observations}

\label{sec:free_xyz_protocol}
\noindent\textbf{MapLift implementation.}\enspace The pooled $2048$-dimensional image feature is concatenated with $\log(\mathrm{GSD}/0.5)$, a constant $1$, and the two nominal grid-center coordinates divided by $259$\,m. Both heads apply layer normalization, a linear layer of width $128$, GELU, and a linear readout. The per-view head predicts two projection and two translation components. The scale head takes the mean feature over views and outputs a scalar correction to log scale. Mixed training uses the fixed height calibration $\alpha=8.1266$. For $N=1,2,3,4,5,6$ views the global batch contains $256,128,84,64,48,40$ groups per update, respectively. The mixed-model training log records $11.35$ hours through update $6000$ on four GPUs.

This control compares geometric prediction with direct coordinate regression on the same maps. MapLift (XYZ) shares the VGGT-$\Omega$ backbone and dense decoder with MapLift. It predicts three signed, normalized coordinates and a confidence per pixel. A GSD-conditioned group scale gives the metric pointmap $\widehat{\vect P}_i=s\widehat{\vect Q}_i$. GSD also enters the scalar coverage hint.

Both models start from the same pretrained weights and train for $6{,}000$ steps with identical observations, augmentations, and reference-centered targets. MapLift (XYZ) weights the robust confidence-weighted point loss and log-scale loss equally, with its own head initialization and learning-rate schedule. Both models weight buildings and nonbuildings by $0.75/0.25$ and give supported building-height bins equal weight. Under these conditions MapLift gives lower four-view building error after rigid alignment on both datasets.

\subsection{What additional observations contribute}

\label{sec:view_protocol}
\noindent\textbf{Number of input views.}\enspace Table~\ref{tab:view_count} follows the same two reference maps per location as distinct source views are added. For each input group, one SE(3) transform is fitted to all GT-valid points. The mean 3D distance over valid building pixels in the reference map gives its score. Scores are averaged over the two references, then over locations within each city, and finally over cities with equal weight.

\begingroup\setlength{\intextsep}{0pt}
\begin{table}[H]
\centering\small
\setlength{\tabcolsep}{2pt}
\begin{tabular*}{\linewidth}{@{\extracolsep{\fill}}lrrrrrr@{}}
\toprule
Dataset & Sites & $N{=}1$ & $N{=}2$ & $N{=}4$ & $N{=}6$ & Reduction\\
\midrule
\multicolumn{7}{@{}l}{\emph{Locations with at least 4 views ($1\!\to\!4$)}}\\
Seattle & 90 & \result{v036_main_seattle_s4_n1}{se3} & \result{v036_main_seattle_s4_n2}{se3} & \result{v036_main_seattle_s4_n4}{se3} & --- & \result{v036_seattle_derived}{gain14_pct}\%\\
US3D & 262 & \result{v036_main_us3d_s4_n1}{se3} & \result{v036_main_us3d_s4_n2}{se3} & \result{v036_main_us3d_s4_n4}{se3} & --- & \result{v036_us3d_derived}{gain14_pct}\%\\
\midrule
\multicolumn{7}{@{}l}{\emph{Locations with at least 6 views ($4\!\to\!6$)}}\\
Seattle & 86 & \result{v036_main_seattle_s6_n1}{se3} & \result{v036_main_seattle_s6_n2}{se3} & \result{v036_main_seattle_s6_n4}{se3} & \result{v036_main_seattle_s6_n6}{se3} & \result{v036_seattle_derived}{gain46_pct}\%\\
US3D & 235 & \result{v036_main_us3d_s6_n1}{se3} & \result{v036_main_us3d_s6_n2}{se3} & \result{v036_main_us3d_s6_n4}{se3} & \result{v036_main_us3d_s6_n6}{se3} & \result{v036_us3d_derived}{gain46_pct}\%\\
\bottomrule
\end{tabular*}
\caption{Effect of input view count $N$ on reference-building point error $E_N$ (m) for mixed-training MapLift. The reduction from $a$ to $b$ views uses unrounded errors, $(E_a-E_b)/E_a\times100\%$.}
\label{tab:view_count}
\end{table}\endgroup

Increasing the input from one to four views reduces error by \result{v036_seattle_derived}{gain14_pct}\% in Seattle and \result{v036_us3d_derived}{gain14_pct}\% on US3D. At locations with six available views, error decreases at every tested view count on both datasets.

\noindent\textbf{Distinct and repeated views.}\enspace Each model receives either four distinct views (ABCD) or four copies of the reference (AAAA) under the same numerical settings.
One Sim(3) fitted to all GT-valid points in the four inputs aligns the building points scored in the fixed reference view.
MapLift's group-fit gains have paired $95\%$ location-bootstrap intervals of $[\result{v036_pair_main_seattle}{group_ci_low},\result{v036_pair_main_seattle}{group_ci_high}]$ on Seattle and $[\result{v036_pair_main_us3d}{group_ci_low},\result{v036_pair_main_us3d}{group_ci_high}]$ on US3D.

At fixed input count, distinct observations reduce MapLift's reference-building error on both datasets. For aerial DUSt3R and MASt3R, distinct observations reduce error in Seattle and increase it on US3D relative to repeated inputs (Table~\ref{tab:interventions}). Table~\ref{tab:interventions} weights locations equally. Atlanta, Jacksonville, and Omaha contribute $172$, $58$, and $32$ locations, respectively, so Atlanta carries more weight here than in the city-averaged main comparison.

\begingroup\setlength{\intextsep}{0pt}
\begin{table}[H]
\centering\small
\setlength{\tabcolsep}{4pt}
\begin{tabular*}{\linewidth}{@{\extracolsep{\fill}}lrrr@{}}
\toprule
Seattle & AAAA$\downarrow$ & ABCD$\downarrow$ & $\Delta\uparrow$\\
\midrule
VGGT & \result{v026_pair_vggt_seattle}{group_repeat} & \result{v026_pair_vggt_seattle}{group_real} & \result{v026_pair_vggt_seattle}{group_gain}\\
VGGT-$\Omega$ & \result{v026_pair_omega_seattle}{group_repeat} & \result{v026_pair_omega_seattle}{group_real} & \result{v026_pair_omega_seattle}{group_gain}\\
$\pi^3$ & \result{v026_pair_pi3_seattle}{group_repeat} & \result{v026_pair_pi3_seattle}{group_real} & \result{v026_pair_pi3_seattle}{group_gain}\\
DA3 & \result{v026_pair_da3_seattle}{group_repeat} & \result{v026_pair_da3_seattle}{group_real} & \result{v026_pair_da3_seattle}{group_gain}\\
MapAnything & \result{v026_pair_mapanything_seattle}{group_repeat} & \result{v026_pair_mapanything_seattle}{group_real} & \result{v026_pair_mapanything_seattle}{group_gain}\\
DUSt3R$^{\dagger}$ & \result{v026_pair_aerial_dust3r_seattle}{group_repeat} & \result{v026_pair_aerial_dust3r_seattle}{group_real} & \result{v026_pair_aerial_dust3r_seattle}{group_gain}\\
MASt3R$^{\dagger}$ & \result{v026_pair_aerial_mast3r_seattle}{group_repeat} & \result{v026_pair_aerial_mast3r_seattle}{group_real} & \result{v026_pair_aerial_mast3r_seattle}{group_gain}\\
\addlinespace[2pt]
MapLift (XYZ) & \underline{\result{v037_repeat_free_seattle}{group_repeat}} & \underline{\result{v037_repeat_free_seattle}{group_real}} & \textbf{\result{v037_repeat_free_seattle}{group_gain}}\\
MapLift & \textbf{\result{v036_pair_main_seattle}{group_repeat}} & \textbf{\result{v036_pair_main_seattle}{group_real}} & \underline{\result{v036_pair_main_seattle}{group_gain}}\\
\midrule
US3D & AAAA$\downarrow$ & ABCD$\downarrow$ & $\Delta\uparrow$\\
\midrule
VGGT & \result{v026_pair_vggt_us3d}{group_repeat} & \result{v026_pair_vggt_us3d}{group_real} & \result{v026_pair_vggt_us3d}{group_gain}\\
VGGT-$\Omega$ & \result{v026_pair_omega_us3d}{group_repeat} & \result{v026_pair_omega_us3d}{group_real} & \result{v026_pair_omega_us3d}{group_gain}\\
$\pi^3$ & \result{v026_pair_pi3_us3d}{group_repeat} & \result{v026_pair_pi3_us3d}{group_real} & \result{v026_pair_pi3_us3d}{group_gain}\\
DA3 & \result{v026_pair_da3_us3d}{group_repeat} & \result{v026_pair_da3_us3d}{group_real} & \result{v026_pair_da3_us3d}{group_gain}\\
MapAnything & \result{v026_pair_mapanything_us3d}{group_repeat} & \result{v026_pair_mapanything_us3d}{group_real} & \result{v026_pair_mapanything_us3d}{group_gain}\\
DUSt3R$^{\dagger}$ & \result{v026_pair_aerial_dust3r_us3d}{group_repeat} & \result{v026_pair_aerial_dust3r_us3d}{group_real} & \result{v026_pair_aerial_dust3r_us3d}{group_gain}\\
MASt3R$^{\dagger}$ & \result{v026_pair_aerial_mast3r_us3d}{group_repeat} & \result{v026_pair_aerial_mast3r_us3d}{group_real} & \result{v026_pair_aerial_mast3r_us3d}{group_gain}\\
\addlinespace[2pt]
MapLift (XYZ) & \underline{\result{v037_repeat_free_us3d}{group_repeat}} & \underline{\result{v037_repeat_free_us3d}{group_real}} & \underline{\result{v037_repeat_free_us3d}{group_gain}}\\
MapLift & \textbf{\result{v036_pair_main_us3d}{group_repeat}} & \textbf{\result{v036_pair_main_us3d}{group_real}} & \textbf{\result{v036_pair_main_us3d}{group_gain}}\\
\bottomrule
\end{tabular*}
\caption{Source content at fixed input count. AAAA repeats the reference and ABCD uses four real observations. Shared Sim(3) reference-building errors and reduction $\Delta=E_{\mathrm{AAAA}}-E_{\mathrm{ABCD}}$ are in meters, averaged over $90$/$262$ locations. $\dagger$: AerialMegaDepth checkpoints.}
\label{tab:interventions}
\end{table}\endgroup\par\medskip

\begin{samepage}
\noindent\textbf{Viewing angle and reconstruction gain.}
At $172$ Atlanta test locations, each image pair was acquired within $173$\,s. Over this interval the scene and sun position change little, while the visible roof and facade areas vary with viewpoint. From the lowest to the highest angle quartile, the reduction in building point error from a second view rises from $0.60$ to $1.21$\,m, and the reduction in height MAE rises from $0.19$ to $0.68$\,m (Table~\ref{tab:atlanta_angle_gain}). The association between angle and point-error reduction persists after adjustment for global RGB histogram distance (partial rank correlation $0.27$, $95\%$ location-bootstrap interval $[0.11,0.42]$). On simulated Sat3D views sharing a textured mesh and baked shadows with mild color augmentation, the second view also reduces point error at all $30$ validation locations, by $1.52$\,m on average.

\nopagebreak[4]\medskip
\begingroup\setlength{\intextsep}{0pt}
\begin{table}[H]
\centering\small
\begin{tabular*}{\linewidth}{@{\extracolsep{\fill}}lrr@{}}
\toprule
Viewing angle & Point gain (m) & Height gain (m)\\
\midrule
$0.0$--$15.3^\circ$  & 0.60 & 0.19\\
$15.3$--$37.9^\circ$ & 1.06 & 0.34\\
$38.1$--$51.6^\circ$ & 1.12 & 0.47\\
$51.7$--$81.2^\circ$ & 1.21 & 0.68\\
\bottomrule
\end{tabular*}
\caption{Gain from a second view on reference buildings. Each quartile contains $43$ locations. Point error uses a shared Sim(3) fit; height MAE uses unaligned above-ground heights.}
\label{tab:atlanta_angle_gain}
\end{table}\endgroup\par
\end{samepage}\medskip

\begin{samepage}
\noindent\textbf{Contributions of height and projection direction.}
With the reference image fixed, the ABCD height map and projection vector each replace the corresponding AAAA prediction in turn (Table~\ref{tab:reference_swap}). In Seattle, using the ABCD height map alone brings point error from $6.52$ to $5.06$\,m, close to the full ABCD result of $4.93$\,m. Changing the vector alone gives $6.48$\,m. Averaged over both replacement orders, the height change accounts for $95\%$ of the total reduction in Seattle and $84\%$ in US3D. The additional views thus help primarily through better height estimates for buildings in the reference image.

\nopagebreak[4]\medskip
\begingroup\setlength{\intextsep}{0pt}
\begin{table}[H]
\centering\small
\begin{tabular*}{\linewidth}{@{\extracolsep{\fill}}llrr@{}}
\toprule
Height source & Vector source & Seattle & US3D\\
\midrule
AAAA & AAAA & 6.52 & 4.36\\
AAAA & ABCD & 6.48 & 4.23\\
ABCD & AAAA & 5.06 & 3.52\\
ABCD & ABCD & 4.93 & 3.31\\
\bottomrule
\end{tabular*}
\caption{Mean reference-building point error (m) in the unaligned local map frame. The reference grid is fixed and its translation is zero. Locations are weighted equally.}
\label{tab:reference_swap}
\end{table}\endgroup\par
\end{samepage}\medskip

\subsection{Matched independent and joint predictions}
\label{sec:joint_protocol}
To measure the benefit of combining observations during inference, the same checkpoint processes four $512\times512$ maps and their GSDs either one view at a time or jointly. The $90$ Seattle and $262$ US3D locations each provide two references, giving $704$ paired comparisons.

Each pointmap enters the map frame at its predicted metric scale. MapLift predicts relative translations for joint inputs and uses zero translation for a single view. MapLift (XYZ) outputs coordinates directly. One SE(3) fitted to all valid points across the four views aligns the reference, pooled building pixels, and fused surface. A second fit to the reference alone measures local shape. Scores average the two references per location, then locations equally.

Fusion represents the metric points in each occupied voxel by their centroid on an origin-anchored $0.25$\,m grid. The choice of voxel size was based on $30$ Sat3D validation locations. Both routes use the same valid source pixels. The visible GT surfaces are deduplicated on the same grid.

Following the point-set evaluation in Tanks and Temples~\cite{knapitsch2017tanks}, the two distances are measured from prediction to GT and from GT to prediction. At $1$\,m, precision is the fraction of predicted points within threshold of GT, and coverage is the fraction of GT points within threshold of a prediction. F1 is their harmonic mean per reference group. On both datasets, joint inference reduces the reference-only shape error and raises F1, while covering a smaller fraction of the visible surface (Table~\ref{tab:joint_fusion_full}). Joint inference may concentrate points from different views on commonly visible surfaces, leaving fewer predictions near GT points at object boundaries or partial occlusions.

\begin{table*}[t]
\centering\small
\setlength{\tabcolsep}{3pt}
\begin{tabular*}{\textwidth}{@{\extracolsep{\fill}}lllrrrrrrr@{}}
\toprule
& & & \multicolumn{3}{c}{Building point error (m)} & \multicolumn{4}{c}{Fused visible surfaces}\\
\cmidrule(lr){4-6}\cmidrule(lr){7-10}
Dataset & Model & Route & Ref.$\downarrow$ & All views$\downarrow$ & Ref. fit$\downarrow$ & $d_{P\to G}\downarrow$ & $d_{G\to P}\downarrow$ & F1@1$\uparrow$ & C@1$\uparrow$\\
\midrule
Seattle ($90$) & MapLift (XYZ) & Independent & \result{v037_joint_free_seattle_independent_se3}{reference_building_m} & \result{v037_joint_free_seattle_independent_se3}{group_building_m} & \result{v037_joint_free_seattle_independent_se3}{reference_fit_building_m} & \result{v037_joint_free_seattle_independent_se3}{accuracy_m} & \underline{\result{v037_joint_free_seattle_independent_se3}{completeness_m}} & \result{v037_joint_free_seattle_independent_se3}{fscore_1m} & \textbf{\result{v037_joint_free_seattle_independent_se3}{coverage_1m}}\\
 &  & Joint & \underline{\result{v037_joint_free_seattle_joint_se3}{reference_building_m}} & \underline{\result{v037_joint_free_seattle_joint_se3}{group_building_m}} & \underline{\result{v037_joint_free_seattle_joint_se3}{reference_fit_building_m}} & \underline{\result{v037_joint_free_seattle_joint_se3}{accuracy_m}} & \textbf{\result{v037_joint_free_seattle_joint_se3}{completeness_m}} & \result{v037_joint_free_seattle_joint_se3}{fscore_1m} & \result{v037_joint_free_seattle_joint_se3}{coverage_1m}\\
 & MapLift & Independent & \result{v036_joint_seattle_independent_se3}{reference_building_m} & \result{v036_joint_seattle_independent_se3}{group_building_m} & \result{v036_joint_seattle_independent_se3}{reference_fit_building_m} & \result{v036_joint_seattle_independent_se3}{accuracy_m} & \result{v036_joint_seattle_independent_se3}{completeness_m} & \underline{\result{v036_joint_seattle_independent_se3}{fscore_1m}} & \underline{\result{v036_joint_seattle_independent_se3}{coverage_1m}}\\
 &  & Joint & \textbf{\result{v036_joint_seattle_joint_se3}{reference_building_m}} & \textbf{\result{v036_joint_seattle_joint_se3}{group_building_m}} & \textbf{\result{v036_joint_seattle_joint_se3}{reference_fit_building_m}} & \textbf{\result{v036_joint_seattle_joint_se3}{accuracy_m}} & \result{v036_joint_seattle_joint_se3}{completeness_m} & \textbf{\result{v036_joint_seattle_joint_se3}{fscore_1m}} & \result{v036_joint_seattle_joint_se3}{coverage_1m}\\
\midrule
US3D ($262$) & MapLift (XYZ) & Independent & \result{v037_joint_free_us3d_independent_se3}{reference_building_m} & \result{v037_joint_free_us3d_independent_se3}{group_building_m} & \result{v037_joint_free_us3d_independent_se3}{reference_fit_building_m} & \result{v037_joint_free_us3d_independent_se3}{accuracy_m} & \result{v037_joint_free_us3d_independent_se3}{completeness_m} & \result{v037_joint_free_us3d_independent_se3}{fscore_1m} & \textbf{\result{v037_joint_free_us3d_independent_se3}{coverage_1m}}\\
 &  & Joint & \result{v037_joint_free_us3d_joint_se3}{reference_building_m} & \result{v037_joint_free_us3d_joint_se3}{group_building_m} & \result{v037_joint_free_us3d_joint_se3}{reference_fit_building_m} & \underline{\result{v037_joint_free_us3d_joint_se3}{accuracy_m}} & \result{v037_joint_free_us3d_joint_se3}{completeness_m} & \result{v037_joint_free_us3d_joint_se3}{fscore_1m} & \result{v037_joint_free_us3d_joint_se3}{coverage_1m}\\
 & MapLift & Independent & \underline{\result{v036_joint_us3d_independent_se3}{reference_building_m}} & \underline{\result{v036_joint_us3d_independent_se3}{group_building_m}} & \underline{\result{v036_joint_us3d_independent_se3}{reference_fit_building_m}} & \result{v036_joint_us3d_independent_se3}{accuracy_m} & \textbf{\result{v036_joint_us3d_independent_se3}{completeness_m}} & \underline{\result{v036_joint_us3d_independent_se3}{fscore_1m}} & \underline{\result{v036_joint_us3d_independent_se3}{coverage_1m}}\\
 &  & Joint & \textbf{\result{v036_joint_us3d_joint_se3}{reference_building_m}} & \textbf{\result{v036_joint_us3d_joint_se3}{group_building_m}} & \textbf{\result{v036_joint_us3d_joint_se3}{reference_fit_building_m}} & \textbf{\result{v036_joint_us3d_joint_se3}{accuracy_m}} & \underline{\result{v036_joint_us3d_joint_se3}{completeness_m}} & \textbf{\result{v036_joint_us3d_joint_se3}{fscore_1m}} & \result{v036_joint_us3d_joint_se3}{coverage_1m}\\
\bottomrule
\end{tabular*}
\caption{Independent and joint prediction on the same four maps. Ref. and All views use one group SE(3) fit. Ref. fit aligns the reference alone. $d_{P\to G}$ and $d_{G\to P}$ are mean distances (m) from prediction to GT and from GT to prediction. F1 and coverage (C) use a $1$\,m threshold. Bold and underlined values mark the best and second-best result within each dataset.}
\label{tab:joint_fusion_full}
\end{table*}

\subsection{Building point errors by height above ground}
\label{sec:height_components}

Table~\ref{tab:height_components} tests how building error varies with pixel height above ground in the same $704$ groups. A pixel at the base of a tall facade counts toward the low bin. Each model uses one group Sim(3) across all height bins and components. Within a bin, scores average the contributing references per location and then the contributing locations.

\begin{table*}[t]
\centering\small
\setlength{\tabcolsep}{4pt}
\begin{tabular*}{\textwidth}{@{\extracolsep{\fill}}lrrrrrrrrr@{}}
\toprule
& \multicolumn{3}{c}{$H^{*}<20$\,m} & \multicolumn{3}{c}{$20\leq H^{*}<60$\,m} & \multicolumn{3}{c}{$H^{*}\geq60$\,m}\\
\cmidrule(lr){2-4}\cmidrule(lr){5-7}\cmidrule(lr){8-10}
Method & $E_{\mathrm{3D}}\downarrow$ & $E_z\downarrow$ & $E_{xy}\downarrow$ & $E_{\mathrm{3D}}\downarrow$ & $E_z\downarrow$ & $E_{xy}\downarrow$ & $E_{\mathrm{3D}}\downarrow$ & $E_z\downarrow$ & $E_{xy}\downarrow$\\
\midrule
\multicolumn{10}{l}{Seattle}\\
VGGT & \result{v032_axis_vggt_seattle_low}{point3d_m} & \result{v032_axis_vggt_seattle_low}{vertical_m} & \result{v032_axis_vggt_seattle_low}{horizontal_m} & \result{v032_axis_vggt_seattle_medium}{point3d_m} & \result{v032_axis_vggt_seattle_medium}{vertical_m} & \result{v032_axis_vggt_seattle_medium}{horizontal_m} & \result{v032_axis_vggt_seattle_high}{point3d_m} & \result{v032_axis_vggt_seattle_high}{vertical_m} & \result{v032_axis_vggt_seattle_high}{horizontal_m}\\
VGGT-$\Omega$ & \result{v032_axis_omega_seattle_low}{point3d_m} & \result{v032_axis_omega_seattle_low}{vertical_m} & \result{v032_axis_omega_seattle_low}{horizontal_m} & \result{v032_axis_omega_seattle_medium}{point3d_m} & \result{v032_axis_omega_seattle_medium}{vertical_m} & \result{v032_axis_omega_seattle_medium}{horizontal_m} & \result{v032_axis_omega_seattle_high}{point3d_m} & \result{v032_axis_omega_seattle_high}{vertical_m} & \result{v032_axis_omega_seattle_high}{horizontal_m}\\
$\pi^3$ & \result{v032_axis_pi3_seattle_low}{point3d_m} & \result{v032_axis_pi3_seattle_low}{vertical_m} & \result{v032_axis_pi3_seattle_low}{horizontal_m} & \result{v032_axis_pi3_seattle_medium}{point3d_m} & \result{v032_axis_pi3_seattle_medium}{vertical_m} & \result{v032_axis_pi3_seattle_medium}{horizontal_m} & \result{v032_axis_pi3_seattle_high}{point3d_m} & \result{v032_axis_pi3_seattle_high}{vertical_m} & \result{v032_axis_pi3_seattle_high}{horizontal_m}\\
DA3-GIANT-1.1 & \result{v032_axis_da3_seattle_low}{point3d_m} & \result{v032_axis_da3_seattle_low}{vertical_m} & \result{v032_axis_da3_seattle_low}{horizontal_m} & \result{v032_axis_da3_seattle_medium}{point3d_m} & \result{v032_axis_da3_seattle_medium}{vertical_m} & \result{v032_axis_da3_seattle_medium}{horizontal_m} & \result{v032_axis_da3_seattle_high}{point3d_m} & \result{v032_axis_da3_seattle_high}{vertical_m} & \result{v032_axis_da3_seattle_high}{horizontal_m}\\
MapAnything & \result{v032_axis_mapanything_seattle_low}{point3d_m} & \result{v032_axis_mapanything_seattle_low}{vertical_m} & \result{v032_axis_mapanything_seattle_low}{horizontal_m} & \result{v032_axis_mapanything_seattle_medium}{point3d_m} & \result{v032_axis_mapanything_seattle_medium}{vertical_m} & \result{v032_axis_mapanything_seattle_medium}{horizontal_m} & \result{v032_axis_mapanything_seattle_high}{point3d_m} & \result{v032_axis_mapanything_seattle_high}{vertical_m} & \result{v032_axis_mapanything_seattle_high}{horizontal_m}\\
DUSt3R$^{\dagger}$ & \result{v032_axis_aerial_dust3r_seattle_low}{point3d_m} & \result{v032_axis_aerial_dust3r_seattle_low}{vertical_m} & \result{v032_axis_aerial_dust3r_seattle_low}{horizontal_m} & \result{v032_axis_aerial_dust3r_seattle_medium}{point3d_m} & \result{v032_axis_aerial_dust3r_seattle_medium}{vertical_m} & \result{v032_axis_aerial_dust3r_seattle_medium}{horizontal_m} & \result{v032_axis_aerial_dust3r_seattle_high}{point3d_m} & \result{v032_axis_aerial_dust3r_seattle_high}{vertical_m} & \result{v032_axis_aerial_dust3r_seattle_high}{horizontal_m}\\
MASt3R$^{\dagger}$ & \result{v032_axis_aerial_mast3r_seattle_low}{point3d_m} & \result{v032_axis_aerial_mast3r_seattle_low}{vertical_m} & \result{v032_axis_aerial_mast3r_seattle_low}{horizontal_m} & \result{v032_axis_aerial_mast3r_seattle_medium}{point3d_m} & \result{v032_axis_aerial_mast3r_seattle_medium}{vertical_m} & \result{v032_axis_aerial_mast3r_seattle_medium}{horizontal_m} & \result{v032_axis_aerial_mast3r_seattle_high}{point3d_m} & \result{v032_axis_aerial_mast3r_seattle_high}{vertical_m} & \result{v032_axis_aerial_mast3r_seattle_high}{horizontal_m}\\
\cmidrule(lr){1-10}
MapLift (XYZ) & \underline{\result{v037_axis_free_seattle_low}{point3d_m}} & \underline{\result{v037_axis_free_seattle_low}{vertical_m}} & \underline{\result{v037_axis_free_seattle_low}{horizontal_m}} & \underline{\result{v037_axis_free_seattle_medium}{point3d_m}} & \underline{\result{v037_axis_free_seattle_medium}{vertical_m}} & \underline{\result{v037_axis_free_seattle_medium}{horizontal_m}} & \underline{\result{v037_axis_free_seattle_high}{point3d_m}} & \underline{\result{v037_axis_free_seattle_high}{vertical_m}} & \underline{\result{v037_axis_free_seattle_high}{horizontal_m}}\\
MapLift & \textbf{\result{v036_axis_main_seattle_low}{point3d_m}} & \textbf{\result{v036_axis_main_seattle_low}{vertical_m}} & \textbf{\result{v036_axis_main_seattle_low}{horizontal_m}} & \textbf{\result{v036_axis_main_seattle_medium}{point3d_m}} & \textbf{\result{v036_axis_main_seattle_medium}{vertical_m}} & \textbf{\result{v036_axis_main_seattle_medium}{horizontal_m}} & \textbf{\result{v036_axis_main_seattle_high}{point3d_m}} & \textbf{\result{v036_axis_main_seattle_high}{vertical_m}} & \textbf{\result{v036_axis_main_seattle_high}{horizontal_m}}\\
\midrule
\multicolumn{10}{l}{US3D}\\
VGGT & \result{v032_axis_vggt_us3d_low}{point3d_m} & \result{v032_axis_vggt_us3d_low}{vertical_m} & \result{v032_axis_vggt_us3d_low}{horizontal_m} & \result{v032_axis_vggt_us3d_medium}{point3d_m} & \result{v032_axis_vggt_us3d_medium}{vertical_m} & \result{v032_axis_vggt_us3d_medium}{horizontal_m} & \result{v032_axis_vggt_us3d_high}{point3d_m} & \result{v032_axis_vggt_us3d_high}{vertical_m} & \result{v032_axis_vggt_us3d_high}{horizontal_m}\\
VGGT-$\Omega$ & \result{v032_axis_omega_us3d_low}{point3d_m} & \result{v032_axis_omega_us3d_low}{vertical_m} & \result{v032_axis_omega_us3d_low}{horizontal_m} & \result{v032_axis_omega_us3d_medium}{point3d_m} & \result{v032_axis_omega_us3d_medium}{vertical_m} & \result{v032_axis_omega_us3d_medium}{horizontal_m} & \result{v032_axis_omega_us3d_high}{point3d_m} & \result{v032_axis_omega_us3d_high}{vertical_m} & \result{v032_axis_omega_us3d_high}{horizontal_m}\\
$\pi^3$ & \result{v032_axis_pi3_us3d_low}{point3d_m} & \result{v032_axis_pi3_us3d_low}{vertical_m} & \result{v032_axis_pi3_us3d_low}{horizontal_m} & \result{v032_axis_pi3_us3d_medium}{point3d_m} & \result{v032_axis_pi3_us3d_medium}{vertical_m} & \result{v032_axis_pi3_us3d_medium}{horizontal_m} & \result{v032_axis_pi3_us3d_high}{point3d_m} & \result{v032_axis_pi3_us3d_high}{vertical_m} & \result{v032_axis_pi3_us3d_high}{horizontal_m}\\
DA3-GIANT-1.1 & \result{v032_axis_da3_us3d_low}{point3d_m} & \result{v032_axis_da3_us3d_low}{vertical_m} & \result{v032_axis_da3_us3d_low}{horizontal_m} & \result{v032_axis_da3_us3d_medium}{point3d_m} & \result{v032_axis_da3_us3d_medium}{vertical_m} & \result{v032_axis_da3_us3d_medium}{horizontal_m} & \result{v032_axis_da3_us3d_high}{point3d_m} & \result{v032_axis_da3_us3d_high}{vertical_m} & \result{v032_axis_da3_us3d_high}{horizontal_m}\\
MapAnything & \result{v032_axis_mapanything_us3d_low}{point3d_m} & \result{v032_axis_mapanything_us3d_low}{vertical_m} & \result{v032_axis_mapanything_us3d_low}{horizontal_m} & \result{v032_axis_mapanything_us3d_medium}{point3d_m} & \result{v032_axis_mapanything_us3d_medium}{vertical_m} & \result{v032_axis_mapanything_us3d_medium}{horizontal_m} & \result{v032_axis_mapanything_us3d_high}{point3d_m} & \result{v032_axis_mapanything_us3d_high}{vertical_m} & \result{v032_axis_mapanything_us3d_high}{horizontal_m}\\
DUSt3R$^{\dagger}$ & \result{v032_axis_aerial_dust3r_us3d_low}{point3d_m} & \result{v032_axis_aerial_dust3r_us3d_low}{vertical_m} & \result{v032_axis_aerial_dust3r_us3d_low}{horizontal_m} & \result{v032_axis_aerial_dust3r_us3d_medium}{point3d_m} & \result{v032_axis_aerial_dust3r_us3d_medium}{vertical_m} & \result{v032_axis_aerial_dust3r_us3d_medium}{horizontal_m} & \result{v032_axis_aerial_dust3r_us3d_high}{point3d_m} & \result{v032_axis_aerial_dust3r_us3d_high}{vertical_m} & \result{v032_axis_aerial_dust3r_us3d_high}{horizontal_m}\\
MASt3R$^{\dagger}$ & \result{v032_axis_aerial_mast3r_us3d_low}{point3d_m} & \result{v032_axis_aerial_mast3r_us3d_low}{vertical_m} & \result{v032_axis_aerial_mast3r_us3d_low}{horizontal_m} & \result{v032_axis_aerial_mast3r_us3d_medium}{point3d_m} & \result{v032_axis_aerial_mast3r_us3d_medium}{vertical_m} & \result{v032_axis_aerial_mast3r_us3d_medium}{horizontal_m} & \result{v032_axis_aerial_mast3r_us3d_high}{point3d_m} & \result{v032_axis_aerial_mast3r_us3d_high}{vertical_m} & \result{v032_axis_aerial_mast3r_us3d_high}{horizontal_m}\\
\cmidrule(lr){1-10}
MapLift (XYZ) & \underline{\result{v037_axis_free_us3d_low}{point3d_m}} & \underline{\result{v037_axis_free_us3d_low}{vertical_m}} & \underline{\result{v037_axis_free_us3d_low}{horizontal_m}} & \underline{\result{v037_axis_free_us3d_medium}{point3d_m}} & \underline{\result{v037_axis_free_us3d_medium}{vertical_m}} & \underline{\result{v037_axis_free_us3d_medium}{horizontal_m}} & \underline{\result{v037_axis_free_us3d_high}{point3d_m}} & \underline{\result{v037_axis_free_us3d_high}{vertical_m}} & \underline{\result{v037_axis_free_us3d_high}{horizontal_m}}\\
MapLift & \textbf{\result{v036_axis_main_us3d_low}{point3d_m}} & \textbf{\result{v036_axis_main_us3d_low}{vertical_m}} & \textbf{\result{v036_axis_main_us3d_low}{horizontal_m}} & \textbf{\result{v036_axis_main_us3d_medium}{point3d_m}} & \textbf{\result{v036_axis_main_us3d_medium}{vertical_m}} & \textbf{\result{v036_axis_main_us3d_medium}{horizontal_m}} & \textbf{\result{v036_axis_main_us3d_high}{point3d_m}} & \textbf{\result{v036_axis_main_us3d_high}{vertical_m}} & \textbf{\result{v036_axis_main_us3d_high}{horizontal_m}}\\
\bottomrule
\end{tabular*}
\caption{Building point, vertical, and horizontal errors after group Sim(3) alignment (m$\downarrow$). Bins use the GT height above ground of each pixel. Each bin weights locations with observations equally. $\dagger$ denotes AerialMegaDepth checkpoints.}
\label{tab:height_components}
\end{table*}

MapLift has the lowest mean point error in every height bin on both datasets. Its largest residuals occur in the highest bin, represented at $40$ Seattle and $23$ US3D locations.

\subsection{Model configurations and robustness to input geometry}
\label{sec:robustness_protocol}
\noindent\textbf{Configuration and translation.}\enspace The crop and offset tests probe sensitivity to field of view and inter-map registration, respectively. Base uses group rotations in training. The final model adds a relative-translation head and auxiliary crop augmentation, uses the reference-grid origin for its targets, and raises the scale and projection-direction loss weights from $0.1$ to $1$. To isolate translation at inference, one control subtracts the predicted horizontal shifts before refitting the group transform.

\noindent\textbf{Crop size.}\enspace Both robustness tests use the same $90$ Seattle locations, $180$ fixed reference groups, and four observations per group.
For centered crops, native side lengths are $1024$, $768$, and $512$ pixels; resizing to $512$ changes effective GSD, field of view, and sampling together.
All conditions score the same central $512\times512$ native window with identical GT masks and bilinear sampling of predicted XYZ. Table~\ref{tab:crop_offset_full} shows that reference-building error increases as the field of view narrows.

\noindent\textbf{Registration offsets.}\enspace Each native crop is $960\times960$ and is resized to $512\times512$.
The reference crop remains centered while the auxiliary crops move $4$, $8$, or $16$ native pixels in three distinct cardinal directions, fixed per group.
These displacements correspond to $2.13$, $4.27$, and $8.53$ input pixels; a control moves every crop together by $16$ native pixels.
GSD is unchanged across offset conditions, and every condition reuses the same GT query support.
Scores average the two targets per location, then weight locations equally. The largest relative offset increases error more than the common shift. Removing the predicted translations further increases error at that offset.

\begin{table}[tbp]
\centering\small\setlength{\tabcolsep}{3pt}
\begin{tabular*}{\linewidth}{@{\extracolsep{\fill}}lrrr@{}}
\toprule
Condition & Base & MapLift ($T=0$) & MapLift\\
\midrule
\multicolumn{4}{@{}l}{\emph{Centered crops, reference buildings}}\\
$1024\times1024$ & \result{v036_crop_gsd_1024_base}{reference_building_se3_m} & \result{v036_crop_gsd_1024_zero}{reference_building_se3_m} & \result{v036_crop_gsd_1024_main}{reference_building_se3_m}\\
$768\times768$ & \result{v036_crop_gsd_768_base}{reference_building_se3_m} & \result{v036_crop_gsd_768_zero}{reference_building_se3_m} & \result{v036_crop_gsd_768_main}{reference_building_se3_m}\\
$512\times512$ & \result{v036_crop_gsd_512_base}{reference_building_se3_m} & \result{v036_crop_gsd_512_zero}{reference_building_se3_m} & \result{v036_crop_gsd_512_main}{reference_building_se3_m}\\
\midrule
\multicolumn{4}{@{}l}{\emph{Registration offsets, buildings across four views}}\\
Centered & \result{v036_crop_shift_center_base}{group_building_se3_m} & \result{v036_crop_shift_center_zero}{group_building_se3_m} & \result{v036_crop_shift_center_main}{group_building_se3_m}\\
Auxiliary $2.13$ px & \result{v036_crop_shift_aux_native4_base}{group_building_se3_m} & \result{v036_crop_shift_aux_native4_zero}{group_building_se3_m} & \result{v036_crop_shift_aux_native4_main}{group_building_se3_m}\\
Auxiliary $4.27$ px & \result{v036_crop_shift_aux_native8_base}{group_building_se3_m} & \result{v036_crop_shift_aux_native8_zero}{group_building_se3_m} & \result{v036_crop_shift_aux_native8_main}{group_building_se3_m}\\
Auxiliary $8.53$ px & \result{v036_crop_shift_aux_native16_base}{group_building_se3_m} & \result{v036_crop_shift_aux_native16_zero}{group_building_se3_m} & \result{v036_crop_shift_aux_native16_main}{group_building_se3_m}\\
All views $8.53$ px & \result{v036_crop_shift_common_native16_base}{group_building_se3_m} & \result{v036_crop_shift_common_native16_zero}{group_building_se3_m} & \result{v036_crop_shift_common_native16_main}{group_building_se3_m}\\
\bottomrule
\end{tabular*}
\caption{Building point error after group SE(3) alignment (m). Each block fixes the scoring region. $T=0$ sets only the predicted translations to zero.}
\label{tab:crop_offset_full}
\end{table}

\noindent\textbf{Orientation.}\enspace Each group is evaluated at $0^\circ$, $90^\circ$, $180^\circ$, and $270^\circ$, with fixed GSD. Predictions are rotated back before scoring.
Across orientations, the range of mean four-view error is below $0.08$\,m on both datasets (Table~\ref{tab:orientation_full}).

\begin{table}[tbp]
\centering\small\setlength{\tabcolsep}{3pt}
\begin{tabular*}{\linewidth}{@{\extracolsep{\fill}}lrrrrrr@{}}
\toprule
Dataset & $N$ & $0^\circ$ & $90^\circ$ & $180^\circ$ & $270^\circ$ & Mean\\
\midrule
Seattle & 4 & 3.758 & 3.781 & 3.804 & 3.830 & 3.793\\
US3D & 2 & 2.689 & 2.702 & 2.636 & 2.720 & 2.687\\
US3D & 3 & 2.416 & 2.396 & 2.418 & 2.410 & 2.410\\
US3D & 4 & 2.119 & 2.105 & 2.061 & 2.135 & 2.105\\
\bottomrule
\end{tabular*}
\caption{Reference-building SE(3) error (m) by input orientation for the final MapLift model. Locations are weighted equally within each dataset and view count.}
\label{tab:orientation_full}
\end{table}

The London example extends tile-level prediction to a continuous region. Each tile uses $512\times512$ maps, with six observations for $63$ tiles and five for $18$.
The $9.14$\,s timing reference was measured for the earlier configuration as the median of $5$ synchronized network-forward runs with model and inputs resident on the GPU.
Known tile locations and an external terrain model place the reconstructed surfaces in a common frame.

\subsection{Three-city training and transfer}
\label{sec:transfer_details}
Training on Chicago, New York, and San Francisco tests how well Sat3D supervision transfers to US3D. The three cities supply $1{,}371$ locations and $31{,}287$ real and simulated maps. Both training configurations use the same VGGT-$\Omega$ initialization, architecture, losses, optimizer schedule, and augmentations. Over $6{,}000$ steps the Sat3D-only model draws $1{,}193{,}650$ real and $298{,}414$ simulated images. Its height readout is calibrated on $12$ Sat3D training groups.

Each configuration uses one training seed, the same view-dependent batch schedule and total image count, and the final checkpoint for evaluation.

For the four-view SE(3) difference, defined as Sat3D-only minus mixed training and averaged over locations, the paired $95\%$ intervals are $[\result{v040_trainpair_seattle_s4_n4}{ci_low},\result{v040_trainpair_seattle_s4_n4}{ci_high}]$\,m on Seattle and $[\result{v040_trainpair_us3d_s4_n4}{ci_low},\result{v040_trainpair_us3d_s4_n4}{ci_high}]$\,m on US3D.
These location-bootstrap intervals indicate similar Seattle errors and lower US3D error with mixed training. The main table averages by city.

On the fixed six-view subsets of Seattle and US3D, the Sat3D-only model's building SE(3) error decreases as the number of input views increases from one to two, four, and six.
Independent and joint inference with the Sat3D-only checkpoint use the same fusion protocol.
On US3D, reference-only SE(3) error decreases from \result{v040_joint_threecity_us3d_independent_se3}{reference_fit_building_m} to \result{v040_joint_threecity_us3d_joint_se3}{reference_fit_building_m}\,m, and F1 at $1$\,m increases from \result{v040_joint_threecity_us3d_independent_se3}{fscore_1m} to \result{v040_joint_threecity_us3d_joint_se3}{fscore_1m}.
Coverage decreases on both datasets, and the US3D GT-to-prediction distance increases. The gains in reference shape and fusion F1 therefore carry over to a dataset held out from task training.

\clearpage
\subsection{Comparison with remote sensing methods}
\label{sec:remote_sensing_baselines}
Table~\ref{tab:rs_ortho} compares building reconstruction from the same four maps. Table~\ref{tab:rs_sensor} compares local building shape, building-pixel coverage and processing time under each method's input requirements.

\noindent\textbf{Accuracy on the same maps.}\enspace MapLift and the winning Overhead Geopose Challenge model~\cite{drivendata2021overhead} receive the same four ground-orthorectified RGB observations. The Geopose challenge includes US3D imagery from Atlanta, Jacksonville, and Omaha. Exact overlap with our test locations is unknown. The released Geopose ensemble estimates geocentric pose per image~\cite{christie2020geocentric}. Its predicted height and displacement, together with map GSD and inter-map translations from SIFT matches~\cite{lowe2004sift}, give metric pointmaps. One SE(3) fit across all four views aligns the reference buildings for scoring.

\par\smallskip\begingroup\setlength{\intextsep}{0pt}
\begin{table}[H]
\centering\small
\begin{tabular*}{\linewidth}{@{\extracolsep{\fill}}lrr@{}}
\toprule
Method & Seattle & US3D \\
\midrule
Geopose winner (incl. US3D training) & 9.326 & 3.685 \\
MapLift, Sat3D only & \textbf{3.711} & \underline{2.650} \\
MapLift, Sat3D + US3D & \underline{3.764} & \textbf{1.862} \\
\bottomrule
\end{tabular*}
\caption{Four-view reference-building $E_{\mathrm{3D}}$ (m$\downarrow$) on the full four-view test cohorts of Seattle ($90$ locations) and US3D ($262$). All methods receive the same map observations.}
\label{tab:rs_ortho}
\end{table}\endgroup\par\smallskip

On the four-view inputs for the six US3D references timed below, median processing times are $2.82$\,s for the Geopose ensemble and pointmap construction and $0.39$\,s for mixed-training MapLift. Both MapLift configurations give lower building error than Geopose in Seattle and on US3D. For MapLift trained on the three Sat3D cities, these results measure transfer to a held-out city and to a different dataset, respectively (Sec.~\ref{sec:transfer_details}).

\medskip
\noindent\textbf{Multi-view satellite reconstruction.}\enspace The three-view comparison uses the two US3D cities with published GeoRay height-search ranges. It includes all $58$ Jacksonville and $32$ Omaha locations in the four-view test subset and uses the first three observations of each ordered group. S2P~\cite{defranchis2014s2p}, SatMVS~\cite{gao2021satmvs}, and GeoRay~\cite{dong2026georay} take original sensor imagery and RPCs. S2P uses stereo matching and triangulation. SatMVS transfers released WHU-TLC weights and uses the native GSD for height refinement. GeoRay uses weights trained on US3D; overlap with our test tiles is unknown. MapLift takes ground-orthorectified RGB maps of the same acquisitions and their GSD. Section~\ref{sec:data_statistics} describes map preparation.

GeoRay and SatMVS process five sensor windows per reference. S2P processes their enclosing rectangle. The target comprises the valid building pixels in the five-window union. Table~\ref{tab:rs_sensor} compares error on the same building pixels predicted by every method and reports coverage separately for each method.

\par\smallskip\begingroup\setlength{\intextsep}{0pt}
\begin{table}[H]
\centering\small
\setlength{\tabcolsep}{2pt}
\begin{tabular*}{\linewidth}{@{\extracolsep{\fill}}lrrr@{}}
\toprule
Method & $E_{\mathrm{3D}}$ $\downarrow$ & Coverage $\uparrow$ & Time $\downarrow$ \\
\midrule
\multicolumn{4}{@{}l}{\itshape Sensor images + RPCs} \\
S2P & 1.195 & 56.01\% & 171.95 \\
SatMVS & 14.886 & 100\% & 2.90 \\
GeoRay & 2.969 & 100\% & 5.97 \\
\midrule
\multicolumn{4}{@{}l}{\itshape Ground-orthorectified RGB + GSD} \\
MapLift, Sat3D only & 1.669 & 100\% & 0.29 \\
MapLift, Sat3D + US3D & 1.226 & 100\% & 0.29 \\
\bottomrule
\end{tabular*}
\caption{Three-view US3D building reconstruction. Error is the mean distance (m) on building pixels predicted by every method. Coverage uses all target building pixels in the five windows as its denominator. Time is in seconds per reference.}
\label{tab:rs_sensor}
\end{table}\endgroup\par\smallskip

Sensor heights are back-projected with the reference RPC. Each method fits one SE(3) per reference on all common valid points and scores the buildings among them. Coverage includes all $90$ locations and $180$ references; $89$ locations and $178$ references have common building points. Errors are averaged over references within locations, locations within cities, and the two cities equally.

We time one reference at each of $3$ preselected locations per city and report the median after warm-up, including input reading, reconstruction and prediction writing. Learned methods use one RTX 4090 and S2P uses one Xeon Gold 6330 CPU thread. Input maps are already orthorectified. The two MapLift variants share an architecture; we time the mixed-training weights.

S2P has the lowest error where matching succeeds, covering $56.01\%$ of target building pixels. Mixed-training MapLift differs from S2P by $0.031$\,m (MapLift minus S2P, paired $95\%$ interval $[-0.116,0.171]$\,m, resampling source tiles within cities). Sat3D-only MapLift also has lower common-building error than GeoRay and SatMVS. Given ground-orthorectified maps and GSD, MapLift takes a median of 0.29\,s per reference with full target-building coverage and requires no RPCs at inference.